\RequirePackage{fix-cm}
\documentclass[a4paper,fleqn]{cas-sc}

\usepackage[numbers,sort&compress]{natbib}
\renewcommand{\bibfont}{\footnotesize}
\usepackage{amsthm}
\usepackage{bm}
\usepackage{algorithm}
\usepackage{algpseudocode}
\usepackage{placeins}
\begingroup\def\bibcite#1#2{}\endgroup

\renewcommand{\ttdefault}{lmtt}
\hypersetup{
  hypertexnames=false,
  pdfauthor={Huy Hoang Le, Kim-Anh Nguyen, Guang Lin},
  pdfsubject={Physics-Informed Wiener Chaos Operators for Ito Stochastic Partial Differential Equations with Dynamics-Dependent Uncertainty Fidelity},
  pdfkeywords={Stochastic partial differential equations, Wiener chaos, Operator learning, Stochastic Galerkin methods, Approximation theory, Uncertainty quantification}
}
\newtheorem{theorem}{Theorem}
\newtheorem{proposition}{Proposition}
\newtheorem{corollary}{Corollary}
\newtheorem{lemma}{Lemma}
\newtheorem{remark}{Remark}

\ExplSyntaxOn
\bool_gset_true:N \g_stm_nologo_bool
\ExplSyntaxOff

\begin{document}
\let\WriteBookmarks\relax
\def\floatpagepagestyle{default}

\shorttitle{Physics-Informed Wiener Chaos Operators for It\^o SPDEs}
\shortauthors{H. H. Le et al.}

\title[mode=title]{Physics-Informed Wiener Chaos Operators for It\^o Stochastic Partial Differential Equations with Dynamics-Dependent Uncertainty Fidelity}

\author[1]{Huy Hoang Le}[orcid=0009-0009-2138-5468]
\ead{lhhoang@powermore.vn}

\author[2]{Kim-Anh Nguyen}[orcid=0000-0002-0976-1987]
\cormark[1]
\ead{nkanh@dut.udn.vn}

\author[3]{Guang Lin}[orcid=0000-0003-3408-847X]
\cormark[1]
\ead{guanglin@purdue.edu}

\cortext[cor1]{Authors to whom any correspondence should be addressed.}

\affiliation[1]{organization={R\&D Department, PowerMore Ltd.}, city={Da Nang}, postcode={550000}, country={Vietnam}}
\affiliation[2]{organization={Department of Electrical Engineering, University of Science and Technology, the University of Danang}, city={Da Nang}, postcode={550000}, country={Vietnam}}
\affiliation[3]{organization={Department of Mathematics, Purdue University}, city={West Lafayette}, state={IN}, postcode={47907}, country={USA}}

\begin{abstract}
Accurate mean-field predictions can conceal severe uncertainty quantification errors, while learning operators for It\^o stochastic partial differential equations under temporally white, spatially projected multiplicative noise faces costly trajectory ensembles and non-differentiable paths. We develop a physics-informed Wiener chaos operator method that learns deterministic Galerkin propagators from modal residuals without simulated trajectory supervision. Noise-amplitude preconditioning, exact lifting of band-limited initial states, sparse Wick--Hermite contractions, and separable differentiation enable direct Parseval evaluation of means, variances, and covariances. At fixed stochastic resolution, we establish small-noise-uniform relative variance stability against the closed Galerkin system under explicit boundedness and non-degeneracy assumptions, and derive reference-free modal and variance bounds for closed Burgers systems via flux symmetry and cubic cancellation. Experiments on linear advection--diffusion, convective Burgers, and cubic Allen--Cahn benchmarks show markedly higher relative variance error for Burgers than Allen--Cahn across paired unseen initial conditions against matched classical Wiener chaos references. Modal decompositions trace this gap to amplitude damping near compressive fronts, and an empirical scaling relation combining viscosity with cumulative deterministic compression predicts log-relative variance error on held-out profiles without refitting. Calibrated ensemble screening isolates reliable Burgers predictions before classical fallback, while cross-hardware benchmarks delineate break-even regimes.
\end{abstract}


\maketitle

%% ============================================================================
\section{Introduction}
\label{sec:intro}

Stochastic partial differential equations (SPDEs) driven by temporal or space--time white noise govern nonlinear filtering~\cite{lototsky1997nonlinear}, stochastic quantization and phase boundaries~\cite{daprato2003strong,hairer2014theory}, randomly forced fluids~\cite{hou2006wiener}, and transport in random media~\cite{holden2010stochastic,lototsky2017stochastic}. For Burgers, advection--diffusion, and Allen--Cahn uncertainty quantification (UQ)~\cite{psaros2023uncertainty}, practitioners require fast parametric maps from initial states and physical parameters to ensemble moments, spatial covariances, and terminal densities across out-of-distribution (OOD) noise levels. Classical Monte Carlo (MC) solvers re-integrate sample ensembles per query and converge slowly with ensemble size~\cite{lord2014introduction}.

For deterministic partial differential equations (PDEs), neural operators (NOs) amortize parametric solution maps. Deep operator networks (DeepONets)~\cite{chen1995universal,lu2021learning,lu2022comprehensive} and Fourier neural operators (FNOs)~\cite{li2021fourier,kovachki2023neural} learn function-space mappings, whereas physics-informed (PI) DeepONets~\cite{raissi2019physics,karniadakis2021physics,wang2021learning,mandl2024separable,huang2025donis} and physics-informed NOs~\cite{li2024physics} train directly from PDE residuals without trajectory labels. Extending physics-informed operator learning without simulated trajectory supervision to white-noise and multiplicative It\^o SPDEs meets three mathematical barriers. Nowhere-differentiable Brownian paths~\cite{lord2014introduction,lototsky2017stochastic} and distributional space--time white noise~\cite{holden2010stochastic,hairer2014theory,lototsky2017stochastic} invalidate pathwise automatic differentiation (AD) of strong governing equations. Under smooth-noise approximations, Karhunen--Lo\`eve (KL) truncations converge to the Stratonovich instead of It\^o limit by the Wong--Zakai theorem~\cite{wong1965convergence,lord2014introduction,lototsky2017stochastic} unless augmented with a drift counterterm, and still require MC inference. Polynomial chaos projection produces a combinatorially growing PDE hierarchy with severe cross-order scale imbalance, spurious soft initial-condition (IC) variance, and gradient dilution.

\begin{figure}[pos=t]
    \centering
    \includegraphics[width=0.82\textwidth]{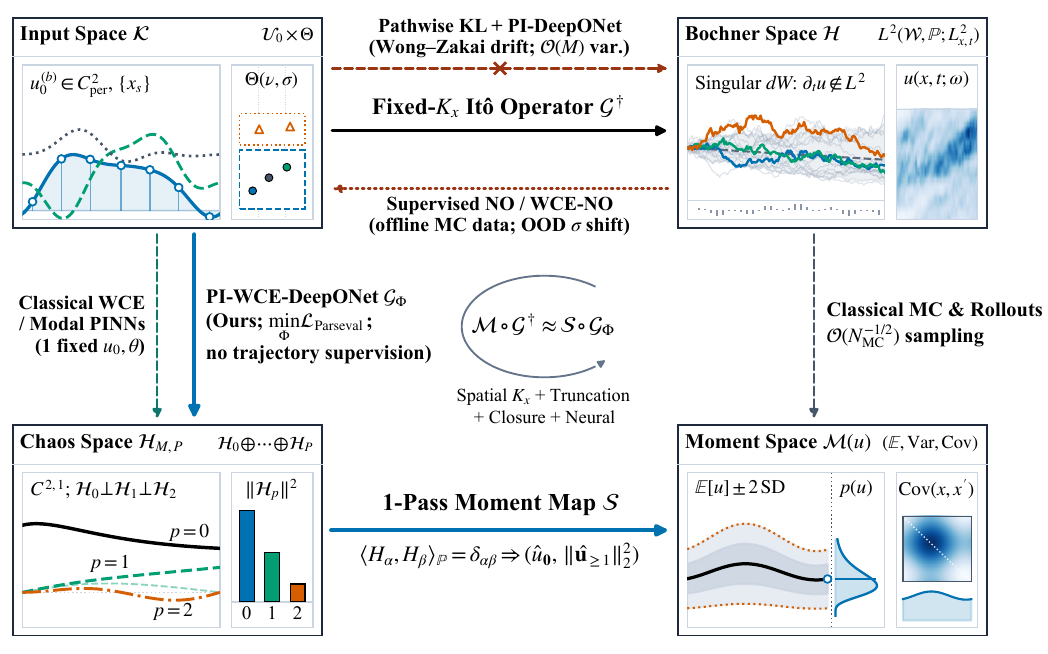}
    \caption{Operator-theoretic positioning of PI-WCE-DeepONet mapping initial conditions and parameters to deterministic chaos modes, direct Parseval moments, and one-point densities without simulated paths.}
    \label{fig:positioning}
\end{figure}

These challenges span four research streams (Table~\ref{tab:positioning} and Fig.~\ref{fig:positioning}). Classical Wiener chaos expansion (WCE) and stochastic Galerkin solvers~\cite{lototsky1997nonlinear,babuska2004galerkin,hou2006wiener,lototsky2017stochastic} integrate per instance, while single-instance modal physics-informed neural networks (PINNs)~\cite{zhang2020learning}, neural WCE solvers~\cite{neufeld2024solving}, physics-constrained polynomial chaos expansions~\cite{sharma2024physics,sharma2025pce}, stochastic Galerkin deep learning~\cite{musco2026deep}, and stochastic separable PINNs~\cite{li2026s2pinn} target random or Galerkin residual formulations without combining parametric It\^o chaos preconditioning and variance-specific stability analysis. By contrast, trajectory- or law-supervised stochastic neural operators~\cite{salvi2022neural,eigel2024functional,shi2026expanding} rely on simulated paths or noise-prior law-matching, and semigroup-factorized solvers for additive noise~\cite{hu2026learn} still train with sampled noise paths and return pathwise rollouts. Deterministic separable or adaptive PINNs using modified multi-layer perceptrons (MLPs)~\cite{wang2021understanding,wang2024respecting,cho2023separable,mandl2024separable} do not address It\^o chaos hierarchies.

Prior solvers already learn polynomial chaos or Galerkin coefficients without simulated solution trajectories~\cite{zhang2020learning,neufeld2024solving,sharma2024physics,sharma2025pce,musco2026deep,li2026s2pinn}. Our approach combines deterministic It\^o--Wick modal residuals, noise-amplitude preconditioning, exact lifting of band-limited initial conditions, and separable forward-mode AD for parametric reuse, reserving MC solvers strictly for held-out validation. Whereas classical stochastic numerics for random conservation laws derive relative-entropy and reconstruction-based a posteriori bounds to drive adaptive refinement~\cite{meyer2020aposteriori,giesselmann2020aposteriori}, we link symmetric Galerkin flux Jacobians to reference-free neural error envelopes, modal compression dynamics, and uncertainty fidelity. Throughout, training without trajectory supervision uses residual objectives free of simulated paths, reference-free denotes bounds evaluated solely from the learned operator under stated hypotheses, and calibrated denotes empirical screening thresholds fitted on small held-out classical-WCE sets.

Beyond eliminating trajectory supervision during training, physics-informed modal operators expose a sharper uncertainty quantification problem: low mean-field or strong mean-square error does not guarantee accurate relative variance or spatial covariance, especially when noise amplitude is small or nonlinear dynamics steepen gradients. Across convective versus dissipative SPDEs, identical stochastic resolutions can yield markedly different uncertainty errors depending on how the governing drift amplifies or damps modal perturbations. Understanding these dynamical pathways is essential both for deriving computable a posteriori error envelopes and for deciding when fast surrogate predictions can be trusted without falling back to classical solvers.

Four scientific questions guide this study. First, can deterministic It\^o--Wick residuals support accurate moment prediction under noise extrapolation? Second, under what assumptions does residual control imply relative variance accuracy? Third, which dynamical and modal mechanisms explain differences in uncertainty fidelity and support selective prediction? Fourth, how do differentiation, stochastic resolution, and reliability requirements affect computational amortization?

Building on Wiener chaos expansions~\cite{cameron1947orthogonal}, It\^o--Wick propagators~\cite{lototsky1997nonlinear,hou2006wiener}, separable DeepONets~\cite{lu2021learning,mandl2024separable}, and Parseval moment identities, our main contributions span four parts:
\begin{enumerate}
    \item Physics-informed stochastic operator learning. We learn It\^o solution operators at prescribed spatial noise resolution through deterministic Wiener chaos propagators without simulated trajectory supervision, combining noise-amplitude preconditioning, exact lifting of band-limited sensor-represented initial conditions, and separable differentiation.
    \item Residual stability and uncertainty error analysis. At fixed stochastic resolution, we establish residual stability and small-noise-uniform relative variance control relative to the closed Galerkin system under explicit boundedness and non-degeneracy assumptions, yielding conditional a posteriori estimates. For closed nonlinear Burgers Galerkin systems, symmetric flux structure and exact cubic cancellation yield reference-free a posteriori bounds on modal and variance errors.
    \item Dynamics-dependent uncertainty fidelity. We quantify the discrepancy between mean-field and uncertainty accuracy and identify compressive fronts as regions of systematic modal amplitude damping. Controlled experiments and independent validation evaluate an empirical scaling relation combining viscosity with cumulative deterministic compression across the tested Burgers initial conditions and viscosities.
    \item Selective reliability and computational reuse. We evaluate calibrated residual- and compression-based screening under independent fixed-threshold testing and quantify the computational trade-offs between prediction accuracy, classical fallback, and amortized inference.
\end{enumerate}

Each contribution separates its mathematical target, stated hypotheses, and empirical support (mapped in full in Table~\ref{tab:theory_exp_map}, Appendix~\ref{app:proofs}). The formulation targets prescribed finite spatial noise resolution with exact lifting for band-limited periodic profiles alongside a separately ablated training recipe (Sections~\ref{sec:math}--\ref{sec:method} and~\ref{sec:scaling_baselines}). Stability, small-noise-uniform relative variance control, and end-to-end closure-defect bounds target the closed Galerkin system and projected equation under audited regularity hypotheses, whereas reference-free Burgers bounds target the closed system via neural flux Jacobians (Section~\ref{sec:theory}). Front-localized amplitude damping and empirical compression-viscosity scaling hold across the tested Burgers profiles and viscosities on untouched holdouts, while calibrated screening, risk-controlled fallback, and break-even trade-offs compare against matched classical solvers and capacity-matched baselines on shared draws (Sections~\ref{sec:experiments}--\ref{sec:scaling_baselines}).

The remainder of the paper is organized as follows. Sections~\ref{sec:math}--\ref{sec:theory} develop the stochastic formulation, operator architecture, and mathematical analysis. Section~\ref{sec:experiments} presents the main numerical benchmarks and generalization audits, Section~\ref{sec:fidelity_mechanisms} analyzes dynamics-dependent uncertainty fidelity and selective prediction, Section~\ref{sec:scaling_baselines} examines differentiation scaling, computational amortization, ablations, two-dimensional extensions, and limitations, and Section~\ref{sec:conclusions} concludes.

%% ============================================================================
\section{Wiener Chaos Formulation and Stochastic Approximation}
\label{sec:math}

Learning an It\^o solution operator directly on rough Brownian sample paths conflates temporal non-differentiability with parametric generalization. In this section, we replace pathwise differentiation with a deterministic PDE hierarchy on smooth Wick--Hermite coordinates, formulate polynomial nonlinearities through sparse contraction algebra, and reduce ensemble moment computation to single-pass Parseval sums.

\begin{table}[pos=t]
\centering
\caption{\textbf{Methodological comparison across spectral and neural approaches for temporally white and spatially projected multiplicative SPDEs.}}
\label{tab:positioning}
{\scriptsize\setlength{\tabcolsep}{1.6pt}%
\begin{tabular}{lcccc}
\toprule
Method & Parametric & Trajectory & It\^o & Moment \\
 & Mapping & Supervision & Formulation & Recovery \\
\midrule
Classical WCE \& Galerkin~\cite{babuska2004galerkin,hou2006wiener} & Per-instance solve & No (det.\ solver) & Yes (WCE) & Direct \\
\makecell[l]{Modal PINNs, WCE, PCE \&\\ S-Galerkin Nets~\cite{zhang2020learning,neufeld2024solving,sharma2024physics,sharma2025pce,musco2026deep,li2026s2pinn}} & Per-instance / gPC & No (physics) & Yes / KL & Direct \\
\makecell[l]{Pathwise KL PI-DeepONet\\ (adapted from~\cite{zhang2019quantifying,wang2021learning})} & Yes & No (pathwise PI) & Wong--Zakai drift & MC sampling \\
Supervised Neural SPDE~\cite{salvi2022neural,eigel2024functional} & Yes & Paired MC paths & Formulation-dependent & Paths / Moments \\
WCE-NO~\cite{shi2026expanding} & Yes & MC / Law-match & Yes & Direct \\
\textbf{PI-WCE-DeepONet (Ours)} & \textbf{Yes} & \textbf{No (det.\ WCE residual)} & \textbf{Retained It\^o} & \textbf{Direct} \\
\bottomrule
\end{tabular}%
}
\end{table}

\subsection{Wiener Chaos Representation}
Let $(\mathcal{W}, \mathcal{F}, \mathbb{P})$ be a complete probability space supporting a cylindrical space--time Wiener process $W$ on the periodic torus $\mathbb{T}_L = \mathbb{R}/(L\mathbb{Z})$ (identified with $\Omega = [0, L) \subset \mathbb{R}$) over $[0, T]$. We solve parametric semilinear It\^o SPDEs with periodic boundary conditions,
\begin{equation}
\begin{cases}
    \mathrm{d}u(x, t) = \big[\mathcal{A}(x; \bm{\theta}) u(x, t) + \mathcal{N}\big(u(x, t), \partial_x u(x, t)\big)\big]\,\mathrm{d}t + \sigma\, g\big(u(x, t)\big)\,\mathrm{d}W(x, t), \\[4pt]
    u(x, 0) = u_0(x), \qquad x \in \mathbb{T}_L, \quad t \in (0, T].
\end{cases}
\label{eq:general_spde}
\end{equation}
Here, $\mathcal{A}(x; \bm{\theta})$ is linear dissipative, $\mathcal{N}$ is a polynomial nonlinearity, $\sigma > 0$ sets noise intensity, and $g(u)$ selects additive ($1$) or multiplicative ($u$) forcing. Given an admissible initial-condition class $\mathcal{U}_0 \subset L^2(\mathbb{T}_L)$ (specialized to compact $\mathcal{K}_u \subset C^2(\mathbb{T}_L)$ in Theorem~\ref{thm:universal}) and parameter domain $\Theta \subset \mathbb{R}^{d_\theta}$, we aim to learn the solution operator $\mathcal{G}^\dagger \colon \mathcal{U}_0 \times \Theta \to L^2(\mathcal{W}, \mathbb{P}; L^2(\Omega \times [0, T]))$ at a prescribed spatial noise resolution $K_x$ (formalized below) without trajectory labels.

To discretize $W$, we pair cosine temporal modes $\{m_i(t)\}_{i=1}^\infty \subset L^2([0, T])$ with periodic Fourier spatial modes $\{e_j(x)\}_{j=1}^\infty \subset L^2(\Omega)$. These basis functions read
\begin{align}
    m_1(t) &= \frac{1}{\sqrt{T}}, \qquad m_i(t) = \sqrt{\frac{2}{T}}\cos\left(\frac{(i-1)\pi t}{T}\right) \quad (i \ge 2), \label{eq:time_basis} \\
    e_1(x) &= \frac{1}{\sqrt{L}}, \qquad e_{2k}(x) = \sqrt{\frac{2}{L}}\cos\left(\frac{2\pi k x}{L}\right), \quad e_{2k+1}(x) = \sqrt{\frac{2}{L}}\sin\left(\frac{2\pi k x}{L}\right) \quad (k \ge 1). \label{eq:space_basis}
\end{align}
Retaining $K_t$ temporal and $K_x$ spatial modes yields $M = K_t K_x$ space--time bases $\psi_m(x, t) = m_i(t) e_j(x)$ from Eqs.~\eqref{eq:time_basis}--\eqref{eq:space_basis} indexed by $m = (i-1)K_x + j$. Setting $K_x = 1$ with $e_1 \equiv L^{-1/2}$ produces spatially homogeneous temporal noise of effective scalar amplitude $\sigma / \sqrt{L}$ (equal to $\sigma$ when $L = 1$). Across all temporal indices $i \ge 1$ and spatial modes $1 \le j \le K_x$, we obtain complete i.i.d.\ standard normal coordinates $\xi_{(i, j)} = \int_0^T \int_\Omega m_i(t) e_j(x)\,\mathrm{d}W \sim \mathcal{N}(0, 1)$, retaining $\{\xi_m\}_{m=1}^M$ for $i \le K_t$.

From probabilists' Hermite polynomials $h_n(\xi) = (-1)^n e^{\xi^2/2} (\mathrm{d}^n / \mathrm{d}\xi^n) e^{-\xi^2/2}$, define the infinite multi-index set $\mathcal{J}_\infty^{K_x} = \{\bm{\alpha} = (\alpha_{ij})_{i \ge 1,\, 1 \le j \le K_x} : \sum_{i, j} \alpha_{ij} < \infty\}$ and retained set $\mathcal{J}_{M, P} = \{\bm{\alpha} \in \mathcal{J}_\infty^{K_x} : |\bm{\alpha}| \le P,\; \alpha_{ij} = 0 \text{ for } i > K_t\}$ of size $J = \tbinom{M + P}{P}$, sorted by $p = |\bm{\alpha}|$. The Wick--Hermite basis $H_{\bm{\alpha}}(\bm{\xi}) = \prod_{i, j} h_{\alpha_{ij}}(\xi_{(i,j)})/\sqrt{\alpha_{ij}!}$ over $\bm{\alpha} \in \mathcal{J}_\infty^{K_x}$ is complete and orthonormal in $L^2(\mathcal{W}, \mathcal{F}_{\bm{\xi}}^{K_x}, \mathbb{P})$, where $\mathcal{F}_{\bm{\xi}}^{K_x} \equiv \sigma(\{\xi_{(i, j)}\}_{i \ge 1,\, 1 \le j \le K_x})$, satisfying $\mathbb{E}[H_{\bm{\alpha}} H_{\bm{\beta}}] = \delta_{\bm{\alpha}\bm{\beta}}$~\cite{cameron1947orthogonal}. Let $u$ denote the SPDE solution under full cylindrical noise and $u^{K_x}$ denote the solution of Eq.~\eqref{eq:general_spde} under $K_x$-mode spatially projected noise $\mathrm{d}W_{K_x}$. Truncating to $\mathcal{J}_{M, P}$ defines the $L^2(\mathcal{W})$-orthogonal projection $u_{M, P} = \Pi_{M, P} u^{K_x}$ via
\begin{equation}
    u_{M, P}(x, t, \omega) = \sum_{\bm{\alpha} \in \mathcal{J}_{M, P}} u_{\bm{\alpha}}(x, t)\, H_{\bm{\alpha}}(\bm{\xi}(\omega)), \qquad u_{\bm{\alpha}}(x, t) = \mathbb{E}\big[u^{K_x}(x, t, \omega) H_{\bm{\alpha}}(\bm{\xi}(\omega))\big].
    \label{eq:wce_trunc}
\end{equation}
This yields the five-level approximation chain $u \to u^{K_x} \to \Pi_{M, P} u^{K_x} \to u_{M, P}^{\mathrm{cl}} \to \hat{u}_{M, P}$, separating spatial noise discretization ($W \to W_{K_x}$), orthogonal chaos projection, nonlinear closure, and neural approximation (Table~\ref{tab:symbol_glossary}, Appendix~\ref{app:mc_hyper}, summarizes all recurring notation). Fixed-$K_x$ Monte Carlo comparisons in Section~\ref{sec:1d_benchmarks} evaluate temporal-basis, chaos-order, closure, and neural errors relative to $u^{K_x}$, while spatial $K_x$ refinement is examined in Section~\ref{sec:basis_rank} and Appendix~\ref{app:wce_scaling}.

\subsection{Deterministic Propagator and Nonlinear Closure}
Projecting the It\^o integral onto each truncated basis polynomial $H_{\bm{\gamma}}(\bm{\xi})$ in Eq.~\eqref{eq:wce_trunc} transfers rough stochastic forcing into a strictly lower-triangular deterministic coupling, whereas nonlinear drift requires a finite-dimensional closure whose discrepancy is accounted for separately (Proposition~\ref{prop:propagator}).

\begin{proposition}[Stochastic Projection and Nonlinear Closure~\cite{lototsky1997nonlinear,hou2006wiener,lototsky2017stochastic}]
\label{prop:propagator}
Fix spatial noise resolution $K_x \ge 1$ and consider the spatially projected target SPDE~\eqref{eq:general_spde} driven by $\mathrm{d}W_{K_x}$ with solution $u^{K_x}$, where $K_x = 1$ corresponds to spatially homogeneous temporal noise. Assume $u^{K_x}$ is an $\{\mathcal{F}_t\}_{t \in [0, T]}$-progressively measurable $L^2(\Omega)$-valued strong (or analytically weak) solution driven by $W_{K_x}$ with deterministic $u_0 \in L^2(\Omega)$ satisfying $\mathbb{E}\int_0^T (\|u^{K_x}\|_{L^2(\Omega)}^2 + \|\mathcal{A}u^{K_x}\|_{L^2(\Omega)}^2 + \|\mathcal{N}(u^{K_x}, \partial_x u^{K_x})\|_{L^2(\Omega)}^2 + \|g(u^{K_x})\|_{L^2(\Omega)}^2)\,\mathrm{d}s < \infty$ (with closed linear operator $\mathcal{A}$, or its weak spatial counterpart). Meanwhile, $\{H_{\bm{\gamma}}(\bm{\xi})\}_{\bm{\gamma} \in \mathcal{J}_\infty^{K_x}}$ is complete in $L^2(\mathcal{W}, \mathcal{F}_{\bm{\xi}}^{K_x}, \mathbb{P})$ with full-coordinate expansion $g(u^{K_x}) = \sum_{\bm{\beta} \in \mathcal{J}_\infty^{K_x}} g_{\bm{\beta}} H_{\bm{\beta}}$ (extending beyond retained indices $i \le K_t$ in $\mathcal{J}_{M, P}$). Projecting Eq.~\eqref{eq:general_spde} onto $\{H_{\bm{\gamma}}(\bm{\xi})\}_{\bm{\gamma} \in \mathcal{J}_{M, P}}$ gives the exact projection identity
\begin{equation*}
\begin{aligned}
    \partial_t u_{\bm{\gamma}}(x, t)
      &= \mathcal{A}(x; \bm{\theta}) u_{\bm{\gamma}}(x, t)
       + \mathbb{E}\big[\mathcal{N}(u^{K_x}, \partial_x u^{K_x}) H_{\bm{\gamma}}\big] \\
      &\quad + \sigma \sum_{m:\,\gamma_m \ge 1} \sqrt{\gamma_m}\, \psi_m(x, t)\, g_{\bm{\gamma} - \bm{\epsilon}_m}(x, t),
\end{aligned}
\end{equation*}
where linear drift and lower-triangular It\^o forcing projections are exact on $\bm{\gamma} \in \mathcal{J}_{M, P}$ for $g(u) \in \{1, u\}$. Setting $q = \Pi_{M, P} u^{K_x}$ and replacing $\Pi_{M, P}\mathcal{N}(u^{K_x}, \partial_x u^{K_x})$ by $\mathcal{N}^{\mathrm{cl}}(q)$ (Section~\ref{sec:closure_algebra}) splits the closure defect $\Delta^{\mathrm{cl}} = (\Pi_{M, P}\mathcal{N}(u^{K_x}) - \Pi_{M, P}\mathcal{N}(q)) + (\Pi_{M, P}\mathcal{N}(q) - \mathcal{N}^{\mathrm{cl}}(q))$ into omitted-mode feedback (present in Burgers and Allen--Cahn) and the internal truncated-cubic contraction defect (Allen--Cahn only), with spatial noise truncation entering separately. Both parts vanish for linear drift; Proposition~\ref{prop:error_decomp} treats nonlinear discrepancy. Setting $g_{\bm{\beta}}^{\mathrm{cl}} \equiv \delta_{\bm{\beta}, \bm{0}}$ ($g(u)=1$) or $g_{\bm{\beta}}^{\mathrm{cl}} \equiv u_{\bm{\beta}}^{\mathrm{cl}}$ ($g(u)=u$) yields the closed propagator
\begin{equation}
\begin{aligned}
    \partial_t u_{\bm{\gamma}}^{\mathrm{cl}}(x, t)
      &= \mathcal{A}(x; \bm{\theta}) u_{\bm{\gamma}}^{\mathrm{cl}}(x, t)
       + \mathcal{N}_{\bm{\gamma}}^{\mathrm{cl}}\big(\{u_{\bm{\alpha}}^{\mathrm{cl}}\}_{\bm{\alpha} \in \mathcal{J}_{M, P}}\big) \\
      &\quad + \sigma \sum_{m:\,\gamma_m \ge 1} \sqrt{\gamma_m}\, \psi_m(x, t)\, g_{\bm{\gamma} - \bm{\epsilon}_m}^{\mathrm{cl}}(x, t),
\end{aligned}
    \label{eq:propagator}
\end{equation}
for every $\bm{\gamma} \in \mathcal{J}_{M, P}$ from initial conditions
\begin{equation}
    u_{\bm{0}}^{\mathrm{cl}}(x, 0) = u_0(x), \qquad u_{\bm{\gamma}}^{\mathrm{cl}}(x, 0) = 0 \quad \text{for all } |\bm{\gamma}| \ge 1,
    \label{eq:propagator_ic}
\end{equation}
where $\bm{\epsilon}_m = (0, \dots, 1, \dots, 0)$ is the $m$-th unit multi-index.
\end{proposition}

\begin{proof}[Proof sketch]
Deterministic $u_0$ and $\mathbb{E}[H_{\bm{\gamma}}] = \delta_{\bm{\gamma}, \bm{0}}$ yield Eq.~\eqref{eq:propagator_ic}, while It\^o--Skorokhod identification and Malliavin duality produce the lower-triangular sum without Wong--Zakai drift (Appendix~\ref{app:proofs_propagator}).
\end{proof}
Finite-chaos reconstructions $\hat{u}_{M, P}(x, t, \omega)$ need not remain adapted to $\{\mathcal{F}_t\}$ at intermediate times $t \in (0, T)$.

\begin{remark}[Lower-Triangular It\^o Coupling and Stratonovich Form]
\label{rem:stratonovich}
For multiplicative noise $g(u) = u$, the It\^o forcing in Eq.~\eqref{eq:propagator} is strictly lower-triangular in chaos order ($\bm{\gamma}$ depends only on $\bm{\gamma} - \bm{\epsilon}_m$ at order $|\bm{\gamma}| - 1$), whereas Stratonovich equations require adding the Wong--Zakai counterterm $\tfrac{1}{2}\sigma^2 g'(u^{K_x})g(u^{K_x})\sum_{j=1}^{K_x} e_j(x)^2$ (equal to $\tfrac{1}{2}\sigma^2 (K_x/L) g'(u^{K_x})g(u^{K_x})$ for odd $K_x$ in Eq.~\eqref{eq:space_basis}).
\end{remark}

\subsection{Polynomial Product Structure and Statistical Moments}
\label{sec:closure_algebra}
Proposition~\ref{prop:propagator} isolates additive and multiplicative Brownian forcing on the right-hand side of Eq.~\eqref{eq:propagator}, whereas polynomial drift terms $\mathcal{N}_{\bm{\gamma}}$ couple all chaos orders through Feldheim triple Wick--Hermite expectations~\cite{hou2006wiener} (Proposition~\ref{prop:triple}).

\begin{proposition}[Polynomial Chaos Product Structure]
\label{prop:triple}
Let $u = \sum_{\bm{\alpha} \in \mathcal{J}_{M, P}} u_{\bm{\alpha}} H_{\bm{\alpha}}$ and $v = \sum_{\bm{\beta} \in \mathcal{J}_{M, P}} v_{\bm{\beta}} H_{\bm{\beta}}$. The $\bm{\gamma}$-th chaos projection of their pointwise product is
\begin{equation}
\begin{aligned}
    (u v)_{\bm{\gamma}}
      &= \sum_{\bm{\alpha} \in \mathcal{J}_{M, P}} \sum_{\bm{\beta} \in \mathcal{J}_{M, P}} C_{\bm{\alpha}\bm{\beta}\bm{\gamma}}\, u_{\bm{\alpha}} v_{\bm{\beta}}, \\
    C_{\bm{\alpha}\bm{\beta}\bm{\gamma}}
      &= \mathbb{E}[H_{\bm{\alpha}} H_{\bm{\beta}} H_{\bm{\gamma}}] = \prod_{m=1}^M c_{1\mathrm{D}}(\alpha_m, \beta_m, \gamma_m).
\end{aligned}
    \label{eq:triple_prod}
\end{equation}
For $n_1, n_2, n_3 \in \mathbb{N}_0$, the univariate factor takes the closed form
\begin{equation}
    c_{1\mathrm{D}}(n_1, n_2, n_3) = \begin{cases}
    \dfrac{\sqrt{n_1!\,n_2!\,n_3!}}{(s-n_1)!\,(s-n_2)!\,(s-n_3)!}, & \begin{array}[c]{@{}l@{}} \text{if } n_1 + n_2 + n_3 = 2s\ (s \in \mathbb{N}_0) \\[1pt] \text{and } s \ge \max(n_1, n_2, n_3), \end{array} \\[10pt]
    0, & \text{otherwise.}
    \end{cases}
    \label{eq:feldheim_1d}
\end{equation}
For second-order chaos with $P = 2$ and $J = 1 + M + M(M+1)/2$, Eq.~\eqref{eq:feldheim_1d} yields the exact ordered nonzero triple count $N_{\mathrm{nnz}} = 1 + 3(J-1) + 3M^2 + M^3 = \mathcal{O}(J^{3/2})$, versus $\mathcal{O}(J^3)$ dense entries.
\end{proposition}

\begin{proof}[Proof sketch]
Coordinate independence factors $C_{\bm{\alpha}\bm{\beta}\bm{\gamma}}$, Hermite linearization gives Eq.~\eqref{eq:feldheim_1d}, and parity-triangle counting at $P=2$ yields $N_{\mathrm{nnz}} = \mathcal{O}(J^{3/2})$ (Appendix~\ref{app:proofs_propagator}).
\end{proof}

These selection rules leave $N_{\mathrm{nnz}} \ll J^3$ nonzero triples $\{(\bm{\alpha}_k, \bm{\beta}_k, \bm{\gamma}_k, C_k)\}_{k=1}^{N_{\mathrm{nnz}}}$ ($4{,}456$ vs.\ $2{,}515{,}456$ at $M = 15, P = 2$). For any $q \in \mathcal{V}_{M, P}$, retained-subspace closures evaluate as $(q\partial_x q)_{\bm{\gamma}} = \sum_{k:\,\bm{\gamma}_k = \bm{\gamma}} C_k\, q_{\bm{\alpha}_k} \partial_x q_{\bm{\beta}_k}$ and $(\mathcal{C}_P(q))_{\bm{\gamma}} \equiv (q\,\Pi_{M, P}(q^2))_{\bm{\gamma}} = \sum_{k:\,\bm{\gamma}_k = \bm{\gamma}} C_k\, q_{\bm{\alpha}_k} (q^2)_{\bm{\beta}_k}$, where $(q^2)_{\bm{\beta}} = \sum_{k':\,\bm{\gamma}_{k'} = \bm{\beta}} C_{k'}\, q_{\bm{\alpha}_{k'}} q_{\bm{\beta}_{k'}}$. Sparse contractions compute quadratic Burgers convection and $(u^3)_{\bm{0}}$ algebraically exactly on $\mathcal{J}_{M, P}$ (verified independently against $10^6$-path Monte Carlo on the stochastic logistic equation in Appendix~\ref{app:logistic}, Table~\ref{tab:logistic_wce}). For $1 \le |\bm{\gamma}| \le P$, nested $(u \cdot \Pi_{M, P}(u^2))_{\bm{\gamma}}$ omits $P < |\bm{\beta}| \le 2P$ modes, leaving an $L^2(\Omega \times [0, T])$ internal defect $\Delta(u^3)_{\bm{\gamma}} = \mathcal{O}(\sigma^{2P+2-|\bm{\gamma}|})$ under Proposition~\ref{prop:scaling} and uniform $L^6$ or $L^\infty$ bounds (Section~\ref{sec:allencahn}, Appendix~\ref{app:proofs_propagator}). Both nonlinear equations also omit unretained feedback ($|\bm{\alpha}| > P$ or $m > M$, e.g., $(u\partial_x u)_{\bm{0}} = \sum_{\bm{\alpha}\in\mathcal{J}_\infty^{K_x}} u_{\bm{\alpha}}\partial_x u_{\bm{\alpha}}$). Periodic projected Burgers convection is energy-neutral ($\langle v, \Pi_{M, P}(v\partial_x v)\rangle = 0$) and mean-conserving, while neural mean-mass drift is governed by $\mathcal{R}_{\bm{0}}$.

\begin{remark}[Variational Structure of Truncated Allen--Cahn Closure]
\label{rem:variational_closure}
On $\mathcal{V}_{M, P} = \mathrm{span}\{H_{\bm{\alpha}} : \bm{\alpha} \in \mathcal{J}_{M, P}\}$, the nested operator $\mathcal{C}_P(v) = \Pi_{M, P}(v\,\Pi_{M, P}(v^2))$ is the $L^2(\mathbb{P})$ gradient of $\mathcal{F}_P(v) = \tfrac{1}{4}\|\Pi_{M, P}(v^2)\|_{L^2(\mathbb{P})}^2 \le \mathcal{F}(v) = \tfrac{1}{4}\mathbb{E}[v^4]$. Its defect $D_P(v) \equiv \mathcal{F}(v) - \mathcal{F}_P(v) = \tfrac{1}{4}\|(I - \Pi_{M, P})(v^2)\|_{L^2(\mathbb{P})}^2 \ge 0$ satisfies $\Delta_P(v) \equiv \nabla D_P(v) = \Pi_{M, P}(v^3) - \mathcal{C}_P(v)$ and $\|\Delta_P(v)\|_{L^2(\mathbb{P})} \le 2\cdot 3^{P/2}\|v\|_{L^4(\mathbb{P})}\sqrt{D_P(v)}$ via Gaussian hypercontractivity. Hence closed periodic Allen--Cahn is $L^2(\Omega \times \mathbb{P})$-dissipative without guaranteed monotonicity, $D_P(\hat{u})$ flags internal cubic defect reference-free, and intermediate enrichment $(P, Q) = (2, 3)$ eliminates order-$0$ and order-$1$ defects without increasing $J$ (Appendix~\ref{app:proofs_propagator}).
\end{remark}

For any finite-chaos expansion $v(x, t, \omega) = \sum_{\bm{\alpha} \in \mathcal{J}_{M, P}} v_{\bm{\alpha}}(x, t) H_{\bm{\alpha}}(\bm{\xi}(\omega))$, Parseval's identity in $L^2(\mathcal{W}, \mathbb{P})$ gives single-pass moments
\begin{align}
    \mathbb{E}[v(x, t)] &= v_{\bm{0}}(x, t), \label{eq:exact_mean} \\
    \mathrm{Var}[v(x, t)] &= \sum_{\bm{\alpha} \in \mathcal{J}_{M, P} \setminus \{\bm{0}\}} v_{\bm{\alpha}}(x, t)^2, \label{eq:exact_var} \\
    \mathrm{Cov}\big(v(x, t), v(x', t)\big) &= \sum_{\bm{\alpha} \in \mathcal{J}_{M, P} \setminus \{\bm{0}\}} v_{\bm{\alpha}}(x, t)\, v_{\bm{\alpha}}(x', t). \label{eq:exact_cov}
\end{align}
These identities apply to $u_{M, P}$, closed $u_{M, P}^{\mathrm{cl}}$, and $\hat{u}_{M, P}$. Learning chaos coefficients closes mean evolution governed by variance and higher moments (Eqs.~\eqref{eq:reynolds_burgers} and~\eqref{eq:ac_mean_renorm}), while $\bm{C}(t) = \bm{U}_+(t)\bm{U}_+(t)^\top \succeq 0$ guarantees positive semidefinite spatial covariance with $\mathrm{rank}(\bm{C}(t)) \le \min(N_x, J - 1)$ (rank one for separable scalar linear transport, richer under nonlinear dynamics). Gaussian draws yield one-point marginals and linear two-time covariance (Section~\ref{sec:advdiff}) without certifying joint path laws.

%% ============================================================================
\section{Physics-Informed Operator Learning}
\label{sec:method}

We build PI-WCE-DeepONet from four coupled components: a separable three-tier factorization (Section~\ref{sec:arch}), initial-condition lifting combined with noise-amplitude preconditioning (Section~\ref{sec:lifting}), forward-mode AD (Section~\ref{sec:ad_complexity}), and causal Parseval-inspired training (Section~\ref{sec:causal_loss}). Section~\ref{sec:theory} then develops the supporting mathematical analysis.

\subsection{Separable Modal Representation}
\label{sec:arch}
\begin{figure}[pos=!htbp]
    \centering
    \includegraphics[width=0.88\textwidth]{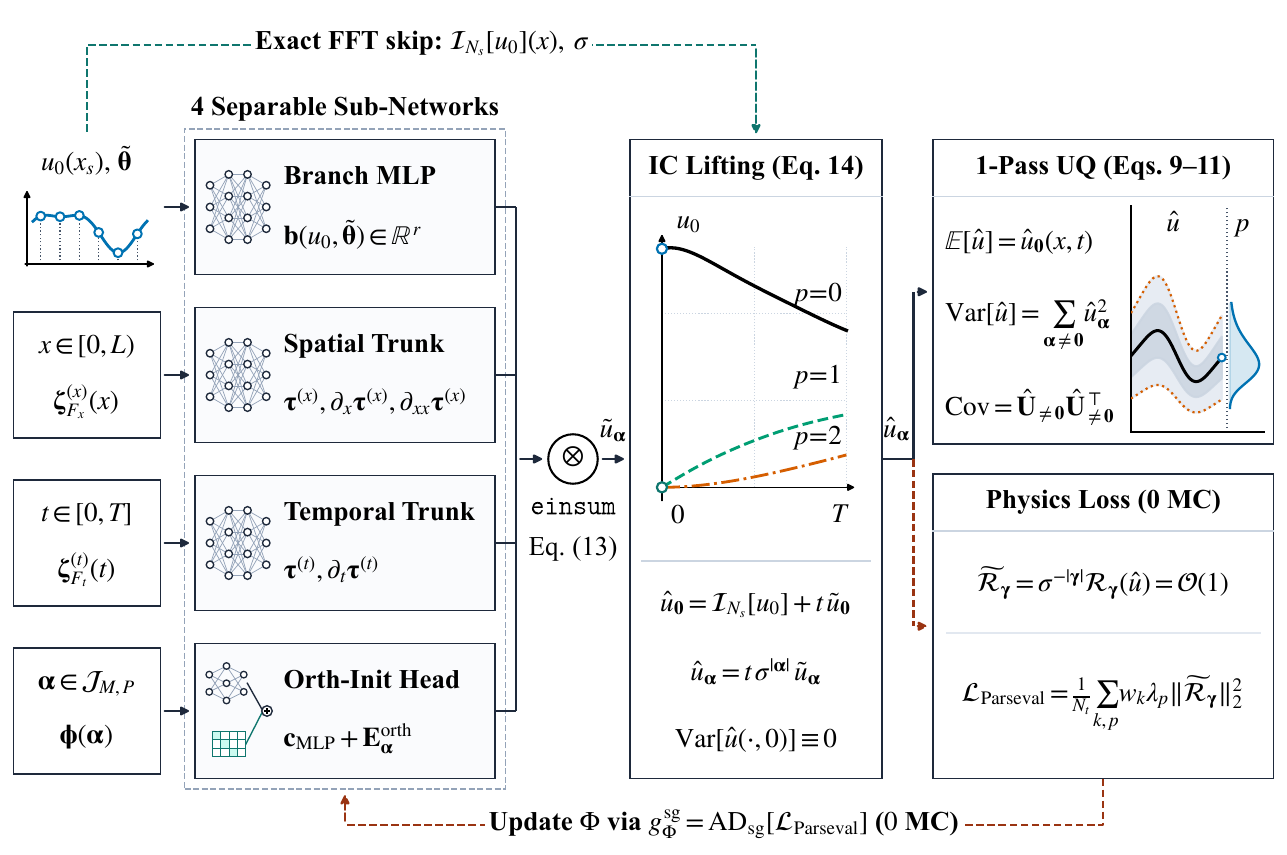}
    \caption{Schematic of a representative three-tier PI-WCE-DeepONet modal branch, separable trunks with forward-mode JVPs, Orth-Init chaos heads, and lifted Parseval moment readout.}
    \label{fig:architecture}
\end{figure}

To represent all $J$ chaos modes without $J$ separate output heads, we parameterize the modal fields with a four-way rank-$r$ tensor factorization (Fig.~\ref{fig:architecture}), decoupling separate sub-networks for order $p = 0$ and order $p = 1$ as well as $p \ge 2$ in the three-tier model of Eq.~\eqref{eq:three_tier}. That factorization reads
\begin{equation}
    \tilde{u}_{\bm{\alpha}}(x, t; u_0, \bm{\theta}) = \sum_{q=1}^r b_q\big(\bm{u}_0^{\mathrm{sens}}, \tilde{\bm{\theta}}\big)\, c_q\big(\bm{\phi}(\bm{\alpha})\big)\, \tau_q^{(x)}(x)\, \tau_q^{(t)}(t).
    \label{eq:cp_deeponet}
\end{equation}

Here, the branch network $\bm{b} \colon \mathbb{R}^{N_s + d_\theta} \to \mathbb{R}^r$ encodes uniform sensors $\bm{u}_0^{\mathrm{sens}} = (u_0(x_1),\allowbreak \dots,\allowbreak u_0(x_{N_s}))$ ($x_s = (s-1)L / N_s$) and affine-normalized parameters $\tilde{\bm{\theta}}$ (mapped to $[-1, 1]^{d_\theta}$ on $\Theta_{\mathrm{train}}$; OOD values may lie outside). The spatial trunk $\bm{\tau}^{(x)}$ embeds $x \in [0, L)$ into periodic Fourier features $\bm{\zeta}_{F_x}^{(x)}(x) = (\cos(2\pi x/L),\allowbreak \sin(2\pi x/L),\allowbreak \dots,\allowbreak \cos(2\pi F_x x/L),\allowbreak \sin(2\pi F_x x/L)) \in \mathbb{R}^{2F_x}$~\cite{lu2022comprehensive}, enforcing periodic boundary conditions exactly. The temporal trunk $\bm{\tau}^{(t)}$ embeds $t \in [0, T]$ via $\bm{\zeta}_{F_t}^{(t)}(t) = (t,\allowbreak \cos(\pi t/T),\allowbreak \sin(\pi t/T),\allowbreak \dots,\allowbreak \cos(F_t \pi t/T),\allowbreak \sin(F_t \pi t/T)) \in \mathbb{R}^{1 + 2F_t}$ (raw $t$ at $F_t = 0$).

To reduce modal spectral bias, the orthogonally initialized chaos head (Orth-Init) $\bm{c} \colon \mathcal{J}_{M, P} \to \mathbb{R}^r$ adds an unconstrained semi-orthogonal residual table $\bm{E}^{\mathrm{orth}} \in \mathbb{R}^{J \times r}$ ($\bm{E}^{\mathrm{orth}}\bm{E}^{\mathrm{orth}\top} \propto \bm{I}_J$ for $J \le r$, or $\bm{E}^{\mathrm{orth}\top}\bm{E}^{\mathrm{orth}} \propto \bm{I}_r$ for $J > r$), countering collinearity among adjacent first-order descriptors spaced $\sqrt{2}/P$ apart via
\begin{equation*}
    \bm{c}(\bm{\alpha}) = \bm{c}_{\mathrm{MLP}}\big(\bm{\phi}(\bm{\alpha})\big) + \bm{E}^{\mathrm{orth}}_{\bm{\alpha}}, \qquad
    \bm{\phi}(\bm{\alpha}) = \left(\frac{\alpha_1}{P}, \dots, \frac{\alpha_M}{P},\; \frac{|\bm{\alpha}|}{P},\; \frac{\|\bm{\alpha}\|_2^2}{P^2}\right) \in [0, 1]^{M+2}.
\end{equation*}
Adam updates $\bm{E}^{\mathrm{orth}}$ freely without Stiefel retraction, lowering second-order off-diagonal coherence empirically (Section~\ref{sec:ablations}).

To limit cross-order interference across $\mathcal{O}(1)$ mean, $\mathcal{O}(\sigma)$ linear, and $\mathcal{O}(\sigma^2)$ higher shells, three-tier PI-WCE-DeepONet equips branch and trunk blocks with input-gated Modified-MLPs~\cite{wang2021understanding} (Table~\ref{tab:hyperparams}, Appendix~\ref{app:hyperparams}) and decouples orders as
\begin{equation}
    \tilde{u}_{\bm{\alpha}}(x, t; u_0, \bm{\theta}) =
    \begin{cases}
        \displaystyle \sum_{q=1}^{r_0} b_q^{(0)}\big(\bm{u}_0^{\mathrm{sens}}, \tilde{\bm{\theta}}\big)\, \tau_q^{(0, x)}(x)\, \tau_q^{(0, t)}(t), & |\bm{\alpha}| = 0, \\[14pt]
        \displaystyle \sum_{q=1}^{r_1} b_q^{(1)}\big(\bm{u}_0^{\mathrm{sens}}, \tilde{\bm{\theta}}\big)\, c_q^{(1)}\big(\bm{\phi}(\bm{\alpha})\big)\, \tau_q^{(1, x)}(x)\, \tau_q^{(1, t)}(t), & |\bm{\alpha}| = 1, \\[14pt]
        \displaystyle \sum_{q=1}^{r} b_q\big(\bm{u}_0^{\mathrm{sens}}, \tilde{\bm{\theta}}\big)\, c_q\big(\bm{\phi}(\bm{\alpha})\big)\, \tau_q^{(x)}(x)\, \tau_q^{(t)}(t), & 2 \le |\bm{\alpha}| \le P,
    \end{cases}
    \label{eq:three_tier}
\end{equation}
where $\bm{c}^{(1)}$ carries its own Orth-Init table and gradients are clipped independently per tier (single-tier uses Eq.~\eqref{eq:cp_deeponet}; two-tier separates $|\bm{\alpha}| = 0$ from $|\bm{\alpha}| \ge 1$). Because tiers $0$ and $1$ add two 1D trunk passes, coordinate Jacobian--vector product (JVP) scaling (Proposition~\ref{prop:complexity}) remains $\mathcal{O}((N_x + N_t) W_{\mathrm{tr}})$.

\subsection{Initial-Condition Lifting and Noise Preconditioning}
\label{sec:lifting}
\begin{figure}[pos=t]
    \centering
    \includegraphics[width=0.88\textwidth]{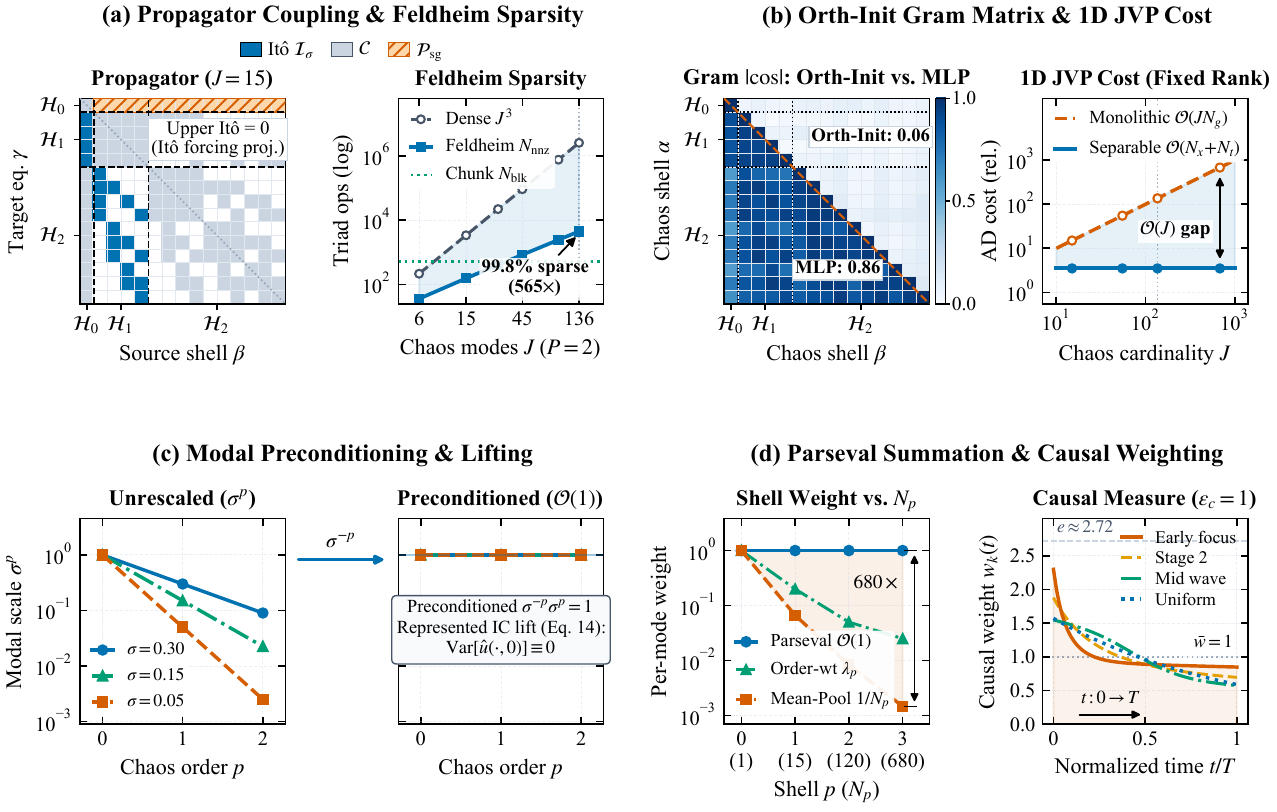}
    \caption{Core mechanisms: (a) lower-triangular It\^o coupling and Feldheim sparsity; (b) Orth-Init coherence and JVP cost; (c) modal preconditioning; (d) causal loss weights.}
    \label{fig:mechanism}
\end{figure}

Matching initial conditions~\eqref{eq:propagator_ic} through a soft penalty leaves $\mathcal{O}(\epsilon_{\mathrm{IC}})$ errors across $J - 1$ higher modes, inflating spurious variance normalized by $\sigma^2$ as $\mathcal{O}((J-1)\epsilon_{\mathrm{IC}}^2 / \sigma^2)$. We prevent this imbalance via spectral IC lifting and noise-amplitude preconditioning (Proposition~\ref{prop:scaling}). Figure~\ref{fig:mechanism} illustrates these four components: lower-triangular It\^o coupling, Feldheim sparsity $N_{\mathrm{nnz}}$ versus $J^3$, the initial $J = 15$ Gram matrix, $\mathcal{O}(1)$ JVP cost, conditional $\mathcal{O}(\sigma^p)$ versus $\mathcal{O}(1)$ rescaled scales, and causal weights $e^{-1} \le w_k \le e$ at $\epsilon_c = 1$.

\begin{proposition}[Stochastic Modal Scaling and Preconditioning]
\label{prop:scaling}
Consider the closed WCE propagator~\eqref{eq:propagator} on $\Omega = \mathbb{T}_L$ with $u_0 \in H^s(\mathbb{T}_L)$ ($s \ge 2$ and $\|u_0\|_{H^2(\mathbb{T}_L)} = \mathcal{O}(1)$) and uniformly parabolic smooth periodic $\mathcal{A}$. Define rescaled modes $v_{\bm{\alpha}} \equiv \sigma^{-|\bm{\alpha}|} u_{\bm{\alpha}}^{\mathrm{cl}}$ for $\sigma > 0$, together with the spaces $X_T \equiv H^1(0, T; H^{s-1}(\mathbb{T}_L)) \cap L^2(0, T; H^{s+1}(\mathbb{T}_L))$ and $Y_T \equiv L^2(0, T; H^{s-1}(\mathbb{T}_L)) \times H^s(\mathbb{T}_L)$.
\par\smallskip\noindent (i) Local expansion. By parity $|\bm{\alpha}| + |\bm{\beta}| - |\bm{\gamma}| \in 2\mathbb{N}_0$, the $v_{\bm{\gamma}}$ system has no negative powers of $\sigma$ and depends polynomially on $\lambda = \sigma^2$ up to degree $P$ (quadratic) or $\lfloor 3P/2 \rfloor$ (truncated-cubic). At $\sigma = 0$, it becomes strictly lower-triangular over shells $|\bm{\gamma}| = p \ge 1$ around deterministic $v_{\bm{0}}^{(0)}$. If $v_{\bm{0}}^{(0)} \in X_T$ has boundedly invertible linearization $L_0 \colon X_T \to Y_T$ and $\psi_m \in L^\infty(0, T; H^s(\mathbb{T}_L))$, then the analytic implicit-function theorem gives $[0, \sigma_*]$ where $v_{\bm{\alpha}}(\sigma) = v_{\bm{\alpha}}^{(0)} + \sigma^2 v_{\bm{\alpha}}^{(2)} + \mathcal{O}(\sigma^4)$ in $X_T$ (hence $L^\infty(\mathbb{T}_L \times [0, T])$ and $L^2(\mathbb{T}_L)$), implying $\|u_{\bm{\alpha}}(\cdot, t)\|_{L^2(\Omega)} = \mathcal{O}(\sigma^{|\bm{\alpha}|})$ uniformly on $[0, T]$ for the rescaled Galerkin solution (without guaranteeing neural extrapolation beyond $\sigma_*$). For linear Eq.~\eqref{eq:bench1} ($K_x = 1, L = 1$), Eq.~\eqref{eq:exact_modal_sol} further gives $\|u_{\bm{\alpha}}(\cdot, t)\|_{L^2} = \mathcal{O}(t^{|\bm{\alpha}|}\sigma^{|\bm{\alpha}|})$ as $t \to 0^+$ and $\sum_{|\bm{\alpha}|=p}\|u_{\bm{\alpha}}(\cdot, t)\|_{L^2}^2 \le \|u_{\mathrm{det}}(\cdot, t)\|_{L^2}^2 (\sigma^2 t)^p/p!$. Soft-IC errors of scale $\epsilon_{\mathrm{IC}}$ across $J - 1$ modes inflate initial variance by $\mathcal{O}((J-1)\epsilon_{\mathrm{IC}}^2/\sigma^2)$.
\par\smallskip\noindent (ii) Lifted ansatz and rescaled residual. For $\sigma \in [\sigma_{\min}, \sigma_{\max}] \subset (0, 1)$ and even $N_s$, let $\mathcal{I}_{N_s}[u_0](x) = \mathrm{Re}\sum_{k=0}^{N_s/2}\hat{c}_k e^{i 2\pi k x/L}$ be the trigonometric interpolant of $\bm{u}_0^{\mathrm{sens}}$ ($\hat{c}_k = (\vartheta_k/N_s)\sum_{s=1}^{N_s} u_0(x_s)e^{-i 2\pi k(s-1)/N_s}$, with $\vartheta_0 = \vartheta_{N_s/2} = 1$ and $\vartheta_k = 2$ otherwise), and set
    \begin{equation}
        \hat{u}_{\bm{0}}(x, t) = \mathcal{I}_{N_s}[u_0](x) + t\,\tilde{u}_{\bm{0}}(x, t), \qquad
        \hat{u}_{\bm{\alpha}}(x, t) = t\,\sigma^{|\bm{\alpha}|}\,\tilde{u}_{\bm{\alpha}}(x, t) \quad (|\bm{\alpha}| \ge 1),
        \label{eq:lifted_ansatz}
    \end{equation}
    so $\mathrm{Var}[\hat{u}_{M, P}(x, 0)] \equiv 0$. Under uniform $L^2(\Omega \times [0, T])$ bounds on $\tilde{u}_{\bm{\gamma}}$, its derivatives $(\partial_t \tilde{u}_{\bm{\gamma}}, \mathcal{A}\tilde{u}_{\bm{\gamma}}, \partial_x \tilde{u}_{\bm{\gamma}})$, and retained nonlinear products (upgrading to $L^\infty$ at fixed $N_s$ for $u_0 \in C^2(\mathbb{T}_L)$), the rescaled residual satisfies $\|\widetilde{\mathcal{R}}_{\bm{\gamma}}\|_{L^2(\Omega \times [0, T])} = \mathcal{O}(1)$ in
    \begin{equation}
        \widetilde{\mathcal{R}}_{\bm{\gamma}}(x, t) \equiv \sigma^{-|\bm{\gamma}|}\Bigl[\partial_t \hat{u}_{\bm{\gamma}} - \mathcal{A}\hat{u}_{\bm{\gamma}} - \mathcal{N}_{\bm{\gamma}}^{\mathrm{cl}}(\{\hat{u}_{\bm{\alpha}}\}) - \sigma \sum_{m:\,\gamma_m \ge 1}\sqrt{\gamma_m}\,\psi_m \hat{g}_{\bm{\gamma}-\bm{\epsilon}_m}\Bigr],
        \label{eq:rescaled_residual}
    \end{equation}
    with $\hat{g}_{\bm{\beta}} \equiv (g(\hat{u}_{M, P}))_{\bm{\beta}}$ and unrescaled physical residual $\mathcal{R}_{\bm{\gamma}} \equiv \sigma^{|\bm{\gamma}|}\widetilde{\mathcal{R}}_{\bm{\gamma}}$.
\par\smallskip\noindent (iii) Uniform relative variance. Write $V_\sigma = \sum_{k=1}^P \sigma^{2k} A_k^\sigma$ and $\widehat{V}_\sigma = \sum_{k=1}^P \sigma^{2k} \widehat{A}_k^\sigma$ with $A_k^\sigma = \sum_{|\bm{\alpha}|=k}(v_{\bm{\alpha}}^\sigma)^2$ alongside $\widehat{A}_k^\sigma = \sum_{|\bm{\alpha}|=k}(\hat{v}_{\bm{\alpha}}^\sigma)^2$ and $\hat{v}_{\bm{\alpha}}^\sigma = t\,\tilde{u}_{\bm{\alpha}}^\sigma$. On any measurable $\mathcal{D} \subset \Omega \times (0, T]$ satisfying $\|A_1^\sigma\|_{L^2(\mathcal{D})} \ge c_0 > 0$ together with $\sup_{\sigma \in (0, \sigma_*]}\|\hat{v}_{\bm{\alpha}}^\sigma - v_{\bm{\alpha}}^\sigma\|_{L^4(\mathcal{D})} \le \delta$ and $\sup_{\sigma \in (0, \sigma_*]}\|v_{\bm{\alpha}}^\sigma\|_{L^4(\mathcal{D})} \le M_{v, 4}$ for $|\bm{\alpha}| \ge 1$, we have $\|\widehat{V}_\sigma - V_\sigma\|_{L^2(\mathcal{D})} / \|V_\sigma\|_{L^2(\mathcal{D})} \le C_{\mathrm{rel}}(\delta)/c_0$ uniformly with $C_{\mathrm{rel}}(\delta) \to 0$ as $\delta \to 0$ (pointwise under $L^\infty$ bounds and $A_1^\sigma \ge c_0 > 0$).
\end{proposition}

\begin{proof}[Proof sketch]
Polynomial $\lambda = \sigma^2$ dependence with block lower-triangular Jacobian at $\lambda = 0$ yields the $X_T$ branch on $[0, \sigma_*]$; dividing Eq.~\eqref{eq:rescaled_residual} by $\sigma^{|\bm{\gamma}|}$ and factoring $(\widehat{V}_\sigma - V_\sigma)/\sigma^2$ complete the proof (Appendix~\ref{app:proofs_scaling_univ}).
\end{proof}

Equation~\eqref{eq:lifted_ansatz} enforces initial conditions identically for band-limited periodic profiles up to harmonic $N_s/2 - 1$ (with out-of-band aliasing $\|u_0 - \mathcal{I}_{N_s}[u_0]\|_{L^2(\Omega)}$ tracked in Proposition~\ref{prop:stability} and Theorem~\ref{thm:small_noise_stability}), without claiming global boundedness beyond $\sigma_*$. Throughout, we separate admissibility ($\mathrm{Var} \ge 0$ and $\widehat{\bm{C}} \succeq 0$), exact represented constraints (zero initial variance, interpolated $u_0$, periodicity), closed-propagator laws, and residual-enforced targets; admissibility alone does not imply fidelity.

\subsection{Computational Complexity}
\label{sec:ad_complexity}
Evaluating the rescaled propagator residual~\eqref{eq:rescaled_residual} across all $J$ modes requires temporal and second-order spatial derivatives $(\partial_t \hat{u}_{\bm{\gamma}}, \partial_x \hat{u}_{\bm{\gamma}}, \partial_{xx} \hat{u}_{\bm{\gamma}})$ at every collocation point. Monolithic reverse-mode AD retains a $(B \times N_x N_t \times A_{\mathrm{tr}})$ activation graph (or $N_x N_t A_{\mathrm{tr}}$ when coordinates are shared across $B$, with $A_{\mathrm{tr}} = \mathcal{O}(D h)$ per coordinate) and executes $2J$ vector-Jacobian sweeps, whereas we eliminate this bottleneck by pairing coordinate separability~\cite{cho2023separable,mandl2024separable} with forward-mode JVPs.

\begin{proposition}[Complexity of Separable Modal Approximation]
\label{prop:complexity}
Let $W_{\mathrm{tr}}$ denote computational work ($\mathcal{O}(D h^2)$) and $A_{\mathrm{tr}}$ denote activation memory ($\mathcal{O}(D h)$) per univariate trunk coordinate evaluation, and let $r$ denote the rank in Eq.~\eqref{eq:cp_deeponet}. Under mode-wise monolithic reverse-mode AD, evaluating $\hat{\bm{U}} \in \mathbb{R}^{B \times J \times N_x \times N_t}$ and $(\partial_t \hat{\bm{U}}, \partial_x \hat{\bm{U}}, \partial_{xx} \hat{\bm{U}})$ takes $\mathcal{O}(J N_x N_t W_{\mathrm{tr}} + B J N_x N_t r)$ operations and $\mathcal{O}(J N_x N_t A_{\mathrm{tr}} + B J N_x N_t)$ memory when graphs persist across sweeps (a shared-trunk reverse-mode baseline differentiating features before assembly also avoids linear trunk scaling in $J$). With separable trunks and forward-mode JVPs, coordinate derivatives are evaluated before modal assembly at $\mathcal{O}((N_x + N_t) W_{\mathrm{tr}} + B J N_x N_t r)$ operations and $\mathcal{O}((N_x + N_t) A_{\mathrm{tr}} + B J N_x N_t)$ memory, eliminating modal differentiation sweeps so trunk differentiation is $\mathcal{O}(1)$ in $B$ and $J$.
\end{proposition}

\begin{proof}
Because $\bm{\tau}^{(x)}$ and $\bm{\tau}^{(t)}$ act element-wise on $\bm{x} \in \mathbb{R}^{N_x}$ and $\bm{t} \in \mathbb{R}^{N_t}$, unit-tangent forward JVPs evaluate $\bm{\tau}^{(x)}, \partial_x \bm{\tau}^{(x)}, \partial_{xx} \bm{\tau}^{(x)}$ and $\bm{\tau}^{(t)}, \partial_t \bm{\tau}^{(t)}$ before assembly in $\mathcal{O}((N_x + N_t) W_{\mathrm{tr}})$ work and $\mathcal{O}((N_x + N_t) A_{\mathrm{tr}})$ activation memory, independent of $B$ and $J$. Four tensor contractions costing $\mathcal{O}(B J N_x N_t r)$ then assemble all modal fields without second-order reverse-mode graphs.
\end{proof}

Proposition~\ref{prop:complexity} (Table~\ref{tab:complexity}, Appendix~\ref{app:scaling_cost}) isolates $\mathcal{O}(1)$-in-$J$ trunk differentiation at fixed rank $r$ and grid $(N_x, N_t)$; modal assembly, sparse Feldheim contractions ($\mathcal{O}(B N_{\mathrm{nnz}} N_x N_t)$, chunked at $N_{\mathrm{blk}} = 512$), branch passes, moment sums, and backpropagation still scale with $J$. Full covariance inference costs $\mathcal{O}(J N_x^2 N_t)$ and $N_{\mathrm{draw}}$ one-point draws cost $\mathcal{O}(N_{\mathrm{draw}} J N_g)$.

\subsection{Modal Residual Minimization and Physics-Based Validation}
\label{sec:causal_loss}
Equation~\eqref{eq:rescaled_residual} balances residual magnitudes across $\sigma$, yet shell multiplicity $N_p = \tbinom{M+p-1}{p}$ grows combinatorially with order $p$ (Fig.~\ref{fig:mechanism}(d)). Here, $P_{\mathrm{act}}(e) = P$ for simultaneous training ($E_{\mathrm{curr}} = 0$) or $\min(P, \lfloor (e-1)/E_{\mathrm{curr}} \rfloor)$ under curriculum ($E_{\mathrm{curr}} \ge 1$). Within each active order, uniform mean pooling averages
\begin{equation}
\begin{aligned}
    \mathcal{L}_{\mathrm{mean}}(\Phi)
      &= \frac{1}{P_{\mathrm{act}} + 1} \sum_{p=0}^{P_{\mathrm{act}}} \frac{1}{B N_p N_x N_t} \\
      &\quad \times \sum_{b=1}^B \sum_{|\bm{\gamma}|=p} \sum_{i=1}^{N_x} \sum_{k=1}^{N_t} \left|\widetilde{\mathcal{R}}_{\bm{\gamma}}\big(x_i, t_k; u_0^{(b)}, \bm{\theta}^{(b)}, \Phi\big)\right|^2.
\end{aligned}
    \label{eq:total_loss}
\end{equation}
Differentiating $\mathcal{L}_{\mathrm{mean}}(\Phi)$ in Eq.~\eqref{eq:total_loss} with respect to each mode's mean-squared residual weights order-$p$ terms by $[(P_{\mathrm{act}} + 1) N_p]^{-1}$, diluting order-$p$ gradient sensitivity by $N_p^{-1}$ relative to order zero (by contrast, Parseval's identity preserves $\mathbb{E}[\|\mathcal{R}_{M, P}\|_{L^2}^2] = \sum_{p=0}^P \sigma^{2p} \sum_{|\bm{\gamma}|=p} \|\widetilde{\mathcal{R}}_{\bm{\gamma}}\|_{L^2}^2$). Instead, we evaluate residuals on sorted temporal nodes $0 \le t_1 \le \dots \le t_{N_t} \le T$, where $N_t$ denotes the total sorted temporal collocation count (equal to $N_t + N_{\mathrm{early}}$ under early-time oversampling in Algorithm~\ref{alg:pi_wce}). Over these nodes, we minimize a preconditioned, Parseval-inspired causal training objective~\cite{wang2024respecting} formulated as a weighted Parseval norm in rescaled modal coordinates,
\begin{align}
    \ell_k(\Phi) &= \sum_{p=0}^{P_{\mathrm{act}}} \lambda_p \sum_{|\bm{\gamma}|=p} \frac{1}{B N_x}\sum_{b=1}^B \sum_{i=1}^{N_x} \left|\widetilde{\mathcal{R}}_{\bm{\gamma}}\big(x_i, t_k; u_0^{(b)}, \bm{\theta}^{(b)}, \Phi\big)\right|^2, \nonumber \\
    \mathcal{L}_{\mathrm{Parseval}}(\Phi) &= \frac{1}{N_t}\sum_{k=1}^{N_t} w_k\,\ell_k(\Phi), \nonumber \\
    \tilde{w}_k &= \begin{cases} \displaystyle \exp\!\left(-\epsilon_c \sum_{j=1}^{k-1} \frac{\mathrm{sg}[\ell_j]}{\sum_{n=1}^{N_t} \mathrm{sg}[\ell_n]}\right), & \displaystyle \sum_{n=1}^{N_t} \mathrm{sg}[\ell_n] > 0, \\[10pt] 1, & \displaystyle \sum_{n=1}^{N_t} \mathrm{sg}[\ell_n] = 0, \end{cases} \qquad
    w_k = \frac{N_t\,\tilde{w}_k}{\sum_{n=1}^{N_t} \tilde{w}_n},
    \label{eq:parseval_causal}
\end{align}
with $\epsilon_c = 1.0$, stop-gradient $\mathrm{sg}[\cdot]$, and non-increasing shell weights $\lambda_0 \ge \dots \ge \lambda_P > 0$ (Appendix~\ref{app:mc_hyper}). Since $\ell_j \ge 0$, the normalized weights satisfy $e^{-\epsilon_c} \le w_k \le e^{\epsilon_c}$. Defining $L_{\mathrm{phys}}(\Phi) \equiv \langle \sum_{\bm{\gamma} \in \mathcal{J}_{M, P}} |\mathcal{R}_{\bm{\gamma}}|^2 \rangle_{\mathrm{grid}}$ on the sampled collocation grid with $P_{\mathrm{act}} = P$, positive $\lambda_p$, and sampled noise $\sigma \in [\sigma_{\min}, \sigma_{\max}] \subset (0, \infty)$, substituting $|\widetilde{\mathcal{R}}_{\bm{\gamma}}|^2 = \sigma^{-2|\bm{\gamma}|}|\mathcal{R}_{\bm{\gamma}}|^2$ establishes the two-sided norm equivalence
\begin{equation*}
\begin{aligned}
    e^{-\epsilon_c}\min_{0 \le p \le P}\left(\lambda_p \sigma_{\max}^{-2p}\right) L_{\mathrm{phys}}(\Phi)
      &\le \mathcal{L}_{\mathrm{Parseval}}(\Phi) \\
      &\le e^{\epsilon_c}\max_{0 \le p \le P}\left(\lambda_p \sigma_{\min}^{-2p}\right) L_{\mathrm{phys}}(\Phi).
\end{aligned}
\end{equation*}
Hence $\mathcal{L}_{\mathrm{Parseval}}$ and $L_{\mathrm{phys}}$ share the same zero-residual set on the sampled grid while differing in conditioning and stationary points (especially under stop-gradient updates); quadrature or generalization assumptions govern transfer to continuous Proposition~\ref{prop:stability}. Our core formulation pairs with an auxiliary training recipe (stop-gradient relaxation, Orth-Init, causal weighting, stratified collocation, randomized spatial shifts, and exponential moving average (EMA) weights) isolated via three-seed ablations (Section~\ref{sec:ablations}, Appendix~\ref{app:opt_baselines}). Under Eq.~\eqref{eq:lifted_ansatz}, $\nabla_\Phi \mathcal{L}_{\mathrm{IC}} \equiv \bm{0}$, so $\lambda_{\mathrm{IC}} = 10$ applies only to Soft-IC.

\begin{remark}[Value-Preserving Cross-Order Gradient Decoupling]
\label{rem:triangular_sg}
Exploiting strictly lower-triangular It\^o coupling (Proposition~\ref{prop:propagator}), we detach lower-order inputs entering $|\bm{\gamma}| \ge 1$ equations ($\mathrm{sg}[\hat{u}_{\bm{\gamma} - \bm{\epsilon}_m}]$ and $\hat{\bm{u}}_{\mathrm{det0}} = (\mathrm{sg}[\hat{u}_{\bm{0}}], \hat{u}_{|\bm{\alpha}|\ge 1})$) and detach higher-order contractions entering $\mathcal{R}_{\bm{0}}$ while preserving self-gradients of $\hat{u}_{\bm{0}}$ through
\begin{equation*}
\begin{aligned}
    (u\partial_x u)_{\bm{0}}^{\mathrm{sg}} &= \hat{u}_{\bm{0}}\partial_x \hat{u}_{\bm{0}} + \sum_{|\bm{\alpha}|\ge 1} \mathrm{sg}[\hat{u}_{\bm{\alpha}}\partial_x \hat{u}_{\bm{\alpha}}], \\
    (u^3)_{\bm{0}}^{\mathrm{sg}} &= \hat{u}_{\bm{0}}^3 + 3\hat{u}_{\bm{0}} \sum_{|\bm{\alpha}|\ge 1} \mathrm{sg}[\hat{u}_{\bm{\alpha}}^2] + \mathrm{sg}\big[\mathbb{E}[\tilde{u}_+^3]\big], \qquad \tilde{u}_+ = \sum_{|\bm{\alpha}|\ge 1} \hat{u}_{\bm{\alpha}} H_{\bm{\alpha}}(\bm{\xi}).
\end{aligned}
\end{equation*}
Because $\mathrm{sg}[z] \equiv z$ in value, forward residuals stay identical ($\mathcal{R}_{\bm{\gamma}}^{\mathrm{sg}} \equiv \mathcal{R}_{\bm{\gamma}}$), acting as a heuristic Picard semi-gradient update without general descent guarantees (checkpoint coupling ratios and cosine similarities appear in Table~\ref{tab:structure_opt_audit_app}, Appendix~\ref{app:diag_cov}).
\end{remark}

\begin{remark}[Temporal Aliasing Suppression and Checkpoint Selection]
\label{rem:t_aliasing}
High-frequency Fourier trunks ($F_t \ge 5$) on fixed temporal grids exhibited Burgers aliasing, absent under stratified temporal sampling ($32$ bins plus four early points in $[0, 0.1]$) and EMA ($\beta_{\mathrm{EMA}} = 0.999$; Table~\ref{tab:structure_opt_audit_app}). Guided by Proposition~\ref{prop:stability}, checkpoints are selected without trajectories using physical residual $\mathcal{V}_2 = \sum_{\bm{\alpha}} \langle \mathcal{R}_{\bm{\alpha}}^2 \rangle_{\mathrm{val}}$ instead of unweighted $\mathcal{V}_0$, because $\sigma^{-4}$-amplified order-$2$ errors dominate $\mathcal{V}_0$ during finite-epoch Burgers optimization (Table~\ref{tab:val_metric_study}, Appendix~\ref{app:opt_baselines}). This agrees with Theorem~\ref{thm:small_noise_stability}, which requires all rescaled shell residuals to vanish simultaneously.
\end{remark}

\begin{algorithm}[!htbp]
\caption{Label-Free PI-WCE-DeepONet Training and Single-Pass Inference}
\label{alg:pi_wce}
\begin{algorithmic}[1]
\Require Multi-index set $\mathcal{J}_{M,P}$, sparse Feldheim triples $\{(\bm{\alpha}_k, \bm{\beta}_k, \bm{\gamma}_k, C_k)\}_{k=1}^{N_{\mathrm{nnz}}}$, parameter space $\Theta$, epochs $E$.
\Ensure Trained three-tier parameters $\Phi^\star$ and single-pass moment predictor.
\For{epoch $e = 1, \dots, E$}
    \State Set $P_{\mathrm{act}} = P$ if $E_{\mathrm{curr}} = 0$ else $\min(P, \lfloor (e-1)/E_{\mathrm{curr}} \rfloor)$ and prefix $J_{\mathrm{act}} = |\mathcal{J}_{M, P_{\mathrm{act}}}|$.
    \State Sample $B$ profiles $\{u_0^{(b)}\} \sim \mathcal{P}_{u_0}$ on $\mathcal{K}_u$, parameters $\{\bm{\theta}^{(b)}\} \sim \mathrm{Unif}(\Theta)$, shifted periodic $\bm{x}$, and sorted stratified $\bm{t} \in \mathbb{R}^{N_t + N_{\mathrm{early}}}$.
    \State Evaluate three-tier branches, chaos embeddings $\bm{c}^{(1)}, \bm{c}$, and 1D forward-mode JVP Modified-MLP trunk derivatives (Eq.~\eqref{eq:three_tier}).
    \State Assemble lifted modal fields $\hat{\bm{U}}, \partial_t \hat{\bm{U}}, \partial_x \hat{\bm{U}}, \partial_{xx} \hat{\bm{U}}$ via Eq.~\eqref{eq:lifted_ansatz} and multilinear tensor contraction.
    \State Compute sparse Feldheim nonlinearities, lower-triangular It\^o forcing, and rescaled residuals $\widetilde{\mathcal{R}}_{\bm{\gamma}}$ via Eq.~\eqref{eq:rescaled_residual} (with cross-order gradient decoupling on nonlinear benchmarks; Remark~\ref{rem:triangular_sg}).
    \State Compute $g_\Phi^{\mathrm{sg}} = \mathrm{AD}_{\mathrm{sg}}[\mathcal{L}_{\mathrm{Parseval}}(\Phi)]$ (Eq.~\eqref{eq:parseval_causal}), update $\Phi^{(e+1)} = \mathrm{AdamUpdate}(\Phi^{(e)}, g_\Phi^{\mathrm{sg}})$ via hierarchy clipping and Cosine Annealing, update EMA weights ($\beta_{\mathrm{EMA}} = 0.999$), and retain $\Phi^\star$ every $500$ epochs via the $101$-point physical Parseval residual ($\sigma$-normalized on Advection--Diffusion).
\EndFor
\State Inference for unseen $(u_0^*, \bm{\theta}^*)$: Evaluate the trained operator $\Phi^\star$ once (without differentiation) and reconstruct $\widehat{\mathbb{E}}[u]$, $\widehat{\mathrm{Var}}[u]$, and $\widehat{\mathrm{Cov}}[u]$ from the resulting chaos coefficients via Eqs.~\eqref{eq:exact_mean}, \eqref{eq:exact_var}, and~\eqref{eq:exact_cov}.
\end{algorithmic}
\end{algorithm}
\FloatBarrier

%% ============================================================================
\section{Mathematical Analysis}
\label{sec:theory}
We now organize our theoretical guarantees across three groups following the chain $u \to u^{K_x} \to \Pi_{M, P} u^{K_x} \to u_{M, P}^{\mathrm{cl}} \to \hat{u}_{M, P}$: operator expressivity and conditional residual stability (Section~\ref{sec:theory_approx}), small-noise-uniform relative uncertainty control and error decomposition (Section~\ref{sec:theory_uq}), and compression-dependent as well as reference-free nonlinear Burgers error bounds (Section~\ref{sec:theory_nonlinear}). All guarantees are distinct from Adam optimization convergence.

\subsection{Operator Approximation and Residual Stability}
\label{sec:theory_approx}

\begin{theorem}[Representational Consistency of Stochastic Solution Operators in Bochner Spaces]
\label{thm:universal}
Fix spatial noise resolution $K_x \ge 1$ on $\mathbb{T}_L = \mathbb{R}/(L\mathbb{Z})$ ($\Omega = [0, L)$), compact $\mathcal{K} = \mathcal{K}_u \times \Theta \subset C^2(\mathbb{T}_L) \times \mathbb{R}^{d_\theta}$ with $\sigma \in [\sigma_{\min}, \sigma_{\max}] \subset (0, \infty)$, and continuous solution operator $\mathcal{G}^\dagger \colon \mathcal{K} \to \mathcal{H} \equiv L^2(\mathcal{W}, \mathcal{F}_{\bm{\xi}}^{K_x}, \mathbb{P}; L^2(\mathbb{T}_L \times [0, T]))$. For any $\epsilon > 0$, there exist orders $(K_t, P) \in \mathbb{N}^2$ ($M = K_t K_x$), even sensor count $N_s \in 2\mathbb{N}$, Fourier cutoffs $(F_x, F_t) \in \mathbb{N} \times \mathbb{N}_0$, rank $r = \sum_{\bm{\alpha} \in \mathcal{J}_{M, P}} r_{\bm{\alpha}} \ge J$ (block-diagonal construction), and finite-width sub-networks $(\bm{b}, \bm{\tau}^{(x)}, \bm{\tau}^{(t)}, \bm{c})$ with non-polynomial $C^\infty$ activations (e.g., $\tanh$) such that $\hat{u}_{M, P} = \sum_{\bm{\alpha} \in \mathcal{J}_{M, P}} \hat{u}_{\bm{\alpha}} H_{\bm{\alpha}}$ satisfies
\begin{equation}
    \sup_{(u_0, \bm{\theta}) \in \mathcal{K}} \mathbb{E}\left[\big\|\mathcal{G}^\dagger(u_0, \bm{\theta}) - \hat{u}_{M, P}(\cdot; u_0, \bm{\theta})\big\|_{L^2(\Omega \times [0, T])}^2\right]^{1/2} < \epsilon.
    \label{eq:universal_bochner}
\end{equation}
Hence $\hat{u}_{\bm{0}} \to \mathbb{E}[\mathcal{G}^\dagger]$ in $L^2(\Omega \times [0, T])$ and $\sum_{|\bm{\alpha}|\ge 1}\hat{u}_{\bm{\alpha}}^2 \to \mathrm{Var}[\mathcal{G}^\dagger]$ in $L^1(\Omega \times [0, T])$, uniformly over $\mathcal{K}$ in the stated space--time norms (not pointwise, uniformly in $t$, or for derivatives).
\end{theorem}

\begin{proof}[Proof sketch]
Cameron--Martin completeness on compact $\mathcal{G}^\dagger(\mathcal{K})$ combined with $C^2(\mathbb{T}_L)$ trigonometric interpolation, quotient regularization via Dini's theorem, and Stone--Weierstrass plus Chen--Chen assembly give Eq.~\eqref{eq:universal_bochner} (Appendix~\ref{app:proofs_scaling_univ}).
\end{proof}

\begin{remark}[Expressivity versus Optimization and Latent Rank]
\label{rem:expressivity_opt}
Theorem~\ref{thm:universal} is non-quantitative without derivative or Adam convergence rates, and assigns $r \ge J$ dedicated channels instead of shared heads ($r < J$ in Tables~\ref{tab:kt_convergence} and~\ref{tab:kx_rank_ablation}). Under $\mathrm{rank}(\widetilde{\bm{U}}) \le r$, Eckart--Young bounds $\|\widetilde{\bm{U}}^\dagger - \widetilde{\bm{U}}\|_F^2 \ge \sum_{k > r} s_k^2$ (tier-wise in Eq.~\eqref{eq:three_tier}) link shared-head error to modal rank (Section~\ref{sec:basis_rank}, Appendix~\ref{app:reg_sensitivity}), while equal-time covariance $\widehat{\bm{C}}(t) = \bm{U}_+(t)\bm{U}_+(t)^\top$ obeys $\mathrm{rank}(\widehat{\bm{C}}(t)) \le \min(J - 1, r, N_x)$ for Eq.~\eqref{eq:cp_deeponet} and $\min\big(N_x,\, \min(M, r_1) + \min(J - 1 - M, r)\big)$ for Eq.~\eqref{eq:three_tier}.
\end{remark}

Theorem~\ref{thm:universal} targets $\mathcal{G}^\dagger$ at fixed $K_x$, whereas residual training enforces Eq.~\eqref{eq:propagator}; Proposition~\ref{prop:stability} bounds error relative to $u_{M, P}^{\mathrm{cl}}$, leaving $\Delta_{\bm{\gamma}}^{\mathrm{cl}}$ to Proposition~\ref{prop:error_decomp}.

\begin{proposition}[Conditional Residual-to-Solution Stability at Fixed Stochastic Resolution]
\label{prop:stability}
Fix $(M, P)$, set $\mathcal{D} \equiv \Omega \times [0, T]$, and let $u_{M, P}^{\mathrm{cl}}$ solve the periodic closed system~\eqref{eq:propagator}--\eqref{eq:propagator_ic} for $g(u) \in \{1, u\}$ with linear advection--diffusion ($u_{M, P}^{\mathrm{cl}} = u_{M, P}$), retained-subspace Burgers convection, or truncated-cubic Allen--Cahn reaction $u \cdot \Pi_{M, P}(u^2)$. Let $\hat{u}_{M, P}$ be a lifted prediction~\eqref{eq:lifted_ansatz} with $\mathcal{R}_{\bm{\gamma}} = \sigma^{|\bm{\gamma}|}\widetilde{\mathcal{R}}_{\bm{\gamma}} \in L^2(0, T; L^2(\Omega))$, initial state $u_0 \in C(\mathbb{T}_L)$, and regularity $u_{M, P}^{\mathrm{cl}}, \hat{u}_{M, P} \in L^2(0, T; H_{\mathrm{per}}^1(\Omega; L^2(\mathcal{W}))) \cap H^1(0, T; H_{\mathrm{per}}^{-1}(\Omega; L^2(\mathcal{W})))$. Assume coercivity $\langle \mathcal{A} w, w \rangle \le -\nu_0 \|\partial_x w\|_{L^2(\Omega)}^2 + C_{\mathcal{A}}\|w\|_{L^2(\Omega)}^2$ ($\nu_0 > 0$ and $C_{\mathcal{A}} \ge 0$), $Q_\psi \equiv \sup_{\mathcal{D}} (\sum_{m=1}^M |\psi_m|^2)^{1/2} < \infty$, and $\max(\|u_{M, P}^{\mathrm{cl}}\|_{L^\infty(\mathcal{D};\, L^2(\mathcal{W}))}, \|\hat{u}_{M, P}\|_{L^\infty(\mathcal{D};\, L^2(\mathcal{W}))}) \le R_2$. With modal error $e_{\bm{\gamma}} \equiv u_{\bm{\gamma}}^{\mathrm{cl}} - \hat{u}_{\bm{\gamma}}$, energy $E(t) \equiv \sum_{\bm{\gamma} \in \mathcal{J}_{M, P}} \|e_{\bm{\gamma}}(\cdot, t)\|_{L^2(\Omega)}^2$, and residual norm $\|\mathcal{R}(s)\|_{\mathcal{H}_x}^2 \equiv \sum_{\bm{\gamma} \in \mathcal{J}_{M, P}} \|\mathcal{R}_{\bm{\gamma}}(\cdot, s)\|_{L^2(\Omega)}^2$, every $t \in [0, T]$ obeys
\begin{equation}
    E(t) \le e^{\Lambda_{\mathrm{stab}} t} \left(\big\|u_0 - \mathcal{I}_{N_s}[u_0]\big\|_{L^2(\Omega)}^2 + \int_0^t \|\mathcal{R}(s)\|_{\mathcal{H}_x}^2 \,\mathrm{d}s\right),
    \label{eq:apriori_stability}
\end{equation}
where $\Lambda_{\mathrm{stab}} = 2C_{\mathcal{A}} + C_{\mathrm{noise}} + 1 + C_{\mathcal{N}}$, with $C_{\mathrm{noise}} = 0$ for $g(u) = 1$ and $2\sigma \sqrt{P}\,Q_\psi$ for $g(u) = u$, hypercontractivity constant $C_4(P) = 3^{P/2}$~\cite{lototsky2017stochastic}, and $C_{\mathcal{N}} = 0$ (advection--diffusion), $C_4(P)^4 R_2^2 / (2\nu_0)$ (Burgers), or $2 + 2 C_4(P)^4 R_2^2$ (Allen--Cahn). Since $Q_\psi^2 = (2K_t - 1)\big(K_x + \mathbf{1}_{\{K_x\text{ even}\}}\big)/(LT)$, Eq.~\eqref{eq:apriori_stability} grows with $K_t$ (Appendix~\ref{app:proofs_stability} gives a $K_t$-independent Duhamel bound~\eqref{eq:duhamel_stability} for linear $K_x = 1$ transport). For nonlinear SPDEs, unknown $R_2$ and $(K_x, K_t, P)$ make Eq.~\eqref{eq:apriori_stability} qualitative and conservative ($865\text{--}2{,}304$ on Burgers), whereas Corollary~\ref{cor:ref_free_burgers} supplies tighter reference-free multipliers (Section~\ref{sec:aposteriori_assessment}).
\end{proposition}

\begin{proof}[Proof sketch]
Testing with $2e_{\bm{\gamma}}$ alongside coercivity, Cauchy--Schwarz, and Gaussian hypercontractivity~\cite{lototsky2017stochastic} yields Eq.~\eqref{eq:apriori_stability} via Gr\"onwall's lemma (Appendix~\ref{app:proofs_stability}).
\end{proof}
Periodic Burgers convection is energy-neutral ($\langle v, v\partial_x v\rangle = 0$) yet amplifies errors along steep compressive gradients, whereas exact Allen--Cahn obeys $(f(u)-f(v))(u-v) \le |u-v|^2$ with $\mathcal{C}_P$ departing via $\nabla D_P$ (Remark~\ref{rem:variational_closure}).

\begin{corollary}[Residual-Based Moment, Covariance, and Wasserstein Error Bounds]
\label{cor:uq_bounds}
Under Proposition~\ref{prop:stability}, let $e_{\bm{\alpha}} = u_{\bm{\alpha}}^{\mathrm{cl}} - \hat{u}_{\bm{\alpha}}$ with $E_+(t) = \sum_{\bm{\alpha} \in \mathcal{J}_{M, P} \setminus \{\bm{0}\}} \|e_{\bm{\alpha}}(\cdot, t)\|_{L^2(\Omega)}^2 \le E(t)$ and $R_+ = \max\{\|\mathrm{Var}[u_{M, P}^{\mathrm{cl}}]^{1/2}\|_{L^\infty(\mathcal{D})},\allowbreak \|\mathrm{Var}[\hat{u}_{M, P}]^{1/2}\|_{L^\infty(\mathcal{D})}\} \le R_2$. At each $t \in [0, T]$, Parseval's identity, Cauchy--Schwarz, and synchronous chaos coupling yield
\begin{equation}
\begin{aligned}
    \big\|\mathbb{E}[u_{M, P}^{\mathrm{cl}}] - \mathbb{E}[\hat{u}_{M, P}]\big\|_{L^2(\Omega)} &\le \sqrt{E(t)}, \qquad
    \big\|\mathrm{Var}[u_{M, P}^{\mathrm{cl}}] - \mathrm{Var}[\hat{u}_{M, P}]\big\|_{L^2(\Omega)} \le 2R_+\sqrt{E_+(t)}, \\
    \big\|\mathrm{Cov}[u_{M, P}^{\mathrm{cl}}] - \mathrm{Cov}[\hat{u}_{M, P}]\big\|_{L^2(\Omega \times \Omega)} &\le 2\sqrt{L}\,R_+\sqrt{E_+(t)}, \\
    \int_\Omega W_2^2\big(\mathcal{L}(u_{M, P}^{\mathrm{cl}}(x, t)),\, \mathcal{L}(\hat{u}_{M, P}(x, t))\big)\,\mathrm{d}x &\le E(t), \qquad
    W_{2, L^2(\Omega)}^2\big(\mathcal{L}(u_{M, P}^{\mathrm{cl}}(\cdot, t)),\, \mathcal{L}(\hat{u}_{M, P}(\cdot, t))\big) \le E(t),
\end{aligned}
    \label{eq:uq_bounds}
\end{equation}
with marginal $W_1$ error bounded by $\sqrt{E(t)/L}$, covariance trace-norm error controlled without $R_+$, and linear observable variance error $|\mathrm{Var}[\langle f, u_{M, P}^{\mathrm{cl}}\rangle] - \mathrm{Var}[\langle f, \hat{u}_{M, P}\rangle]| \le \|f\|_{L^2(\Omega)}^2 \|C_a - C_b\|_1$ for any $f \in L^2(\Omega)$ (Appendix~\ref{app:proofs_stability}).
\end{corollary}

\subsection{Relative Uncertainty Accuracy and Error Decomposition}
\label{sec:theory_uq}
Whereas Corollary~\ref{cor:uq_bounds} gives absolute bounds via $R_2$, Theorem~\ref{thm:small_noise_stability} derives small-noise-uniform $L^4$ and relative variance control directly from rescaled residuals in one dimension.

\begin{theorem}[Small-Noise-Uniform Residual-to-Uncertainty Stability]
\label{thm:small_noise_stability}
Fix $(M, P)$ on $\Omega = \mathbb{T}_L$ with $\nu_0 > 0$ and $\sigma_* \in (0, 1]$, and assume Proposition~\ref{prop:stability} on $[0, T]$ with uniform rescaled bounds $\max_{\bm{\alpha}} \max(\|v_{\bm{\alpha}}^\sigma\|_{L^\infty(\mathcal{D})}, \|\hat{v}_{\bm{\alpha}}^\sigma\|_{L^\infty(\mathcal{D})}) \le M_v$ for all $\sigma \in (0, \sigma_*]$ ($v_{\bm{\alpha}}^\sigma = \sigma^{-|\bm{\alpha}|} u_{\bm{\alpha}}^{\mathrm{cl}, \sigma}$ and $\hat{v}_{\bm{\alpha}}^\sigma = \sigma^{-|\bm{\alpha}|} \hat{u}_{\bm{\alpha}}^\sigma$). Set $\tilde{e}_{\bm{\gamma}}^\sigma \equiv v_{\bm{\gamma}}^\sigma - \hat{v}_{\bm{\gamma}}^\sigma$ and $\mathcal{E}_{\mathrm{res}}^2 \equiv \|u_0 - \mathcal{I}_{N_s}[u_0]\|_{L^2(\Omega)}^2 + \int_0^T \sum_{\bm{\gamma} \in \mathcal{J}_{M, P}} \|\widetilde{\mathcal{R}}_{\bm{\gamma}}^\sigma(\cdot, s)\|_{L^2(\Omega)}^2\,\mathrm{d}s$. Then there exist $\sigma$-independent $\widetilde{\Lambda}_* > 0$ and $C_* = (2 + \widetilde{\Lambda}_* T)e^{\widetilde{\Lambda}_* T}$ (depending on $M, P, \nu_0, C_{\mathcal{A}}, Q_\psi, \sigma_*, M_v, T$) such that
\begin{equation}
    \sup_{t \in [0, T]} \sum_{\bm{\gamma} \in \mathcal{J}_{M, P}} \|\tilde{e}_{\bm{\gamma}}^\sigma(\cdot, t)\|_{L^2(\Omega)}^2 + \nu_0 \int_0^T \sum_{\bm{\gamma} \in \mathcal{J}_{M, P}} \|\partial_x \tilde{e}_{\bm{\gamma}}^\sigma(\cdot, t)\|_{L^2(\Omega)}^2\,\mathrm{d}t \le C_*\,\mathcal{E}_{\mathrm{res}}^2,
    \label{eq:rescaled_energy_stab}
\end{equation}
and, with 1D periodic Gagliardo--Nirenberg constant $C_{\mathrm{GN}} \equiv T/L + 2\sqrt{T/\nu_0}$,
\begin{equation}
    \|\tilde{e}_{\bm{\gamma}}^\sigma\|_{L^4(\Omega \times [0, T])} \le C_{\mathrm{GN}}^{1/4}\sqrt{C_*}\,\mathcal{E}_{\mathrm{res}} \qquad \forall \bm{\gamma} \in \mathcal{J}_{M, P}.
    \label{eq:gn_l4_bound}
\end{equation}
On any measurable $\mathcal{D} \subset \Omega \times (0, T]$ with $\|A_1^\sigma\|_{L^2(\mathcal{D})} \ge c_0 > 0$ uniformly on $(0, \sigma_*]$ ($A_k^\sigma = \sum_{|\bm{\alpha}|=k}(v_{\bm{\alpha}}^\sigma)^2$), $\widehat{V}_\sigma = \mathrm{Var}[\hat{u}_{M, P}^\sigma]$ obeys
\begin{equation}
    \frac{\|\widehat{V}_\sigma - V_\sigma^{\mathrm{cl}}\|_{L^2(\mathcal{D})}}{\|V_\sigma^{\mathrm{cl}}\|_{L^2(\mathcal{D})}} \le C_1\,\mathcal{E}_{\mathrm{res}} + C_2\,\mathcal{E}_{\mathrm{res}}^2,
    \label{eq:small_noise_relvar_res}
\end{equation}
uniformly for $\sigma \in (0, \sigma_*]$ with $\sigma$-independent constants $C_1$ and $C_2$.
\end{theorem}

\begin{proof}[Proof sketch]
Rescaling Proposition~\ref{prop:stability} by $\sigma^{-|\bm{\gamma}|}$ cancels $\sigma$ in stochastic coupling and bounds nonlinear factors by $\max(1, \sigma_*^{2P})$; retaining dissipation yields Eq.~\eqref{eq:rescaled_energy_stab}, 1D Sobolev interpolation gives Eq.~\eqref{eq:gn_l4_bound}, and Proposition~\ref{prop:scaling} establishes Eq.~\eqref{eq:small_noise_relvar_res} (Appendix~\ref{app:proofs_stability}).
\end{proof}
Theorem~\ref{thm:small_noise_stability} holds strictly at fixed $(M, P)$ in 1D relative to $V_\sigma^{\mathrm{cl}}$ under the joint a posteriori bound $M_v$ and $\nu_0 > 0$ (not as $M, P \to \infty$ or $\nu_0 \to 0^+$); both $(M_v, c_0)$ are audited in Section~\ref{sec:error_attr} and Table~\ref{tab:thm2_mv_c0_audit} (Appendix~\ref{app:diag_cov}).

\begin{corollary}[Linear Small-Noise Relative Variance Control and Conditional A Posteriori Bound]
\label{cor:linear_aposteriori_var}
Under Theorem~\ref{thm:small_noise_stability} with $\sigma \in (0, \sigma_*]$ ($\sigma_* \le 1$) and $M_v$, set $\bm{z}_\sigma = (\sigma^{|\bm{\alpha}|-1} v_{\bm{\alpha}}^\sigma)_{|\bm{\alpha}|\ge 1}$ and $\hat{\bm{z}}_\sigma = (\sigma^{|\bm{\alpha}|-1} \hat{v}_{\bm{\alpha}}^\sigma)_{|\bm{\alpha}|\ge 1}$. On any measurable $\mathcal{D} \subset \Omega \times (0, T]$ with $\|V_\sigma^{\mathrm{cl}}\|_{L^2(\mathcal{D})} \ge c_0 \sigma^2$ ($c_0 > 0$),
\begin{equation}
    \frac{\|\widehat{V}_\sigma - V_\sigma^{\mathrm{cl}}\|_{L^2(\mathcal{D})}}{\|V_\sigma^{\mathrm{cl}}\|_{L^2(\mathcal{D})}} \le \frac{2\sqrt{J - 1}\, M_v \sqrt{T C_*}}{c_0}\, \mathcal{E}_{\mathrm{res}}.
    \label{eq:linear_small_noise_relvar}
\end{equation}
In addition, for any $\delta_V > 0$ with $\|\widehat{V}_\sigma - V_\sigma^{\mathrm{cl}}\|_{L^2(\mathcal{D})} \le \delta_V$ (e.g., $\delta_V = 2\sigma^2 \sqrt{J - 1}\, M_v \sqrt{T C_*}\, \mathcal{E}_{\mathrm{res}}$), whenever $\|\widehat{V}_\sigma\|_{L^2(\mathcal{D})} > \delta_V$,
\begin{equation}
    \frac{\|\widehat{V}_\sigma - V_\sigma^{\mathrm{cl}}\|_{L^2(\mathcal{D})}}{\|V_\sigma^{\mathrm{cl}}\|_{L^2(\mathcal{D})}} \le \frac{\delta_V}{\|\widehat{V}_\sigma\|_{L^2(\mathcal{D})} - \delta_V}.
    \label{eq:aposteriori_relvar}
\end{equation}
\end{corollary}

\begin{proof}[Proof sketch]
Pointwise $|\bm{z}_\sigma|_{\ell^2}, |\hat{\bm{z}}_\sigma|_{\ell^2} \le \sqrt{J - 1}\, M_v$ cancels $\sigma^2$ in Eq.~\eqref{eq:rescaled_energy_stab} against $\|V_\sigma^{\mathrm{cl}}\|_{L^2(\mathcal{D})} \ge c_0\sigma^2$ to give Eq.~\eqref{eq:linear_small_noise_relvar}, and the reverse triangle inequality gives Eq.~\eqref{eq:aposteriori_relvar} (Appendix~\ref{app:proofs_stability}).
\end{proof}
Equation~\eqref{eq:aposteriori_relvar} replaces $c_0$ with observable $\|\widehat{V}_\sigma\|_{L^2(\mathcal{D})}$ while staying conditional on $(C_*, M_v)$ from Theorem~\ref{thm:small_noise_stability} (distinct from Corollary~\ref{cor:ref_free_burgers}). When a leading mode converges in $L^4(\mathcal{D})$ to nonzero $w_m$ as $\sigma \to 0^+$, Lemma~\ref{lem:non_degeneracy} (Appendix~\ref{app:proofs_decomp}, Eq.~\eqref{eq:non_degeneracy}) guarantees $\|V_\sigma^{\mathrm{cl}}\|_{L^2(\mathcal{D})} \ge \tfrac{1}{4}\sigma^2 \|w_m\|_{L^4(\mathcal{D})}^2$.

\begin{proposition}[Non-Equivalence of Mean-Field and Relative Uncertainty Accuracy]
\label{prop:non_equiv}
Let $V \equiv \mathrm{Var}[u_{M, P}^{\mathrm{cl}}]$ alongside $\widehat{V} \equiv \mathrm{Var}[\hat{u}_{M, P}]$ and $e_+ \equiv (\sum_{|\bm{\alpha}|\ge 1} e_{\bm{\alpha}}^2)^{1/2}$. Bochner--Wiener orthogonality splits strong error via
\begin{equation}
    \big\|u_{M, P}^{\mathrm{cl}}(\cdot, t) - \hat{u}_{M, P}(\cdot, t)\big\|_{L^2(\Omega \times \mathcal{W})}^2 = \|e_{\bm{0}}(\cdot, t)\|_{L^2(\Omega)}^2 + E_+(t).
    \label{eq:sol_fluc_orth}
\end{equation}
Where $V > 0$, the ratio $\varrho_+ \equiv e_+ / \sqrt{V}$ satisfies $|\widehat{V} - V|/V \le 2\varrho_+ + \varrho_+^2$. Over $\mathcal{D}$ with $\|V\|_{L^1(\mathcal{D})} > 0$ and $\bar{\varrho}_+ \equiv \|e_+\|_{L^2(\mathcal{D})} / \|V\|_{L^1(\mathcal{D})}^{1/2}$, we obtain $\|\widehat{V} - V\|_{L^1(\mathcal{D})}/\|V\|_{L^1(\mathcal{D})} \le 2\bar{\varrho}_+ + \bar{\varrho}_+^2$, whereas in $L^2(\mathcal{D})$ Corollary~\ref{cor:uq_bounds} scales as $\mathcal{O}(\|e_+\|_{L^2(\mathcal{D})}/\sigma)$ when $\|V\|_{L^2(\mathcal{D})} \asymp \sigma^2$ and $R_+ = \mathcal{O}(\sigma)$. For $u_\sigma = m + \sigma Z$ ($\|m\|_{L^2} = 1$, zero-mean $\|Z\|_{L^2(\Omega \times \mathcal{W})} = 1$, and $\mathrm{Var}[Z] \in L^2$) and predictor $\hat{u}_\sigma = m$, mean error is $0$ and strong relative error $\sigma / (1+\sigma^2)^{1/2} \to 0$, yet $\mathcal{E}_{\mathrm{var}} = 100\%$ in both $L^1$ and $L^2$ for all $\sigma > 0$.
\end{proposition}

\begin{proof}[Proof sketch]
Orthogonality, Cauchy--Schwarz on $|\widehat{V} - V| \le 2\sqrt{V}e_+ + e_+^2$, and the $m + \sigma Z$ counterexample complete the proof (Appendix~\ref{app:proofs_decomp}).
\end{proof}

\begin{proposition}[Stochastic Truncation and Operator Approximation Errors]
\label{prop:error_decomp}
Let $u^{K_x} \in \mathcal{H}$ with exact projection $q = \Pi_{M, P} u^{K_x}$, closed solution $u_{M, P}^{\mathrm{cl}}$, and prediction $\hat{u}_{M, P} \in \mathcal{H}_{M, P} \equiv \Pi_{M, P}\mathcal{H}$. First, orthogonality and the triangle inequality yield
\begin{equation}
\begin{aligned}
    \big\|u^{K_x} - \hat{u}_{M, P}\big\|_{\mathcal{H}}^2 &= \big\|u^{K_x} - \Pi_{M, P} u^{K_x}\big\|_{\mathcal{H}}^2 + \big\|\Pi_{M, P} u^{K_x} - \hat{u}_{M, P}\big\|_{\mathcal{H}}^2, \\
    \big\|\Pi_{M, P} u^{K_x} - \hat{u}_{M, P}\big\|_{\mathcal{H}} &\le \big\|\Pi_{M, P} u^{K_x} - u_{M, P}^{\mathrm{cl}}\big\|_{\mathcal{H}} + \big\|u_{M, P}^{\mathrm{cl}} - \hat{u}_{M, P}\big\|_{\mathcal{H}}.
\end{aligned}
    \label{eq:sol_decomp}
\end{equation}
Under Proposition~\ref{prop:stability} with strong closure defect $\Delta_{\bm{\gamma}}^{\mathrm{cl}} \in L^2(0, T; L^2(\Omega))$,
\begin{equation}
    \big\|q(\cdot, t) - \hat{u}_{M, P}(\cdot, t)\big\|_{L^2(\Omega \times \mathcal{W})}^2 \le e^{\Lambda_{\mathrm{stab}} t}\Bigl(\big\|u_0 - \mathcal{I}_{N_s}[u_0]\big\|_{L^2(\Omega)}^2 + \int_0^t \sum_{\bm{\gamma} \in \mathcal{J}_{M, P}} \big\|\Delta_{\bm{\gamma}}^{\mathrm{cl}}(\cdot, s) - \mathcal{R}_{\bm{\gamma}}(\cdot, s)\big\|_{L^2(\Omega)}^2\,\mathrm{d}s\Bigr),
    \label{eq:unified_closure_res}
\end{equation}
with $\mathcal{R}_{\bm{\gamma}} = 0$ and zero initial defect bounding $q - u_{M, P}^{\mathrm{cl}}$, where the cross term $-2\langle \Delta_{\bm{\gamma}}^{\mathrm{cl}}, \mathcal{R}_{\bm{\gamma}} \rangle$ permits cancellation or reinforcement (an analogous $H^{-1}$ weak Burgers bound appears in Appendix~\ref{app:proofs_decomp}). Second, variance splits almost everywhere into orthogonal truncation and sign-indefinite approximation via
\begin{equation}
    \mathrm{Var}[u^{K_x}(x, t)] - \mathrm{Var}[\hat{u}_{M, P}(x, t)]
      = \underbrace{\sum_{\bm{\alpha} \in \mathcal{J}_\infty^{K_x} \setminus \mathcal{J}_{M, P}} u_{\bm{\alpha}}(x, t)^2}_{\mathcal{E}_{\mathrm{trunc}}(x, t) \,\ge\, 0}
      + \underbrace{\sum_{\bm{\alpha} \in \mathcal{J}_{M, P} \setminus \{\bm{0}\}} \big(u_{\bm{\alpha}}(x, t)^2 - \hat{u}_{\bm{\alpha}}(x, t)^2\big)}_{\mathcal{E}_{\mathrm{approx}}(x, t)},
    \label{eq:var_decomp}
\end{equation}
where $\mathcal{E}_{\mathrm{approx}}$ separates closure from neural error, and $C_{\mathrm{proj}} \preceq C_{\mathrm{true}}$ with $\mathrm{Tr}(C_{\mathrm{true}} - C_{\mathrm{proj}}) = \|u^{K_x} - q\|_{L^2(\Omega \times \mathcal{W})}^2$. Third, for linear Eq.~\eqref{eq:bench1} ($K_x = 1, L = 1, K_t \ge 2, P \ge 1$) with deterministic $u_{\mathrm{det}}$ and $\varrho_{K_t}^2(t) = \sum_{i=1}^{K_t}(\int_0^t m_i(s)\,\mathrm{d}s)^2$,
\begin{equation}
    \mathcal{E}_{\mathrm{trunc}}(x, t)
      = \underbrace{u_{\mathrm{det}}(x, t)^2\!\left(e^{\sigma^2 t} - e^{\sigma^2 \varrho_{K_t}^2(t)}\right)}_{\mathcal{E}_{\mathrm{basis}}(x, t) \,\ge\, 0}
      + \underbrace{u_{\mathrm{det}}(x, t)^2 \sum_{p=P+1}^\infty \frac{\big(\sigma^2 \varrho_{K_t}^2(t)\big)^p}{p!}}_{\mathcal{E}_{\mathrm{order}}(x, t) \,\ge\, 0},
    \label{eq:trunc_split}
\end{equation}
bounded by $u_{\mathrm{det}}(x, t)^2 e^{\sigma^2 t}[(\sigma^2 t)^{P+1}/(P+1)! + 2\sigma^2 T / (\pi^2(K_t - 1))]$, with $\mathcal{E}_{\mathrm{basis}}$ vanishing at $t = T$ where $\varrho_{K_t}^2(T) = T$.
\end{proposition}

\begin{proof}[Proof sketch]
Orthogonality, paired testing in Proposition~\ref{prop:stability}, and Parseval's identity on $\mathbf{1}_{[0, t]}$ establish Eqs.~\eqref{eq:sol_decomp}--\eqref{eq:trunc_split} (Appendix~\ref{app:proofs_decomp}).
\end{proof}

\begin{corollary}[End-to-End Closure-Defect and SPDE Error Bounds]
\label{cor:end_to_end_closure}
Under Propositions~\ref{prop:stability} and~\ref{prop:error_decomp} on $\mathcal{D} = \Omega \times [0, T]$, write $u^{K_x} = q + r_\perp$ ($q = \Pi_{M, P} u^{K_x}$ and $r_\perp = (I - \Pi_{M, P}) u^{K_x}$) with $q, \hat{u}_{M, P} \in L^2(0, T; H_{\mathrm{per}}^1(\Omega; L^2(\mathcal{W}))) \cap H^1(0, T; H_{\mathrm{per}}^{-1}(\Omega; L^2(\mathcal{W})))$. For viscous Burgers ($\mathcal{N}(u) = -\tfrac{1}{2}\partial_x(u^2)$), assuming $u^{K_x}, q \in L^\infty(\mathcal{D}; L^4(\mathcal{W}))$ with $R_4 = \max(\|u^{K_x}\|_{L^\infty(\mathcal{D};\, L^4(\mathcal{W}))}, \|q\|_{L^\infty(\mathcal{D};\, L^4(\mathcal{W}))})$ together with $R_2 = \max(\|q\|_{L^\infty(\mathcal{D};\, L^2(\mathcal{W}))}, \|\hat{u}_{M, P}\|_{L^\infty(\mathcal{D};\, L^2(\mathcal{W}))})$ and $\Lambda_{\mathrm{stab}}' = 2C_{\mathcal{A}} + C_{\mathrm{noise}} + 1 + C_4(P)^4 R_2^2 / \nu_0$, every $t \in [0, T]$ obeys
\begin{equation}
\begin{aligned}
    \big\|u^{K_x}(\cdot, t) - \hat{u}_{M, P}(\cdot, t)\big\|_{L^2(\Omega \times \mathcal{W})}^2
      &\le \big\|r_\perp(\cdot, t)\big\|_{L^2(\Omega \times \mathcal{W})}^2
       + e^{\Lambda_{\mathrm{stab}}' t}\biggl(\big\|u_0 - \mathcal{I}_{N_s}[u_0]\big\|_{L^2(\Omega)}^2 \\
      &\quad + \frac{R_4^2}{\nu_0}\int_0^t \big\|r_\perp(\cdot, s)\big\|_{L^2(\Omega;\, L^4(\mathcal{W}))}^2\,\mathrm{d}s
       + \int_0^t \|\mathcal{R}(s)\|_{\mathcal{H}_x}^2\,\mathrm{d}s\biggr).
\end{aligned}
    \label{eq:e2e_burgers}
\end{equation}
For truncated-cubic Allen--Cahn ($\mathcal{N}(u) = u - u^3$ and $\mathcal{N}^{\mathrm{cl}}(q) = q - \mathcal{C}_P(q)$), assuming $u^{K_x}, q \in L^\infty(\mathcal{D}; L^6(\mathcal{W}))$ with $R_6 = \max(\|u^{K_x}\|_{L^\infty(\mathcal{D};\, L^6(\mathcal{W}))}, \|q\|_{L^\infty(\mathcal{D};\, L^6(\mathcal{W}))})$ and taking $\Lambda_{\mathrm{stab}}, D_P(q)$ from Proposition~\ref{prop:stability} and Remark~\ref{rem:variational_closure}, every $t \in [0, T]$ obeys
\begin{equation}
\begin{aligned}
    \big\|u^{K_x}(\cdot, t) - \hat{u}_{M, P}(\cdot, t)\big\|_{L^2(\Omega \times \mathcal{W})}^2
      &\le \big\|r_\perp(\cdot, t)\big\|_{L^2(\Omega \times \mathcal{W})}^2
       + e^{\Lambda_{\mathrm{stab}} t}\biggl(\big\|u_0 - \mathcal{I}_{N_s}[u_0]\big\|_{L^2(\Omega)}^2 \\
      &\quad + 36 R_6^4 \int_0^t \big\|r_\perp(\cdot, s)\big\|_{L^2(\Omega;\, L^6(\mathcal{W}))}^2\,\mathrm{d}s \\
      &\quad + 16\cdot 3^P R_6^2 \int_0^t \!\int_\Omega D_P(q(x, s))\,\mathrm{d}x\,\mathrm{d}s
       + 2\int_0^t \|\mathcal{R}(s)\|_{\mathcal{H}_x}^2\,\mathrm{d}s\biggr).
\end{aligned}
    \label{eq:e2e_allencahn}
\end{equation}
Setting $\mathcal{R} \equiv 0$ and replacing $\mathcal{I}_{N_s}[u_0]$ by $u_0$ yields the closed-system bounds for $u^{K_x} - u_{M, P}^{\mathrm{cl}}$.
\end{corollary}

\begin{proof}[Proof sketch]
Lower-triangular It\^o forcing contributes zero omitted-mode defect; applying H\"older's inequality to the Burgers flux defect and cubic tail difference plus Remark~\ref{rem:variational_closure} for $\Delta_P(q)$ inside Eq.~\eqref{eq:unified_closure_res} yields Eqs.~\eqref{eq:e2e_burgers}--\eqref{eq:e2e_allencahn} (Appendix~\ref{app:proofs_decomp}).
\end{proof}
Corollary~\ref{cor:end_to_end_closure} links residuals to $u^{K_x}$ at fixed $(M, P)$ (not unconditional $(K_t, P) \to \infty$ convergence because $\Lambda_{\mathrm{stab}}, \Lambda_{\mathrm{stab}}'$ grow with resolution). For the spatial gap $u \to u^{K_x}$, trace-class $Q$-Wiener forcing with $\sum_{j=1}^\infty \lambda_j < \infty$ ensures $\mathbb{E}[\|(W - W_{K_x})(\cdot, t)\|_{L^2(\Omega)}^2] = t\sum_{j > K_x} \lambda_j \to 0$.

\subsection{Compression-Dependent and Reference-Free Stability}
\label{sec:theory_nonlinear}
To clarify why convective flows amplify modal defects relative to phase-field dynamics, we first bound the linearized Burgers tangent problem and then the full coupled Galerkin error.

\begin{proposition}[Compression-Dependent Amplification of First-Order Stochastic Perturbations]
\label{prop:compression_amp}
Let $\bar{u} \in L^\infty(0, T; W^{1, \infty}(\mathbb{T}_L))$ be periodic with compressive rate $g(t) \equiv \|(-\partial_x \bar{u}(\cdot, t))_+\|_{L^\infty(\mathbb{T}_L)}$ and $\Gamma(t) \equiv \int_0^t g(s)\,\mathrm{d}s$. Any $w \in L^2(0, T; H_{\mathrm{per}}^1(\mathbb{T}_L)) \cap H^1(0, T; H_{\mathrm{per}}^{-1}(\mathbb{T}_L))$ solving $\partial_t w + \partial_x(\bar{u} w) = \nu \partial_{xx} w + f$ ($\nu > 0$ and $f \in L^2(0, T; L^2(\mathbb{T}_L))$) satisfies, for all $t \in [0, T]$,
\begin{equation}
    \|w(\cdot, t)\|_{L^2(\mathbb{T}_L)} \le e^{\Gamma(t)/2}\, \|w(\cdot, 0)\|_{L^2(\mathbb{T}_L)} + \int_0^t e^{(\Gamma(t) - \Gamma(s))/2}\, \|f(\cdot, s)\|_{L^2(\mathbb{T}_L)}\,\mathrm{d}s.
    \label{eq:compression_amp}
\end{equation}
\end{proposition}

\begin{proof}[Proof sketch]
Integrating $\partial_x(\bar{u} w)$ by parts and applying Gr\"onwall's lemma yield Eq.~\eqref{eq:compression_amp} (Appendix~\ref{app:proofs_compression}); Proposition~\ref{prop:nonlinear_compression} next eliminates the unclosed higher-order coupling $\mathcal{D}_{\bm{\gamma}}$.
\end{proof}

\begin{proposition}[Compression-Dependent Residual Stability for Nonlinear Stochastic Galerkin Burgers Systems]
\label{prop:nonlinear_compression}
Fix $(M, P)$ with $\nu > 0$ on $\mathbb{T}_L$. Write $\bm{U} = (u_{\bm{\alpha}}^{\mathrm{cl}})$ with $\widehat{\bm{U}} = (\hat{u}_{\bm{\alpha}})$, error $\bm{E} = \bm{U} - \widehat{\bm{U}}$, midpoint $\bm{Z} = \tfrac{1}{2}(\bm{U} + \widehat{\bm{U}})$, flux $F_{\bm{\gamma}}(\bm{U}) = \tfrac{1}{2}\sum_{\bm{\alpha},\bm{\beta}} C_{\bm{\alpha}\bm{\beta}\bm{\gamma}} U_{\bm{\alpha}} U_{\bm{\beta}}$, coupling $\bm{S}_\psi$ ($0$ for $g=1$; $(\bm{S}_\psi \bm{E})_{\bm{\gamma}} = \sum_{m:\,\gamma_m \ge 1}\sqrt{\gamma_m}\,\psi_m E_{\bm{\gamma}-\bm{\epsilon}_m}$ for $g=u$), and residual $\bm{\mathcal{R}} = (\mathcal{R}_{\bm{\gamma}})$. Assume $\bm{U}, \widehat{\bm{U}} \in L^2(0, T; H_{\mathrm{per}}^1(\mathbb{T}_L; \mathbb{R}^J)) \cap H^1(0, T; H_{\mathrm{per}}^{-1}(\mathbb{T}_L; \mathbb{R}^J))$ with $\bm{Z} \in L^1(0, T; W^{1, \infty}(\mathbb{T}_L; \mathbb{R}^J))$ and $\bm{\mathcal{R}} \in L^2(0, T; L^2(\mathbb{T}_L; \mathbb{R}^J))$. Define the symmetric Jacobian $A_{\bm{\gamma}\bm{\beta}}(\bm{Z}) \equiv \sum_{\bm{\alpha}} C_{\bm{\alpha}\bm{\beta}\bm{\gamma}} Z_{\bm{\alpha}}$ alongside $g_J(t) \equiv \operatorname*{ess\,sup}_{x \in \mathbb{T}_L}[\lambda_{\max}(-\partial_x \bm{A}(\bm{Z}(x, t)))]_+$, integral $\Gamma_J(T) \equiv \int_0^T g_J(t)\,\mathrm{d}t$, and $b(t) \equiv \tfrac{1}{2}g_J(t) + \sigma \|\operatorname{sym}\bm{S}_\psi(\cdot, t)\|_{L^\infty_x, \mathrm{op}}$. Then $\partial_t \bm{E} + \partial_x(\bm{A}(\bm{Z})\bm{E}) = \nu\partial_{xx}\bm{E} + \sigma \bm{S}_\psi \bm{E} - \bm{\mathcal{R}}$, and for all $t \in [0, T]$,
\begin{equation}
    \big\|\bm{E}(\cdot, t)\big\|_{L^2(\mathbb{T}_L; \mathbb{R}^J)} \le e^{\int_0^t b(r)\,\mathrm{d}r}\big\|\bm{E}(\cdot, 0)\big\|_{L^2(\mathbb{T}_L; \mathbb{R}^J)} + \int_0^t e^{\int_s^t b(r)\,\mathrm{d}r}\big\|\bm{\mathcal{R}}(\cdot, s)\big\|_{L^2(\mathbb{T}_L; \mathbb{R}^J)}\,\mathrm{d}s.
    \label{eq:nonlinear_compression_stab}
\end{equation}
Relative to deterministic $u_{\mathrm{det}}$ ($g_{\mathrm{det}}(t) = \|(-\partial_x u_{\mathrm{det}})_+\|_{L^\infty}$ and $\Gamma_{\mathrm{det}}(T) = \int_0^T g_{\mathrm{det}}\,\mathrm{d}t$) with $(C_{\bm{\alpha}})_{\bm{\gamma}\bm{\beta}} \equiv C_{\bm{\alpha}\bm{\beta}\bm{\gamma}}$,
\begin{equation}
    \big|\Gamma_J(T) - \Gamma_{\mathrm{det}}(T)\big| \le \int_0^T \big\|\partial_x(Z_{\bm{0}} - u_{\mathrm{det}})\big\|_{L^\infty}\,\mathrm{d}t + \sum_{\bm{\alpha}\neq\bm{0}} \|\bm{C}_{\bm{\alpha}}\|_{\mathrm{op}} \int_0^T \big\|\partial_x Z_{\bm{\alpha}}\big\|_{L^\infty}\,\mathrm{d}t.
    \label{eq:gammaJ_perturbation}
\end{equation}
For $\sigma \in (0, \sigma_*]$ and $u_0 \in H^s(\mathbb{T}_L)$ ($s \ge 2$), the Sobolev embedding $X_T \hookrightarrow L^2(0, T; H^{s+1}(\mathbb{T}_L)) \hookrightarrow L^1(0, T; W^{1, \infty}(\mathbb{T}_L))$ from Proposition~\ref{prop:scaling} yields $\mathcal{O}(\sigma^2)$ mean-shift and $\mathcal{O}(\sigma^{|\bm{\alpha}|})$ modal gradient bounds for $\bm{U}$; pairing this with the explicit neural gradient-scaling assumption $\int_0^T \|\partial_x(\widehat{U}_{\bm{0}} - u_{\mathrm{det}})\|_{L^\infty}\,\mathrm{d}t = \mathcal{O}(\sigma)$ and $\int_0^T \|\partial_x \widehat{U}_{\bm{\alpha}}\|_{L^\infty}\,\mathrm{d}t = \mathcal{O}(\sigma^{|\bm{\alpha}|})$ ($|\bm{\alpha}| \ge 1$) establishes $\Gamma_J(T) = \Gamma_{\mathrm{det}}(T) + \mathcal{O}(\sigma)$.
\end{proposition}

\begin{proof}[Proof sketch]
Feldheim symmetry gives $\bm{F}(\bm{U}) - \bm{F}(\widehat{\bm{U}}) = \bm{A}(\bm{Z})\bm{E}$ with $\bm{A}(\bm{Z}) = \bm{A}(\bm{Z})^\top$; periodic integration by parts and Gr\"onwall's lemma prove Eq.~\eqref{eq:nonlinear_compression_stab}, and Weyl's eigenvalue inequality gives Eq.~\eqref{eq:gammaJ_perturbation} (Appendix~\ref{app:proofs_compression}).
\end{proof}

\begin{corollary}[Reference-Free Residual Stability and Variance Bounds for Nonlinear Burgers Operators]
\label{cor:ref_free_burgers}
Under Proposition~\ref{prop:nonlinear_compression}, replace the midpoint assumption by $\widehat{\bm{U}} \in L^1(0, T; W^{1, \infty}(\mathbb{T}_L; \mathbb{R}^J))$. Define $\bm{A}(\widehat{\bm{U}})$ together with $\hat{g}_J(t) \equiv \operatorname*{ess\,sup}_{x \in \mathbb{T}_L}[\lambda_{\max}(-\partial_x \bm{A}(\widehat{\bm{U}}))]_+$, integral $\widehat{\Gamma}_J(T) \equiv \int_0^T \hat{g}_J\,\mathrm{d}t$, rate $\hat{b}(t) \equiv \tfrac{1}{2}\hat{g}_J(t) + \sigma \|\operatorname{sym}\bm{S}_\psi(\cdot, t)\|_{L^\infty_x, \mathrm{op}}$, and
\begin{equation}
    \hat{\beta}(t) \equiv \operatorname*{ess\,sup}_{x \in \mathbb{T}_L} \lambda_{\max}\!\left(-\frac{1}{2}\partial_x \bm{A}(\widehat{\bm{U}}(x, t)) + \sigma \operatorname{sym}\bm{S}_\psi(x, t)\right) \le \hat{b}(t).
    \label{eq:beta_hat_rate}
\end{equation}
Testing with $\bm{e}_{\bm{0}}$ yields $-\tfrac{1}{2}\partial_x \widehat{U}_{\bm{0}}$ whose periodic essential supremum is non-negative, so $0 \le \hat{\beta}(t) \le \hat{b}(t)$ a.e.\ with $\hat{\beta}, \hat{b} \in L^1(0, T)$. Writing $\bm{Z} = \widehat{\bm{U}} + \tfrac{1}{2}\bm{E}$, total symmetry of $C_{\bm{\alpha}\bm{\beta}\bm{\gamma}}$ and periodicity enforce exact cubic cancellation $\int_{\mathbb{T}_L} \bm{E}^\top (\partial_x \bm{A}(\bm{E})) \bm{E}\,\mathrm{d}x = 0$. Setting the non-decreasing reference-free envelope (where $\bm{E}(\cdot, 0) = (u_0 - \hat{u}_{\bm{0}}(\cdot, 0), -\widehat{\bm{U}}_+(\cdot, 0))$ and $\|\bm{E}(\cdot, 0)\|_{L^2(\mathbb{T}_L; \mathbb{R}^J)}$ reduces to $\|u_0 - \mathcal{I}_{N_s}[u_0]\|_{L^2(\mathbb{T}_L)}$ under Eq.~\eqref{eq:lifted_ansatz})
\begin{equation}
    \eta(t) \equiv e^{\int_0^t \hat{\beta}(r)\,\mathrm{d}r}\big\|\bm{E}(\cdot, 0)\big\|_{L^2(\mathbb{T}_L; \mathbb{R}^J)} + \int_0^t e^{\int_s^t \hat{\beta}(r)\,\mathrm{d}r}\big\|\bm{\mathcal{R}}(\cdot, s)\big\|_{L^2(\mathbb{T}_L; \mathbb{R}^J)}\,\mathrm{d}s,
    \label{eq:eta_ref_free}
\end{equation}
every $t \in [0, T]$ obeys (and identically with $\hat{b}$ in place of $\hat{\beta}$)
\begin{equation}
    \big\|\bm{E}(\cdot, t)\big\|_{L^2(\mathbb{T}_L; \mathbb{R}^J)} \le \eta(t), \qquad
    \big\|\bm{E}(\cdot, t)\big\|_{L^2(\mathbb{T}_L; \mathbb{R}^J)}^2 + 2\nu \int_0^t \big\|\partial_x \bm{E}(\cdot, s)\big\|_{L^2(\mathbb{T}_L; \mathbb{R}^J)}^2\,\mathrm{d}s \le \eta(t)^2.
    \label{eq:eta_dissipation}
\end{equation}
With integrated variances $Q(t) = \|\bm{U}_+(\cdot, t)\|_{L^2}^2$ and $\widehat{Q}(t) = \|\widehat{\bm{U}}_+(\cdot, t)\|_{L^2}^2$, we obtain
\begin{equation}
    \big[\sqrt{\widehat{Q}(t)} - \eta(t)\big]_+^2 \le Q(t) \le \big(\sqrt{\widehat{Q}(t)} + \eta(t)\big)^2, \qquad
    \big\|\widehat{V}(\cdot, t) - V(\cdot, t)\big\|_{L^1(\mathbb{T}_L)} \le 2\sqrt{\widehat{Q}(t)}\,\eta(t) + \eta(t)^2,
    \label{eq:var_interval_l1}
\end{equation}
giving relative $L^1$ bound $\big(2\sqrt{\widehat{Q}}\,\eta + \eta^2\big) / \big(\sqrt{\widehat{Q}} - \eta\big)^2$ whenever $\sqrt{\widehat{Q}(t)} > \eta(t)$. Setting $D_\eta \equiv \big(T/L + \sqrt{2T/\nu}\big)^{1/4}\eta(T)$, 1D periodic Gagliardo--Nirenberg interpolation gives
\begin{equation}
    \big\|\widehat{V} - V\big\|_{L^2(\mathbb{T}_L \times [0, T])} \le 2\big\|\widehat{V}\big\|_{L^2(\mathbb{T}_L \times [0, T])}^{1/2} D_\eta + D_\eta^2,
    \label{eq:var_l2_spacetime}
\end{equation}
and, whenever $\|\widehat{V}\|_{L^2(\mathbb{T}_L \times [0, T])}^{1/2} > D_\eta$,
\begin{equation}
    \frac{\big\|\widehat{V} - V\big\|_{L^2(\mathbb{T}_L \times [0, T])}}{\big\|V\big\|_{L^2(\mathbb{T}_L \times [0, T])}} \le \frac{2\big\|\widehat{V}\big\|_{L^2(\mathbb{T}_L \times [0, T])}^{1/2} D_\eta + D_\eta^2}{\Big(\big\|\widehat{V}\big\|_{L^2(\mathbb{T}_L \times [0, T])}^{1/2} - D_\eta\Big)^2}.
    \label{eq:var_l2_rel_spacetime}
\end{equation}
\end{corollary}

\begin{proof}[Proof sketch]
Cubic cancellation $\bm{E}^\top(\partial_x\bm{A}(\bm{E}))\bm{E} = \tfrac{1}{3}\partial_x(\sum C_{\bm{\alpha}\bm{\beta}\bm{\gamma}} E_{\bm{\alpha}} E_{\bm{\beta}} E_{\bm{\gamma}})$ vanishes over $\mathbb{T}_L$, leaving Rayleigh quotient bound $\hat{\beta}(t) \ge 0$ and Eq.~\eqref{eq:eta_dissipation} via Gr\"onwall's lemma; Parseval, reverse triangle, and 1D Gagliardo--Nirenberg interpolation give Eqs.~\eqref{eq:var_interval_l1}--\eqref{eq:var_l2_rel_spacetime} (Appendix~\ref{app:proofs_reffree}).
\end{proof}
Flux-Jacobian symmetry is classical for quadratic Galerkin laws~\cite{lototsky2017stochastic}, and cubic cancellation parallels relative-entropy a posteriori splitting~\cite{meyer2020aposteriori,giesselmann2020aposteriori}. Here Corollary~\ref{cor:ref_free_burgers} removes $\bm{U}$ from the multiplier and $R_+$, yet remains a continuous closed-$(M, P)$ bound whose numerical evaluation relies on discrete quadrature, loses tightness across steep shocks, does not bound $u - u_{M, P}^{\mathrm{cl}}$, and does not inherit the small-noise uniformity of Theorem~\ref{thm:small_noise_stability} (Section~\ref{sec:aposteriori_assessment}). Likewise, the $\Gamma_J = \Gamma_{\mathrm{det}} + \mathcal{O}(\sigma)$ step invokes explicit neural gradient-scaling hypotheses on $\widehat{\bm{U}}$ beyond the closed-solution Sobolev bounds of Proposition~\ref{prop:scaling}, so $\Gamma(T)$ and $\Gamma_J(T)$ serve as empirical predictors in Section~\ref{sec:controlled_gamma}.

Combining Eqs.~\eqref{eq:sol_decomp} and~\eqref{eq:unified_closure_res} over compact $\mathcal{K} = \mathcal{K}_u \times \Theta$ yields $\|u^{K_x} - \hat{u}_{M, P}\|_{\mathcal{H}_{\mathcal{K}}} \le \mathcal{E}_{\mathrm{chaos}} + C_{\mathrm{stab}}\|\Delta^{\mathrm{cl}}\|_{\mathcal{H}_{\mathcal{K}}} + C_{\mathrm{stab}}(\mathcal{E}_{\mathrm{IC}} + \|\mathcal{R}_\Phi\|_{\mathcal{H}_{\mathcal{K}}})$, where $\mathcal{H}_{\mathcal{K}} = L^2(\mathcal{K}; \mathcal{H})$ and $\|\mathcal{R}_\Phi\|_{\mathcal{H}_{\mathcal{K}}}^2 \le C_{\mathrm{loss}}\mathcal{L}_{\mathrm{Parseval}}(\Phi) + \mathcal{E}_{\mathrm{quad}} + \mathcal{E}_{\mathrm{gen}}$ under $\sup_{\mathcal{K}}\Lambda_{\mathrm{stab}} < \infty$. At fixed $(M, P)$, vanishing loss, quadrature, and generalization errors reach the truncation-and-closure floor, whereas $C_{\mathrm{stab}}$ grows under $(M, P)$ refinement; cosine truncation also induces $\mathcal{O}(t^2)$ initial variance growth via $\varrho_{K_t}^2(t) = ((2K_t - 1)/T)\,t^2 + \mathcal{O}(t^4)$. Table~\ref{tab:theory_exp_map} (Appendix~\ref{app:proofs}) summarizes every theoretical scope and audit.

%% ============================================================================
\section{Numerical Validation}
\label{sec:experiments}

We validate PI-WCE-DeepONet across three 1D periodic SPDE benchmarks on $[0, 1) \times [0, 1]$ (advection--diffusion, Burgers, Allen--Cahn; Sections~\ref{sec:1d_benchmarks}--\ref{sec:error_attr}) and three 2D spatial extensions on $[0, 1)^2 \times [0, 0.5]$ (two with temporal noise and one three-mode spatial-noise Allen--Cahn test; Section~\ref{sec:2d_extension}), reporting three-seed mean $\pm$ standard deviation (SD) ($s \in \{42, 43, 44\}$) unless noted.

\subsection{Experimental Setup, Baselines, and Metrics}
\label{sec:exp_setup}
Smooth periodic profiles $u_0(x) = a_0 + \sum_{k=1}^{K_{\mathrm{IC}}} k^{-1}(a_k^{(c)} \cos(2\pi k x) + a_k^{(s)} \sin(2\pi k x))$ are sampled online at $N_s = 64$ uniform sensors with $K_{\mathrm{IC}} = 3$ alongside $a_0 \sim \mathcal{U}(0.5, 1.5)$ and $a_k^{(c)}, a_k^{(s)} \sim \mathcal{U}(-0.5, 0.5)$. Following Hou et al.~\cite{hou2006wiener}, Benchmarks~2--3 use $(K_x, K_t, P) = (3, 5, 2)$ ($M = 15, J = 136$), while Benchmark~1 uses $(1, 4, 2)$ ($M = 4, J = 15$). Full three-tier PI-WCE pairs Modified-MLP trunks~\cite{wang2021understanding} with stratified temporal collocation and EMA ($\beta_{\mathrm{EMA}} = 0.999$); full architectural, optimizer, and integrator settings appear in Table~\ref{tab:hyperparams} (Appendix~\ref{app:mc_hyper}). Offline development fixed physical-residual checkpoint criterion $\mathcal{V}_2$ for Burgers and Allen--Cahn (with $\sigma$-normalized comparison reported in Table~\ref{tab:main_results} and used on linear advection--diffusion).

We compare against pseudo-spectral MC, supervised WCE-NO~\cite{shi2026expanding}, and pathwise KL-PI-DeepONet (adapted from~\cite{zhang2019quantifying,wang2021learning}) with Wong--Zakai drift ($500$-path inference). Under both the main three-seed protocol ($8{,}000 = 16 \times 500$ MC paths, Table~\ref{tab:main_results}) and the single-seed $11$-surrogate comparison ($4{,}096 = 16 \times 256$ paths, Appendix~\ref{app:ext_baselines}), adapted supervised baselines observe only $16$ distinct $(u_0, \bm{\theta})$ pairs and carry $3{\times}\text{--}21{\times}$ fewer parameters than three-tier PI-WCE (except the 2D FNO baseline on Adv.--Diff., $595{,}458$ vs.\ $523{,}392$ parameters); capacity-matched supervised WCE-NO is isolated separately in Table~\ref{tab:capacity_matched_wceno}. Reference MC uses integrating-factor Milstein (Benchmark~1) and $2/3$-dealiased Heun with geometric It\^o increments ($\Delta t = 10^{-3}$, Benchmarks~2--3; $3{,}000$ paths in Table~\ref{tab:main_results} unless noted). On a $64 \times 21$ grid, accuracy uses relative $L^2$ error on moments and spatial covariance plus terminal marginal Wasserstein-1 distance, defined as
\begin{equation*}
    \mathrm{RelL}_2(\hat{f}, f^{\mathrm{ref}}) = \frac{\|\hat{f} - f^{\mathrm{ref}}\|_2}{\|f^{\mathrm{ref}}\|_2}, \qquad
    W_1(T) = \frac{1}{N_x}\sum_{i=1}^{N_x} \int_0^1 \Bigl|F_{\hat{u}(x_i, T)}^{-1}(q) - F_{u^{\mathrm{ref}}(x_i, T)}^{-1}(q)\Bigr|\,\mathrm{d}q,
\end{equation*}
where $F^{-1}$ is the empirical quantile function. Training variability uses three-seed SDs, IC and MC uncertainty uses bootstrap intervals (Appendix~\ref{app:mc_hyper}), and $W_1(T)$ assesses one-point marginals without certifying joint path laws.

\begin{table}[pos=!t]
\centering
\caption{\textbf{Multi-seed comparison across three 1D SPDE benchmarks (mean $\pm$ SD, seeds $42$--$44$, vs.\ $3{,}000$-path GPU MC unless noted).}}
\label{tab:main_results}
{\scriptsize\setlength{\tabcolsep}{3.4pt}\setlength{\aboverulesep}{0.35ex}\setlength{\belowrulesep}{0.35ex}\renewcommand{\arraystretch}{0.95}%
\begin{tabular}{llccc}
\toprule
Benchmark & Method / Regime & $\mathrm{RelL}_2(\mathbb{E}[u]) \downarrow$ & $\mathrm{RelL}_2(\mathrm{Var}[u]) \downarrow$ & $W_1(T) \downarrow$ \\
\midrule
Adv.--Diff.\ (Test 0) & Exact-WCE Reference Discrepancy (Eq.~\eqref{eq:exact_modal_sol}, vs.\ $3{,}000$-MC) & $0.0029$ & $0.0523$ & $0.0041$ \\
Adv.--Diff.\ (Test 0) & PI-WCE (Three-tier, vs.\ Exact WCE, 0 MC) & $0.0053 \pm 0.0021$ & $0.0072 \pm 0.0020$ & --- \\
Adv.--Diff.\ (Test 0) & PI-WCE (Three-tier, 0 MC) & $\mathbf{0.0054 \pm 0.0021}$ & $\mathbf{0.0405 \pm 0.0010}$ & $\mathbf{0.0064 \pm 0.0005}$ \\
Adv.--Diff.\ (Test 0) & PI-WCE (Single-tier, 0 MC) & \underline{$0.0246 \pm 0.0094$} & \underline{$0.0771 \pm 0.0247$} & \underline{$0.0207 \pm 0.0047$} \\
Adv.--Diff.\ (Test 0) & WCE-NO ($8{,}000$ MC) & $0.0749 \pm 0.0232$ & $0.2171 \pm 0.0547$ & $0.0607 \pm 0.0231$ \\
Adv.--Diff.\ (Test 0) & Pathwise KL-PI-DeepONet (0 MC) & $0.1210 \pm 0.0213$ & $0.3499 \pm 0.1382$ & $0.0473 \pm 0.0239$ \\
\midrule
Adv.--Diff.\ (Test 1) & Exact-WCE Reference Discrepancy (Eq.~\eqref{eq:exact_modal_sol}, vs.\ $3{,}000$-MC) & $0.0041$ & $0.0523$ & $0.0072$ \\
Adv.--Diff.\ (Test 1) & PI-WCE (Three-tier, vs.\ Exact WCE, 0 MC) & $0.0220 \pm 0.0029$ & $0.0363 \pm 0.0078$ & --- \\
Adv.--Diff.\ (Test 1) & PI-WCE (Three-tier, 0 MC) & $\mathbf{0.0220 \pm 0.0029}$ & $\mathbf{0.0584 \pm 0.0071}$ & $\mathbf{0.0161 \pm 0.0050}$ \\
Adv.--Diff.\ (Test 1) & PI-WCE (Single-tier, 0 MC) & \underline{$0.0617 \pm 0.0416$} & \underline{$0.1751 \pm 0.1069$} & \underline{$0.0627 \pm 0.0118$} \\
Adv.--Diff.\ (Test 1) & WCE-NO ($8{,}000$ MC) & $0.1819 \pm 0.0639$ & $0.3560 \pm 0.1553$ & $0.1279 \pm 0.0289$ \\
Adv.--Diff.\ (Test 1) & Pathwise KL-PI-DeepONet (0 MC) & $0.2189 \pm 0.0186$ & $0.4940 \pm 0.0805$ & $0.1193 \pm 0.0160$ \\
\midrule
Burgers (In-Dist) & PI-WCE (Three-tier, phys.-res.\ ckpt, 0 MC) & $\mathbf{0.0056 \pm 0.0008}$ & $\mathbf{0.2032 \pm 0.0081}$ & $\mathbf{0.0072 \pm 0.0003}$ \\
Burgers (In-Dist) & PI-WCE (Three-tier, $\sigma$-norm.\ ckpt, 0 MC) & \underline{$0.0150 \pm 0.0011$} & \underline{$0.2398 \pm 0.0057$} & \underline{$0.0119 \pm 0.0015$} \\
Burgers (In-Dist) & PI-WCE (Two-tier, fixed $t$-grid, 0 MC) & $0.0502 \pm 0.0058$ & $0.3830 \pm 0.0071$ & $0.0451 \pm 0.0061$ \\
Burgers (In-Dist) & PI-WCE (Single-tier, Shared Parseval, 0 MC) & $0.0780 \pm 0.0504$ & $0.5136 \pm 0.1938$ & $0.0789 \pm 0.0766$ \\
Burgers (In-Dist) & PI-WCE (Mean-Pool, 0 MC) & $0.0928 \pm 0.0417$ & $0.6571 \pm 0.1054$ & $0.0948 \pm 0.0529$ \\
Burgers (In-Dist) & WCE-NO ($8{,}000$ MC) & $0.0682 \pm 0.0335$ & $0.6853 \pm 0.2955$ & $0.0650 \pm 0.0313$ \\
Burgers (In-Dist) & Pathwise KL-PI-DeepONet (0 MC) & $0.1433 \pm 0.0173$ & $0.8523 \pm 0.0066$ & $0.1503 \pm 0.0290$ \\
\midrule
Burgers (OOD $\sigma=0.30$) & PI-WCE (Three-tier, phys.-res.\ ckpt, 0 MC) & \underline{$0.0172 \pm 0.0033$} & $\mathbf{0.2307 \pm 0.0072}$ & \underline{$0.0237 \pm 0.0028$} \\
Burgers (OOD $\sigma=0.30$) & PI-WCE (Three-tier, $\sigma$-norm.\ ckpt, 0 MC) & $\mathbf{0.0171 \pm 0.0027}$ & \underline{$0.2748 \pm 0.0012$} & $\mathbf{0.0199 \pm 0.0010}$ \\
Burgers (OOD $\sigma=0.30$) & PI-WCE (Two-tier, fixed $t$-grid, 0 MC) & $0.0496 \pm 0.0071$ & $0.3628 \pm 0.0086$ & $0.0461 \pm 0.0045$ \\
Burgers (OOD $\sigma=0.30$) & PI-WCE (Single-tier, Shared Parseval, 0 MC) & $0.0922 \pm 0.0538$ & $0.5573 \pm 0.1057$ & $0.0871 \pm 0.0573$ \\
Burgers (OOD $\sigma=0.30$) & PI-WCE (Mean-Pool, 0 MC) & $0.1047 \pm 0.0426$ & $0.7027 \pm 0.0721$ & $0.1254 \pm 0.0538$ \\
Burgers (OOD $\sigma=0.30$) & WCE-NO ($8{,}000$ MC) & $0.1224 \pm 0.1105$ & $1.0079 \pm 0.1763$ & $0.1999 \pm 0.0366$ \\
Burgers (OOD $\sigma=0.30$) & Pathwise KL-PI-DeepONet (0 MC) & $0.3343 \pm 0.0195$ & $0.9673 \pm 0.0036$ & $0.4187 \pm 0.0261$ \\
\midrule
Allen--Cahn (In-Dist) & PI-WCE (Three-tier, phys.-res.\ ckpt, 0 MC) & $\mathbf{0.0037 \pm 0.0003}$ & $\mathbf{0.1043 \pm 0.0005}$ & $\mathbf{0.0052 \pm 0.0010}$ \\
Allen--Cahn (In-Dist) & PI-WCE (Two-tier, Decoupled + Causal, 0 MC) & \underline{$0.0095 \pm 0.0026$} & \underline{$0.1274 \pm 0.0012$} & \underline{$0.0111 \pm 0.0032$} \\
Allen--Cahn (In-Dist) & PI-WCE (Single-tier, Shared Parseval, 0 MC) & $0.0866 \pm 0.0316$ & $0.2413 \pm 0.0491$ & $0.0805 \pm 0.0408$ \\
Allen--Cahn (In-Dist) & PI-WCE (Mean-Pool, 0 MC) & $0.0367 \pm 0.0137$ & $0.3788 \pm 0.0040$ & $0.0249 \pm 0.0059$ \\
Allen--Cahn (In-Dist) & WCE-NO ($8{,}000$ MC) & $0.1070 \pm 0.0064$ & $0.1591 \pm 0.0189$ & $0.0853 \pm 0.0217$ \\
Allen--Cahn (In-Dist) & Pathwise KL-PI-DeepONet (0 MC) & $0.0720 \pm 0.0010$ & $0.7010 \pm 0.0090$ & $0.0469 \pm 0.0075$ \\
\midrule
Allen--Cahn (OOD $\sigma=0.28$) & PI-WCE (Three-tier, phys.-res.\ ckpt, 0 MC) & $\mathbf{0.0086 \pm 0.0019}$ & $\mathbf{0.0894 \pm 0.0016}$ & $\mathbf{0.0122 \pm 0.0018}$ \\
Allen--Cahn (OOD $\sigma=0.28$) & PI-WCE (Two-tier, Decoupled + Causal, 0 MC) & \underline{$0.0203 \pm 0.0022$} & \underline{$0.1034 \pm 0.0003$} & \underline{$0.0226 \pm 0.0038$} \\
Allen--Cahn (OOD $\sigma=0.28$) & PI-WCE (Single-tier, Shared Parseval, 0 MC) & $0.0887 \pm 0.0701$ & $0.2030 \pm 0.0605$ & $0.0628 \pm 0.0553$ \\
Allen--Cahn (OOD $\sigma=0.28$) & PI-WCE (Mean-Pool, 0 MC) & $0.0538 \pm 0.0501$ & $0.3280 \pm 0.0452$ & $0.0407 \pm 0.0218$ \\
Allen--Cahn (OOD $\sigma=0.28$) & WCE-NO ($8{,}000$ MC) & $0.1102 \pm 0.0326$ & $0.2872 \pm 0.1327$ & $0.1021 \pm 0.0464$ \\
Allen--Cahn (OOD $\sigma=0.28$) & Pathwise KL-PI-DeepONet (0 MC) & $0.1133 \pm 0.0020$ & $0.9390 \pm 0.0023$ & $0.1461 \pm 0.0046$ \\
\bottomrule
\end{tabular}%
}
\par\smallskip\noindent\parbox{\textwidth}{\footnotesize Single-tier linear baseline uses a $10{,}000$-MC reference; Exact-WCE rows normalize by CPU seed-$999$ $3{,}000$-MC (full space--time variance bootstrap SDs $0.0094$ Test~0, $0.0089$ Test~1; matched CPU PI-WCE errors in Section~\ref{sec:advdiff}). Table~\ref{tab:mc_convergence} lists terminal $3{,}000$-MC bootstrap SDs ($0.0240$ Adv.--Diff., $0.0348$ Burgers OOD, $0.0239$ Allen--Cahn). Parameters (PI-WCE 3-tier / WCE-NO / KL-PI-DeepONet): Adv.--Diff.\ $523\text{k}/144\text{k}/92\text{k}$; Burgers and Allen--Cahn $1.93\text{M}/566\text{k}/93\text{k}$ ($16$-pair budget, Appendix~\ref{app:ext_baselines}). Best/second-best neural results are \textbf{bold}/\underline{underlined} across both checkpoint criteria.}
\end{table}

\subsection{One-Dimensional Benchmark Results: Linear, Convective, and Phase-Field SPDEs}
\label{sec:1d_benchmarks}
We evaluate accuracy and UQ reliability across three complementary stochastic benchmarks representing linear transport, nonlinear convective steepening, and dissipative phase-field dynamics.

\subsubsection{Exact Modal Verification: 1D Stochastic Advection--Diffusion}
\label{sec:advdiff}
We first verify our propagator on the 1D periodic stochastic advection--diffusion equation with temporal multiplicative Brownian forcing ($K_x = 1, K_t = 4, M = 4, P = 2, J = 15$),
\begin{equation}
    \mathrm{d}u(x, t) = \big(-v\,\partial_x u + \nu\,\partial_{xx} u\big)\,\mathrm{d}t + \sigma\,u\,\mathrm{d}W(t),
    \label{eq:bench1}
\end{equation}
trained without simulated trajectory supervision over $(v, \nu, \sigma) \in [0.2, 1.0] \times [0.02, 0.10] \times [0.05, 0.30]$. Because Eq.~\eqref{eq:bench1} admits the closed-form modal solution $u_{\bm{\alpha}}^{\mathrm{exact}}(x, t)$ in Eq.~\eqref{eq:exact_modal_sol} (Appendix~\ref{app:exact}), individual chaos modes can be audited directly without MC sampling error. After $5{,}000$ training epochs, three-tier PI-WCE reduces mean and variance errors by factors exceeding five relative to WCE-NO and KL-PI-DeepONet in both in-domain test regimes ($\sigma \in \{0.20, 0.28\}$; Table~\ref{tab:main_results}). Because $K_x = 1$ induces rank-one spatial covariance $u(x, t, \omega) = u_{\mathrm{det}}(x, t) Z(t, \omega)$, Benchmark~1 provides an analytical modal verification that isolates It\^o accuracy and temporal-versus-order truncation.

\begin{figure}[pos=!htbp]
    \centering
    \includegraphics[width=0.89\textwidth]{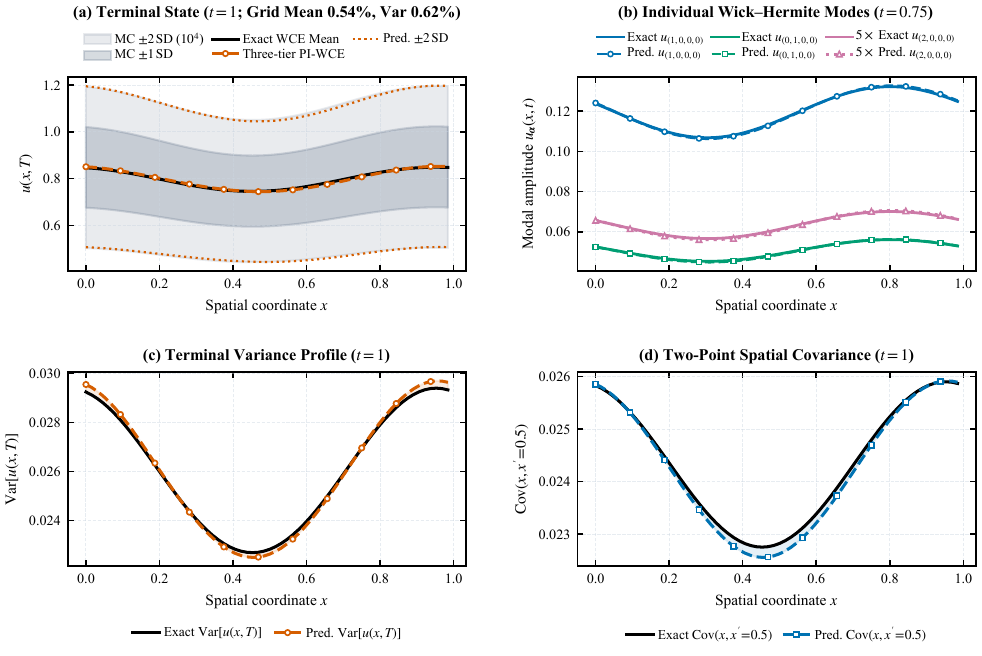}
    \caption{Exact modal verification on 1D advection--diffusion: (a) terminal mean and SD envelopes; (b) higher-order Wick--Hermite modes; (c) terminal variance; (d) spatial covariance slice.}
    \label{fig:bench1}
\end{figure}

Against the analytical finite-WCE solution (Eq.~\eqref{eq:exact_modal_sol}), three-tier PI-WCE attains sub-percent variance error on Test~0 and low single-digit error on Test~1 (Table~\ref{tab:main_results}). On the matched CPU $3{,}000$-path MC draw (seed $999$ with $\Delta t = 10^{-3}$), Exact-WCE variance discrepancy is $0.0523$ on both tests (full space--time bootstrap SDs $0.0094$ and $0.0089$, versus $0.0533$ when normalized by $\|V_{\mathrm{exact}}\|_2$ in Table~\ref{tab:mc_convergence}), and three-tier PI-WCE yields $0.0525 \pm 0.0010$ (Test~0) and $0.0674 \pm 0.0055$ (Test~1), consistent with reverse-triangle bounds $[0.0447, 0.0599]$ and $[0.0141, 0.0905]$. Analytical truncation from Eq.~\eqref{eq:trunc_split} (Table~\ref{tab:eq22_linear_split}) is $5.205\%$ (Test~0) and $5.264\%$ (Test~1), with temporal-basis error exceeding $99\%$ of the total. On the full $64 \times 21 \times 64 \times 21$ two-time covariance tensor, three-tier PI-WCE achieves $0.64\% \pm 0.14\%$ against exact WCE and $2.34\% \pm 0.04\%$ against the exact SPDE on Test~0 ($2.98\%$ and $3.76\%$ on Test~1), with mean-mass drift $0.011\% \pm 0.008\%$ (Table~\ref{tab:structure_opt_audit_app}, Appendix~\ref{app:diag_cov}). Figure~\ref{fig:bench1} verifies higher-order modes and spatial covariance slices at $t = 0.75$ against $10^4$-path MC without implying pathwise adaptedness.

\subsubsection{Nonlinear Convective Shocks: 1D Stochastic Burgers}
\label{sec:burgers}
We next test quadratic nonlinear mode coupling on the spatially projected ($K_x = 3$) version of the 1D viscous Burgers equation driven by multiplicative space--time white noise~\cite{hou2006wiener},
\begin{equation}
    \mathrm{d}u(x, t) = \big(-u\,\partial_x u + \nu\,\partial_{xx} u\big)\,\mathrm{d}t + \sigma\,u\,\mathrm{d}W(x, t),
    \label{eq:bench2}
\end{equation}
trained without simulated trajectory supervision over $(\nu, \sigma) \in [0.02, 0.08] \times [0.05, 0.20]$ at $K_x = 3, K_t = 5$ ($M = 15, P = 2, J = 136$). Within the retained closed Wiener chaos system, projecting Eq.~\eqref{eq:bench2} onto $\bm{\gamma} = \bm{0}$ via Feldheim orthogonality (Proposition~\ref{prop:triple}, $C_{\bm{\alpha}\bm{\beta}\bm{0}} = \delta_{\bm{\alpha}\bm{\beta}}$) yields the closed Reynolds-averaged mean equation
\begin{equation}
\begin{aligned}
    \partial_t u_{\bm{0}}^{\mathrm{cl}} + u_{\bm{0}}^{\mathrm{cl}}\,\partial_x u_{\bm{0}}^{\mathrm{cl}} - \nu\,\partial_{xx} u_{\bm{0}}^{\mathrm{cl}}
      &= -\frac{1}{2}\,\partial_x \Biggl(\sum_{\bm{\alpha} \in \mathcal{J}_{M, P} \setminus \{\bm{0}\}} \big(u_{\bm{\alpha}}^{\mathrm{cl}}(x, t)\big)^2\Biggr) \\
      &= -\frac{1}{2}\,\partial_x \mathrm{Var}\big[u_{M, P}^{\mathrm{cl}}(x, t)\big].
\end{aligned}
    \label{eq:reynolds_burgers}
\end{equation}
By contrast, the exact expectation $m = \mathbb{E}[u^{K_x}]$ satisfies $\partial_t m + m\,\partial_x m - \nu\,\partial_{xx} m = -\tfrac{1}{2}\,\partial_x \mathrm{Var}[u^{K_x}]$, so the zero-order closure defect $\Delta_{\bm{0}}^{\mathrm{cl}} = -\tfrac{1}{2}\,\partial_x \mathcal{E}_{\mathrm{trunc}}$ (with $q = \Pi_{M, P}u^{K_x}$ and $\mathcal{E}_{\mathrm{trunc}} = \mathrm{Var}[u^{K_x}] - \mathrm{Var}[q]$) satisfies $\|\Delta_{\bm{0}}^{\mathrm{cl}}\|_{H^{-1}(\Omega)} \le \tfrac{1}{2}\|\mathcal{E}_{\mathrm{trunc}}\|_{L^2(\Omega)}$, linking to Proposition~\ref{prop:error_decomp}. Omitted higher-order chaos energy therefore feeds back into the mean field through its spatial gradient across steepening fronts.

\begin{figure}[pos=!htbp]
    \centering
    \includegraphics[width=0.91\textwidth]{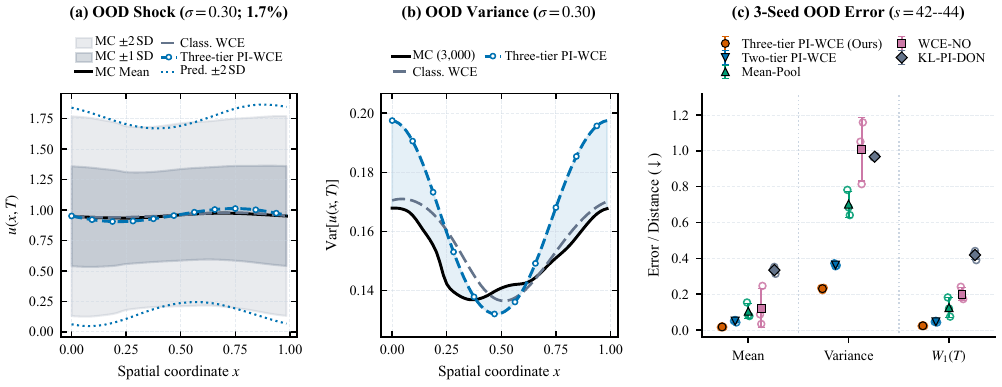}
    \caption{Out-of-distribution 1D stochastic Burgers ($\sigma{=}0.30$): (a) terminal mean and SD bands; (b) terminal variance; (c) three-seed error distributions across baselines.}
    \label{fig:burgers}
\end{figure}

Table~\ref{tab:main_results} and Fig.~\ref{fig:burgers} (seed-$42$ profiles with $\pm 1, \pm 2\,\mathrm{SD}$ bands against $3{,}000$-path MC and classical WCE) evaluate an in-distribution case $(\nu, \sigma) = (0.04, 0.15)$ and a noise-extrapolation case $(0.03, 0.30)$ beyond $\sigma_{\max} = 0.20$. Three-tier PI-WCE outperforms the fixed-grid two-tier variant, supervised WCE-NO, and pathwise KL-PI-DeepONet across mean, variance, and $W_1(T)$ without trajectory labels; under out-of-distribution noise, WCE-NO overestimates the variance, while pathwise KL-PI-DeepONet shows substantial discrepancies near steep fronts. Physical-residual checkpointing lowers full-field variance error, whereas $\sigma$-normalized selection favors mean and terminal marginals in extrapolation, showing a quantity-of-interest validation trade-off. In the canonical Burgers tests, three-tier PI-WCE captures the mean evolution and terminal one-point marginals (without certifying joint laws), while larger full-grid variance errors arise from front-localized modal approximation errors and finite-WCE discrepancies (Section~\ref{sec:error_attr}; multi-axis WCE sweeps appear in Table~\ref{tab:multiaxis_wce}).

\subsubsection{Cubic Phase-Field Dynamics: 1D Stochastic Allen--Cahn}
\label{sec:allencahn}
\begin{figure}[pos=!htbp]
    \centering
    \includegraphics[width=0.88\textwidth]{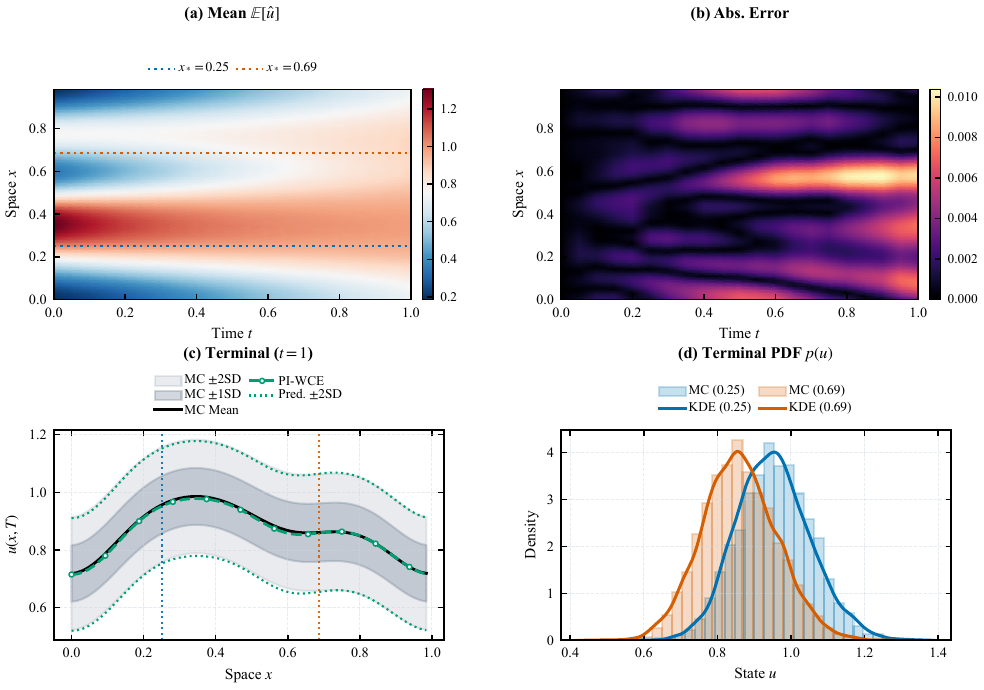}
    \caption{Spatiotemporal dynamics on 1D stochastic Allen--Cahn ($\varepsilon{=}0.08, \sigma{=}0.12$): (a) predicted mean; (b) MC error; (c) terminal SD bands; (d) terminal probe densities.}
    \label{fig:allencahn}
\end{figure}

We then evaluate cubic nonlinearities on the spatially projected ($K_x = 3$) version of the 1D stochastic Allen--Cahn equation with double-well potential $V(u) = \tfrac{1}{4}(u^2 - 1)^2$ ($M = 15, P = 2, J = 136$),
\begin{equation}
    \mathrm{d}u(x, t) = \big(\varepsilon^2 \partial_{xx} u + u - u^3\big)\,\mathrm{d}t + \sigma\,u\,\mathrm{d}W(x, t),
    \label{eq:bench3}
\end{equation}
over $(\varepsilon, \sigma) \in [0.04, 0.12] \times [0.05, 0.20]$. Applying Proposition~\ref{prop:triple} to Eq.~\eqref{eq:bench3} within the closed Galerkin system and splitting $u_{M, P}^{\mathrm{cl}} = u_{\bm{0}}^{\mathrm{cl}} + \tilde{u}_+^{\mathrm{cl}}$ ($\tilde{u}_+^{\mathrm{cl}} = \sum_{|\bm{\alpha}|\ge 1} u_{\bm{\alpha}}^{\mathrm{cl}} H_{\bm{\alpha}}$) gives the closed variance-corrected mean equation
\begin{equation}
\begin{aligned}
    \partial_t u_{\bm{0}}^{\mathrm{cl}}
      &= \varepsilon^2 \partial_{xx} u_{\bm{0}}^{\mathrm{cl}}
       + \Bigl(1 - 3\,\mathrm{Var}\big[u_{M, P}^{\mathrm{cl}}(x, t)\big]\Bigr) u_{\bm{0}}^{\mathrm{cl}} \\
      &\quad - \big(u_{\bm{0}}^{\mathrm{cl}}\big)^3 - \mathbb{E}\big[(\tilde{u}_+^{\mathrm{cl}})^3\big].
\end{aligned}
    \label{eq:ac_mean_renorm}
\end{equation}
The variance-dependent reaction term modifies the effective mean dynamics and can shift the preferred phase values, while the third central moment accounts for asymmetric stochastic fluctuations. Because $q = \Pi_{M, P}u^{K_x}$ shares mean $m$ with $u^{K_x}$ and Proposition~\ref{prop:triple} evaluates $(q^3)_{\bm{0}}$ exactly, the zero-mode closure defect is $\Delta_{\bm{0}}^{\mathrm{cl}} = -3m(\mathrm{Var}[u^{K_x}] - \mathrm{Var}[q]) - (\mu_3(u^{K_x}) - \mu_3(q))$ when finite third central moments $\mu_3$ exist. Three-seed Allen--Cahn accuracy is summarized in Table~\ref{tab:main_results} and visualized in Fig.~\ref{fig:allencahn}, which plots seed-$42$ predictions ($\varepsilon = 0.08$ and $\sigma = 0.12$) against $4{,}000$-path MC and terminal kernel density estimates at $x_* \in \{0.25, 0.69\}$. Across these test regimes, progressive modal separation resolves the mean--variance trade-off: Mean-Pool favors order $0$, single-tier sharpens variance at higher mean error, two-tier improves both, and full three-tier PI-WCE tracks classical WCE closely so its MC discrepancy largely reflects the finite-WCE reference gap.

Auditing the omitted $P < |\bm{\beta}| \le 2P$ cubic contraction defect $\Delta(u^3)_{\bm{\gamma}}$ against exact degree-$4$ Hermite projections on classical WCE (Fig.~\ref{fig:ac_closure}, Appendix~\ref{app:diag_cov}) confirms zero defect in $(u^3)_{\bm{0}}$, terminal relative error $2.98 \times 10^{-4}$ to $1.41 \times 10^{-2}$ over $\sigma \in [0.12, 0.35]$, and log--log slopes $4.85$ (theory $5$) for $p = 1$ and $3.88$ (theory $4$) for $p = 2$. Intermediate enrichment $\mathcal{C}_{2, 3}(u)$ ($680$ order-$3$ modes, Remark~\ref{rem:variational_closure}) removes the order-$1$ defect identically ($0.000$) at $1.66\times$ runtime without increasing $J = 136$, cutting order-$2$ defect by two orders of magnitude at $\sigma = 0.12$ ($5.17 \times 10^{-3} \to 1.62 \times 10^{-5}$). Thus omitted fluctuations enter Allen--Cahn via local reaction terms and Burgers via spatial variance gradients.

\subsection{Independent Generalization, Error Interaction Budget, and Boundaries}
\label{sec:error_attr}
On an independent locked set of $30$ freshly sampled profiles ($2{,}000$-resample bootstrap confidence intervals (CIs), conditional on frozen three-seed models; Table~\ref{tab:locked_reliability}), Burgers incurs $+11.68$ percentage points ($\mathrm{pp}$) higher paired mean variance error $E_V \equiv \mathrm{RelL}_2(\widehat{V}, V_{\mathrm{cl}})$ than Allen--Cahn ($95\%$ CI $[9.55, 13.70]\,\mathrm{pp}$; median $+11.24\,\mathrm{pp}$, CI $[8.85, 14.04]\,\mathrm{pp}$). Empirical reliability $\mathcal{S}(\tau) = (1/30)\sum_{i=1}^{30}\mathbf{1}\{E_V^{(i)} \le \tau\}$ is high on advection--diffusion and Allen--Cahn but drops sharply on Burgers at tight tolerances, while inter-seed modal dispersion stays at most $0.033\%$ ($\le 0.06\%$ canonically). Shell-resolved bias and $20$-IC summaries appear in Table~\ref{tab:shell_bias_reliability} (Appendix~\ref{app:diag_cov}).

\begin{table}[pos=!htbp]
\centering
\caption{\textbf{Independent $30$-IC reliability assessment with bootstrap CIs (seed $20261215$, conditional on frozen three-seed models).}}
\label{tab:locked_reliability}
{\scriptsize\setlength{\tabcolsep}{2.0pt}\setlength{\aboverulesep}{0.35ex}\setlength{\belowrulesep}{0.35ex}\renewcommand{\arraystretch}{0.95}%
\begin{tabular}{lccccc}
\toprule
Benchmark (Locked $30$ ICs) & \makecell{Med $E_V$ ($95\%$ CI)} & \makecell{90th Pct.\ $E_V$ ($95\%$ CI)} & $\mathcal{S}(5 / 10 / 20\%)$ & $\rho(R_{\mathrm{phys}}, E_V)$ & \makecell{Schatten-$1$ / Mass$^\dagger$} \\
\midrule
Adv.--Diff.\ (Test 0) & $0.0059\,[0.0049, 0.0070]$ & $0.0155\,[0.0088, 0.0191]$ & $100\% / 100\% / 100\%$ & --- & --- / $0.011\%$ \\
Allen--Cahn (In-Dist) & $0.0096\,[0.0060, 0.0148]$ & $0.0397\,[0.0218, 0.0681]$ & $90.0\% / 96.7\% / 100\%$ & $0.895$ & $0.0204$ / --- \\
Burgers (In-Dist) & $0.1309\,[0.1051, 0.1547]$ & $0.2480\,[0.1675, 0.2599]$ & $10.0\% / 30.0\% / 83.3\%$ & $0.793$ & $0.1009$ / $0.45\%$ \\
\bottomrule
\end{tabular}%
}
\par\smallskip\noindent\parbox{\textwidth}{\footnotesize $E_V \equiv \mathrm{RelL}_2(\widehat{V}, V_{\mathrm{cl}})$ and $\mathcal{S}(\tau) \equiv (1/30)\sum_{i=1}^{30}\mathbf{1}\{E_V^{(i)} \le \tau\}$. Exact WCE for Adv.--Diff.\ ($M{=}4, P{=}2$); classical WCE otherwise ($M{=}15, P{=}2$); $R_{\mathrm{phys}} \equiv \sqrt{\mathcal{V}_2}$. CIs resample $30$ ICs ($2{,}000$ draws); inter-seed dispersion $\le 0.033\%$. $\mathcal{S}(2\%)$: $96.7\%$ (Adv.--Diff.), $70.0\%$ (Allen--Cahn), $0.0\%$ (Burgers). $^\dagger$Canonical-IC means from Table~\ref{tab:structure_opt_audit_app}.}
\end{table}

To dissect this gap, Table~\ref{tab:error_budget_multi_ic} evaluates $\|\bm{e}_{\mathrm{total}}\|_2^2 = \|\bm{e}_{\mathrm{NN}}\|_2^2 + \|\bm{e}_{\mathrm{WCE}}\|_2^2 + 2\langle \bm{e}_{\mathrm{NN}}, \bm{e}_{\mathrm{WCE}} \rangle$ over $12$ fresh ICs against a shared $2{,}000$-path MC draw (half-split floor $0.030\text{--}0.033$; Fig.~\ref{fig:compression_reliability}(d)), with $\bm{e}_{\mathrm{NN}} = (\widehat{V} - V_{\mathrm{cl}}) / \|V_{\mathrm{MC}}\|_2$ and $\bm{e}_{\mathrm{WCE}} = (V_{\mathrm{cl}} - V_{\mathrm{MC}}) / \|V_{\mathrm{MC}}\|_2$, plus alignment cosine $\chi_V = \langle \bm{e}_{\mathrm{WCE}}, \bm{e}_{\mathrm{NN}} \rangle / (\|\bm{e}_{\mathrm{WCE}}\|_2 \|\bm{e}_{\mathrm{NN}}\|_2)$. Fine-step $10^4$-MC comparisons, MC-normalized neural-to-WCE bounds, terminal order-$2$ variance shares, and per-seed canonical $\chi_V$ values appear in Table~\ref{tab:classical_floor_broad} (Appendix~\ref{app:diag_cov}), alongside covariance Frobenius and structure audits (Tables~\ref{tab:cov_frob} and~\ref{tab:structure_opt_audit_app}).

Table~\ref{tab:error_budget_multi_ic} reveals opposite error regimes. On Allen--Cahn In-Dist, the finite-WCE reference gap dominates neural error, while on Allen--Cahn OOD every profile exhibits negative error alignment ($\chi_V < 0$), pulling total discrepancy near or below $e_{\mathrm{WCE}}$ via partial compensation. On Burgers, neural approximation dominates both regimes and aligns positively with $e_{\mathrm{WCE}}$, amplifying total discrepancy; frozen Burgers models nevertheless preserve mean mass within $0.45\% \pm 0.11\%$ and It\^o energy balance within $0.27\% \pm 0.18\%$, with $10.09\% \pm 0.80\%$ terminal covariance Schatten-$1$ error versus $2.04\% \pm 0.36\%$ on Allen--Cahn.

\begin{table}[pos=!htbp]
\centering
\caption{\textbf{Multi-IC common-denominator variance error budget ($12$ unseen ICs, seed $20261218$, shared $2{,}000$-MC).}}
\label{tab:error_budget_multi_ic}
{\scriptsize\setlength{\tabcolsep}{1.5pt}\setlength{\aboverulesep}{0.35ex}\setlength{\belowrulesep}{0.35ex}\renewcommand{\arraystretch}{0.95}%
\begin{tabular}{lcccccc}
\toprule
Regime ($12$ ICs) & $e_{\mathrm{NN}}$ Med (IQR) & $e_{\mathrm{WCE}}$ Med (IQR) & $e_{\mathrm{tot}}$ Med (IQR) & $\chi_V$ Med (IQR) & $\%(\chi_V < 0)$ & Source \\
\midrule
Burgers In-Dist ($0.04$) & $0.147$ ($0.09$--$0.20$) & $0.097$ ($0.08$--$0.11$) & $0.205$ ($0.16$--$0.27$) & $+0.59$ ($+0.49, +0.69$) & $0.0\%$ & Neural \\
Burgers Low-$\nu$ ($0.02$) & $0.396$ ($0.30$--$0.50$) & $0.093$ ($0.08$--$0.11$) & $0.440$ ($0.36$--$0.55$) & $+0.51$ ($+0.35, +0.57$) & $8.3\%$ & Front NN \\
Allen--Cahn In-Dist ($\sigma{=}0.12$) & $0.007$ ($0.005$--$0.031$) & $0.143$ ($0.13$--$0.16$) & $0.150$ ($0.13$--$0.16$) & $+0.25$ ($+0.08, +0.40$) & $0.0\%$ & WCE gap \\
Allen--Cahn OOD ($\sigma{=}0.28$) & $0.020$ ($0.015$--$0.062$) & $0.138$ ($0.12$--$0.15$) & $0.143$ ($0.12$--$0.15$) & $-0.51$ ($-0.58, -0.19$) & $100.0\%$ & Cancels \\
\bottomrule
\end{tabular}%
}
\par\smallskip\noindent\parbox{\textwidth}{\footnotesize Medians and interquartile ranges (IQR); $2{,}000$-MC half-split floor is $0.030\text{--}0.033$. This diagnostic $12$-IC draw uses seed $20261218$ (distinct in higher harmonics from the $200$-IC draw in Table~\ref{tab:selective_reliability}, which is strictly disjoint from selective dev/calib seeds $54321$ and $20261215$).}
\end{table}

Extended distribution-shift sweeps (Fig.~\ref{fig:broad_gen} and Table~\ref{tab:broad_generalization}, Appendix~\ref{app:diag_cov}) confirm low error on unseen smooth and localized profiles. On eight non-band-limited $C^0$ periodic tent waves (seed $20261225$ with mean aliasing $9.13\times 10^{-4}$ and max $1.72\times 10^{-3}$ on $N_{\mathrm{ref}} = 1{,}024$, relative $0.10\%$, with $N_x = 64$ vs.\ $256$ WCE within $0.02\%$), frozen ensembles reach $1.62\%$ mean and $11.22\%$ variance error on Burgers versus $1.31\%$ and $0.98\%$ on Allen--Cahn. Out-of-band harmonics ($K_{\mathrm{IC}} = 6$) raise mean errors to $17.04\%$ (Burgers) and $15.23\%$ (Allen--Cahn), while $\nu = 0.015$ drives Burgers variance error to $56.64\%$. Auditing Theorem~\ref{thm:small_noise_stability} across tested $\sigma$ ranges and $30$ locked ICs (Table~\ref{tab:thm2_mv_c0_audit}) yields finite stable $M_v$ ($1.306\text{--}2.320$) and strictly positive global floors $c_0$ ($\ge 0.154$ Adv.--Diff., $\ge 0.299$ Burgers, $\ge 0.381$ Allen--Cahn).

%% ============================================================================
\section{Dynamics-Dependent Uncertainty Fidelity}
\label{sec:fidelity_mechanisms}

We investigate how governing dynamics control uncertainty fidelity in four stages. Sections~\ref{sec:controlled_gamma} and~\ref{sec:aposteriori_assessment} test whether deterministic compression and viscosity predict Burgers uncertainty error across profiles and unseen off-grid viscosities, and numerically audit the continuous reference-free bounds of Corollary~\ref{cor:ref_free_burgers}. Modal amplitude damping across compressive fronts and independent fixed-threshold selective prediction on $200$ fresh profiles follow in Sections~\ref{sec:modal_decomp} and~\ref{sec:selective_reliability}.

\subsection{Predicting Uncertainty Errors from Deterministic Compression}
\label{sec:controlled_gamma}
\begin{figure}[pos=!htbp]
    \centering
    \includegraphics[width=0.87\textwidth]{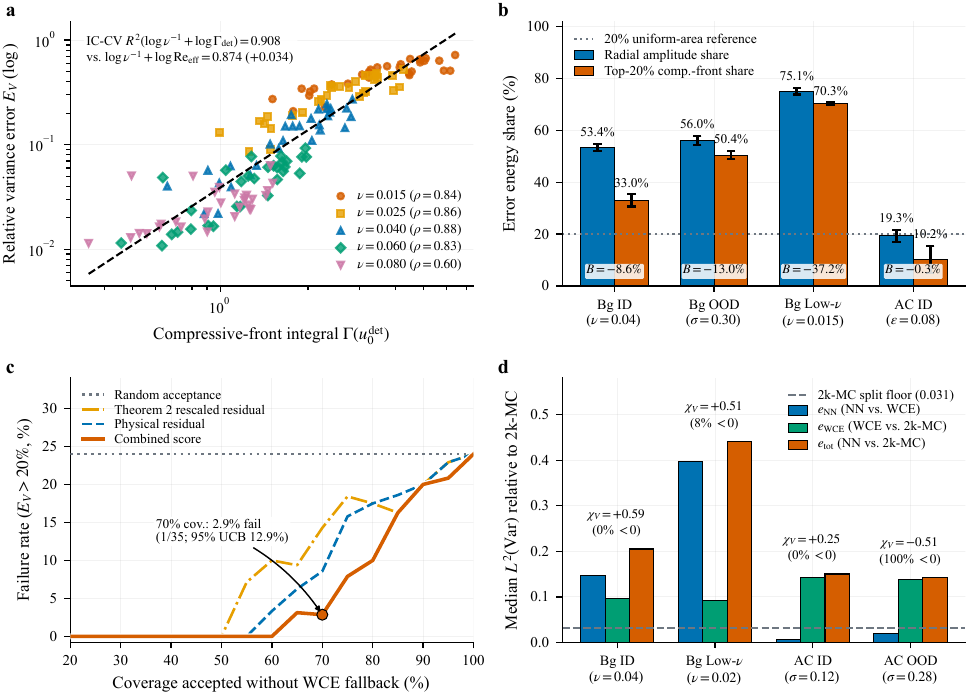}
    \caption{Burgers uncertainty diagnostics: (a) $150$-case compression sweep; (b) radial and front error shares; (c) $50$-IC risk--coverage curves; (d) $12$-IC variance error budget.}
    \label{fig:compression_reliability}
\end{figure}

On an exploratory set of $45$ Burgers instances (Fig.~\ref{fig:burgers_mechanisms}(b) in Appendix~\ref{app:reg_sensitivity}; Table~\ref{tab:alignment_predictors_app} in Appendix~\ref{app:diag_cov}), the dimensionless compressive integral $\Gamma(u_{\mathrm{det}}) = \int_0^T \|(-\partial_x u_{\mathrm{det}}(\cdot, t))_+\|_\infty\,\mathrm{d}t$ showed the highest rank correlation with three-seed variance error ($\rho = 0.950$), ahead of $\mathrm{Re}_{\mathrm{eff}} = \|u_0 - \bar{u}_0\|_\infty L / \nu$ ($\rho = 0.919$), $\nu^{-1}$ ($\rho = 0.883$), and $R_{\mathrm{phys}}$ ($\rho = 0.827$). To test Propositions~\ref{prop:compression_amp}--\ref{prop:nonlinear_compression}, we run a controlled $150$-case factorial sweep crossing $30$ fresh initial conditions (seed $20261216$, disjoint from Table~\ref{tab:locked_reliability}) with five viscosities $\nu \in \{0.015, 0.025, 0.040, 0.060, 0.080\}$ at $\sigma = 0.15$ (Table~\ref{tab:controlled_gamma} and Fig.~\ref{fig:compression_reliability}(a)). All cases use standalone deterministic integration $\Gamma_{\mathrm{det}}$ without stochastic solves, matching the WCE-mean integral $\Gamma$ closely ($r = 0.994$).

Within steepening regimes ($\nu \le 0.06$), $\Gamma_{\mathrm{det}}$ ranks profile difficulty more accurately than $\mathrm{Re}_{\mathrm{eff}}$ without a neural pass (Table~\ref{tab:controlled_gamma}). Under simultaneous double holdout ($25$ blocks predicting $6$ unseen ICs at $1$ unseen $\nu$), combining $\log \nu^{-1} + \log \Gamma_{\mathrm{det}}$ ($M_6$) outperforms both $\mathrm{Re}_{\mathrm{eff}}$ and initial slope $\mathcal{S}_0 \equiv T\|(-\partial_x u_0)_+\|_\infty$, whereas adding $R_{\mathrm{phys}}$ lowers cross-viscosity accuracy.

Fitting $E_V \approx C_{\mathrm{emp}}\,\nu^{-a}\Gamma_{\mathrm{det}}^b$ yields $C_{\mathrm{emp}} = 0.00310$ with $a = 0.875$ and $b = 1.076$; neither pooled ordinary least squares ($F(2, 147) = 1.218$ with $p = 0.299$) nor an IC-cluster bootstrap Wald test ($\chi^2(2) = 3.032$ with $p = 0.220$) rejects $(a, b) = (1, 1)$. Setting $\nu^* \equiv \nu T / L^2$ in the empirical reduced law $E_V \approx C_{\mathrm{red}} \Gamma_{\mathrm{det}} / \nu^*$ ($C_{\mathrm{red}} = 0.00215$) achieves post-selection Double-Holdout $R^2 = 0.9020$ (Fig.~\ref{fig:nonlinear_mechanism_audit}(a)), capturing the monotone trend across $\Gamma_{\mathrm{det}} \in [1.0, 4.5]$ while viscous front width separates $\nu^{-1}$ from compression (partial $\rho(\log\Gamma_{\mathrm{det}}, \log E_V \mid \log\nu^{-1}) = 0.858$ across $225$ combined cases). Tested frozen on $75$ untouched holdout cases ($25$ unseen ICs across $\nu^* \in \{0.020, 0.035, 0.050\}$ at $\sigma = 0.15$), the model $M_{\mathrm{reduced}}$ yields $R^2 = 0.8145$ (unrestricted $M_6$ reaches $0.8181$), log root-mean-square error (RMSE) $= 0.3650$, Spearman $\rho = 0.956$, and empirical $90\%$ and $95\%$ prediction-interval coverages of $69/75$ ($92.0\%$, exact $95\%$ CI $[83.4\%, 97.0\%]$) and $75/75$ ($100.0\%$, CI $[95.2\%, 100.0\%]$). Here $C_{\mathrm{red}}$ is an empirical regime prefactor depending on architecture, budget, $\sigma$, and input distribution.

\begin{table}[pos=!htbp]
\centering
\caption{\textbf{Controlled $150$-case Burgers validation of standalone $\Gamma_{\mathrm{det}}$, regression models, and reduced scaling ($30$ ICs, seed $20261216$).}}
\label{tab:controlled_gamma}
{\footnotesize\setlength{\tabcolsep}{1.8pt}\setlength{\aboverulesep}{0.35ex}\setlength{\belowrulesep}{0.35ex}\renewcommand{\arraystretch}{1.08}%
\resizebox{\textwidth}{!}{%
\begin{tabular}{lccccc}
\toprule
Within-$\nu$ Stratum ($N_{\mathrm{IC}}=30$) & Mean $E_V$ & Mean $\Gamma_{\mathrm{det}}$ & $\rho(\Gamma_{\mathrm{det}}, E_V)$ & $\rho(\mathrm{Re}_{\mathrm{eff}}, E_V)$ & $\rho(R_{\mathrm{phys}}, E_V)$ \\
\midrule
$\nu = 0.015$ & $0.4881$ & $4.525$ & $\mathbf{0.831}$ & $0.602$ & $0.733$ \\
$\nu = 0.025$ & $0.3109$ & $2.874$ & $\mathbf{0.862}$ & $0.611$ & $0.820$ \\
$\nu = 0.040$ & $0.1349$ & $1.896$ & $\mathbf{0.887}$ & $0.640$ & $0.869$ \\
$\nu = 0.060$ & $0.0465$ & $1.310$ & $0.832$ & $0.641$ & $\mathbf{0.842}$ \\
$\nu = 0.080$ & $0.0279$ & $0.999$ & $0.599$ & $0.628$ & $\mathbf{0.761}$ \\
\midrule
Out-of-Sample $\log E_V$ Model & \makecell{IC-CV $R^2$ \\ (RMSE)} & \makecell{LOVO $R^2$ \\ (RMSE)} & \makecell{Double $R^2$ \\ (RMSE)} & \multicolumn{2}{c}{\makecell{Paired IC-Bootstrap Check \\ ($95\%$ CI on $\Delta R^2$)}} \\
\midrule
$M_1$: $\log \nu^{-1}$ ($1$ pred.) & $0.7701\,(0.5932)$ & $0.7382\,(0.6329)$ & $0.7160\,(0.6592)$ & \multicolumn{2}{c}{$\rho(\log\Gamma_{\mathrm{det}}, \log E_V \mid \log\nu^{-1}) = 0.858$} \\
$M_2$: $\log \mathrm{Re}_{\mathrm{eff}}$ ($1$ pred.) & $0.8730\,(0.4408)$ & $0.8341\,(0.5038)$ & $0.8338\,(0.5043)$ & \multicolumn{2}{c}{$\Delta R^2(M_6, M_2)$ IC-CV: $+0.0352\,[+0.006, +0.062]$} \\
$M_{3b}$: $\log\Gamma_{\mathrm{det}}$ ($M_3$ lin.: $0.685$) & $0.8238\,(0.5193)$ & $0.8179\,(0.5279)$ & $0.7986\,(0.5552)$ & \multicolumn{2}{c}{$\rho(\log\Gamma_{\mathrm{det}} \mid \log\nu^{-1}, \log\mathrm{Re}_{\mathrm{eff}}) = 0.661$ ($r = 0.549$)} \\
$M_7$: $\log\nu^{-1} + \log\mathrm{Re}_{\mathrm{eff}}$ ($2$ pred.) & $0.8738\,(0.4394)$ & $0.8222\,(0.5216)$ & $0.8180\,(0.5278)$ & \multicolumn{2}{c}{$\Delta R^2(M_6, M_7)$ Double: $+0.0365\,[+0.008, +0.063]$} \\
$M_8$: $\log\nu^{-1} + \log \mathcal{S}_0$ ($2$ pred.) & $0.7728\,(0.5896)$ & $0.7487\,(0.6202)$ & $0.7177\,(0.6572)$ & \multicolumn{2}{c}{$\Delta R^2(M_6, M_8)$ Double: $+0.1367\,[+0.063, +0.218]$} \\
$M_6$: $\log \nu^{-1} + \log\Gamma_{\mathrm{det}}$ ($2$ pred.) & $0.9082\,(0.3749)$ & $0.8575\,(0.4670)$ & $0.8545\,(0.4719)$ & \multicolumn{2}{c}{Scaling: $C_{\mathrm{emp}}{=}0.0031, a{=}0.875, b{=}1.076$} \\
$M_9$: $\log\nu^{-1}{+}\log\Gamma_{\mathrm{det}}{+}\log R_{\mathrm{phys}}$ & $\mathbf{0.9127}\,(0.3656)$ & $0.8329\,(0.5057)$ & $0.8241\,(0.5189)$ & \multicolumn{2}{c}{$\Delta R^2(M_9, M_6)$ Double: $-0.0304\,[-0.051, -0.009]$} \\
$M_{10}$: $\log\nu^{-1}{+}\log\mathrm{Re}_{\mathrm{eff}}{+}\log\Gamma_{\mathrm{det}}$ & $0.9071\,(0.3771)$ & $0.8567\,(0.4683)$ & $0.8532\,(0.4739)$ & \multicolumn{2}{c}{$\Delta R^2(M_{10}, M_7)$ Double: $+0.0353\,[+0.005, +0.062]$} \\
$M_{\mathrm{reduced}}$: $c + \log(\Gamma_{\mathrm{det}}/\nu^*)$ ($1$ int.) & $0.9114\,(0.3682)$ & $\mathbf{0.9033}\,(0.3847)$ & $\mathbf{0.9020}\,(0.3873)$ & \multicolumn{2}{c}{$\Delta R^2(M_{\mathrm{red}}, M_6)$ Double: $+0.0475\,[+0.037, +0.061]$} \\
\bottomrule
\end{tabular}%
}%
}
\par\smallskip\noindent\parbox{\textwidth}{\footnotesize Double Holdout uses $25$ blocks of $6$ unseen ICs $\times 1$ unseen $\nu$. IC-CV: IC cross-validation; LOVO: leave-one-viscosity-out. Regression labels $M_1$--$M_{10}$ (omitting exploratory intermediate models $M_4, M_5$ while preserving identifiers plotted in Fig.~\ref{fig:nonlinear_mechanism_audit}(a)) are distinct from validation criteria $\mathcal{V}_0$--$\mathcal{V}_2$ in Section~\ref{sec:exp_setup}.}
\end{table}

\subsection{Numerical Assessment of Reference-Free Stability Bounds}
\label{sec:aposteriori_assessment}
\begin{figure}[pos=!htbp]
    \centering
    \includegraphics[width=0.90\textwidth]{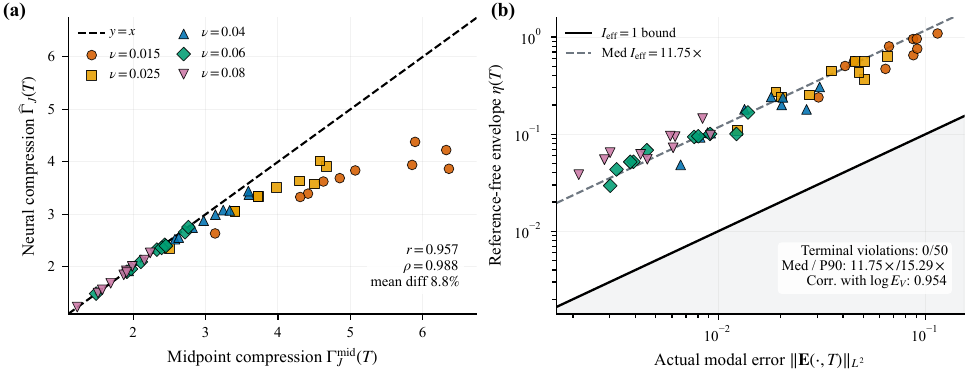}
    \caption{Reference-free Burgers diagnostics across $50$ cases: (a) neural compression $\widehat{\Gamma}_J(T)$ versus midpoint $\Gamma_J^{\mathrm{mid}}(T)$; (b) $\hat{\beta}$-envelope $\eta(T)$ versus terminal modal error.}
    \label{fig:aposteriori_effectivity}
\end{figure}

We evaluate Proposition~\ref{prop:nonlinear_compression} and Corollary~\ref{cor:ref_free_burgers} on frozen Burgers checkpoints across $50$ cases ($10$ unseen ICs $\times$ five viscosities at $\sigma = 0.15$; Figs.~\ref{fig:nonlinear_mechanism_audit}(d) and~\ref{fig:aposteriori_effectivity}). Midpoint $\bm{A}(\bm{Z})$ shows zero asymmetry, matches $\bm{F}(\bm{U}) - \bm{F}(\widehat{\bm{U}}) = \bm{A}(\bm{Z})\bm{E}$ to $2.49 \times 10^{-14}$, and keeps the cyclic cancellation defect $\le 7.06 \times 10^{-11}$ across all $50$ cases. Whereas the generic exponent $\tfrac{1}{2}\Lambda_{\mathrm{stab}} T$ of Proposition~\ref{prop:stability} reaches $865.0\text{--}2{,}304.0$, the rate integral $\int_0^T \hat{\beta}\,\mathrm{d}t$ of Corollary~\ref{cor:ref_free_burgers} lowers it to $1.495$ (In-Dist), $2.416$ (OOD), and $1.909$ ($\nu = 0.015$, while $\hat{b}$ yields $1.747\text{--}2.977$). Across $\sigma \in [0.02, 0.30]$, the gap $|\Gamma_J^{\mathrm{cl}}(T) - \Gamma_{\mathrm{det}}(T)|$ scales with slope $1.050$ (modal gradient slopes $0.981$ at $p=1$ and $1.977$ at $p=2$; closed mean-shift slope $1.939$, supporting $\mathcal{O}(\sigma^2)$ Sobolev scaling, while neural midpoint slope $0.472$ reflects the mean floor). Over the $50$-case sweep, $\Gamma_J^{\mathrm{mid}}$ tracks $\Gamma_{\mathrm{det}}$ ($r = 0.969, \rho = 0.956$) and reference-free $\widehat{\Gamma}_J$ tracks $\Gamma_J^{\mathrm{mid}}$ ($r = 0.957, \rho = 0.988$, with an $8.8\%$ mean gap).

All $50$ terminal evaluations satisfy the modal bound (median effectivity $12.08\times$ single-seed and $11.75\times$ ensemble; $r(\log\eta, \log E_V) = 0.954$; Fig.~\ref{fig:aposteriori_effectivity}(b)). No single-seed case violates any positive time ($R_{\max} \le 0.854$), while one ensemble case at $\nu = 0.015$ dips to $R_{\max} = 1.011$ at $t = 0.05$ before recovering a $1.45\times$ margin at $t = 0.10$. The integrated-$Q$ bound~\eqref{eq:var_interval_l1} is finite in $27/50$ cases ($54\%$; median effectivity $56.15\times$ S42, $51.76\times$ Ens3), the absolute $L^2$ bound~\eqref{eq:var_l2_spacetime} holds in $50/50$ cases ($85.50\times$ / $77.46\times$), and the relative $L^2$ bound~\eqref{eq:var_l2_rel_spacetime} is finite in $15/50$ ($30\%$ S42) and $17/50$ ($34\%$ Ens3) cases, rising steeply with $\nu$ (Table~\ref{tab:cor3_by_nu_app}, Appendix~\ref{app:reg_sensitivity}). Grid refinement keeps $\int_0^T \hat{\beta}\,\mathrm{d}t$ and $\eta(T)$ stable within $<1.6\%$; at $9.34\,\mathrm{s}$ per CPU query for $136\times 136$ eigensolves, this estimator serves offline auditing, whereas fast screening ($0.43\text{--}0.99\,\mathrm{s}$) supports online reliability.

\subsection{Modal Amplitude Damping and Front Localization}
\label{sec:modal_decomp}
To separate amplitude damping from directional modal misalignment, write $\bm{e}(x, t) = \hat{\bm{u}}_+(x, t) - \bm{u}_+^{\mathrm{cl}}(x, t) = \bm{e}_\parallel + \bm{e}_\perp$ for the $J - 1$ non-zero chaos coefficients ($|\bm{\alpha}| \ge 1$), decomposing the error into components parallel and orthogonal to $\bm{u}_+^{\mathrm{cl}}$ wherever $\|\bm{u}_+^{\mathrm{cl}}\|_2 > 0$ (with sign opposite to $\bm{E} = \bm{U} - \widehat{\bm{U}}$ in Proposition~\ref{prop:nonlinear_compression} so $B_{\mathrm{tot}} < 0$ directly reflects underestimation). Because $\|\bm{e}\|_2^2 = \|\bm{e}_\parallel\|_2^2 + \|\bm{e}_\perp\|_2^2$ and $\langle \bm{u}_+^{\mathrm{cl}}, \bm{e} \rangle$ acts purely radially, integrated variance bias splits algebraically as $B_{\mathrm{tot}} = B_{\mathrm{linear}} + B_{\mathrm{quadratic}}$ (where $B_{\mathrm{linear}} = 2\int\langle\bm{u}_+^{\mathrm{cl}}, \bm{e}\rangle\,\mathrm{d}x\,\mathrm{d}t / \int V_{\mathrm{cl}}\,\mathrm{d}x\,\mathrm{d}t$ and $B_{\mathrm{quadratic}} = \int\|\bm{e}\|_2^2\,\mathrm{d}x\,\mathrm{d}t / \int V_{\mathrm{cl}}\,\mathrm{d}x\,\mathrm{d}t$, verified to $< 10^{-15}$), while radial error energy share equals $\|\bm{e}_\parallel\|_{L^2(\Omega\times[0, T])}^2 / \|\bm{e}\|_{L^2(\Omega\times[0, T])}^2$.

Figure~\ref{fig:compression_reliability}(b) summarizes the frozen three-tier ensembles, reporting radial error share out of squared modal error and top-$20\%$ front share out of squared variance error. On Burgers, negative variance bias grows in magnitude from $8.59\%$ at $\nu = 0.04$ ($B_{\mathrm{tot}} = -8.59\% \approx -9.57\% + 0.98\%$) to $37.17\%$ at $\nu = 0.015$ ($B_{\mathrm{tot}} = -37.17\% \approx -49.85\% + 12.69\%$), while radial error share rises from $53.4\%$ to $75.1\%$. By contrast, Allen--Cahn in-distribution shows negligible bias ($B_{\mathrm{tot}} = -0.26\% \approx -0.31\% + 0.05\%$ with $19.3\%$ radial share), and out-of-distribution noise yields $B_{\mathrm{tot}} = +2.51\% \approx +2.39\% + 0.12\%$. Additional shell-resolved bias terms appear in Table~\ref{tab:shell_bias_reliability} (Appendix~\ref{app:diag_cov}).

\begin{figure}[pos=!htbp]
    \centering
    \includegraphics[width=0.86\textwidth]{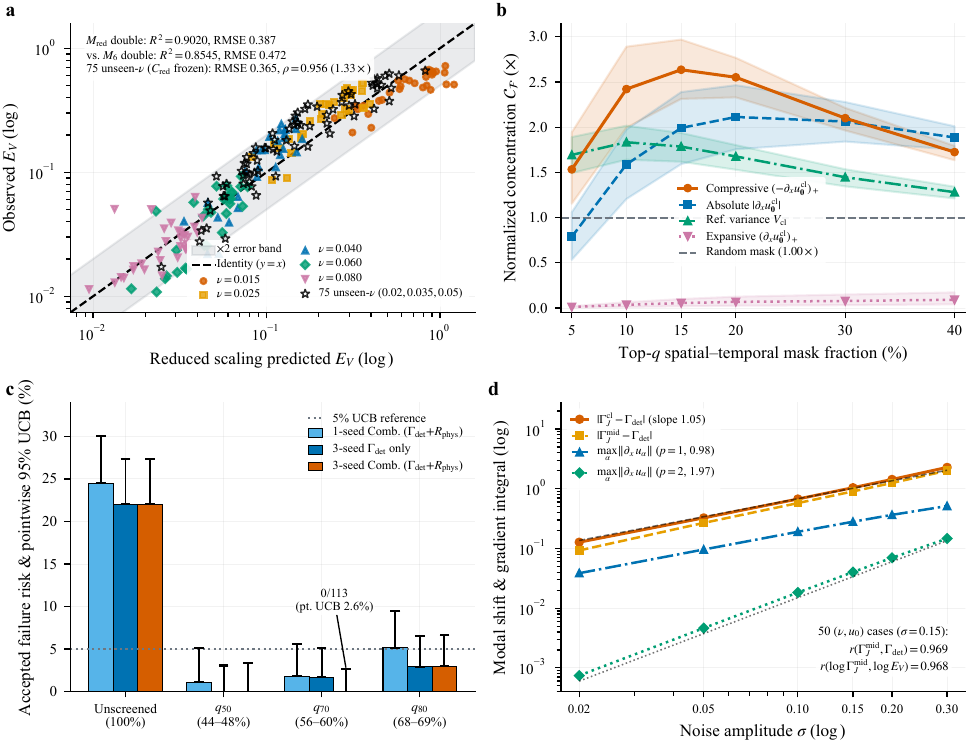}
    \caption{Nonlinear mechanism validation: (a) double-holdout and $75$-case reduced scaling; (b) $30$-IC front error concentration; (c) $200$-IC selective risks; (d) modal compression noise scaling.}
    \label{fig:nonlinear_mechanism_audit}
\end{figure}

To distinguish disproportionate error concentration near fronts from regions of high variance, define normalized error concentration over $\mathcal{F} \subset \mathcal{D} = \Omega \times [0, T]$ by
\begin{equation*}
    \mathcal{C}_{\mathcal{F}} \equiv \frac{\int_{\mathcal{F}} |\widehat{V} - V_{\mathrm{cl}}|^2\,\mathrm{d}x\,\mathrm{d}t \,/\, \int_{\mathcal{D}} |\widehat{V} - V_{\mathrm{cl}}|^2\,\mathrm{d}x\,\mathrm{d}t}{\int_{\mathcal{F}} V_{\mathrm{cl}}\,\mathrm{d}x\,\mathrm{d}t \,/\, \int_{\mathcal{D}} V_{\mathrm{cl}}\,\mathrm{d}x\,\mathrm{d}t}.
\end{equation*}
Partitioning $\mathcal{D}$ into the top-$20\%$ compressive-front quantile $(-\partial_x u_{\bm{0}}^{\mathrm{cl}})_+ \ge q_{0.80}$ and its complement verifies $B_{\mathrm{tot}} = w_{\mathcal{F}} B_{\mathcal{F}} + (1 - w_{\mathcal{F}}) B_{\mathcal{S}}$ to $< 10^{-16}$. On canonical Burgers In-Dist, this compressive zone holds $33.0\%$ of squared variance error against variance share $w_{\mathcal{F}} = 18.9\%$, which gives $\mathcal{C}_{\mathcal{F}} = 1.74\times$ and local bias $B_{\mathcal{F}} = -16.94\%$ (versus $-6.64\%$ outside). At $\nu = 0.015$, it absorbs $70.3\%$ of squared error against $w_{\mathcal{F}} = 36.8\%$, lifting concentration to $\mathcal{C}_{\mathcal{F}} = 1.91\times$ with bias $B_{\mathcal{F}} = -62.94\%$ versus $-22.15\%$ elsewhere. By comparison, Allen--Cahn In-Dist concentrates only $10.2\%$ in the same zone ($\mathcal{C}_{\mathcal{F}} = 0.80\times$). Across the $30$ locked ICs (Fig.~\ref{fig:nonlinear_mechanism_audit}(b)), in-distribution Burgers has a mean radial error share of $51.2\%$ ($95\%$ CI $[45.8\%, 56.4\%]$) and a normalized front concentration of $2.55\times$ ($95\%$ CI $[2.33, 2.77]$). At $\nu = 0.015$, the radial share increases to $70.7\%$, while normalized concentration decreases to $2.04\times$. The corresponding Allen--Cahn values are $25.5\%$ and $1.12\times$.

Sweeping quantile fraction $q \in \{5\%, 10\%, 15\%, 20\%, 30\%, 40\%\}$ shows that compressive gradients $(-\partial_x u_{\bm{0}}^{\mathrm{cl}})_+$ yield the highest normalized error concentration over intermediate mask fractions $q = 10\%\text{--}30\%$ ($2.42\times$ to $2.64\times$ for $q \in [10\%, 20\%]$, capturing $88.8\%$ of Burgers In-Dist variance error by $q = 40\%$). This concentration exceeds unsigned $|\partial_x u_{\bm{0}}^{\mathrm{cl}}|$ ($1.59\times$ to $2.11\times$) and variance magnitude $V_{\mathrm{cl}}$ ($1.83\times$ down to $1.68\times$), as well as uniform area ($1.00\times$). Rarefaction zones carry at most $2.65\%$ of variance error, with $\mathcal{C}_{\mathcal{F}}$ between $0.01\times$ and $0.09\times$. Across the tested Burgers regimes, variance errors are strongly associated with radial amplitude underestimation near compressive fronts. The limited improvement obtained through periodic alignment in the steep-front cases further supports this interpretation (Table~\ref{tab:alignment_predictors_app}, Appendix~\ref{app:diag_cov}; spatial--temporal convergence checks appear in Table~\ref{tab:ref_convergence_app}, Appendix~\ref{app:wce_scaling}).

\subsection{Selective Uncertainty Prediction}
\label{sec:selective_reliability}
We evaluate selective prediction on Burgers at $\nu = 0.04$ and $\sigma = 0.15$, using matched classical WCE ($M = 15, P = 2$) as the reference. The combined score
\begin{equation}
    S_{\mathrm{comb}}(u_0, \hat{u}) \equiv \beta_0 + \beta_1\,\Gamma_{\mathrm{det}}(u_0) + \beta_2\,\log R_{\mathrm{phys}}(u_0, \hat{u})
    \label{eq:s_comb_def}
\end{equation}
is fitted onto $\log E_V$ via least squares on $20$ development profiles (seed $54321$). Calibration thresholds are frozen on the $30$ locked profiles reported in Table~\ref{tab:locked_reliability} (seed $20261215$). Independent sets of $50$ profiles (seed $20261217$) and $200$ profiles (seed $20261218$) then evaluate ranking and fixed-threshold reliability under conditional risk $R(c) = \mathbb{P}(E_V > \tau \mid S \le q)$, coverage $c(q) = \mathbb{P}(S \le q)$, and tie-averaged partial area under the risk--coverage curve $\mathrm{AURC}_{0.2} \equiv (1/0.8)\int_{0.2}^{1.0} R(c)\,\mathrm{d}c$ (Figs.~\ref{fig:compression_reliability}(c) and~\ref{fig:nonlinear_mechanism_audit}(c); ranking table in Table~\ref{tab:selective_ranking}, Appendix~\ref{app:reg_sensitivity}). On the $50$-IC sets, $\mathrm{AURC}_{0.2}$ drops from $0.2400$ (random) to $0.0605$ for Combined on Burgers ($\tau = 20\%$), while the rescaled residual $\mathcal{E}_{\mathrm{res}}$ of Theorem~\ref{thm:small_noise_stability} leads on Allen--Cahn ($\rho = 0.966, \mathrm{AURC}_{0.2} = 0.0343$).

Across the independent $200$-profile test set, $\Gamma_{\mathrm{det}}$ attains the lowest ensemble $\mathrm{AURC}_{0.2}$ ($0.0442$), followed by Combined ($0.0467$) and $R_{\mathrm{phys}}$ ($0.0688$) versus $0.2200$ random (Table~\ref{tab:selective_ranking}). At frozen $n_{\mathrm{cal}} = 30$ threshold $q_{70}$, Ens3 Combined accepts $113/200$ profiles with zero observed failures (Table~\ref{tab:selective_reliability}; Fig.~\ref{fig:nonlinear_mechanism_audit}(c)), while simultaneous Bonferroni-$12$ Clopper--Pearson $95\%$ upper confidence bounds (UCBs) across the two $12$-rule groups ($\alpha_{\mathrm{Bonf}} = 0.05/12$, joint family-wise error rate (FWER) $\le 0.10$) hold conditional risk to $4.73\%$ and end-to-end risk to $2.70\%$ (vs.\ $2.62\%$ pointwise). Removing post-selection via pre-registered Ens3 Combined calibrated on an independent $n_{\mathrm{cal}} = 100$ set (seed $20261222$, unscreened $9/100$) preserves $0/113$ failures at $q_{70}$ with valid pointwise $95\%$ UCBs of $2.62\%$ conditional and $1.49\%$ end-to-end ($1.42\times$ hybrid speedup, $N_{\mathrm{hyb}}^* = 7{,}660$); pre-registered Ens3 $\Gamma_{\mathrm{det}}$ yields $0/115$ failures (pointwise UCB $2.57\%$ at $2.06\times$ speedup and $N_{\mathrm{hyb}}^* = 4{,}388$). Under Learn-then-Test Bonferroni-$10$ FWER control ($\delta = 0.05$ across $q_{40}\text{--}q_{85}$ with $n_{\mathrm{cal}} = 100$), $0/100$ calibration failures yield end-to-end UCB $5.16\% > 5.0\%$ (passing strictly for end-to-end risk at $\alpha = 0.06$ at $q_{65}$ with $0/100$ failures and UCB $4.99\% < 5.0\%$, whereas conditional risk on $0/65$ accepted profiles is $7.57\%$). Applied frozen to failure-regime stress tests, Ens3 Combined $q_{70}$ flags $18/20$ steep profiles at $\nu = 0.015$ ($20/20$ true failures, median $E_V = 0.507$) and $16/20$ high-noise profiles at $\nu = 0.030$ and $\sigma = 0.35$ ($6/20$ true failures, $0/6$ false accepts, median $E_V = 0.182$).

\begin{table}[pos=!htbp]
\centering
\caption{\textbf{Disjoint $200$-IC fixed-threshold reliability on Burgers ($\nu{=}0.04, \sigma{=}0.15, \tau{=}20\%$).}}
\label{tab:selective_reliability}
{\footnotesize\setlength{\tabcolsep}{1.8pt}\setlength{\aboverulesep}{0.35ex}\setlength{\belowrulesep}{0.35ex}\renewcommand{\arraystretch}{0.95}%
\begin{tabular}{llccccc}
\toprule
Protocol / Rule & $q_c$ (Cut) & Cov.\ ($n$) & $k$ & Risk (Pt.\ UCB) & Bonf.\ UCB & E2E Fail \\
\midrule
Ens3, Unscreened & $q_{100}$ (---) & $100.0\%$ ($200$) & $44$ & $22.00\%$ ($27.37\%$) & --- & $22.00\%$ \\
\midrule
Ens3, Combined & $q_{50}$ ($-2.1681$) & $44.0\%$ ($88$) & $0$ & $0.00\%$ ($3.35\%$) & $6.04\%$ & $0.00\%$ \\
Ens3, Combined & $q_{70}$ ($-2.0032$) & $56.5\%$ ($113$) & $0$ & $\mathbf{0.00\%}$ ($2.62\%$) & $\mathbf{4.73\%}$ & $0.00\%$ \\
Ens3, Combined & $q_{80}$ ($-1.7992$) & $67.5\%$ ($135$) & $4$ & $2.96\%$ ($6.65\%$) & $9.21\%$ & $2.00\%$ \\
\midrule
Ens3, $\Gamma_{\mathrm{det}}$ & $q_{50}$ ($1.8911$) & $48.0\%$ ($96$) & $0$ & $0.00\%$ ($3.07\%$) & $5.55\%$ & $0.00\%$ \\
Ens3, $\Gamma_{\mathrm{det}}$ & $q_{70}$ ($2.0932$) & $60.0\%$ ($120$) & $2$ & $1.67\%$ ($5.15\%$) & $7.67\%$ & $1.00\%$ \\
Ens3, $\Gamma_{\mathrm{det}}$ & $q_{80}$ ($2.3012$) & $68.5\%$ ($137$) & $4$ & $2.92\%$ ($6.56\%$) & $9.08\%$ & $2.00\%$ \\
\midrule
S42, Unscreened & $q_{100}$ (---) & $100.0\%$ ($200$) & $49$ & $24.50\%$ ($30.02\%$) & --- & $24.50\%$ \\
\midrule
S42, Combined & $q_{50}$ ($-2.1427$) & $45.0\%$ ($90$) & $1$ & $1.11\%$ ($5.16\%$) & $8.18\%$ & $0.50\%$ \\
S42, Combined & $q_{70}$ ($-1.9957$) & $55.5\%$ ($111$) & $2$ & $1.80\%$ ($5.56\%$) & $8.27\%$ & $1.00\%$ \\
S42, Combined & $q_{80}$ ($-1.7756$) & $68.0\%$ ($136$) & $7$ & $5.15\%$ ($9.45\%$) & $12.33\%$ & $3.50\%$ \\
\midrule
S42, $\Gamma_{\mathrm{det}}$ & $q_{50}$ ($1.8911$) & $48.0\%$ ($96$) & $2$ & $2.08\%$ ($6.41\%$) & $9.52\%$ & $1.00\%$ \\
S42, $\Gamma_{\mathrm{det}}$ & $q_{70}$ ($2.0932$) & $60.0\%$ ($120$) & $4$ & $3.33\%$ ($7.47\%$) & $10.32\%$ & $2.00\%$ \\
S42, $\Gamma_{\mathrm{det}}$ & $q_{80}$ ($2.3012$) & $68.5\%$ ($137$) & $6$ & $4.38\%$ ($8.46\%$) & $11.22\%$ & $3.00\%$ \\
\midrule
\multicolumn{7}{l}{\textbf{Pre-registered single-rule validation ($n_{\mathrm{cal}}=100$, seed $20261222$; coverage $95\%$ CI in note)}} \\
Ens3, Comb.\ ($n_{\mathrm{cal}}{=}100$) & $q_{50}$ ($-2.3045$) & $37.5\%$ ($75$) & $0$ & $0.00\%$ ($3.92\%$) & --- & $0.00\%$ \\
Ens3, Comb.\ ($n_{\mathrm{cal}}{=}100$) & $q_{70}$ ($-2.0046$) & $56.5\%$ ($113$) & $0$ & $\mathbf{0.00\%}$ ($\mathbf{2.62\%}$) & --- & $0.00\%$ \\
Ens3, Comb.\ ($n_{\mathrm{cal}}{=}100$) & $q_{80}$ ($-1.8418$) & $65.5\%$ ($131$) & $4$ & $3.05\%$ ($6.85\%$) & --- & $2.00\%$ \\
Ens3, $\Gamma_{\mathrm{det}}$ ($n_{\mathrm{cal}}{=}100$) & $q_{70}$ ($2.0630$) & $57.5\%$ ($115$) & $0$ & $\mathbf{0.00\%}$ ($\mathbf{2.57\%}$) & --- & $0.00\%$ \\
\bottomrule
\end{tabular}%
}
\par\smallskip\noindent\parbox{\textwidth}{\footnotesize Upper: $n_{\mathrm{cal}}{=}30$ frozen cutoffs with pointwise and Bonferroni-$12$ $95\%$ Clopper--Pearson UCBs ($0/200$ E2E: $1.49\%$ pt., $2.70\%$ Bonf.). Bottom: pre-registered $n_{\mathrm{cal}}{=}100$ cutoffs (valid pt.\ UCBs; cov.\ CIs: $q_{50}$ $[30.8, 44.6]\%$, $q_{70}$ $[49.3, 63.5]\%$, $q_{80}$ $[58.5, 72.1]\%$, $\Gamma_{\mathrm{det}}$ $q_{70}$ $[50.3, 64.5]\%$). \textbf{Bold} marks the highest-coverage zero-failure configurations.}
\end{table}
\FloatBarrier

%% ============================================================================
\section{Computational Efficiency, Amortization, and Applicability}
\label{sec:scaling_baselines}

Having established accuracy and selective reliability on one-dimensional benchmarks, we now evaluate differentiation scaling and reliability-conditioned amortization (Section~\ref{sec:ad_amortization}), synthesize component ablations, extended baselines, and stochastic resolution interactions (Section~\ref{sec:ablations}), test two-dimensional spatial extensions (Section~\ref{sec:2d_extension}), and delineate applicability boundaries (Section~\ref{sec:discussion}).

\subsection{Differentiation Scaling and Reliability-Conditioned Amortization}
\label{sec:ad_amortization}
\begin{figure}[pos=!htbp]
    \centering
    \includegraphics[width=0.90\textwidth]{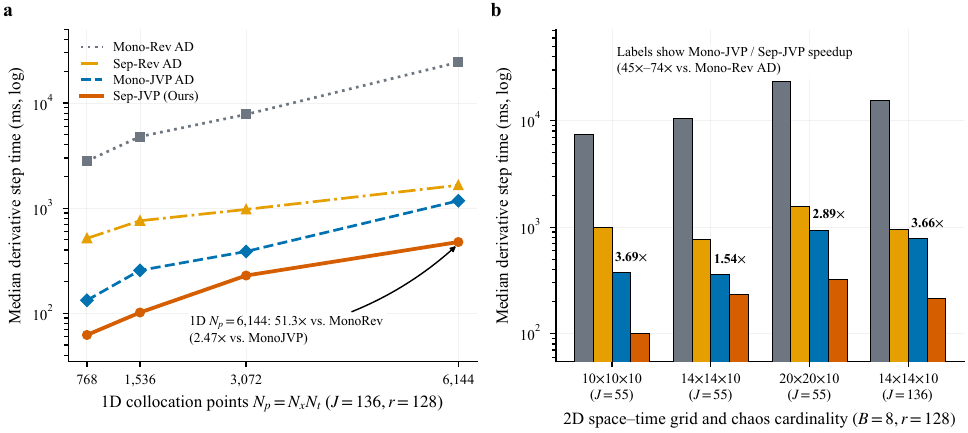}
    \caption{Matched $2{\times}2$ factorial differentiation scaling across 1D and 2D grids showing median CPU latency ($B{=}8, r{=}128$) on matched derivative fields.}
    \label{fig:ad_crossover}
\end{figure}

Consistent with Proposition~\ref{prop:complexity}, separable forward-mode JVP accelerates steady-state Tesla T4 GPU steps ($J = 136$) by $14.4\times$ with $19.7\times$ lower peak memory ($488.3 \to 33.8\,\mathrm{ms}$ and $3{,}233 \to 164\,\mathrm{MB}$; Table~\ref{tab:scaling}, Fig.~\ref{fig:scaling}), reaches $29.8\times$ steady-state CPU speedup at $J = 560$ ($P = 3, r = 560$, Benchmark~1; Table~\ref{tab:steady_ad_app}), and achieves $34.0\text{--}51.3\times$ (1D) and up to $72.7\times$ (2D) CPU speedups over matched reverse-mode AD (Fig.~\ref{fig:ad_crossover}, Table~\ref{tab:ad_microbench_app}).

Cross-hardware (GPU-train / CPU-deploy) break-even $T_{\mathrm{train}} + N T_{\mathrm{infer}} < N T_{\mathrm{ref}}$ excludes offline selection and calibration (Table~\ref{tab:amortization_tol}, Fig.~\ref{fig:pareto_reliability}, Appendix~\ref{app:scaling_cost}). Single-seed Allen--Cahn breaks even at $436$ queries ($1{,}302$ three-seed) with $90\%$ reliability at $\tau = 5\%$. On Burgers ($\tau = 20\%$), Table~\ref{tab:hybrid_amortization} maps the risk--speedup frontier via $T_{\mathrm{check}} = T_{\mathrm{det}} + T_{\mathrm{res}} + T_{\mathrm{score}}$: unscreened S42 delivers $210.9\times$ speedup ($N_{\mathrm{hyb}}^* = 751$) at $24.50\%$ risk, S42 Pre-$\Gamma$ ($q_{80}$) runs at $2.70\times$ ($N_{\mathrm{hyb}}^* = 1{,}188$) and $4.38\%$ risk, and Ens3 Combined ($q_{70}$) achieves $0/113$ failures (Bonferroni-$12$ UCB $4.73\%$) at $1.42\times$ speedup ($N_{\mathrm{hyb}}^* = 7{,}660$).

\begin{table}[pos=!htbp]
\centering
\caption{\textbf{Cross-hardware hybrid break-even on $200$ fresh Burgers queries ($\nu{=}0.04, \sigma{=}0.15, \tau{=}20\%$).}}
\label{tab:hybrid_amortization}
{\footnotesize\setlength{\tabcolsep}{1.8pt}\setlength{\aboverulesep}{0.35ex}\setlength{\belowrulesep}{0.35ex}\renewcommand{\arraystretch}{0.95}%
\begin{tabular}{llccccc}
\toprule
Rule ($T_{\mathrm{tr}}\,\mathrm{s},\, T_{\mathrm{inf}}\,\mathrm{ms},\, T_{\mathrm{chk}}\,\mathrm{ms}$) & Target ($c_{\mathrm{real}}$) & Cond.\ Risk & E2E Fail & $T_{\mathrm{hyb}}$ (s) & Speedup & $N_{\mathrm{hyb}}^*$ \\
\midrule
S42 Unscr.\ ($2{,}906.3,\, 18.4,\, 0$) & $q_{100}$ ($100.0\%$) & $24.50\%$ & $24.50\%$ & $0.0184$ & $210.9\times$ & $751$ \\
S42 Comb.\ ($2{,}906.3,\, 18.4,\, 434.1$) & $q_{50}$ ($45.0\%$) & $1.11\%$ & $0.50\%$ & $2.59$ & $1.50\times$ & $2{,}240$ \\
S42 Comb.\ ($2{,}906.3,\, 18.4,\, 434.1$) & $q_{70}$ ($55.5\%$) & $1.80\%$ & $1.00\%$ & $2.18$ & $1.78\times$ & $1{,}704$ \\
S42 Comb.\ ($2{,}906.3,\, 18.4,\, 434.1$) & $q_{80}$ ($68.0\%$) & $5.15\%$ & $3.50\%$ & $1.70$ & $2.29\times$ & $1{,}326$ \\
S42 Pre-$\Gamma$ ($2{,}906.3,\, 18.4,\, 203.9$) & $q_{50}$ ($48.0\%$) & $2.08\%$ & $1.00\%$ & $2.24$ & $1.74\times$ & $1{,}758$ \\
S42 Pre-$\Gamma$ ($2{,}906.3,\, 18.4,\, 203.9$) & $q_{70}$ ($60.0\%$) & $3.33\%$ & $2.00\%$ & $1.77$ & $2.20\times$ & $1{,}372$ \\
S42 Pre-$\Gamma$ ($2{,}906.3,\, 18.4,\, 203.9$) & $q_{80}$ ($68.5\%$) & $4.38\%$ & $3.00\%$ & $1.44$ & $2.70\times$ & $1{,}188$ \\
\midrule
Ens3 Unscr.\ ($8{,}765.3,\, 60.0,\, 0$) & $q_{100}$ ($100.0\%$) & $22.00\%$ & $22.00\%$ & $0.0600$ & $64.8\times$ & $2{,}290$ \\
Ens3 Comb.\ ($8{,}765.3,\, 60.0,\, 992.9$) & $q_{50}$ ($44.0\%$) & $0.00\%$ & $0.00\%$ & $3.23$ & $1.20\times$ & $13{,}316$ \\
Ens3 Comb.\ ($8{,}765.3,\, 60.0,\, 992.9$) & $q_{70}$ ($56.5\%$) & $\mathbf{0.00\%}$ & $0.00\%$ & $2.74$ & $1.42\times$ & $7{,}660$ \\
Ens3 Comb.\ ($8{,}765.3,\, 60.0,\, 992.9$) & $q_{80}$ ($67.5\%$) & $2.96\%$ & $2.00\%$ & $2.32$ & $1.68\times$ & $5{,}576$ \\
Ens3 Pre-$\Gamma$ ($8{,}765.3,\, 60.0,\, 203.9$) & $q_{50}$ ($48.0\%$) & $0.00\%$ & $0.00\%$ & $2.25$ & $1.72\times$ & $5{,}365$ \\
Ens3 Pre-$\Gamma$ ($8{,}765.3,\, 60.0,\, 203.9$) & $q_{70}$ ($60.0\%$) & $1.67\%$ & $1.00\%$ & $1.80$ & $2.17\times$ & $4{,}187$ \\
Ens3 Pre-$\Gamma$ ($8{,}765.3,\, 60.0,\, 203.9$) & $q_{80}$ ($68.5\%$) & $2.92\%$ & $2.00\%$ & $1.47$ & $2.65\times$ & $3{,}624$ \\
\bottomrule
\end{tabular}%
}
\par\smallskip\noindent\parbox{\textwidth}{\footnotesize GPU-train / CPU-deploy with $T_{\mathrm{check}} = T_{\mathrm{det}} + T_{\mathrm{res}} + T_{\mathrm{score}}$, $T_{\mathrm{WCE}} = 3.889\,\mathrm{s}$, and $30$-IC frozen thresholds (exact $95\%$ UCBs in Table~\ref{tab:selective_reliability}). Combined uses $T_{\mathrm{hyb}}^{\mathrm{comb}} = T_{\mathrm{infer}} + T_{\mathrm{check}} + (1 - c_{\mathrm{real}}) T_{\mathrm{WCE}}$; pre-inference $\Gamma_{\mathrm{det}}$ uses $T_{\mathrm{hyb}}^{\Gamma} = T_{\mathrm{check}} + c_{\mathrm{real}} T_{\mathrm{infer}} + (1 - c_{\mathrm{real}}) T_{\mathrm{WCE}}$. Counts omit offline dev, calib WCE, and tuning runs. \textbf{Bold} marks the highest-coverage zero-failure rule.}
\end{table}

\subsection{Ablations, Extended Baselines, and Resolution--Capacity Interactions}
\label{sec:ablations}
\label{sec:basis_rank}
Removing exact spectral IC lifting inflates Benchmark~1 variance error $28.9\times$ ($0.0960 \to 2.7780$), and disabling both lifting and $\sigma^{|\bm{\alpha}|}$ preconditioning expands Burgers initial gradient-norm imbalance from $5.02\times$ to $1{,}263.1\times$ (Table~\ref{tab:ablation}, Fig.~\ref{fig:ablation}(a), Appendix~\ref{app:opt_baselines}). Orth-Init lowers initial order-$2$ head coherence from $0.897$ to $0.701$ ($0.144$ Burgers and $0.075$ Allen--Cahn after training). Across the six-variant $600$-epoch three-seed Burgers ablation at $M = 6, J = 28$ (Table~\ref{tab:stopgrad_factorial}), stop-gradient decoupling and Orth-Init drive the primary gains (removing either lifts variance error from $0.4586$ to $0.7160$ and $0.8178$), while causal weighting ($\epsilon_c = 1.0$) slows early $600$-epoch decay yet in single-seed $400$-epoch fine-tuning at $M = 15$ and $J = 136$ (initialized from the $\epsilon_c = 1.0$-trained $8{,}000$-epoch Burgers checkpoint) retaining $\epsilon_c = 1.0$ outperforms $\epsilon_c = 0.0$ on both In-Dist ($0.0154/0.1843$ vs.\ $0.0160/0.1969$) and OOD ($0.0166/0.2312$ vs.\ $0.0172/0.2478$).

Across the $11$-model extended comparison (Fig.~\ref{fig:10baselines} and Tables~\ref{tab:baselines_full}--\ref{tab:multiseed_fairness}, Appendix~\ref{app:ext_baselines}), three-tier PI-WCE outperforms adapted surrogates without trajectory labels. Capacity-matched CPU WCE-NO (Table~\ref{tab:capacity_matched_wceno}) confirms this advantage persists even at $16{,}384\text{--}32{,}768$ offline paths, where near-boundary and OOD variance errors remain $2.8\text{--}4.2\times$ higher despite far shorter supervised training.

Stochastic resolution interacts tightly with latent rank $r$ (Tables~\ref{tab:kt_convergence}--\ref{tab:kx_rank_ablation} and~\ref{tab:multiaxis_wce}, Appendix~\ref{app:wce_scaling}). On single-tier Allen--Cahn ($r = 128$), refining $K_t = 2 \to 5$ ($J = 136 > r$) produces non-monotonic neural error despite a shrinking WCE gap. Switching to three-tier with $r = 64 > J$ ($K_x = 1, P = 2$) restores strictly monotonic variance error reduction ($22.98\% \to 15.29\% \to 11.40\%$, tracking the WCE gap $22.58\% \to 7.68\%$; Table~\ref{tab:kt_convergence}). Similarly, on Burgers ($K_x = 5, J = 351 > r = 256$), rank and batch bottlenecks stall convergence (Table~\ref{tab:kx_rank_ablation}), whereas a matched-budget trace-class $Q$-Wiener advection--diffusion study ($r = 160 > J$ with $B = 16$ and weights $w_j = (1 + \lfloor j/2 \rfloor)^{-2}$; Table~\ref{tab:rank_kx5_app}) restores monotonic $K_x \in \{1, 3, 5\}$ reduction ($19.83\% \to 18.41\% \to 17.60\%$) relative to $K_x = 9$.

\subsection{Two-Dimensional Spatial Extension at Fixed Stochastic Resolution}
\label{sec:2d_extension}
We extend separable trunks to $[0, 1)^2 \times (0, 0.5]$ ($12 \times 12$ sensors, $24 \times 24 \times 26$ grid; Table~\ref{tab:spde_2d} and Fig.~\ref{fig:spde_2d}, Appendix~\ref{app:extension_2d}). Under temporal multiplicative noise ($K_t = 4, P = 2, J = 15$), three-tier PI-WCE outperforms WCE-NO ($2{,}048$ offline paths) and Soft-IC across both linear advection--diffusion and cubic Allen--Cahn, delivering $83\text{--}100\times$ inference speedup and $264\text{--}320$-query CPU break-even on 2D Allen--Cahn ($16.1\,\mathrm{ms}$/query). Beyond temporal forcing, Panel~(C) tests 2D Allen--Cahn under three orthonormal spatial modes $\{1, \sqrt{2}\cos(2\pi x), \sqrt{2}\cos(2\pi y)\}$ ($K_x^{2\mathrm{D}} = 3, K_t = 2, P = 2, J = 28, N_{\mathrm{nnz}} = 406$), maintaining consistent accuracy across in-distribution and OOD $\sigma = 0.35$ forcing relative to $5{,}000$-path MC and matched 2D WCE.

\begin{table}[pos=!htbp]
\centering
\caption{\textbf{Two-dimensional spatial extensions under temporal and spatial multiplicative noise ($[0, 1)^2$, $P{=}2$, 6-thread CPU, seeds $42$--$44$).}}
\label{tab:spde_2d}
{\scriptsize\setlength{\tabcolsep}{2.2pt}\setlength{\aboverulesep}{0.20ex}\setlength{\belowrulesep}{0.20ex}\renewcommand{\arraystretch}{0.80}%
\resizebox{\textwidth}{!}{%
\begin{tabular}{lcccc}
\toprule
Method (Config) & Params & Train (+MC)/Infer & In-Dist ($\mathbb{E}/\mathrm{Var}/W_1$) $\downarrow$ & OOD $\sigma{=}0.35$ ($\mathbb{E}/\mathrm{Var}/W_1$) $\downarrow$ \\
\midrule
\multicolumn{5}{l}{\textbf{(A) 2D Advection--Diffusion (Linear, $K_t{=}4, J{=}15$, $1{,}200$ epochs; $10{,}000$-MC runtime $46.8\text{--}55.9\,\mathrm{s}$)}} \\
\midrule
Exact WCE ($J{=}15$) & --- & --- / $<1\,\mathrm{ms}$ & $0.0010 / 0.0549 / 0.0082$ & $0.0008 / 0.0544 / 0.0111$ \\
PI-WCE (Ours, 0 MC) & $349{,}872$ & $490.7\,\mathrm{s}$ / $35.3\,\mathrm{ms}$ & $\mathbf{0.0248{\pm}0.0031} / \mathbf{0.1111{\pm}0.0008} / \mathbf{0.0318{\pm}0.0041}$ & $\mathbf{0.0257{\pm}0.0033} / \mathbf{0.1161{\pm}0.0019} / \mathbf{0.0346{\pm}0.0047}$ \\
PI-WCE (Soft-IC, 0 MC) & $124{,}544$ & $464.9\,\mathrm{s}$ / $15.3\,\mathrm{ms}$ & $0.0742{\pm}0.0007 / 0.2019{\pm}0.0207 / 0.0363{\pm}0.0017$ & $0.0802{\pm}0.0009 / 0.3124{\pm}0.0424 / 0.0455{\pm}0.0015$ \\
WCE-NO (Moment, $2{,}048$ MC) & $124{,}544$ & $99.6(+11.5)\,\mathrm{s}$ / $7.4\,\mathrm{ms}$ & $0.0670{\pm}0.0065 / 0.2212{\pm}0.0450 / 0.0448{\pm}0.0046$ & $0.0864{\pm}0.0064 / 0.6203{\pm}0.0380 / 0.1131{\pm}0.0066$ \\
WCE-NO (Modal, $2{,}048$ MC) & $124{,}544$ & $185.8(+11.5)\,\mathrm{s}$ / $21.4\,\mathrm{ms}$ & $0.0861{\pm}0.0096 / 9.7659{\pm}1.2257 / 0.1837{\pm}0.0159$ & $0.1115{\pm}0.0162 / 2.7820{\pm}0.1530 / 0.1357{\pm}0.0098$ \\
\midrule
\multicolumn{5}{l}{\textbf{(B) 2D Allen--Cahn (Cubic, $K_t{=}4, J{=}15, N_{\mathrm{nnz}}{=}155$, $900$ epochs; $10{,}000$-MC runtime $49.4\text{--}50.2\,\mathrm{s}$)}} \\
\midrule
Class.\ WCE ($J{=}15$) & --- & --- / $1.34\text{--}1.62\,\mathrm{s}$ & $0.0005 / 0.0974 / 0.0055$ & $0.0015 / 0.1160 / 0.0122$ \\
PI-WCE (Ours, 0 MC) & $347{,}568$ & $421.5\,\mathrm{s}$ / $16.1\,\mathrm{ms}$ & $\mathbf{0.0141{\pm}0.0024} / \mathbf{0.1183{\pm}0.0026} / \mathbf{0.0165{\pm}0.0017}$ & $\mathbf{0.0163{\pm}0.0011} / \mathbf{0.1275{\pm}0.0007} / \mathbf{0.0273{\pm}0.0043}$ \\
PI-WCE (Soft-IC, 0 MC) & $123{,}776$ & $135.6\,\mathrm{s}$ / $6.3\,\mathrm{ms}$ & $0.0928{\pm}0.0158 / 0.1247{\pm}0.0038 / 0.0366{\pm}0.0059$ & $0.0942{\pm}0.0148 / 0.2459{\pm}0.0351 / 0.0382{\pm}0.0057$ \\
WCE-NO (Moment, $2{,}048$ MC) & $123{,}776$ & $75.0(+6.5)\,\mathrm{s}$ / $7.2\,\mathrm{ms}$ & $0.0814{\pm}0.0048 / 0.3077{\pm}0.1659 / 0.0387{\pm}0.0003$ & $0.1106{\pm}0.0072 / 0.3916{\pm}0.1674 / 0.0606{\pm}0.0069$ \\
\midrule
\multicolumn{5}{l}{\textbf{(C) 2D Allen--Cahn, Spatial Noise ($K_x^{2\mathrm{D}}{=}3, K_t{=}2, P{=}2, J{=}28, N_{\mathrm{nnz}}{=}406$, $600$ epochs; $5{,}000$-MC $39.4\text{--}56.1\,\mathrm{s}$)}} \\
\midrule
Class.\ WCE ($J{=}28$) & --- & --- / --- & $0.0030 / 0.2022 / \text{---}$ & $0.0036 / 0.1923 / \text{---}$ \\
PI-WCE (Ours, 0 MC) & $330{,}768$ & $202.5{\pm}17.6\,\mathrm{s}$ / --- & $0.0540{\pm}0.0104 / 0.2907{\pm}0.0115 / \text{---}$ & $0.0538{\pm}0.0085 / 0.2860{\pm}0.0099 / \text{---}$ \\
\bottomrule
\end{tabular}%
}%
}
\par\smallskip\noindent\parbox{\textwidth}{\footnotesize Three-seed mean $\pm$ SD on $24 \times 24 \times 26$ fields vs.\ $10{,}000$-MC in (A)--(B) ($2{,}048$ offline paths for WCE-NO) and vs.\ $5{,}000$-MC in (C) ($\varepsilon{=}0.06$). Ours vs.\ matched 2D WCE ($\mathbb{E}/\mathrm{Var}$): $0.0249/0.0893$ (In-Dist), $0.0257/0.0920$ (OOD) on (A); $0.0141/0.0713$ (In-Dist), $0.0156/0.0748$ (OOD) on (B); $0.0540{\pm}0.0104/0.2523{\pm}0.0272$ (In-Dist), $0.0537{\pm}0.0087/0.2750{\pm}0.0249$ (OOD) on (C).}
\end{table}

\subsection{Applicability and Limitations}
\label{sec:discussion}
Four limitations bound these findings. First, stability and uncertainty guarantees govern the closed finite-dimensional Galerkin system; Corollary~\ref{cor:end_to_end_closure} bounds $u^{K_x}$ error conditionally on $r_\perp$ and $D_P(q)$ without an a priori nonlinear tail rate, while $C_{\mathrm{proj}} \preceq C_{\mathrm{true}}$ and cosine truncation causes quadratic early-time variance growth (Proposition~\ref{prop:error_decomp}). Second, multi-window Markovian reuse~\cite{wan2005adaptive} reaches $T_{\mathrm{long}} \in \{3, 4\}$ without retraining by trading single-pass moments for ensemble sampling, where noise-broadened states exit the $K_{\mathrm{IC}} = 3$ training class (Appendix~\ref{app:extension_2d}, Eq.~\eqref{eq:markov_rollout}, Table~\ref{tab:markov_rollout}). Third, combinatorial $J$ and $N_{\mathrm{nnz}}$ still govern assembly, contractions, and backpropagation (Proposition~\ref{prop:complexity}); small-noise stability remains local to $[0, \sigma_*]$; out-of-band $K_{\mathrm{IC}} = 6$, low-viscosity $\nu = 0.015$, and low-$\nu$ Corollary~\ref{cor:ref_free_burgers} bounds ($30\text{--}34\%$ finite overall) degrade; and singular $\Phi_2^4$ SPDEs~\cite{daprato2003strong,hairer2014theory}, high-dimensional space--time white noise, and non-polynomial drifts remain out of scope. Fourth, offline development used small classical-WCE sets for $\mathcal{V}_2$ selection and calibration ($n_{\mathrm{cal}} = 30$, plus pre-registered $n_{\mathrm{cal}} = 100$ in Table~\ref{tab:selective_reliability}), and several extended baselines remain capacity-unmatched (Table~\ref{tab:capacity_matched_wceno} isolates capacity-matched CPU WCE-NO), so practical amortization depends on tolerance, risk, calibration cost, and query volume (Table~\ref{tab:hybrid_amortization}).

%% ============================================================================
\section{Conclusion}
\label{sec:conclusions}
Learning deterministic Wiener chaos propagators from modal residuals recovers parametric It\^o solution operators without simulated trajectory supervision. At fixed stochastic resolution, initial-condition lifting, noise-amplitude preconditioning, and separable differentiation support Parseval moment evaluation, conditional residual stability, and small-noise-uniform relative variance control under explicit assumptions. Modal flux symmetry and exact cubic cancellation further yield reference-free Burgers modal and variance bounds.

Numerical experiments show that accurate mean fields coexist with sharply different uncertainty fidelity across dynamics. Against matched classical Wiener chaos references, convective Burgers flows incur larger variance errors than dissipative Allen--Cahn dynamics through front-localized radial amplitude damping. Viscosity and cumulative deterministic compression predict this difficulty across unseen profiles without refitting, while reference-free bounds track error trends despite growing conservative at low viscosity.

Calibrated physics-based screening isolates reliable Burgers predictions before classical fallback, tying computational reuse to accuracy tolerance, acceptable risk, and query volume. Adaptive chaos refinement, high-dimensional space--time white noise, and non-polynomial drifts remain open frontiers.

\section*{Data availability}
Code and data are available at \url{https://github.com/HuyHoangLe0201/PI-WCE-DeepONet}. The reproducibility package holds reference solvers, chaos-index and sparse contraction builders, configurations, seeds, protocols, and archived results for the benchmarks, validations, resolution studies, scaling tests, and bound audits. Checkpoints and arrays for selected preliminary single- and two-tier runs, plus raw MC paths for Block~3 of Table~\ref{tab:broad_generalization}, were not retained.

\section*{Funding}
Guang Lin acknowledges the support of the DARPA MATHBAC program under grant number HR0011-26-3-E152; the National Science Foundation (DMS-2533878, DMS-2053746, DMS-2134209, ECCS-2328241, CBET-2347401, and OAC-2311848); the U.S. Department of Energy (DOE) Office of Science Advanced Scientific Computing Research program (DE-SC0023161) and Fusion Energy Sciences program (DE-SC0024583); and the SciDAC LEADS Institute.

\section*{Declaration of generative AI and AI-assisted technologies}
Google Gemini assisted with language editing, formatting, and code. The authors verified all derivations, experiments, and claims and take full responsibility.

\FloatBarrier
\renewcommand{\bibfont}{\fontsize{8pt}{9.2pt}\selectfont}

\FloatBarrier
\clearpage
\appendix
\renewcommand{\thesection}{S\arabic{section}}
\renewcommand{\thetable}{S\arabic{table}}
\renewcommand{\thefigure}{S\arabic{figure}}
\renewcommand{\thealgorithm}{S\arabic{algorithm}}
\renewcommand{\theequation}{S\arabic{equation}}
\setcounter{section}{0}
\setcounter{table}{0}
\setcounter{figure}{0}
\setcounter{algorithm}{0}
\setcounter{equation}{0}

\setcounter{topnumber}{6}
\setcounter{bottomnumber}{4}
\setcounter{totalnumber}{7}
\renewcommand{\thelemma}{S\arabic{lemma}}
\setcounter{lemma}{0}
\makeatletter
\setlength{\@fptop}{0pt}
\setlength{\@fpsep}{6pt plus 2pt}
\setlength{\@fpbot}{0pt plus 1fil}
\setlength{\floatsep}{6pt plus 2pt minus 1pt}
\setlength{\textfloatsep}{8pt plus 2pt minus 2pt}
\setlength{\abovecaptionskip}{3pt}
\setlength{\belowcaptionskip}{3pt}
\makeatother
\section{Proofs of Theoretical Results}
\label{app:proofs}

Table~\ref{tab:theory_exp_map} maps every theoretical result in the main manuscript to its empirical audit, scope, and stated limitations.

\begin{table}[pos=!htbp]
\centering
\caption{\textbf{Correspondence between theoretical results, empirical audits, and scopes.}}
\label{tab:theory_exp_map}
{\scriptsize\setlength{\tabcolsep}{3.0pt}\setlength{\aboverulesep}{0.35ex}\setlength{\belowrulesep}{0.35ex}\renewcommand{\arraystretch}{1.02}%
\begin{tabular}{>{\raggedright\arraybackslash}p{0.28\textwidth}>{\raggedright\arraybackslash}p{0.26\textwidth}>{\raggedright\arraybackslash}p{0.40\textwidth}}
\toprule
Theoretical Result & Empirical Audit & Scope and limitations \\
\midrule
Propagator \& Closure (Props.~\ref{prop:propagator}--\ref{prop:triple}, Rem.~\ref{rem:variational_closure}) & Fig.~\ref{fig:ac_closure}, Tables~\ref{tab:logistic_wce}, \ref{tab:multiaxis_wce} & Fixed $(M, P)$; $D_P$ flags cubic defect ($Q{=}3$ removes order-$1$ defect), no monotonicity \\
Modal Preconditioning (Prop.~\ref{prop:scaling}) & Tables~\ref{tab:ablation}, \ref{tab:broad_generalization}, Fig.~\ref{fig:broad_gen}(a) & Enforces zero initial non-mean modes via lifting; $\mathcal{O}(\sigma^2)$ only on $[0, \sigma_*]$ \\
Separable Complexity (Prop.~\ref{prop:complexity}) & Figs.~\ref{fig:scaling}, \ref{fig:ad_crossover}, Tables~\ref{tab:complexity}, \ref{tab:ad_microbench_app} & Trunk diff.\ independent of $J$ at fixed rank/grid; contraction floor \\
Bochner Expressivity (Thm.~\ref{thm:universal}, Rem.~\ref{rem:expressivity_opt}) & Table~\ref{tab:kx_rank_ablation}, Fig.~\ref{fig:burgers_mechanisms}(a) & Fixed-$K_x$ compact representation; no Adam convergence rate \\
Stability, Non-Deg.\ \& UQ (Prop.~\ref{prop:stability}, Lem.~\ref{lem:non_degeneracy}, Cors.~\ref{cor:uq_bounds}--\ref{cor:linear_aposteriori_var}, Thm.~\ref{thm:small_noise_stability}) & Tables~\ref{tab:locked_reliability}, \ref{tab:shell_bias_reliability}, Fig.~\ref{fig:compression_reliability}(c) & Relative to $u_{M, P}^{\mathrm{cl}}$ at fixed $(M, P)$; conditional a posteriori \\
Non-Equiv., Error Split \& E2E (Props.~\ref{prop:non_equiv}--\ref{prop:error_decomp}, Cor.~\ref{cor:end_to_end_closure}) & Fig.~\ref{fig:compression_reliability}(d), Tables~\ref{tab:error_budget_multi_ic}, \ref{tab:eq22_linear_split} & Fixed-$(M, P)$ $u^{K_x}$ link via $r_\perp, D_P$; trace-class $K_x$ tail \\
Compressive Stability (Props.~\ref{prop:compression_amp}--\ref{prop:nonlinear_compression}, Cor.~\ref{cor:ref_free_burgers}) & Figs.~\ref{fig:aposteriori_effectivity}, \ref{fig:compression_reliability}(a--b), \ref{fig:nonlinear_mechanism_audit}, Table~\ref{tab:controlled_gamma} & Closed-$(M, P)$ ref.-free $L^1_x$ \& $L^2_{x,t}$ var.; discrete quadrature \\
\bottomrule
\end{tabular}%
}
\end{table}

\subsection{It\^o--Wick Propagator Derivation}
\label{app:proofs_propagator}

\begin{proof}[Full Derivation of Proposition~\ref{prop:propagator}]
We first verify the initial condition, spatial-operator projections, and It\^o--Skorokhod identification, then apply Malliavin duality to derive the lower-triangular forcing sum. Since $u_0(x)$ is deterministic and $H_{\bm{0}} \equiv 1$, orthogonality $\mathbb{E}[H_{\bm{\gamma}}] = \delta_{\bm{\gamma}, \bm{0}}$ gives Eq.~\eqref{eq:propagator_ic}. Spatial-drift integrability $\mathbb{E}\int_0^T (\|\mathcal{A}u^{K_x}\|_{L^2(\Omega)}^2 + \|\mathcal{N}(u^{K_x}, \partial_x u^{K_x})\|_{L^2(\Omega)}^2)\,\mathrm{d}s < \infty$ with closed $\mathcal{A}$ (or weak spatial testing against smooth periodic test functions) justifies commuting spatial operators with stochastic expectation to produce $\mathcal{A}u_{\bm{\gamma}}$ and $\mathbb{E}[\mathcal{N}(u^{K_x}, \partial_x u^{K_x}) H_{\bm{\gamma}}]$.

Writing $\mathrm{d}W_{K_x}(x, s) = \sum_{j=1}^{K_x} e_j(x)\,\mathrm{d}\beta_j(s)$ with independent Brownian motions $\beta_j(t) = \int_0^t \int_\Omega e_j(y)\,\mathrm{d}W(y, s)$ ($K_x = 1$ for purely temporal noise), index $\psi_m(x, s) = m_i(s) e_j(x)$ by $m = (i-1)K_x + j$ (identified with $(i, j)$). Here $\{m_i(s)\}_{i=1}^{K_t}$ on $[0, T]$ defines a global Gaussian projection instead of an $\mathcal{F}_t$-adapted finite-dimensional filtration. Nevertheless, $\{\mathcal{F}_t\}$-adaptedness and square-integrability $\mathbb{E}\int_0^T \|g(u^{K_x}(\cdot, s))\|_{L^2(\Omega)}^2\,\mathrm{d}s < \infty$ restrict the integrand to the adapted It\^o domain inside $\mathrm{Dom}(\delta_j)$~\cite{lototsky1997nonlinear,holden2010stochastic,lototsky2017stochastic} (unlike anticipating integrands). Thus, for almost every $x \in \Omega$ the identity $\int_0^t g(u^{K_x}(x, s))\,\mathrm{d}\beta_j(s) = \delta_j(\mathbf{1}_{[0,t]} g(u^{K_x}(x, \cdot)))$ holds almost surely without Wong--Zakai drift.

By Cameron--Martin completeness~\cite{cameron1947orthogonal}, every Wick--Hermite polynomial $H_{\bm{\gamma}}(\bm{\xi}) = \prod_{i, j} h_{\gamma_{(i,j)}}(\xi_{(i,j)})/\sqrt{\gamma_{(i,j)}!}$ built from $\xi_{(i,j)} = \int_0^T m_i(s)\,\mathrm{d}\beta_j(s)$ belongs to the Malliavin space $\mathbb{D}^{1,2}$. Using $h_n'(\xi) = n h_{n-1}(\xi)$ and $D_s^{(j)} \xi_{(i', j')} = \delta_{j, j'} m_{i'}(s)$ gives the coordinatewise Malliavin derivative
\begin{equation*}
    D_s^{(j)} H_{\bm{\gamma}}(\bm{\xi}) = \sum_{i:\,\gamma_{(i,j)} \ge 1} \sqrt{\gamma_{(i,j)}}\, m_i(s)\, H_{\bm{\gamma} - \bm{\epsilon}_{(i,j)}}(\bm{\xi}).
\end{equation*}
Applying Malliavin integration-by-parts duality $\mathbb{E}[\delta_j(v)\,F] = \mathbb{E}[\int_0^T v(s)\, D_s^{(j)} F\,\mathrm{d}s]$ to $F = H_{\bm{\gamma}}(\bm{\xi})$ yields
\begin{align*}
    \mathbb{E}\!\left[\left(\int_0^t g(u^{K_x}(x, s))\,\mathrm{d}W_{K_x}(x, s)\right) H_{\bm{\gamma}}(\bm{\xi})\right]
    &= \sum_{j=1}^{K_x} e_j(x) \int_0^t \mathbb{E}\!\left[g(u^{K_x}(x, s))\, D_s^{(j)} H_{\bm{\gamma}}(\bm{\xi})\right]\,\mathrm{d}s \\
    &= \int_0^t \sum_{m:\,\gamma_m \ge 1} \sqrt{\gamma_m}\, \psi_m(x, s)\, g_{\bm{\gamma} - \bm{\epsilon}_m}(x, s)\,\mathrm{d}s,
\end{align*}
since $g_{\bm{\beta}}(x, s) = \mathbb{E}[g(u^{K_x}(x, s)) H_{\bm{\beta}}(\bm{\xi})]$. Because the temporal integrand lies in $L^2(0, T; L^2(\Omega))$ (or $L^2(0, T; H_{\mathrm{per}}^{-1}(\Omega))$ in the weak formulation), differentiating in $t$ in that Bochner space establishes the exact It\^o--WCE projection identity in Proposition~\ref{prop:propagator}; replacing $\mathbb{E}[\mathcal{N}(u^{K_x}, \partial_x u^{K_x}) H_{\bm{\gamma}}]$ with the retained-subspace closure $\mathcal{N}_{\bm{\gamma}}^{\mathrm{cl}}$ yields the closed propagator~\eqref{eq:propagator} with closure defect $\Delta_{\bm{\gamma}}^{\mathrm{cl}}$.
\end{proof}

\begin{proof}[Proof of Proposition~\ref{prop:triple}]
Because the standard normal coordinates $\xi_1, \dots, \xi_M$ are mutually independent, $H_{\bm{\alpha}}(\bm{\xi}) = \allowbreak \prod_{m=1}^M \tilde{h}_{\alpha_m}(\xi_m)$ with normalized Hermite polynomials $\tilde{h}_n(\xi) = h_n(\xi)/\sqrt{n!}$, so expectation factors coordinatewise as $C_{\bm{\alpha}\bm{\beta}\bm{\gamma}} = \allowbreak \prod_{m=1}^M \mathbb{E}[\tilde{h}_{\alpha_m}\tilde{h}_{\beta_m}\tilde{h}_{\gamma_m}]$. Using the Hermite linearization identity
\begin{equation*}
    h_{n_1}(\xi)h_{n_2}(\xi) = \sum_{k=0}^{\min(n_1, n_2)} k!\binom{n_1}{k}\binom{n_2}{k}h_{n_1+n_2-2k}(\xi),
\end{equation*}
together with orthogonality $\mathbb{E}[h_r(\xi)h_{n_3}(\xi)] = n_3!\,\delta_{r, n_3}$ selects the unique index $k = (n_1 + n_2 - n_3)/2$ whenever $n_1 + n_2 + n_3 = 2s$ is even and $s \ge \max(n_1, n_2, n_3)$. Dividing by $\sqrt{n_1!n_2!n_3!}$ and rewriting $n_1 - k = s - n_2$ together with $n_2 - k = s - n_1$ and $k = s - n_3$ establishes Eqs.~\eqref{eq:triple_prod}--\eqref{eq:feldheim_1d}.

For $P = 2$ with $J - 1 = M + M(M+1)/2$, the parity and triangle conditions restrict nonzero triples $(\bm{\alpha}, \bm{\beta}, \bm{\gamma})$ to five unordered degree patterns, which group into four counting categories. The constant triple $(0, 0, 0)$ accounts for $1$ triple, permutations with one zero entry have equal nonzero indices and supply $3(J - 1)$ triples, and permutations of $(1, 1, 2)$ pair any $\bm{\epsilon}_i$ and $\bm{\epsilon}_j$ with $\bm{\epsilon}_i + \bm{\epsilon}_j$ in $M^2$ ways across three positions, giving $3M^2$ triples. Only the admissible degree pattern $(2, 2, 2)$ remains, since $(1, 1, 1)$ and $(1, 2, 2)$ are excluded by parity. It consists of $M$ diagonal triples $(2\bm{\epsilon}_i, 2\bm{\epsilon}_i, 2\bm{\epsilon}_i)$ together with $3M(M-1)$ permutations of $(2\bm{\epsilon}_i, \bm{\epsilon}_i + \bm{\epsilon}_j, \bm{\epsilon}_i + \bm{\epsilon}_j)$ for $i \neq j$ and $M(M-1)(M-2)$ cyclic triples $(\bm{\epsilon}_i + \bm{\epsilon}_j, \bm{\epsilon}_j + \bm{\epsilon}_k, \bm{\epsilon}_k + \bm{\epsilon}_i)$ for distinct $i, j, k$, summing to $M + 3M(M-1) + M(M-1)(M-2) = M^3$. Summing all partitions gives $N_{\mathrm{nnz}} = 1 + 3(J-1) + 3M^2 + M^3 = M^3 + \tfrac{9}{2}M^2 + \tfrac{9}{2}M + 1 = \mathcal{O}(J^{3/2})$ (for example, $N_{\mathrm{nnz}} = 4{,}456$ versus $J^3 = 2{,}515{,}456$ at $M = 15$).
\end{proof}

\begin{proof}[Cubic Closure Scaling and Variational Identity (Section~\ref{sec:closure_algebra} and Remark~\ref{rem:variational_closure})]
We first bound the omitted intermediate cubic modes under small-noise rescaling, then establish the variational gradient identity, hypercontractive bound, and $(P, Q) = (2, 3)$ enrichment cancellation. For the omitted intermediate cubic sum $\Delta(u^3)_{\bm{\gamma}} = \sum_{P < |\bm{\beta}| \le 2P} \sum_{\bm{\alpha} \in \mathcal{J}_{M, P}} C_{\bm{\alpha}\bm{\beta}\bm{\gamma}} u_{\bm{\alpha}} (u^2)_{\bm{\beta}}$, the parity-triangle conditions in Eq.~\eqref{eq:feldheim_1d} enforce $|\bm{\alpha}| + |\bm{\beta}| \ge |\bm{\gamma}|$ and $|\bm{\alpha}| + |\bm{\gamma}| \ge |\bm{\beta}|$ together with parity $|\bm{\alpha}| + |\bm{\beta}| - |\bm{\gamma}| \in 2\mathbb{N}_0$. If $|\bm{\gamma}| = 0$, every $\bm{\alpha} \in \mathcal{J}_{M, P}$ satisfies $|\bm{\alpha}| + |\bm{\gamma}| \le P < P + 1 \le |\bm{\beta}|$, so $C_{\bm{\alpha}\bm{\beta}\bm{0}} = 0$ and $\Delta(u^3)_{\bm{0}} \equiv 0$. When $1 \le |\bm{\gamma}| \le P$, writing $(u^2)_{\bm{\beta}} = \sum_{\bm{\delta}, \bm{\eta} \in \mathcal{J}_{M, P}} C_{\bm{\delta}\bm{\eta}\bm{\beta}} u_{\bm{\delta}} u_{\bm{\eta}}$ gives $|\bm{\delta}| + |\bm{\eta}| \ge |\bm{\beta}|$ by Eq.~\eqref{eq:feldheim_1d}, so rescaling $u_{\bm{\mu}} = \sigma^{|\bm{\mu}|} v_{\bm{\mu}}$ assigns each nonzero summand exponent $|\bm{\alpha}| + |\bm{\delta}| + |\bm{\eta}| \ge |\bm{\alpha}| + |\bm{\beta}| \ge 2|\bm{\beta}| - |\bm{\gamma}| \ge 2P + 2 - |\bm{\gamma}|$. Applying H\"older's inequality ($L^6 \cdot L^6 \cdot L^6 \to L^2$) under uniform $L^6(\Omega \times [0, T])$ or $L^\infty(\Omega \times [0, T])$ bounds on $v_{\bm{\mu}}$ (guaranteed on $[0, \sigma_*]$ by Proposition~\ref{prop:scaling}) yields $\|\Delta(u^3)_{\bm{\gamma}}\|_{L^2(\Omega \times [0, T])} = \mathcal{O}(\sigma^{2P + 2 - |\bm{\gamma}|})$.

On $\mathcal{V}_{M, P} = \mathrm{span}\{H_{\bm{\alpha}} : \bm{\alpha} \in \mathcal{J}_{M, P}\}$, differentiating $\mathcal{F}_P(v) = \tfrac{1}{4}\|\Pi_{M, P}(v^2)\|_{L^2(\mathbb{P})}^2$ in any test direction $w \in \mathcal{V}_{M, P}$ gives $\langle \nabla \mathcal{F}_P(v), w \rangle_{\mathbb{P}} = \langle \Pi_{M, P}(v^2), \Pi_{M, P}(v w) \rangle_{\mathbb{P}} = \langle \Pi_{M, P}(v \Pi_{M, P}(v^2)), w \rangle_{\mathbb{P}} = \langle \mathcal{C}_P(v), w \rangle_{\mathbb{P}}$. Because $\nabla \mathcal{F}(v) = \Pi_{M, P}(v^3)$ on $\mathcal{V}_{M, P}$, subtracting gives $\nabla D_P(v) = \Pi_{M, P}(v^3) - \mathcal{C}_P(v) = \Delta_P(v)$. Testing against unit $w \in \mathcal{V}_{M, P}$ with $\|w\|_{L^2(\mathbb{P})} = 1$ and using Gaussian hypercontractivity $\|w\|_{L^4(\mathbb{P})} \le 3^{P/2}$ together with $\|(I - \Pi_{M, P})(v^2)\|_{L^2(\mathbb{P})} = 2\sqrt{D_P(v)}$ produces
\begin{equation*}
\begin{aligned}
    \big|\langle \Delta_P(v), w \rangle_{\mathbb{P}}\big|
      &= \big|\langle (I - \Pi_{M, P})(v^2),\, v w \rangle_{\mathbb{P}}\big| \\
      &\le 2\sqrt{D_P(v)}\,\|v\|_{L^4(\mathbb{P})}\|w\|_{L^4(\mathbb{P})}
       \le 2\cdot 3^{P/2} \|v\|_{L^4(\mathbb{P})}\sqrt{D_P(v)},
\end{aligned}
\end{equation*}
which proves $\|\Delta_P(v)\|_{L^2(\mathbb{P})} \le 2\cdot 3^{P/2} \|v\|_{L^4(\mathbb{P})}\sqrt{D_P(v)}$.

Finally, for enriched intermediate projection $\mathcal{C}_{P, Q}(v) = \Pi_{M, P}(v\,\Pi_{M, Q}(v^2))$ with $(P, Q) = (2, 3)$, every nonzero term contributing to $|\bm{\gamma}| \le 1$ satisfies $|\bm{\beta}| \le |\bm{\alpha}| + |\bm{\gamma}| \le 2 + 1 = 3 = Q$ by Eq.~\eqref{eq:feldheim_1d}, so all order-$0$ and order-$1$ internal cubic defects vanish identically without enlarging $J$.
\end{proof}

\subsection{Noise-Amplitude Scaling and Universal Approximation}
\label{app:proofs_scaling_univ}

\begin{proof}[Proof of Proposition~\ref{prop:scaling}]
We establish the three claims in sequence: small-noise analyticity of the rescaled Galerkin branch via the implicit-function theorem, exact initial variance and $\mathcal{O}(1)$ residual scaling of the lifted ansatz, and uniform relative variance control. Define the rescaled variables $v_{\bm{\alpha}} \equiv \sigma^{-|\bm{\alpha}|} u_{\bm{\alpha}}^{\mathrm{cl}}$ for $\sigma > 0$ and parameter $\lambda \equiv \sigma^2$. Substituting $u_{\bm{\alpha}}^{\mathrm{cl}} = \sigma^{|\bm{\alpha}|} v_{\bm{\alpha}}$ into the closed propagator~\eqref{eq:propagator} and dividing the $\bm{\gamma}$-th equation by $\sigma^{|\bm{\gamma}|}$ transforms quadratic nonlinearities $\mathcal{N}_{\bm{\gamma}}^{\mathrm{cl}}$ (with $\mathcal{B}(a, b) = -\tfrac{1}{2}\partial_x(ab)$ for Burgers, and analogously truncated-cubic terms $\mathcal{C}_P$) into
\begin{equation*}
\begin{aligned}
    \partial_t v_{\bm{\gamma}}
      &= \mathcal{A} v_{\bm{\gamma}}
       + \sum_{\bm{\alpha}, \bm{\beta} \in \mathcal{J}_{M, P}} C_{\bm{\alpha}\bm{\beta}\bm{\gamma}}\, \lambda^{(|\bm{\alpha}| + |\bm{\beta}| - |\bm{\gamma}|)/2}\, \mathcal{B}(v_{\bm{\alpha}}, v_{\bm{\beta}}) \\
      &\quad + \sum_{m:\,\gamma_m \ge 1} \sqrt{\gamma_m}\, \psi_m\, h_{\bm{\gamma} - \bm{\epsilon}_m},
\end{aligned}
\end{equation*}
where $h_{\bm{\beta}} = v_{\bm{\beta}}$ for $g(u)=u$ and $h_{\bm{\beta}} = \delta_{\bm{\beta}, \bm{0}}$ for $g(u)=1$. By the Feldheim parity rule (Eq.~\eqref{eq:feldheim_1d}), every non-zero triple satisfies $(|\bm{\alpha}| + |\bm{\beta}| - |\bm{\gamma}|)/2 \in \mathbb{N}_0$, so the transformed system defines a real-analytic polynomial map $\mathfrak{F}(v, \lambda) = (\mathfrak{F}_{\bm{\gamma}}(v, \lambda))_{\bm{\gamma} \in \mathcal{J}_{M, P}} \colon X_T^J \times \mathbb{R} \to Y_T^J$, with
\begin{equation*}
\begin{aligned}
    \mathfrak{F}_{\bm{\gamma}}(v, \lambda)
      &\equiv \Bigl(\partial_t v_{\bm{\gamma}} - \mathcal{A}v_{\bm{\gamma}} - \mathcal{N}_{\bm{\gamma}}^{(\lambda)}(v) \\
      &\qquad - \sum_{m:\,\gamma_m \ge 1}\sqrt{\gamma_m}\,\psi_m h_{\bm{\gamma}-\bm{\epsilon}_m},\; v_{\bm{\gamma}}(\cdot, 0) - \delta_{\bm{\gamma}, \bm{0}} u_0\Bigr),
\end{aligned}
\end{equation*}
on the parabolic spaces $X_T = H^1(0, T; H^{s-1}(\mathbb{T}_L)) \cap L^2(0, T; H^{s+1}(\mathbb{T}_L))$ and $Y_T = L^2(0, T; H^{s-1}(\mathbb{T}_L)) \times H^s(\mathbb{T}_L)$ with $s \ge 2 > 1/2$. Because $H^s(\mathbb{T}_L)$ is a Banach algebra and $X_T \hookrightarrow C([0, T]; H^s(\mathbb{T}_L)) \cap L^2(0, T; H^{s+1}(\mathbb{T}_L)) \subset L^\infty(\mathbb{T}_L \times [0, T])$, the operator $\partial_t - \mathcal{A}$ maps $X_T \to L^2(0, T; H^{s-1})$ boundedly, $\psi_m h_{\bm{\gamma}-\bm{\epsilon}_m} \in L^2(0, T; H^s)$, and all multilinear Burgers ($v_{\bm{\alpha}}\partial_x v_{\bm{\beta}} \in L^2(0, T; H^s)$) and cubic ($v_{\bm{\alpha}} v_{\bm{\beta}} v_{\bm{\delta}} \in L^2(0, T; H^s)$) terms define continuous multilinear, hence real-analytic, mappings on $X_T^J \times \mathbb{R}$. At $\lambda = 0$, every $(|\bm{\alpha}| + |\bm{\beta}| - |\bm{\gamma}|)/2 \ge 1$ term vanishes (for $\mathcal{C}_P(u)$, summing $(|\bm{\alpha}| + |\bm{\beta}| - |\bm{\gamma}|)/2 \in \mathbb{N}_0$ and $(|\bm{\delta}| + |\bm{\eta}| - |\bm{\beta}|)/2 \in \mathbb{N}_0$ yields integer exponent $(|\bm{\alpha}| + |\bm{\delta}| + |\bm{\eta}| - |\bm{\gamma}|)/2 \le \lfloor 3P/2 \rfloor$, which also vanishes whenever strictly positive), leaving $\mathfrak{F}_{\bm{0}}(v, 0) = 0$ as the deterministic PDE for $v_{\bm{0}}^{(0)} \in X_T$.

For any $|\bm{\gamma}| = p \ge 1$, degree-preserving terms satisfy $|\bm{\alpha}| + |\bm{\beta}| = p$ (and for $\mathcal{C}_P(u)$, the sum $|\bm{\alpha}| + |\bm{\delta}| + |\bm{\eta}| = p$, where the three cases assigning order $p$ to one of $(\bm{\alpha}, \bm{\delta}, \bm{\eta})$ force $\bm{\beta} = \bm{0}$ when $|\bm{\alpha}| = p$ or $\bm{\beta} = \bm{\gamma}$ when $|\bm{\delta}| = p$ or $|\bm{\eta}| = p$, leaving $3(v_{\bm{0}}^{(0)})^2 v_{\bm{\gamma}}$ on the diagonal). Any factor of order $p$ therefore forces the remaining indices to be $\bm{0}$, where $C_{\bm{0}\bm{\beta}\bm{\gamma}} = \delta_{\bm{\beta}\bm{\gamma}}$ restricts the order-$p$ dependence solely to $v_{\bm{\gamma}}$ itself, while all remaining forcing involves strictly lower orders $|\bm{\alpha}| < p$. Ordering $\mathcal{J}_{M, P}$ by total order $p = 0, 1, \dots, P$ renders the Fr\'echet derivative $D_v \mathfrak{F}(v^{(0)}, 0)$ block lower-triangular across modes with every diagonal block given by the invertible linearized parabolic operator $L_0 = (\partial_t - \mathcal{A} - D\mathcal{N}(v_{\bm{0}}^{(0)}),\, \cdot|_{t=0}) \colon X_T \to Y_T$ (solvable by forward induction on $\bm{\gamma}$).

By the real-analytic implicit-function theorem at $(v^{(0)}, 0)$, there exists $\sigma_* > 0$ such that for $|\lambda| \le \sigma_*^2$ the solution branch is real-analytic in $X_T^J$ and satisfies uniform bounds in $X_T \hookrightarrow L^\infty(\mathbb{T}_L \times [0, T])$ and $v_{\bm{\alpha}}(\sigma) = v_{\bm{\alpha}}^{(0)} + \sigma^2 v_{\bm{\alpha}}^{(2)} + \mathcal{O}(\sigma^4)$ in $X_T$ on $[0, \sigma_*]$. Whenever the rescaled branch remains uniformly bounded in $L^2(\Omega)$ on $[0, T]$ as $\sigma \to 0^+$ at fixed $(M, P)$, we inherit $\|u_{\bm{\alpha}}(\cdot, t)\|_{L^2(\Omega)} = \mathcal{O}(\sigma^{|\bm{\alpha}|})$ uniformly on $[0, T]$.

In addition, for the linear multiplicative advection--diffusion problem~\eqref{eq:bench1} ($K_x = 1$), Eq.~\eqref{eq:exact_modal_sol} with $|\mu_i(t)| = \mathcal{O}(t)$ yields $u_{\bm{\alpha}}(x, t) = \mathcal{O}(t^{|\bm{\alpha}|}\sigma^{|\bm{\alpha}|})$ as $t \to 0^+$, and summing via the multinomial theorem with $\varrho_{K_t}^2(t) = \sum_{i=1}^{K_t}\mu_i(t)^2 \le t$ gives $\sum_{|\bm{\alpha}|=p} |u_{\bm{\alpha}}(x, t)|^2 \le u_{\mathrm{det}}(x, t)^2 (\sigma^2 t)^p / p!$ uniformly in $K_t$. Summing $(u_{\bm{\alpha}}^{\mathrm{soft}}(x, 0))^2 \sim \epsilon_{\mathrm{IC}}^2$ over $J-1$ higher modes induces $(J-1)\epsilon_{\mathrm{IC}}^2 / \sigma^2$ spurious initial variance normalized by the $\mathcal{O}(\sigma^2)$ stochastic variance scale.

For exact initial variance, Eq.~\eqref{eq:lifted_ansatz} at $t=0$ gives $\hat{u}_{\bm{0}}(x, 0) = \mathcal{I}_{N_s}[u_0](x)$ and $\hat{u}_{\bm{\alpha}}(x, 0) = 0$ for $|\bm{\alpha}| \ge 1$, so $\sum_{|\bm{\alpha}|\ge 1} \hat{u}_{\bm{\alpha}}(x, 0)^2 \equiv 0$. Dividing Eq.~\eqref{eq:rescaled_residual} by $\sigma^{|\bm{\gamma}|}$ leaves $\partial_t \hat{u}_{\bm{0}}$ and $\mathcal{A}\hat{u}_{\bm{0}}$ bounded in $L^2(\Omega \times [0, T])$ via $\|u_0\|_{H^2(\Omega)} = \mathcal{O}(1)$ and $H^2$-stability of $\mathcal{I}_{N_s}[u_0]$. For $|\bm{\gamma}| \ge 1$, the ansatz $\hat{u}_{\bm{\gamma}} = t\,\sigma^{|\bm{\gamma}|}\tilde{u}_{\bm{\gamma}}$ gives $\partial_t \hat{u}_{\bm{\gamma}} = \sigma^{|\bm{\gamma}|}(\tilde{u}_{\bm{\gamma}} + t\,\partial_t \tilde{u}_{\bm{\gamma}})$ and $\|\sigma\,\psi_m \hat{g}_{\bm{\gamma} - \bm{\epsilon}_m}\|_{L^2} = \mathcal{O}(\sigma^{|\bm{\gamma}|})$. Under uniform $L^2(\Omega \times [0, T])$ bounds on $\tilde{u}_{\bm{\gamma}}$, the derivatives $(\partial_t \tilde{u}_{\bm{\gamma}}, \mathcal{A}\tilde{u}_{\bm{\gamma}}, \partial_x \tilde{u}_{\bm{\gamma}})$, and retained products, $\|\widetilde{\mathcal{R}}_{\bm{\gamma}}\|_{L^2} = \mathcal{O}(1)$ holds with bounded $\mathcal{O}(\sigma^{|\bm{\alpha}|+|\bm{\beta}|-|\bm{\gamma}|}) \le 1$ factors on $\sigma \in [\sigma_{\min}, \sigma_{\max}] \subset (0, 1)$ (and pointwise $\mathcal{O}(1)$ bounds at fixed $N_s$ when $u_0 \in C^2(\mathbb{T}_L)$ and $\tilde{u}_{\bm{\gamma}}$ and its derivatives are uniformly $L^\infty(\Omega \times [0, T])$-bounded).

For small-noise-uniform relative variance control on $\mathcal{D} \subset \Omega \times (0, T]$, non-negativity $A_k^\sigma \ge 0$ implies $\|V_\sigma\|_{L^2(\mathcal{D})} \ge \sigma^2 \|A_1^\sigma\|_{L^2(\mathcal{D})} \ge c_0 \sigma^2$ for $\sigma \in (0, \sigma_*]$. Factoring $(\widehat{V}_\sigma - V_\sigma)/\sigma^2 = \sum_{k=1}^P \sigma^{2(k-1)} (\widehat{A}_k^\sigma - A_k^\sigma)$ and applying Cauchy--Schwarz in $L^4(\mathcal{D})$ to each mode difference gives $\|\widehat{A}_k^\sigma - A_k^\sigma\|_{L^2(\mathcal{D})} \le \sum_{|\bm{\alpha}|=k} \|\hat{v}_{\bm{\alpha}}^\sigma - v_{\bm{\alpha}}^\sigma\|_{L^4(\mathcal{D})} (2\|v_{\bm{\alpha}}^\sigma\|_{L^4(\mathcal{D})} + \|\hat{v}_{\bm{\alpha}}^\sigma - v_{\bm{\alpha}}^\sigma\|_{L^4(\mathcal{D})}) \le |\{\bm{\alpha}: |\bm{\alpha}|=k\}|\,\delta(2M_{v, 4} + \delta)$. Summing across $k = 1, \dots, P$ with $\sigma \le \sigma_*$ and dividing by $c_0$ yields $\|\widehat{V}_\sigma - V_\sigma\|_{L^2(\mathcal{D})} / \|V_\sigma\|_{L^2(\mathcal{D})} \le C_{\mathrm{rel}}(\delta) / c_0 \to 0$ uniformly in $\sigma \in (0, \sigma_*]$; identical $L^\infty(\mathcal{D})$ factor bounds give pointwise control when $A_1^\sigma \ge c_0 > 0$ on $\mathcal{D}$.
\end{proof}

\begin{proof}[Proof of Theorem~\ref{thm:universal}]
We split the Bochner approximation error into four $\epsilon/4$ budgets: chaos truncation, initial-condition interpolation, small-time quotient regularization, and separable network assembly. Assume $\mathcal{G}^\dagger \colon \mathcal{K} \to \mathcal{H}$ is continuous on compact $\mathcal{K} = \mathcal{K}_u \times \Theta$ and measurable with respect to $\mathcal{F}_{\bm{\xi}}^{K_x}$. Let $\Pi_{M, P} \colon \mathcal{H} \to \mathcal{H}$ denote $L^2(\mathcal{W})$-orthogonal projection onto $\mathrm{span}\{H_{\bm{\alpha}}(\bm{\xi}) : \bm{\alpha} \in \mathcal{J}_{M, P}\}$, and choose a nested cofinal sequence $\mathcal{J}_{K_t^{(n)} K_x, P_n}$ whose union is $\mathcal{J}_\infty^{K_x}$. By Cameron--Martin completeness~\cite{cameron1947orthogonal,lototsky2017stochastic}, $\Pi_{M_n, P_n} \to I$ strongly on $\mathcal{H}$; compactness of $\mathcal{G}^\dagger(\mathcal{K}) \subset \mathcal{H}$ supplies $(M, P)$ ($M = K_t K_x$) with $J = |\mathcal{J}_{M, P}|$ such that $\sup_{\mathcal{K}} \|(I - \Pi_{M, P})\mathcal{G}^\dagger\|_{\mathcal{H}} < \epsilon / 4$. Compactness of $\mathcal{K}_u \subset C^2(\mathbb{T}_L)$ and the trigonometric error bound $\|u_0 - \mathcal{I}_{N_s}[u_0]\|_{L^2(\mathbb{T}_L)} \le C N_s^{-2}\|u_0\|_{C^2(\mathbb{T}_L)}$ give $\sup_{\mathcal{K}_u}\|u_0 - \mathcal{I}_{N_s}[u_0]\|_{L^2(\Omega \times [0, T])} < \epsilon / 4$ for all even $N_s \ge N_{s, 0}$.

For $\delta > 0$ and $\bm{\alpha} \in \mathcal{J}_{M, P}$, set $v_{\bm{\alpha}, \delta}(x, t; u_0, \bm{\theta}) = (u_{\bm{\alpha}}(x, t; u_0, \bm{\theta}) - \delta_{\bm{\alpha}, \bm{0}} u_0(x)) / ((t + \delta)\sigma^{|\bm{\alpha}|})$, giving $(u_{\bm{\alpha}} - \delta_{\bm{\alpha}, \bm{0}} u_0) - t\sigma^{|\bm{\alpha}|} v_{\bm{\alpha}, \delta} = [\delta/(t + \delta)](u_{\bm{\alpha}} - \delta_{\bm{\alpha}, \bm{0}} u_0)$. Since $f_\delta(u_0, \bm{\theta}) = \sum_{\bm{\alpha} \in \mathcal{J}_{M, P}} \|[\delta/(t + \delta)](u_{\bm{\alpha}} - \delta_{\bm{\alpha}, \bm{0}} u_0)\|_{L^2(\Omega \times [0, T])}^2$ is continuous, decreases monotonically as $\delta \downarrow 0^+$, and vanishes pointwise by dominated convergence, Dini's theorem on compact $\mathcal{K}$ guarantees a fixed $\delta > 0$ with $\sup_{\mathcal{K}} \sqrt{f_\delta} < \epsilon / 4$.

At this fixed $\delta > 0$, the bound $(t + \delta)^{-1}\sigma^{-|\bm{\alpha}|} \le \delta^{-1}\max\{1, \sigma_{\min}^{-P}\}$ ensures $(u_0, \bm{\theta}) \mapsto v_{\bm{\alpha}, \delta}(\cdot; u_0, \bm{\theta}) \in L^2(\mathbb{T}_L \times [0, T])$ is continuous on $\mathcal{K}$. Setting $B_\sigma \equiv \max\{1, \sigma_{\max}^P\}$ keeps $t\sigma^{|\bm{\alpha}|} \le T B_\sigma$ uniformly for $0 \le |\bm{\alpha}| \le P$ whether $\sigma_{\max} < 1$ or $\sigma_{\max} \ge 1$. Covering $\mathcal{K}$ by finitely many balls of $L^2(\mathbb{T}_L \times [0, T])$-oscillation $< \epsilon / (16\sqrt{J} T B_\sigma)$, selecting $C(\mathbb{T}_L \times [0, T])$ representatives via $L^2$-density, and blending with a partition of unity gives $w_{\bm{\alpha}, \delta} \in C(\mathbb{T}_L \times [0, T] \times \mathcal{K})$ with $\sup_{\mathcal{K}} \|t\sigma^{|\bm{\alpha}|}(v_{\bm{\alpha}, \delta} - w_{\bm{\alpha}, \delta})\|_{L^2} < \epsilon / (8\sqrt{J})$.

Since the continuous inclusion $(\mathcal{K}_u, \|\cdot\|_{C^2}) \hookrightarrow (\mathcal{K}_u, \|\cdot\|_{C^0})$ is a homeomorphism onto compact $\mathcal{K}_u \subset C(\mathbb{T}_L)$, the function $w_{\bm{\alpha}, \delta}$ is $C(\mathbb{T}_L)$-continuous in $u_0$, so by Stone--Weierstrass, Chen--Chen~\cite{chen1995universal,lu2021learning}, and MLP density on $(\bm{\zeta}_{F_x}^{(x)}, \bm{\zeta}_{F_t}^{(t)})$, rank-$r_{\bm{\alpha}}$ blocks (on $N_{s, \bm{\alpha}}$ sensors, cutoff $F_{x, \bm{\alpha}}$) approximate $w_{\bm{\alpha}, \delta}$ within $\epsilon / (8\sqrt{J L T^3}\,B_\sigma)$ uniformly on $\mathbb{T}_L \times [0, T] \times \mathcal{K}$. Aligning even $N_s \ge N_{s, 0}$ divisible by all $N_{s, \bm{\alpha}}$, setting $r = \sum_{\bm{\alpha}} r_{\bm{\alpha}} \ge J$ and $F_x = \max_{\bm{\alpha}} F_{x, \bm{\alpha}}$, and choosing $\bm{E}^{\mathrm{orth}}_{\bm{\alpha}} = \bm{S}_{\bm{\alpha}} - \bm{c}_{\mathrm{MLP}}(\bm{\phi}(\bm{\alpha}))$ for block selector $\bm{S} \in \{0, 1\}^{J \times r}$ in Eq.~\eqref{eq:cp_deeponet} (and analogously per tier in Eq.~\eqref{eq:three_tier} with $r_0 = r_{\bm{0}}$ together with $r_1 = \sum_{|\bm{\alpha}|=1} r_{\bm{\alpha}}$ and $r = \sum_{2 \le |\bm{\alpha}| \le P} r_{\bm{\alpha}}$) yields $\|t\sigma^{|\bm{\alpha}|}(v_{\bm{\alpha}, \delta} - \tilde{u}_{\bm{\alpha}})\|_{L^2(\Omega \times [0, T])} < \epsilon / (4\sqrt{J})$. Parseval and the triangle inequality give $\|\mathcal{G}^\dagger - \hat{u}_{M, P}\|_{\mathcal{H}} < \epsilon$ uniformly on $\mathcal{K}$, establishing Eq.~\eqref{eq:universal_bochner}, and Cauchy--Schwarz gives moment convergence in the stated space--time norms.
\end{proof}

\subsection{Residual Stability and Small-Noise Relative Variance}
\label{app:proofs_stability}

\begin{proof}[Proof of Proposition~\ref{prop:stability}]
We first derive the general Gr\"onwall bound by testing the modal error system in $L^2(\Omega)$ and bounding linear, stochastic, and hypercontractive nonlinear terms, then specialize to linear $K_x = 1$ transport via commuting nilpotent creation operators. Assume $u_{M, P}^{\mathrm{cl}}$ and $\hat{u}_{M, P}$ satisfy $u_{M, P}^{\mathrm{cl}}, \hat{u}_{M, P} \in L^2(0, T; H_{\mathrm{per}}^1(\Omega; L^2(\mathcal{W})))$ with time derivatives in the dual space $L^2(0, T; H_{\mathrm{per}}^{-1}(\Omega; L^2(\mathcal{W})))$. Testing with $2 e_{\bm{\gamma}}$ in $L^2(\Omega)$ and integrating Burgers convection $-\tfrac{1}{2}\partial_x(u^2)$ by parts on periodic $\Omega$ is then justified, while $L^\infty(\mathcal{D}; L^2(\mathcal{W}))$ boundedness and Gaussian hypercontractivity ensure $L^4(\mathcal{W})$ integrability of retained Burgers and truncated-cubic products. Set the modal error $e_{\bm{\gamma}} = u_{\bm{\gamma}}^{\mathrm{cl}} - \hat{u}_{\bm{\gamma}}$, full error $e = \sum_{\bm{\gamma}} e_{\bm{\gamma}} H_{\bm{\gamma}}$, and energy $E(t) = \sum_{\bm{\gamma} \in \mathcal{J}_{M, P}} \|e_{\bm{\gamma}}(\cdot, t)\|_{L^2(\Omega)}^2$; Eq.~\eqref{eq:lifted_ansatz} gives $e_{\bm{\gamma}}(x, 0) = 0$ for $|\bm{\gamma}| \ge 1$, so $E(0) = \|u_0 - \mathcal{I}_{N_s}[u_0]\|_{L^2(\Omega)}^2$. Testing Eq.~\eqref{eq:propagator} minus $\sigma^{|\bm{\gamma}|}$ times Eq.~\eqref{eq:rescaled_residual} with $2 e_{\bm{\gamma}}$ and summing over $\bm{\gamma} \in \mathcal{J}_{M, P}$ gives
\begin{multline*}
    \frac{\mathrm{d}}{\mathrm{d}t} E(t) = 2\sum_{\bm{\gamma}} \langle \mathcal{A} e_{\bm{\gamma}}, e_{\bm{\gamma}} \rangle + 2\sum_{\bm{\gamma}} \langle \mathcal{N}_{\bm{\gamma}}(u_{M,P}^{\mathrm{cl}}) - \mathcal{N}_{\bm{\gamma}}(\hat{u}_{M,P}), e_{\bm{\gamma}} \rangle \\
    + 2\sigma \sum_{\bm{\gamma}} \sum_{m:\,\gamma_m \ge 1} \sqrt{\gamma_m}\, \langle \psi_m (g_{\bm{\gamma}-\bm{\epsilon}_m}^{\mathrm{cl}} - \hat{g}_{\bm{\gamma}-\bm{\epsilon}_m}), e_{\bm{\gamma}} \rangle - 2\sum_{\bm{\gamma}} \langle \mathcal{R}_{\bm{\gamma}}, e_{\bm{\gamma}} \rangle.
\end{multline*}
Coercivity bounds the linear term by $-2\nu_0 \|\partial_x e\|_{L^2(\Omega \times \mathcal{W})}^2 + 2C_{\mathcal{A}} E(t)$. For additive forcing ($g(u)=1$), the forcing difference vanishes identically ($C_{\mathrm{noise}} = 0$). Under linear multiplicative forcing ($g(u)=u$), denote by $S_\psi e$ the stochastic coupling sum with components $(S_\psi e)_{\bm{\gamma}} \equiv \sum_{m:\,\gamma_m \ge 1} \sqrt{\gamma_m}\,\psi_m e_{\bm{\gamma} - \bm{\epsilon}_m}$. Since $\sum_m \gamma_m \le P$, Cauchy--Schwarz and re-indexing $\bm{\beta} = \bm{\gamma} - \bm{\epsilon}_m$ yield
\begin{equation*}
\begin{aligned}
    \sum_{\bm{\gamma} \in \mathcal{J}_{M, P}} \big\|(S_\psi e)_{\bm{\gamma}}\big\|_{L^2(\Omega)}^2
      &\le P \sum_{\bm{\beta} \in \mathcal{J}_{M, P-1}} \int_\Omega e_{\bm{\beta}}^2 \sum_{m=1}^M \psi_m^2\,\mathrm{d}x \\
      &\le P\,Q_\psi^2 E(t),
\end{aligned}
\end{equation*}
so Cauchy--Schwarz gives $2\sigma\sum_{\bm{\gamma}} \langle (S_\psi e)_{\bm{\gamma}}, e_{\bm{\gamma}} \rangle \le 2\sigma\|S_\psi e\|_{L^2(\Omega\times\mathcal{W})}\|e\|_{L^2(\Omega\times\mathcal{W})} \le C_{\mathrm{noise}} E(t)$ with $C_{\mathrm{noise}} = 2\sigma\sqrt{P}\,Q_\psi$. For Eqs.~\eqref{eq:time_basis}--\eqref{eq:space_basis}, $\sup_x \sum_{j=1}^{K_x} e_j(x)^2 = (K_x + \mathbf{1}_{\{K_x\text{ even}\}})/L$ and $\sup_t \sum_{i=1}^{K_t} m_i(t)^2 = (2K_t - 1)/T$ give $Q_\psi^2 = (2K_t - 1)(K_x + \mathbf{1}_{\{K_x\text{ even}\}})/(LT)$, preventing uniform white-noise bounds.

By Gaussian hypercontractivity~\cite{lototsky2017stochastic}, order-$P$ polynomials satisfy $\|f\|_{L^4(\mathcal{W})} \le C_4(P)\|f\|_{L^2(\mathcal{W})}$ with $C_4(P) = 3^{P/2}$. For Burgers ($\mathcal{N}(u) = -\tfrac{1}{2}\partial_x(u^2)$) with $a = u_{M,P}^{\mathrm{cl}}$ and $b = \hat{u}_{M,P}$, periodic integration by parts gives $2\langle \mathcal{N}(a) - \mathcal{N}(b), e \rangle = \langle (a + b)e, \partial_x e \rangle$, bounded by $2\nu_0 \|\partial_x e\|_{L^2}^2 + (C_4(P)^4 R_2^2 / (2\nu_0)) E(t)$. In the Allen--Cahn equation $\mathcal{N}_{\bm{\gamma}}(u) = u_{\bm{\gamma}} - (\mathcal{C}_P(u))_{\bm{\gamma}}$, writing $\Pi = \Pi_{M, P}$ gives $2\langle \mathcal{C}_P(a) - \mathcal{C}_P(b), e \rangle = \|\Pi(a^2 - b^2)\|_{L^2}^2 + \langle \Pi(a^2 + b^2), \Pi(e^2) \rangle$, and pointwise $L^4(\mathcal{W})$ hypercontractivity bounds $-2\langle \mathcal{C}_P(a) - \mathcal{C}_P(b), e \rangle \le 2 C_4(P)^4 R_2^2 E(t)$, giving $C_{\mathcal{N}} = 2 + 2 C_4(P)^4 R_2^2$. Since $-2\sum_{\bm{\gamma}} \langle \mathcal{R}_{\bm{\gamma}}, e_{\bm{\gamma}} \rangle \le E(t) + \sum_{\bm{\gamma}} \|\mathcal{R}_{\bm{\gamma}}\|_{L^2}^2$, summing yields $\tfrac{\mathrm{d}}{\mathrm{d}t} E(t) \le \Lambda_{\mathrm{stab}} E(t) + \|\mathcal{R}(t)\|_{\mathcal{H}_x}^2$, and Gr\"onwall gives Eq.~\eqref{eq:apriori_stability}.

For the multiplicatively forced periodic Burgers and Allen--Cahn benchmarks, checking $Y(t) = \|u_{M, P}^{\mathrm{cl}}(\cdot, t)\|_{L^2(\Omega \times \mathbb{P})}^2$ gives $Y(t) \le Y(0)\exp(2\sigma\sqrt{P}\,Q_\psi t)$ for Burgers and $\mathrm{d}Y/\mathrm{d}t \le (2 + 2\sigma\sqrt{P}\,Q_\psi)Y - (2/L)Y^2$ for Allen--Cahn via $\langle v, \mathcal{C}_P(v)\rangle_{\mathbb{P}} \ge (\mathbb{E}[v^2])^2$, without replacing $R_2$.

Turning to linear advection--diffusion with $K_x = 1$, where $\psi_i = L^{-1/2} m_i$ and the semigroup is contractive ($\|e^{\tau\mathcal{A}}\|_{\mathrm{op}} \le 1$), let $A_{s, t} = \int_s^t S_\psi(\tau)\,\mathrm{d}\tau$ on $\mathcal{J}_{K_t, P}$. Since $[S_\psi(s), S_\psi(t)] = 0$, each $S_\psi$ commutes with $e^{\tau\mathcal{A}} \otimes I_J$, and $A_{s, t}^{P+1} = 0$, Duhamel's formula gives $\bm{e}(t) = (e^{t\mathcal{A}} \otimes \exp(\sigma A_{0, t}))\bm{e}(0) - \int_0^t (e^{(t-s)\mathcal{A}} \otimes \exp(\sigma A_{s, t}))\bm{\mathcal{R}}(s)\,\mathrm{d}s$ with $\exp(\sigma A_{s, t}) = \sum_{k=0}^P \sigma^k A_{s, t}^k / k!$. In $L^2(\mathcal{W}, \mathbb{P})$, the operator $A_{s, t}$ acts as Wick multiplication by $L^{-1/2} W_{s, t}$, where $W_{s, t} = \sum_{i=1}^{K_t} \mu_i(s, t)\xi_i$ with $\mu_i(s, t) \equiv \int_s^t m_i(\tau)\,\mathrm{d}\tau$ has variance $\varrho_{s, t}^2 = \sum_{i=1}^{K_t} (\int_s^t m_i(\tau)\,\mathrm{d}\tau)^2 \le t - s$ by Bessel's inequality. If $\varrho_{s, t} = 0$, then $A_{s, t} = 0$; otherwise, orthogonally rotating $\bm{\xi}$ so $\eta_1 = W_{s, t} / \varrho_{s, t}$ preserves each $\mathcal{H}_p$ isometrically and reduces the operator to $(A_{s, t}\widetilde{w})_{\tilde{\bm{\gamma}}} = L^{-1/2}\varrho_{s, t}\sqrt{\tilde{\gamma}_1}\,\widetilde{w}_{\tilde{\bm{\gamma}} - \tilde{\bm{\epsilon}}_1}$. Iterating $k \in \{0, \dots, P\}$ times multiplies by $\prod_{j=0}^{k-1} \sqrt{\tilde{\gamma}_1 - j} \le \sqrt{P! / (P - k)!}$ since $\tilde{\gamma}_1 \le P$, so $\|A_{s, t}^k\|_{\mathrm{op}} = (\varrho_{s, t}/\sqrt{L})^k\sqrt{P!/(P - k)!} \le (\sqrt{(t - s)/L})^k\sqrt{P!/(P - k)!}$ and $\|\exp(\sigma A_{s, t})\|_{\mathrm{op}} \le M_P^\sharp(t - s)$ independently of $K_t$, proving
\begin{equation}
\begin{aligned}
    \sqrt{E(t)}
      &\le M_P^\sharp(t)\sqrt{E(0)} + \int_0^t M_P^\sharp(t - s)\,\|\mathcal{R}(s)\|_{\mathcal{H}_x}\,\mathrm{d}s, \\
    M_P^\sharp(\tau)
      &\equiv \sum_{k=0}^P \frac{(\sigma\sqrt{\tau/L})^k}{k!}\sqrt{\frac{P!}{(P - k)!}}.
\end{aligned}
    \label{eq:duhamel_stability}
\end{equation}
\end{proof}

\begin{proof}[Proof of Corollary~\ref{cor:uq_bounds}]
By Parseval's identity in $L^2(\mathcal{W}, \mathbb{P})$, we have $\mathbb{E}[u_{M, P}^{\mathrm{cl}} - \hat{u}_{M, P}] = e_{\bm{0}}$, giving $\|\mathbb{E}[u_{M, P}^{\mathrm{cl}}] - \mathbb{E}[\hat{u}_{M, P}]\|_{L^2(\Omega)} = \|e_{\bm{0}}(\cdot, t)\|_{L^2(\Omega)} \le \sqrt{E(t)}$. Denote the non-mean chaos vectors at $(x, t)$ by $\bm{u}_+^{\mathrm{cl}}$ and $\hat{\bm{u}}_+$ in $\ell^2(\mathcal{J}_{M, P}\setminus\{\bm{0}\})$ with difference $\bm{e}_+ = \bm{u}_+^{\mathrm{cl}} - \hat{\bm{u}}_+$ and norms $\|\bm{u}_+^{\mathrm{cl}}(x, t)\|_2$ and $\|\hat{\bm{u}}_+(x, t)\|_2$ bounded by $R_+$. For pointwise variance,
\begin{equation*}
\begin{aligned}
    \big|\mathrm{Var}[u_{M, P}^{\mathrm{cl}}] - \mathrm{Var}[\hat{u}_{M, P}]\big|
      &= \big|\|\bm{u}_+^{\mathrm{cl}}\|_2^2 - \|\hat{\bm{u}}_+\|_2^2\big| \\
      &\le \|\bm{u}_+^{\mathrm{cl}} + \hat{\bm{u}}_+\|_2\,\|\bm{e}_+\|_2
       \le 2 R_+ \|\bm{e}_+\|_2,
\end{aligned}
\end{equation*}
and taking $L^2(\Omega)$ norms produces $\|\mathrm{Var}[u_{M, P}^{\mathrm{cl}}] - \mathrm{Var}[\hat{u}_{M, P}]\|_{L^2(\Omega)} \le 2 R_+ \sqrt{E_+(t)}$.

Considering spatial covariance kernels $C_a(x, x') = \langle \bm{u}_+^{\mathrm{cl}}(x, t), \bm{u}_+^{\mathrm{cl}}(x', t) \rangle_{\ell^2}$ and $C_b(x, x') = \langle \hat{\bm{u}}_+(x, t), \hat{\bm{u}}_+(x', t) \rangle_{\ell^2}$, adding and subtracting $\langle \bm{u}_+^{\mathrm{cl}}(x, t), \hat{\bm{u}}_+(x', t) \rangle_{\ell^2}$ implies $|C_a(x, x') - C_b(x, x')| \le R_+ (\|\bm{e}_+(x')\|_2 + \|\bm{e}_+(x)\|_2)$; integrating $(s + r)^2 \le 2s^2 + 2r^2$ over $\Omega \times \Omega$ gives $\|C_a - C_b\|_{L^2(\Omega \times \Omega)} \le 2\sqrt{L}\,R_+\sqrt{E_+(t)}$. Next, viewing $U_+$ and $\widehat{U}_+$ as the Hilbert--Schmidt operators $\ell^2(\mathcal{J}_{M, P}\setminus\{\bm{0}\}) \to L^2(\Omega)$ with kernels $u_{\bm{\alpha}}^{\mathrm{cl}}(\cdot, t)$ and $\hat{u}_{\bm{\alpha}}(\cdot, t)$ satisfies $C_a - C_b = U_+(U_+ - \widehat{U}_+)^* + (U_+ - \widehat{U}_+)\widehat{U}_+^*$, so the trace-norm inequality $\|AB\|_1 \le \|A\|_{\mathrm{HS}}\|B\|_{\mathrm{HS}}$ establishes $\|C_a - C_b\|_1 \le (\|U_+\|_{\mathrm{HS}} + \|\widehat{U}_+\|_{\mathrm{HS}})\sqrt{E_+(t)}$ without $R_+$, and $|\mathrm{Var}[\langle f, u_{M, P}^{\mathrm{cl}}\rangle] - \mathrm{Var}[\langle f, \hat{u}_{M, P}\rangle]| = |\langle (C_a - C_b)f, f\rangle| \le \|f\|_{L^2(\Omega)}^2 \|C_a - C_b\|_1$.

Finally, coupling $u_{M, P}^{\mathrm{cl}}$ and $\hat{u}_{M, P}$ synchronously through shared Gaussian coordinates $\bm{\xi}$ yields
\begin{equation*}
\begin{aligned}
    W_2^2\big(\mathcal{L}(u_{M, P}^{\mathrm{cl}}(x, t)),\, \mathcal{L}(\hat{u}_{M, P}(x, t))\big)
      &\le \mathbb{E}\big[\big|u_{M, P}^{\mathrm{cl}}(x, t) - \hat{u}_{M, P}(x, t)\big|^2\big] \\
      &= \sum_{\bm{\alpha} \in \mathcal{J}_{M, P}} e_{\bm{\alpha}}(x, t)^2.
\end{aligned}
\end{equation*}
Integrating over $\Omega$ establishes both the integrated pointwise $W_2^2$ bound and the Hilbert-space $W_{2, L^2(\Omega)}^2 \le E(t)$ inequality in Eq.~\eqref{eq:uq_bounds}, while Cauchy--Schwarz gives $\tfrac{1}{L}\int_\Omega W_1(\mathcal{L}(u_{M, P}^{\mathrm{cl}}(x, t)),\, \mathcal{L}(\hat{u}_{M, P}(x, t)))\,\mathrm{d}x \le \sqrt{E(t)/L}$.
\end{proof}

\begin{proof}[Proof of Theorem~\ref{thm:small_noise_stability}]
We derive a $\sigma$-independent energy estimate for the rescaled error system and combine it with one-dimensional periodic Gagliardo--Nirenberg interpolation to obtain uniform relative variance control. Write $v_{\bm{\alpha}}^\sigma = \sigma^{-|\bm{\alpha}|} u_{\bm{\alpha}}^{\mathrm{cl}, \sigma}$ alongside $\hat{v}_{\bm{\alpha}}^\sigma = \sigma^{-|\bm{\alpha}|} \hat{u}_{\bm{\alpha}}^\sigma$ and $\tilde{e}_{\bm{\gamma}}^\sigma = v_{\bm{\gamma}}^\sigma - \hat{v}_{\bm{\gamma}}^\sigma$. By Eq.~\eqref{eq:lifted_ansatz}, $\tilde{e}_{\bm{\gamma}}^\sigma(x, 0) = 0$ for $|\bm{\gamma}| \ge 1$ and $\tilde{e}_{\bm{0}}^\sigma(x, 0) = u_0(x) - \mathcal{I}_{N_s}[u_0](x)$, giving $\widetilde{E}(0) \equiv \sum_{\bm{\gamma} \in \mathcal{J}_{M, P}} \|\tilde{e}_{\bm{\gamma}}^\sigma(\cdot, 0)\|_{L^2(\Omega)}^2 = \|u_0 - \mathcal{I}_{N_s}[u_0]\|_{L^2(\Omega)}^2$. Subtracting Eq.~\eqref{eq:rescaled_residual} from the rescaled closed system produces
\begin{equation*}
\begin{aligned}
    \partial_t \tilde{e}_{\bm{\gamma}}^\sigma
      &= \mathcal{A}\tilde{e}_{\bm{\gamma}}^\sigma
       + \big(\mathcal{N}_{\bm{\gamma}}^{(\sigma)}(v^\sigma) - \mathcal{N}_{\bm{\gamma}}^{(\sigma)}(\hat{v}^\sigma)\big) \\
      &\quad + \mathbf{1}_{\{g(u)=u\}}(S_\psi \tilde{e}^\sigma)_{\bm{\gamma}} - \widetilde{\mathcal{R}}_{\bm{\gamma}}^\sigma,
\end{aligned}
\end{equation*}
where the additive forcing difference vanishes and the linear multiplicative term satisfies $\sigma^{-|\bm{\gamma}|}\cdot\sigma(u_{\bm{\gamma}-\bm{\epsilon}_m}^{\mathrm{cl},\sigma} - \hat{u}_{\bm{\gamma}-\bm{\epsilon}_m}^\sigma) = \tilde{e}_{\bm{\gamma}-\bm{\epsilon}_m}^\sigma$ for $|\bm{\gamma}| \ge 1$, removing all $\sigma$ dependence from $S_\psi \tilde{e}^\sigma$. Testing with $2\tilde{e}_{\bm{\gamma}}^\sigma$ in $L^2(\Omega)$ and summing over $\bm{\gamma} \in \mathcal{J}_{M, P}$ gives $2\langle \mathcal{A}\tilde{e}^\sigma, \tilde{e}^\sigma\rangle \le -2\nu_0 \sum_{\bm{\gamma}}\|\partial_x \tilde{e}_{\bm{\gamma}}^\sigma\|_{L^2}^2 + 2C_{\mathcal{A}}\widetilde{E}(t)$ along with $2\langle S_\psi \tilde{e}^\sigma, \tilde{e}^\sigma\rangle \le 2\sqrt{P}\,Q_\psi \widetilde{E}(t)$ (as in Proposition~\ref{prop:stability} without $\sigma$), and $-2\langle \widetilde{\mathcal{R}}^\sigma, \tilde{e}^\sigma\rangle \le \widetilde{E}(t) + \sum_{\bm{\gamma}} \|\widetilde{\mathcal{R}}_{\bm{\gamma}}^\sigma\|_{L^2}^2$.

For nonlinear drifts at fixed $(M, P)$, Proposition~\ref{prop:triple} ensures $|\bm{\alpha}| + |\bm{\beta}| - |\bm{\gamma}| \in 2\mathbb{N}_0$, so every $\sigma$-factor obeys $0 < \sigma^{|\bm{\alpha}| + |\bm{\beta}| - |\bm{\gamma}|} \le \max(1, \sigma_*^{2P}) = 1$ (since $\sigma_* \le 1$). In Burgers, symmetrizing $C_{\bm{\alpha}\bm{\beta}\bm{\gamma}} = C_{\bm{\beta}\bm{\alpha}\bm{\gamma}}$ and integrating by parts give $2\langle \mathcal{B}(v_{\bm{\alpha}}^\sigma, v_{\bm{\beta}}^\sigma) - \mathcal{B}(\hat{v}_{\bm{\alpha}}^\sigma, \hat{v}_{\bm{\beta}}^\sigma), \tilde{e}_{\bm{\gamma}}^\sigma\rangle = \langle \tilde{e}_{\bm{\alpha}}^\sigma v_{\bm{\beta}}^\sigma + \hat{v}_{\bm{\alpha}}^\sigma \tilde{e}_{\bm{\beta}}^\sigma,\, \partial_x \tilde{e}_{\bm{\gamma}}^\sigma\rangle$; using $\max(\|v_{\bm{\alpha}}^\sigma\|_{L^\infty},\, \|\hat{v}_{\bm{\alpha}}^\sigma\|_{L^\infty}) \le M_v$ and Young's inequality absorbs $\nu_0 \sum_{\bm{\gamma}} \|\partial_x \tilde{e}_{\bm{\gamma}}^\sigma\|_{L^2}^2$, leaving $\widetilde{C}_{\mathcal{N}}\widetilde{E}(t)$ with $\widetilde{C}_{\mathcal{N}}$ scaling as $M_v^2 / \nu_0$ independently of $\sigma$. For truncated-cubic Allen--Cahn $\mathcal{C}_P$, every double-triple coefficient carries $\sigma^{|\bm{\alpha}| + |\bm{\delta}| + |\bm{\eta}| - |\bm{\gamma}|} \le 1$ by two applications of Proposition~\ref{prop:triple}, and $L^\infty$ bounds $\le M_v$ bound the reaction difference by $\widetilde{C}_{\mathcal{N}}\widetilde{E}(t)$ independently of $\sigma$. Summing yields
\begin{equation*}
\begin{aligned}
    \frac{\mathrm{d}}{\mathrm{d}t}\widetilde{E}(t)
      &+ \nu_0 \sum_{\bm{\gamma} \in \mathcal{J}_{M, P}} \|\partial_x \tilde{e}_{\bm{\gamma}}^\sigma(\cdot, t)\|_{L^2(\Omega)}^2 \\
      &\le \widetilde{\Lambda}_* \widetilde{E}(t) + \sum_{\bm{\gamma} \in \mathcal{J}_{M, P}} \|\widetilde{\mathcal{R}}_{\bm{\gamma}}^\sigma(\cdot, t)\|_{L^2(\Omega)}^2,
\end{aligned}
\end{equation*}
with $\widetilde{\Lambda}_* = 2C_{\mathcal{A}} + 2\sqrt{P}\,Q_\psi + 1 + \widetilde{C}_{\mathcal{N}}$ independent of $\sigma \in (0, \sigma_*]$. Gr\"onwall's inequality gives $\sup_{t \in [0, T]} \widetilde{E}(t) \le e^{\widetilde{\Lambda}_* T}\mathcal{E}_{\mathrm{res}}^2$, and integrating over $[0, T]$ gives $\nu_0 \int_0^T \sum_{\bm{\gamma}}\|\partial_x \tilde{e}_{\bm{\gamma}}^\sigma\|_{L^2}^2\,\mathrm{d}s \le (1 + \widetilde{\Lambda}_* T e^{\widetilde{\Lambda}_* T})\mathcal{E}_{\mathrm{res}}^2$, which establishes Eq.~\eqref{eq:rescaled_energy_stab} with $C_* = (2 + \widetilde{\Lambda}_* T)e^{\widetilde{\Lambda}_* T}$.

For 1D periodic Gagliardo--Nirenberg interpolation, for any $w \in H_{\mathrm{per}}^1([0, L))$ and $t \in [0, T]$, the mean-value theorem chooses $x_0 \in [0, L)$ with $w(x_0)^2 = \tfrac{1}{L}\|w\|_{L^2(\Omega)}^2$, whence $w(x)^2 = w(x_0)^2 + \int_{x_0}^x 2w(y)\partial_x w(y)\,\mathrm{d}y \le \tfrac{1}{L}\|w\|_{L^2(\Omega)}^2 + 2\|w\|_{L^2(\Omega)}\|\partial_x w\|_{L^2(\Omega)}$ for every $x \in [0, L)$. Multiplying by $w(x)^2$, integrating over $\Omega \times [0, T]$, and applying Cauchy--Schwarz in time give
\begin{equation*}
\begin{aligned}
    \|w\|_{L^4(\Omega \times [0, T])}^4
      &\le \frac{T}{L}\Bigl(\sup_{t \in [0, T]}\|w(\cdot, t)\|_{L^2(\Omega)}^2\Bigr)^2 \\
      &\quad + 2\sqrt{T}\Bigl(\sup_{t \in [0, T]}\|w(\cdot, t)\|_{L^2(\Omega)}^2\Bigr)^{3/2}\Bigl(\int_0^T \|\partial_x w(\cdot, t)\|_{L^2(\Omega)}^2\,\mathrm{d}t\Bigr)^{1/2}.
\end{aligned}
\end{equation*}
Inserting Eq.~\eqref{eq:rescaled_energy_stab} yields Eq.~\eqref{eq:gn_l4_bound} with $C_{\mathrm{GN}} = T/L + 2\sqrt{T/\nu_0}$. Applying the algebraic estimate of Proposition~\ref{prop:scaling} (Step~3) at each fixed $\sigma \in (0, \sigma_*]$ with $\delta = C_{\mathrm{GN}}^{1/4}\sqrt{C_*}\,\mathcal{E}_{\mathrm{res}}$ and $M_{v, 4} = (LT)^{1/4} M_v$ (using $\|V_\sigma^{\mathrm{cl}}\|_{L^2(\mathcal{D})} \ge c_0 \sigma^2$ and $\sigma^{2(k-1)} \le 1$ for $\sigma_* \le 1$) establishes Eq.~\eqref{eq:small_noise_relvar_res} with $\sigma$-independent $C_1 = 2(J-1)(LT)^{1/4} M_v C_{\mathrm{GN}}^{1/4}\sqrt{C_*} / c_0$ and $C_2 = (J-1) C_{\mathrm{GN}}^{1/2} C_* / c_0$.
\end{proof}

\begin{proof}[Proof of Corollary~\ref{cor:linear_aposteriori_var}]
For part~(i), set $z_{\bm{\alpha}}^\sigma = \sigma^{|\bm{\alpha}| - 1} v_{\bm{\alpha}}^\sigma$ and $\hat{z}_{\bm{\alpha}}^\sigma = \sigma^{|\bm{\alpha}| - 1} \hat{v}_{\bm{\alpha}}^\sigma$ for $\bm{\alpha} \in \mathcal{J}_{M, P} \setminus \{\bm{0}\}$, collecting $J - 1$ components into $\bm{z}_\sigma$ and $\hat{\bm{z}}_\sigma$. By definition of $v_{\bm{\alpha}}^\sigma = \sigma^{-|\bm{\alpha}|} u_{\bm{\alpha}}^{\mathrm{cl}, \sigma}$, we have $V_\sigma^{\mathrm{cl}}(x, t) = \sigma^2 \|\bm{z}_\sigma(x, t)\|_{\ell^2}^2$ and $\widehat{V}_\sigma(x, t) = \sigma^2 \|\hat{\bm{z}}_\sigma(x, t)\|_{\ell^2}^2$. Since $\sigma \in (0, 1]$ and $|\bm{\alpha}| \ge 1$, uniform $L^\infty$ boundedness implies $\|\bm{z}_\sigma(x, t)\|_{\ell^2} \le \sqrt{J - 1}\, M_v$ and $\|\hat{\bm{z}}_\sigma(x, t)\|_{\ell^2} \le \sqrt{J - 1}\, M_v$ almost everywhere on $\mathcal{D}$. Writing
\begin{equation*}
\begin{aligned}
    \big|\widehat{V}_\sigma(x, t) - V_\sigma^{\mathrm{cl}}(x, t)\big|
      &= \sigma^2 \big|\|\hat{\bm{z}}_\sigma\|_{\ell^2}^2 - \|\bm{z}_\sigma\|_{\ell^2}^2\big| \\
      &\le \sigma^2 \big(\|\hat{\bm{z}}_\sigma\|_{\ell^2} + \|\bm{z}_\sigma\|_{\ell^2}\big)\, \|\bm{z}_\sigma - \hat{\bm{z}}_\sigma\|_{\ell^2}
       \le 2\sigma^2 \sqrt{J - 1}\, M_v\, \|\tilde{\bm{e}}^\sigma\|_{\ell^2},
\end{aligned}
\end{equation*}
where $\|\bm{z}_\sigma - \hat{\bm{z}}_\sigma\|_{\ell^2} \le (\sum_{|\bm{\alpha}|\ge 1} |\tilde{e}_{\bm{\alpha}}^\sigma|^2)^{1/2} \le \|\tilde{\bm{e}}^\sigma\|_{\ell^2}$, squaring and integrating over $\mathcal{D} \subset \Omega \times [0, T]$ gives
\begin{equation*}
\begin{aligned}
    \big\|\widehat{V}_\sigma - V_\sigma^{\mathrm{cl}}\big\|_{L^2(\mathcal{D})}^2
      &\le 4\sigma^4 (J - 1) M_v^2 \int_0^T \sum_{\bm{\gamma} \in \mathcal{J}_{M, P}} \|\tilde{e}_{\bm{\gamma}}^\sigma(\cdot, t)\|_{L^2(\Omega)}^2\,\mathrm{d}t \\
      &\le 4\sigma^4 (J - 1) M_v^2 T C_* \mathcal{E}_{\mathrm{res}}^2,
\end{aligned}
\end{equation*}
by Theorem~\ref{thm:small_noise_stability} (Eq.~\eqref{eq:rescaled_energy_stab}). Taking square roots and dividing by $\|V_\sigma^{\mathrm{cl}}\|_{L^2(\mathcal{D})} \ge c_0 \sigma^2$ cancels $\sigma^2$ and proves Eq.~\eqref{eq:linear_small_noise_relvar}.

For part~(ii), if $\|\widehat{V}_\sigma - V_\sigma^{\mathrm{cl}}\|_{L^2(\mathcal{D})} \le \delta_V$ and $\|\widehat{V}_\sigma\|_{L^2(\mathcal{D})} > \delta_V$, the reverse triangle inequality gives $\|V_\sigma^{\mathrm{cl}}\|_{L^2(\mathcal{D})} \ge \|\widehat{V}_\sigma\|_{L^2(\mathcal{D})} - \|\widehat{V}_\sigma - V_\sigma^{\mathrm{cl}}\|_{L^2(\mathcal{D})} \ge \|\widehat{V}_\sigma\|_{L^2(\mathcal{D})} - \delta_V > 0$, directly establishing Eq.~\eqref{eq:aposteriori_relvar}.
\end{proof}

\subsection{Non-Degeneracy and Error Decomposition}
\label{app:proofs_decomp}

\begin{lemma}[Non-Degeneracy of the Leading Stochastic Response]
\label{lem:non_degeneracy}
Assume the setting of Theorem~\ref{thm:small_noise_stability} on a measurable space--time region $\mathcal{D} \subset \Omega \times (0, T]$ for $\sigma \in (0, \sigma_*]$. Suppose there exist a coordinate index $m \in \{1, \dots, M\}$ and a limiting field $w_m \in L^4(\mathcal{D})$ satisfying $\|w_m\|_{L^4(\mathcal{D})} > 0$ such that $\|v_{\bm{\epsilon}_m}^\sigma - w_m\|_{L^4(\mathcal{D})} \to 0$ as $\sigma \to 0^+$. Then there exists $\sigma_0 \in (0, \sigma_*]$ such that for all $\sigma \in (0, \sigma_0]$,
\begin{equation}
\begin{aligned}
    \big\|A_1^\sigma\big\|_{L^2(\mathcal{D})}
      &\ge \frac{1}{4}\|w_m\|_{L^4(\mathcal{D})}^2, \qquad \text{and hence} \\
    \big\|V_\sigma^{\mathrm{cl}}\big\|_{L^2(\mathcal{D})}
      &\ge \sigma^2 \big\|A_1^\sigma\big\|_{L^2(\mathcal{D})} \ge \frac{1}{4}\sigma^2 \|w_m\|_{L^4(\mathcal{D})}^2.
\end{aligned}
    \label{eq:non_degeneracy}
\end{equation}
\end{lemma}

\begin{proof}[Proof of Lemma~\ref{lem:non_degeneracy}]
Since $A_1^\sigma = \sum_{|\bm{\alpha}|=1} (v_{\bm{\alpha}}^\sigma)^2 \ge (v_{\bm{\epsilon}_m}^\sigma)^2 \ge 0$ and $V_\sigma^{\mathrm{cl}} = \sum_{k=1}^P \sigma^{2k} A_k^\sigma \ge \sigma^2 A_1^\sigma \ge 0$ pointwise on $\mathcal{D}$, taking the $L^2(\mathcal{D})$ norm yields
\begin{equation*}
\begin{aligned}
    \big\|A_1^\sigma\big\|_{L^2(\mathcal{D})}
      &\ge \big\|(v_{\bm{\epsilon}_m}^\sigma)^2\big\|_{L^2(\mathcal{D})}
       = \big\|v_{\bm{\epsilon}_m}^\sigma\big\|_{L^4(\mathcal{D})}^2, \\
    \big\|V_\sigma^{\mathrm{cl}}\big\|_{L^2(\mathcal{D})}
      &\ge \sigma^2 \big\|A_1^\sigma\big\|_{L^2(\mathcal{D})}.
\end{aligned}
\end{equation*}
Because $\|v_{\bm{\epsilon}_m}^\sigma - w_m\|_{L^4(\mathcal{D})} \to 0$ as $\sigma \to 0^+$ and $\|w_m\|_{L^4(\mathcal{D})} > 0$, there exists $\sigma_0 \in (0, \sigma_*]$ such that $\|v_{\bm{\epsilon}_m}^\sigma - w_m\|_{L^4(\mathcal{D})} \le \tfrac{1}{2}\|w_m\|_{L^4(\mathcal{D})}$ for every $\sigma \in (0, \sigma_0]$. Applying the reverse triangle inequality in $L^4(\mathcal{D})$ gives $\|v_{\bm{\epsilon}_m}^\sigma\|_{L^4(\mathcal{D})} \ge \|w_m\|_{L^4(\mathcal{D})} - \|v_{\bm{\epsilon}_m}^\sigma - w_m\|_{L^4(\mathcal{D})} \ge \tfrac{1}{2}\|w_m\|_{L^4(\mathcal{D})}$, so squaring establishes Eq.~\eqref{eq:non_degeneracy}.
\end{proof}

\begin{proof}[Proof of Proposition~\ref{prop:non_equiv}]
By Cameron--Martin orthogonality, $\mathbb{E}[(u_{M, P}^{\mathrm{cl}} - \hat{u}_{M, P})^2] = e_{\bm{0}}^2 + \sum_{\bm{\alpha}\neq \bm{0}} e_{\bm{\alpha}}^2 = e_{\bm{0}}^2 + e_+^2$, so spatial integration over $\Omega$ establishes Eq.~\eqref{eq:sol_fluc_orth}. Next, writing $\hat{u}_{\bm{\alpha}} = u_{\bm{\alpha}}^{\mathrm{cl}} - e_{\bm{\alpha}}$ in $\widehat{V} - V = \sum_{\bm{\alpha}\neq\bm{0}} (\hat{u}_{\bm{\alpha}}^2 - (u_{\bm{\alpha}}^{\mathrm{cl}})^2)$ gives $|\widehat{V} - V| = |\sum_{\bm{\alpha}\neq\bm{0}} (e_{\bm{\alpha}}^2 - 2u_{\bm{\alpha}}^{\mathrm{cl}} e_{\bm{\alpha}})| \le 2\sqrt{V}\,e_+ + e_+^2$ pointwise by Cauchy--Schwarz. Dividing by $V(x, t) > 0$ establishes $|\widehat{V} - V| / V \le 2\varrho_+ + \varrho_+^2$. Integrating over $\mathcal{D}$ via Cauchy--Schwarz $\int_{\mathcal{D}} \sqrt{V}\,e_+ \le \|V\|_{L^1(\mathcal{D})}^{1/2}\|e_+\|_{L^2(\mathcal{D})}$ and dividing by $\|V\|_{L^1(\mathcal{D})} > 0$ yields $\|\widehat{V} - V\|_{L^1(\mathcal{D})} / \|V\|_{L^1(\mathcal{D})} \le 2\bar{\varrho}_+ + \bar{\varrho}_+^2$, while applying the pointwise bound $|\widehat{V} - V| \le 2R_+ e_+$ in $L^2(\mathcal{D})$ gives $\|\widehat{V} - V\|_{L^2(\mathcal{D})} / \|V\|_{L^2(\mathcal{D})} \le 2R_+\|e_+\|_{L^2(\mathcal{D})} / \|V\|_{L^2(\mathcal{D})}$.

Finally, for $u_\sigma = m + \sigma Z$ satisfying $\|m\|_{L^2(\Omega)} = 1$ at fixed $t$ (or in $L^2(\Omega \times [0, T])$) with $\mathbb{E}[Z] = 0$ and $\|Z\|_{L^2(\Omega \times \mathcal{W})} = 1$ alongside $\hat{u}_\sigma = m$, we have $\mathbb{E}[\hat{u}_\sigma] = m = \mathbb{E}[u_\sigma]$ together with $\|u_\sigma - \hat{u}_\sigma\|_{L^2(\Omega \times \mathcal{W})} = \sigma$ and $\|u_\sigma\|_{L^2(\Omega \times \mathcal{W})}^2 = 1 + \sigma^2$, so $\mathcal{E}_{\mathrm{sol}} = \sigma / (1 + \sigma^2)^{1/2} \to 0$ as $\sigma \to 0^+$ while $\mathrm{Var}[\hat{u}_\sigma] = 0$ leaves $\mathcal{E}_{\mathrm{var}} = 100\%$.
\end{proof}

\begin{proof}[Proof of Proposition~\ref{prop:error_decomp}]
(i) Because $(I - \Pi_{M, P}) u^{K_x}$ is $L^2(\mathcal{W})$-orthogonal to $\mathrm{span}\{H_{\bm{\alpha}} : \bm{\alpha} \in \mathcal{J}_{M, P}\}$ and $\Pi_{M, P} u^{K_x} - \hat{u}_{M, P}$ lies in that subspace, the Pythagorean theorem in $\mathcal{H}$ yields the first identity in Eq.~\eqref{eq:sol_decomp}; adding and subtracting $u_{M, P}^{\mathrm{cl}}$ and applying the triangle inequality gives the second bound. For Eq.~\eqref{eq:unified_closure_res}, replacing $-\mathcal{R}_{\bm{\gamma}}$ in Proposition~\ref{prop:stability} by $\Delta_{\bm{\gamma}}^{\mathrm{cl}} - \mathcal{R}_{\bm{\gamma}}$ gives the first bound, and setting $\mathcal{R}_{\bm{\gamma}} \equiv 0$ with zero initial error gives the second. Under conservative Burgers flux defects $\Delta_{\bm{\gamma}}^{\mathrm{cl}} = -\partial_x F_{\bm{\gamma}}$, integration by parts and Young's inequality give $2\langle -\partial_x F_{\bm{\gamma}}, e_{\bm{\gamma}} \rangle = 2\langle F_{\bm{\gamma}}, \partial_x e_{\bm{\gamma}} \rangle \le \nu_0 \|\partial_x e_{\bm{\gamma}}\|_{L^2}^2 + \nu_0^{-1} \|F_{\bm{\gamma}}\|_{L^2}^2$. Bounding Burgers convection via $\nu_0 \|\partial_x e\|_{L^2}^2 + (C_4(P)^4 R_2^2 / \nu_0)E(t)$ splits diffusion coercivity equally, replacing $\|\Delta_{\bm{\gamma}}^{\mathrm{cl}} - \mathcal{R}_{\bm{\gamma}}\|_{L^2}^2$ in Eq.~\eqref{eq:unified_closure_res} by $\nu_0^{-1}\|F_{\bm{\gamma}}\|_{L^2}^2 + \|\mathcal{R}_{\bm{\gamma}}\|_{L^2}^2$ and updating the Gr\"onwall exponent to $\Lambda_{\mathrm{stab}}' = 2C_{\mathcal{A}} + C_{\mathrm{noise}} + 1 + C_4(P)^4 R_2^2 / \nu_0$ (with $R_2 = \max(\|q\|_{L^\infty(\mathcal{D};\, L^2(\mathcal{W}))},\, \|v\|_{L^\infty(\mathcal{D};\, L^2(\mathcal{W}))})$ on $\mathcal{D} = \Omega \times [0, T]$).

(ii) Splitting $\mathcal{J}_\infty^{K_x} \setminus \{\bm{0}\}$ into $\mathcal{J}_\infty^{K_x} \setminus \mathcal{J}_{M, P}$ and $\mathcal{J}_{M, P} \setminus \{\bm{0}\}$ in Cameron--Martin variances a.e.\ gives Eq.~\eqref{eq:var_decomp}, while inserting $\pm\mathrm{Var}[u_{M, P}^{\mathrm{cl}}]$ isolates nonlinear closure and setting $C_{\mathrm{tail}} \equiv C_{\mathrm{true}} - C_{\mathrm{proj}}$ gives $\langle f, C_{\mathrm{tail}} f \rangle_{L^2(\Omega)} = \sum_{\bm{\alpha} \notin \mathcal{J}_{M, P}} |\langle f, u_{\bm{\alpha}} \rangle_{L^2(\Omega)}|^2 \ge 0$ and $\mathrm{Tr}(C_{\mathrm{tail}}) = \sum_{\bm{\alpha} \notin \mathcal{J}_{M, P}} \|u_{\bm{\alpha}}\|_{L^2(\Omega)}^2 = \int_\Omega (\mathrm{Var}[u^{K_x}] - \mathrm{Var}[q])\,\mathrm{d}x$.

(iii) For Eq.~\eqref{eq:bench1} with $K_x = 1, M = K_t \ge 2$, the multinomial theorem and Eq.~\eqref{eq:exact_modal_sol} sum order-$p$ modes to $u_{\mathrm{det}}^2 (\sigma^2 \varrho_{K_t}^2(t))^p / p!$. Subtracting $p = 1, \dots, P$ from $\mathrm{Var}[u] = u_{\mathrm{det}}^2(e^{\sigma^2 t} - 1)$ gives Eq.~\eqref{eq:trunc_split}, where both $\mathcal{E}_{\mathrm{basis}} \ge 0$ (since $\varrho_{K_t}^2(t) \le t$) and $\mathcal{E}_{\mathrm{order}} \ge 0$ are non-negative. By Eq.~\eqref{eq:time_basis}, $\mu_1(T) = \int_0^T T^{-1/2}\,\mathrm{d}s = \sqrt{T}$ and $\mu_i(T) = \sqrt{2/T}\int_0^T \cos((i-1)\pi s / T)\,\mathrm{d}s = 0$ for $i \ge 2$, so $\varrho_{K_t}^2(T) = T$ and $\mathcal{E}_{\mathrm{basis}}(x, T) \equiv 0$. Since $\mathbf{1}_{[0, t]} \in L^2(0, T)$ has cosine coefficients $\mu_i(t)$ ($k = i - 1$ for $i \ge 2$), Parseval's identity gives $0 \le t - \varrho_{K_t}^2(t) = \tfrac{2T}{\pi^2}\sum_{k=K_t}^\infty \sin^2(k\pi t/T)/k^2 \le \tfrac{2T}{\pi^2(K_t - 1)}$. Applying $e^{\sigma^2 t} - e^{\sigma^2 \varrho_{K_t}^2(t)} \le e^{\sigma^2 t}\sigma^2\big(t - \varrho_{K_t}^2(t)\big)$ and $\sum_{p=P+1}^\infty x^p / p! \le e^x x^{P+1}/(P+1)!$ at $x = \sigma^2 \varrho_{K_t}^2(t) \in [0, \sigma^2 t]$ completes the proof.
\end{proof}

\begin{proof}[Proof of Corollary~\ref{cor:end_to_end_closure}]
By Cameron--Martin orthogonality of $r_\perp = (I - \Pi_{M, P})u^{K_x}$ to $\mathcal{H}_{M, P} = \Pi_{M, P}\mathcal{H}$, we have
\begin{equation*}
    \big\|u^{K_x}(\cdot, t) - \hat{u}_{M, P}(\cdot, t)\big\|_{L^2(\Omega \times \mathcal{W})}^2
      = \big\|r_\perp(\cdot, t)\big\|_{L^2(\Omega \times \mathcal{W})}^2
       + \big\|q(\cdot, t) - \hat{u}_{M, P}(\cdot, t)\big\|_{L^2(\Omega \times \mathcal{W})}^2,
\end{equation*}
with deterministic initial condition giving $q(\cdot, 0) - \hat{u}_{M, P}(\cdot, 0) = u_0 - \mathcal{I}_{N_s}[u_0]$. For every retained index $\bm{\gamma} \in \mathcal{J}_{M, P}$ and active mode $m \le M$ with $\gamma_m \ge 1$, the shifted multi-index $\bm{\gamma} - \bm{\epsilon}_m$ also belongs to $\mathcal{J}_{M, P}$, so the lower-triangular It\^o forcing projection in Proposition~\ref{prop:propagator} satisfies $g_{\bm{\gamma} - \bm{\epsilon}_m} = q_{\bm{\gamma} - \bm{\epsilon}_m}$ for $g(u) = u$ (and $g_{\bm{\gamma} - \bm{\epsilon}_m} = \delta_{\bm{\gamma} - \bm{\epsilon}_m, \bm{0}} = g_{\bm{\gamma} - \bm{\epsilon}_m}^{\mathrm{cl}}$ for $g(u) = 1$) identically with zero omitted-mode forcing defect.

For viscous Burgers, the total closure defect takes the conservative flux form $\Delta^{\mathrm{cl}} = -\partial_x F^{\mathrm{cl}}$ with $F^{\mathrm{cl}} = \tfrac{1}{2}\Pi_{M, P}((u^{K_x})^2 - q^2) = \tfrac{1}{2}\Pi_{M, P}((u^{K_x} + q)r_\perp)$. By Parseval's identity, $L^2(\mathcal{W})$-contractivity of $\Pi_{M, P}$, and Cauchy--Schwarz in $L^2(\mathcal{W})$,
\begin{equation*}
\begin{aligned}
    \sum_{\bm{\gamma} \in \mathcal{J}_{M, P}} \big|F_{\bm{\gamma}}^{\mathrm{cl}}(x, s)\big|^2
      &\le \frac{1}{4}\mathbb{E}\big[|u^{K_x} + q|^2\,|r_\perp|^2\big]
       \le \frac{1}{4}\|u^{K_x} + q\|_{L^4(\mathcal{W})}^2\,\|r_\perp\|_{L^4(\mathcal{W})}^2 \\
      &\le R_4^2\,\|r_\perp(x, s)\|_{L^4(\mathcal{W})}^2,
\end{aligned}
\end{equation*}
since $\|u^{K_x} + q\|_{L^4(\mathcal{W})} \le 2R_4$. Integrating over $\Omega$ and substituting into the conservative $H^{-1}$ flux form of Eq.~\eqref{eq:unified_closure_res} derived in the proof of Proposition~\ref{prop:error_decomp} yields Eq.~\eqref{eq:e2e_burgers}.

For truncated-cubic Allen--Cahn, linear reaction cancels identically ($\Pi_{M, P}(u^{K_x}) - q = 0$), leaving
\begin{equation*}
    \Delta^{\mathrm{cl}}
      = -\Pi_{M, P}\!\Big(\big((u^{K_x})^2 + u^{K_x}q + q^2\big)r_\perp\Big) - \Delta_P(q),
\end{equation*}
where $\Delta_P(q) = \Pi_{M, P}(q^3) - \mathcal{C}_P(q)$. Applying $(a + b)^2 \le 2a^2 + 2b^2$ together with $L^2(\mathcal{W})$-contractivity of $\Pi_{M, P}$ and H\"older's inequality with exponents $(3/2, 3)$ yields
\begin{equation*}
\begin{aligned}
    \big\|\Delta^{\mathrm{cl}}(x, s)\big\|_{L^2(\mathcal{W})}^2
      &\le 2\,\big\|(u^{K_x})^2 + u^{K_x}q + q^2\big\|_{L^3(\mathcal{W})}^2\,\|r_\perp(x, s)\|_{L^6(\mathcal{W})}^2
       + 2\,\big\|\Delta_P(q(x, s))\big\|_{L^2(\mathcal{W})}^2 \\
      &\le 18 R_6^4\,\|r_\perp(x, s)\|_{L^6(\mathcal{W})}^2
       + 8\cdot 3^P R_6^2\,D_P(q(x, s)),
\end{aligned}
\end{equation*}
where the first term uses $\|(u^{K_x})^2 + u^{K_x}q + q^2\|_{L^3(\mathcal{W})} \le \|u^{K_x}\|_{L^6}^2 + \|u^{K_x}\|_{L^6}\|q\|_{L^6} + \|q\|_{L^6}^2 \le 3R_6^2$, and the second applies the hypercontractive bound of Remark~\ref{rem:variational_closure}, $\|\Delta_P(q)\|_{L^2(\mathcal{W})} \le 2\cdot 3^{P/2}\|q\|_{L^4(\mathcal{W})}\sqrt{D_P(q)}$, alongside $\|q\|_{L^4(\mathcal{W})} \le \|q\|_{L^6(\mathcal{W})} \le R_6$. Integrating over $\Omega$ and applying $\|\Delta^{\mathrm{cl}} - \mathcal{R}\|_{L^2}^2 \le 2\|\Delta^{\mathrm{cl}}\|_{L^2}^2 + 2\|\mathcal{R}\|_{L^2}^2$ inside Eq.~\eqref{eq:unified_closure_res} establishes Eq.~\eqref{eq:e2e_allencahn}. Setting $\mathcal{R} \equiv 0$ and $\mathcal{I}_{N_s}[u_0] = u_0$ yields the closed-system-to-SPDE bounds.
\end{proof}

\subsection{Compression Amplification and Nonlinear Burgers Stability}
\label{app:proofs_compression}

\begin{proof}[Proof of Proposition~\ref{prop:compression_amp}]
Multiplying $\partial_t w + \partial_x(\bar{u} w) = \nu \partial_{xx} w + f$ by $w$ in $L^2(\mathbb{T}_L)$ and integrating over $[0, L)$ under periodic boundary conditions gives
\begin{equation*}
\begin{aligned}
    \frac{1}{2}\frac{\mathrm{d}}{\mathrm{d}t}\|w(\cdot, t)\|_{L^2(\mathbb{T}_L)}^2
      &+ \nu \|\partial_x w(\cdot, t)\|_{L^2(\mathbb{T}_L)}^2 \\
      &= -\int_{\mathbb{T}_L} w\,\partial_x(\bar{u} w)\,\mathrm{d}x
        + \int_{\mathbb{T}_L} f w\,\mathrm{d}x.
\end{aligned}
\end{equation*}
Integrating by parts on $\mathbb{T}_L$ yields $\int_{\mathbb{T}_L} w\,\partial_x(\bar{u} w)\,\mathrm{d}x = \int_{\mathbb{T}_L} (\partial_x \bar{u}) w^2\,\mathrm{d}x + \tfrac{1}{2}\int_{\mathbb{T}_L} \bar{u}\,\partial_x(w^2)\,\mathrm{d}x = \tfrac{1}{2}\int_{\mathbb{T}_L} (\partial_x \bar{u}) w^2\,\mathrm{d}x$. Hence
\begin{equation*}
\begin{aligned}
    -\int_{\mathbb{T}_L} w\,\partial_x(\bar{u} w)\,\mathrm{d}x
      &= \frac{1}{2}\int_{\mathbb{T}_L} (-\partial_x \bar{u}) w^2\,\mathrm{d}x \\
      &\le \frac{1}{2}\|(-\partial_x \bar{u}(\cdot, t))_+\|_{L^\infty(\mathbb{T}_L)}\, \|w(\cdot, t)\|_{L^2(\mathbb{T}_L)}^2
       = \frac{1}{2} g(t) \|w(\cdot, t)\|_{L^2(\mathbb{T}_L)}^2.
\end{aligned}
\end{equation*}
Dropping the non-negative viscous dissipation $\nu \|\partial_x w\|_{L^2}^2 \ge 0$ and applying Cauchy--Schwarz to $\langle f, w \rangle$ gives, for $\|w\|_\delta \equiv (\|w\|_{L^2}^2 + \delta^2)^{1/2}$ ($\delta > 0$), $\tfrac{\mathrm{d}}{\mathrm{d}t}\|w\|_\delta \le \tfrac{1}{2} g(t)\|w\|_\delta + \|f\|_{L^2}$. Multiplying by the integrating factor $\exp(-\Gamma(t)/2)$, integrating over $[0, t]$, and letting $\delta \downarrow 0^+$ establishes Eq.~\eqref{eq:compression_amp}.
\end{proof}

\begin{proof}[Proof of Proposition~\ref{prop:nonlinear_compression}]
We first exploit Feldheim symmetry to derive an exact symmetric error advection identity and Gr\"onwall bound, then apply Weyl's eigenvalue inequality to compare $\Gamma_J(T)$ with $\Gamma_{\mathrm{det}}(T)$. Symmetry $C_{\bm{\alpha}\bm{\beta}\bm{\gamma}} = C_{\bm{\beta}\bm{\alpha}\bm{\gamma}}$ in Eq.~\eqref{eq:feldheim_1d} gives $A_{\bm{\gamma}\bm{\beta}}(\bm{Z}) = A_{\bm{\beta}\bm{\gamma}}(\bm{Z})$ and yields
\begin{equation*}
\begin{aligned}
    F_{\bm{\gamma}}(\bm{U}) - F_{\bm{\gamma}}(\widehat{\bm{U}})
      &= \frac{1}{2}\sum_{\bm{\alpha}, \bm{\beta} \in \mathcal{J}_{M, P}} C_{\bm{\alpha}\bm{\beta}\bm{\gamma}} \big((U_{\bm{\alpha}} - \widehat{U}_{\bm{\alpha}})\widehat{U}_{\bm{\beta}} + U_{\bm{\alpha}}(U_{\bm{\beta}} - \widehat{U}_{\bm{\beta}})\big) \\
      &= \sum_{\bm{\beta} \in \mathcal{J}_{M, P}} \Bigl(\sum_{\bm{\alpha} \in \mathcal{J}_{M, P}} C_{\bm{\alpha}\bm{\beta}\bm{\gamma}} Z_{\bm{\alpha}}\Bigr) E_{\bm{\beta}}
       = (\bm{A}(\bm{Z})\bm{E})_{\bm{\gamma}}.
\end{aligned}
\end{equation*}
Subtracting Eq.~\eqref{eq:rescaled_residual} (multiplied by $\sigma^{|\bm{\gamma}|}$) from the closed Burgers system $\partial_t \bm{U} + \partial_x \bm{F}(\bm{U}) = \nu \partial_{xx}\bm{U} + \sigma \bm{g}_\psi(\bm{U})$ (where $\bm{g}_\psi(\bm{U}) = \bm{S}_\psi \bm{U}$ for $g(u)=u$ and is state-independent, canceling in $\bm{U} - \widehat{\bm{U}}$, for $g(u)=1$) therefore gives the exact nonlinear modal error equation $\partial_t \bm{E} + \partial_x(\bm{A}(\bm{Z})\bm{E}) = \nu \partial_{xx}\bm{E} + \sigma \bm{S}_\psi \bm{E} - \bm{\mathcal{R}}$. Testing in $L^2(\mathbb{T}_L; \mathbb{R}^J)$ with $\bm{E}$ under periodic boundary conditions and using symmetry $\bm{A}(\bm{Z}) = \bm{A}(\bm{Z})^\top$ in $\bm{E}^\top \bm{A}(\bm{Z})\partial_x \bm{E} = \tfrac{1}{2}\partial_x(\bm{E}^\top \bm{A}(\bm{Z})\bm{E}) - \tfrac{1}{2}\bm{E}^\top (\partial_x \bm{A}(\bm{Z}))\bm{E}$ yield
\begin{equation*}
    \int_{\mathbb{T}_L} \bm{E}^\top \partial_x\big(\bm{A}(\bm{Z})\bm{E}\big)\,\mathrm{d}x = \frac{1}{2}\int_{\mathbb{T}_L} \bm{E}^\top \big(\partial_x \bm{A}(\bm{Z})\big)\bm{E}\,\mathrm{d}x,
\end{equation*}
since the exact derivative vanishes under periodic integration. Hence
\begin{equation*}
\begin{aligned}
    \frac{1}{2}\frac{\mathrm{d}}{\mathrm{d}t}\|\bm{E}(\cdot, t)\|_{L^2}^2 + \nu\|\partial_x \bm{E}(\cdot, t)\|_{L^2}^2
      &= \frac{1}{2}\int_{\mathbb{T}_L} \bm{E}^\top \big(-\partial_x \bm{A}(\bm{Z})\big)\bm{E}\,\mathrm{d}x \\
      &\quad + \sigma\langle (\operatorname{sym}\bm{S}_\psi)\bm{E}, \bm{E}\rangle_{L^2} - \langle \bm{\mathcal{R}}, \bm{E}\rangle_{L^2}.
\end{aligned}
\end{equation*}

Because $-\partial_x \bm{A}(\bm{Z}(x, t))$ is symmetric at almost every $(x, t)$, its Rayleigh quotient satisfies $\bm{E}^\top(-\partial_x \bm{A}(\bm{Z}))\bm{E} \le g_J(t)|\bm{E}|^2$ a.e.\ on $\mathbb{T}_L$, while $\sigma\langle (\operatorname{sym}\bm{S}_\psi)\bm{E}, \bm{E}\rangle_{L^2} \le \sigma \|\operatorname{sym}\bm{S}_\psi(\cdot, t)\|_{L^\infty_x, \mathrm{op}}\|\bm{E}\|_{L^2}^2$ and $-\langle \bm{\mathcal{R}}, \bm{E}\rangle_{L^2} \le \|\bm{\mathcal{R}}\|_{L^2}\|\bm{E}\|_{L^2}$. Dropping $\nu\|\partial_x \bm{E}\|_{L^2}^2 \ge 0$, setting $\|\bm{E}\|_\delta \equiv (\|\bm{E}\|_{L^2}^2 + \delta^2)^{1/2}$ ($\delta > 0$) so $\tfrac{\mathrm{d}}{\mathrm{d}t}\|\bm{E}\|_\delta \le b(t)\|\bm{E}\|_\delta + \|\bm{\mathcal{R}}\|_{L^2}$, applying Gr\"onwall's inequality with integrating factor $\exp(-\int_0^t b(r)\,\mathrm{d}r)$, and letting $\delta \downarrow 0^+$ establishes Eq.~\eqref{eq:nonlinear_compression_stab}.

For Eq.~\eqref{eq:gammaJ_perturbation}, $C_{\bm{0}\bm{\beta}\bm{\gamma}} = \delta_{\bm{\beta}\bm{\gamma}}$ splits $-\partial_x \bm{A}(\bm{Z}) = (-\partial_x u_{\mathrm{det}})\bm{I}_J - \bm{P}(x, t)$ with $\bm{P}(x, t) \equiv \partial_x(Z_{\bm{0}} - u_{\mathrm{det}})\bm{I}_J + \sum_{\bm{\alpha}\neq\bm{0}} (\partial_x Z_{\bm{\alpha}})\bm{C}_{\bm{\alpha}}$. By Weyl's eigenvalue inequality for symmetric matrices, $|\lambda_{\max}(-\partial_x \bm{A}(\bm{Z})) - (-\partial_x u_{\mathrm{det}})| \le \|\bm{P}(x, t)\|_{\mathrm{op}} \le |\partial_x(Z_{\bm{0}} - u_{\mathrm{det}})| + \sum_{\bm{\alpha}\neq\bm{0}} \|\bm{C}_{\bm{\alpha}}\|_{\mathrm{op}} |\partial_x Z_{\bm{\alpha}}|$ pointwise; taking $[\cdot]_+$ (since $|a_+ - b_+| \le |a - b|$) and taking essential suprema over $\mathbb{T}_L$ gives $|g_J(t) - g_{\mathrm{det}}(t)| \le \|\partial_x(Z_{\bm{0}} - u_{\mathrm{det}})(\cdot, t)\|_{L^\infty} + \sum_{\bm{\alpha}\neq\bm{0}} \|\bm{C}_{\bm{\alpha}}\|_{\mathrm{op}}\|\partial_x Z_{\bm{\alpha}}(\cdot, t)\|_{L^\infty}$. Integrating over $[0, T]$ establishes Eq.~\eqref{eq:gammaJ_perturbation}. For the closed Burgers solution $\bm{U}$ under Proposition~\ref{prop:scaling} ($s \ge 2$ on $\mathbb{T}_L$), the analytic expansion $v_{\bm{\alpha}}(\sigma) = v_{\bm{\alpha}}^{(0)} + \sigma^2 v_{\bm{\alpha}}^{(2)} + \mathcal{O}(\sigma^4)$ in $X_T$ combines with the one-dimensional Sobolev embedding $H^{s+1}(\mathbb{T}_L) \hookrightarrow W^{1, \infty}(\mathbb{T}_L)$ ($s + 1 \ge 3$) and Cauchy--Schwarz in time to give $\int_0^T \|\partial_x(U_{\bm{0}} - u_{\mathrm{det}})\|_{L^\infty}\,\mathrm{d}t = \mathcal{O}(\sigma^2)$ and $\int_0^T \|\partial_x U_{\bm{\alpha}}\|_{L^\infty}\,\mathrm{d}t = \mathcal{O}(\sigma^{|\bm{\alpha}|})$ for $|\bm{\alpha}| \ge 1$. Pairing this closed-branch bound with the explicit neural gradient-scaling assumption on $\widehat{\bm{U}}$ inside $\bm{Z} = \tfrac{1}{2}(\bm{U} + \widehat{\bm{U}})$ yields $\Gamma_J(T) = \Gamma_{\mathrm{det}}(T) + \mathcal{O}(\sigma)$.
\end{proof}

\subsection{Reference-Free Burgers Bounds}
\label{app:proofs_reffree}

\begin{proof}[Proof of Corollary~\ref{cor:ref_free_burgers}]
We first establish cubic flux cancellation and the reference-free modal energy and gradient-dissipation bounds, then lift these estimates to integrated $L^1$ and space--time $L^2$ variance enclosures. Because $\bm{Z} = \widehat{\bm{U}} + \tfrac{1}{2}\bm{E}$ and $\bm{A}(\cdot)$ is linear, we expand $\bm{F}(\bm{U}) - \bm{F}(\widehat{\bm{U}}) = \bm{A}(\widehat{\bm{U}})\bm{E} + \tfrac{1}{2}\bm{A}(\bm{E})\bm{E} = \bm{A}(\widehat{\bm{U}})\bm{E} + \bm{F}(\bm{E})$ directly without requiring $\bm{Z} \in L^1(0, T; W^{1, \infty}(\mathbb{T}_L; \mathbb{R}^J))$. By definition of the Wick--Hermite triple product $C_{\bm{\alpha}\bm{\beta}\bm{\gamma}} = \mathbb{E}[H_{\bm{\alpha}} H_{\bm{\beta}} H_{\bm{\gamma}}]$, the tensor $C_{\bm{\alpha}\bm{\beta}\bm{\gamma}}$ is invariant under every permutation of $(\bm{\alpha}, \bm{\beta}, \bm{\gamma})$. For a.e.\ $t \in (0, T)$, the one-dimensional Banach algebra property of $H_{\mathrm{per}}^1(\mathbb{T}_L) \hookrightarrow C(\mathbb{T}_L)$ ensures that $\bm{F}(\bm{E})(\cdot, t) \in H_{\mathrm{per}}^1(\mathbb{T}_L; \mathbb{R}^J)$ and the symmetric cubic scalar field $S(x, t) \equiv \sum_{\bm{\alpha}, \bm{\beta}, \bm{\gamma} \in \mathcal{J}_{M, P}} C_{\bm{\alpha}\bm{\beta}\bm{\gamma}} E_{\bm{\alpha}} E_{\bm{\beta}} E_{\bm{\gamma}}$ satisfies $S(\cdot, t) \in H_{\mathrm{per}}^1(\mathbb{T}_L)$ with weak derivative
\begin{equation*}
\begin{aligned}
    \partial_x S
      &= 3 \sum_{\bm{\alpha}, \bm{\beta}, \bm{\gamma} \in \mathcal{J}_{M, P}} C_{\bm{\alpha}\bm{\beta}\bm{\gamma}} (\partial_x E_{\bm{\alpha}}) E_{\bm{\beta}} E_{\bm{\gamma}} \\
      &= 3\,\bm{E}^\top \big(\partial_x \bm{A}(\bm{E})\big)\bm{E} = 6\,\bm{E}^\top \partial_x \bm{F}(\bm{E})
\end{aligned}
\end{equation*}
(where the middle expression agrees identically when $\bm{E} \in W^{1, \infty}(\mathbb{T}_L; \mathbb{R}^J)$). Under periodic boundary conditions on $\mathbb{T}_L$, integrating the exact spatial derivative gives $\int_{\mathbb{T}_L} \bm{E}^\top \partial_x \bm{F}(\bm{E})\,\mathrm{d}x = \tfrac{1}{6}\int_{\mathbb{T}_L} \partial_x S\,\mathrm{d}x = 0$ (and $\int_{\mathbb{T}_L} \bm{E}^\top (\partial_x \bm{A}(\bm{E})) \bm{E}\,\mathrm{d}x = \tfrac{1}{3}\int_{\mathbb{T}_L} \partial_x S\,\mathrm{d}x = 0$), while $\widehat{\bm{U}} \in L^1(0, T; W^{1, \infty}(\mathbb{T}_L; \mathbb{R}^J))$ justifies $\int_{\mathbb{T}_L} \bm{E}^\top \partial_x(\bm{A}(\widehat{\bm{U}})\bm{E})\,\mathrm{d}x = \tfrac{1}{2}\int_{\mathbb{T}_L} \bm{E}^\top (\partial_x \bm{A}(\widehat{\bm{U}}))\bm{E}\,\mathrm{d}x$. Testing $\partial_t \bm{E} + \partial_x(\bm{A}(\widehat{\bm{U}})\bm{E} + \bm{F}(\bm{E})) = \nu\partial_{xx}\bm{E} + \sigma \bm{S}_\psi \bm{E} - \bm{\mathcal{R}}$ with $\bm{E}$ therefore yields
\begin{equation*}
\begin{aligned}
    \frac{1}{2}\frac{\mathrm{d}}{\mathrm{d}t}\|\bm{E}(\cdot, t)\|_{L^2}^2 + \nu\|\partial_x \bm{E}(\cdot, t)\|_{L^2}^2
      &= \int_{\mathbb{T}_L} \bm{E}^\top \Bigl(-\frac{1}{2}\partial_x \bm{A}(\widehat{\bm{U}}(x, t)) + \sigma \operatorname{sym}\bm{S}_\psi(x, t)\Bigr)\bm{E}\,\mathrm{d}x \\
      &\quad - \langle \bm{\mathcal{R}}, \bm{E}\rangle_{L^2}.
\end{aligned}
\end{equation*}

Because $\widehat{\bm{U}} \in L^1(0, T; W^{1, \infty}(\mathbb{T}_L; \mathbb{R}^J))$, the symmetric matrix $\bm{M}(x, t) \equiv -\tfrac{1}{2}\partial_x \bm{A}(\widehat{\bm{U}}(x, t)) + \sigma\operatorname{sym}\bm{S}_\psi(x, t)$ lies in $L^1(0, T; L^\infty(\mathbb{T}_L; \mathbb{R}^{J\times J}))$, giving $\hat{\beta}, \hat{b} \in L^1(0, T)$ in Eq.~\eqref{eq:beta_hat_rate}. Evaluating $\bm{M}$ against the zero-mode unit vector $\bm{e}_{\bm{0}}$ gives $\bm{e}_{\bm{0}}^\top \bm{M}(x, t)\bm{e}_{\bm{0}} = -\tfrac{1}{2}\partial_x \widehat{U}_{\bm{0}}(x, t)$ since $C_{\bm{\alpha}\bm{0}\bm{0}} = \delta_{\bm{\alpha}, \bm{0}}$ and $(\bm{S}_\psi)_{\bm{0}\bm{0}} = 0$. Because $\int_{\mathbb{T}_L} \partial_x \widehat{U}_{\bm{0}}(x, t)\,\mathrm{d}x = 0$ by periodicity, $\operatorname*{ess\,sup}_{x \in \mathbb{T}_L}(-\tfrac{1}{2}\partial_x \widehat{U}_{\bm{0}}(x, t)) \ge 0$ a.e., whence $\hat{\beta}(t) \ge 0$ a.e.\ and $\eta(t)$ in Eq.~\eqref{eq:eta_ref_free} is non-decreasing. Since $\bm{M}(x, t)$ is real symmetric almost everywhere, its pointwise Rayleigh quotient is bounded above by $\hat{\beta}(t)|\bm{E}(x, t)|^2$, while $\lambda_{\max}(A + B) \le [\lambda_{\max}(A)]_+ + \|B\|_{\mathrm{op}}$ ensures $\hat{\beta}(t) \le \hat{b}(t)$.

Setting $y(t) \equiv \|\bm{E}(\cdot, t)\|_{L^2(\mathbb{T}_L; \mathbb{R}^J)}$ and dropping $\nu\|\partial_x \bm{E}\|_{L^2}^2 \ge 0$, Cauchy--Schwarz and smoothing $\| \bm{E} \|_\delta = (y^2 + \delta^2)^{1/2}$ ($\delta > 0$) give $\mathrm{d}_t \|\bm{E}\|_\delta \le \hat{\beta}(t)\|\bm{E}\|_\delta + \|\bm{\mathcal{R}}\|_{L^2}$; Gr\"onwall's lemma and $\delta \downarrow 0^+$ establish $y(t) \le \eta(t)$ in Eq.~\eqref{eq:eta_dissipation}. Retaining dissipation instead, $\hat{\beta}(t) \ge 0$ and $0 \le y(s) \le \eta(s)$ imply $\tfrac{1}{2}\mathrm{d}_s y(s)^2 + \nu\|\partial_x \bm{E}(\cdot, s)\|_{L^2}^2 \le \hat{\beta}(s)\eta(s)^2 + \|\bm{\mathcal{R}}(\cdot, s)\|_{L^2}\eta(s) = \tfrac{1}{2}\mathrm{d}_s \eta(s)^2$ a.e.; integrating over $[0, t]$ with $y(0) = \eta(0)$ gives Eq.~\eqref{eq:eta_dissipation} (and likewise with $\hat{b}$ in place of $\hat{\beta}$).

For Eq.~\eqref{eq:var_interval_l1}, Parseval's identity gives $Q(t) = \|\bm{U}_+(\cdot, t)\|_{L^2(\mathbb{T}_L; \mathbb{R}^{J-1})}^2$ and $\widehat{Q}(t) = \|\widehat{\bm{U}}_+(\cdot, t)\|_{L^2(\mathbb{T}_L; \mathbb{R}^{J-1})}^2$, while $\|\bm{U}_+(\cdot, t) - \widehat{\bm{U}}_+(\cdot, t)\|_{L^2} \le \|\bm{E}(\cdot, t)\|_{L^2} \le \eta(t)$. Applying the reverse triangle inequality $\big|\sqrt{Q(t)} - \sqrt{\widehat{Q}(t)}\big| \le \|\bm{U}_+ - \widehat{\bm{U}}_+\|_{L^2} \le \eta(t)$ yields $[\sqrt{\widehat{Q}(t)} - \eta(t)]_+ \le \sqrt{Q(t)} \le \sqrt{\widehat{Q}(t)} + \eta(t)$, and squaring produces the integrated variance enclosure. Finally, writing $\bm{U}_+ = \widehat{\bm{U}}_+ + \bm{E}_+$ pointwise gives $|\widehat{V} - V| = |\sum_{|\bm{\alpha}|\ge 1}(\widehat{U}_{\bm{\alpha}}^2 - (\widehat{U}_{\bm{\alpha}} + E_{\bm{\alpha}})^2)| = |\sum_{|\bm{\alpha}|\ge 1}(E_{\bm{\alpha}}^2 + 2\widehat{U}_{\bm{\alpha}} E_{\bm{\alpha}})| \le |\bm{E}_+|^2 + 2|\widehat{\bm{U}}_+|\,|\bm{E}_+|$ by pointwise Cauchy--Schwarz. Integrating over $\mathbb{T}_L$ and applying $L^2(\mathbb{T}_L)$ Cauchy--Schwarz give $\|\widehat{V}(\cdot, t) - V(\cdot, t)\|_{L^1(\mathbb{T}_L)} \le 2\sqrt{\widehat{Q}(t)}\,\eta(t) + \eta(t)^2$, and dividing by $Q(t) \ge (\sqrt{\widehat{Q}(t)} - \eta(t))^2 > 0$ when $\sqrt{\widehat{Q}(t)} > \eta(t)$ proves Eq.~\eqref{eq:var_interval_l1}.

For Eqs.~\eqref{eq:var_l2_spacetime}--\eqref{eq:var_l2_rel_spacetime}, set $w(x, t) \equiv |\bm{E}_+(x, t)|_{\ell^2}$. Differentiating $(|\bm{E}_+|^2 + \delta^2)^{1/2}$ ($\delta \downarrow 0^+$) gives $|\partial_x w| \le |\partial_x \bm{E}_+|_{\ell^2}$ a.e., so $\sup_{t \in [0, T]}\|w(\cdot, t)\|_{L^2(\mathbb{T}_L)}^2 \le \eta(T)^2$ and $\int_0^T \|\partial_x w(\cdot, t)\|_{L^2(\mathbb{T}_L)}^2\,\mathrm{d}t \le \eta(T)^2 / (2\nu)$ by Eq.~\eqref{eq:eta_dissipation}. Inserting these bounds into the 1D periodic Gagliardo--Nirenberg inequality from Theorem~\ref{thm:small_noise_stability} implies $\|w\|_{L^4(\mathbb{T}_L \times [0, T])}^4 \le \big(T/L + 2\sqrt{T/(2\nu)}\big)\eta(T)^4 = D_\eta^4$, so $\|w\|_{L^4} \le D_\eta$. Applying the triangle and H\"older inequalities to $|\widehat{V} - V| \le 2|\widehat{\bm{U}}_+|\,w + w^2$ with $\big\lVert |\widehat{\bm{U}}_+| \big\rVert_{L^4(\mathbb{T}_L\times[0, T])}^2 = \|\widehat{V}\|_{L^2(\mathbb{T}_L\times[0, T])}$ gives $\|\widehat{V} - V\|_{L^2} \le 2\|\widehat{V}\|_{L^2}^{1/2} D_\eta + D_\eta^2$. Whenever $\|\widehat{V}\|_{L^2}^{1/2} > D_\eta$, the reverse triangle inequality in $L^4(\mathbb{T}_L\times[0, T]; \ell^2)$ gives $\|V\|_{L^2}^{1/2} = \big\lVert |\bm{U}_+| \big\rVert_{L^4} \ge \big\lVert |\widehat{\bm{U}}_+| \big\rVert_{L^4} - \|w\|_{L^4} \ge \|\widehat{V}\|_{L^2}^{1/2} - D_\eta > 0$, proving Eq.~\eqref{eq:var_l2_rel_spacetime}.
\end{proof}

\section{Analytical and Verification Benchmarks}
\label{app:exact}

For the periodic 1D SPDE~\eqref{eq:bench1} ($K_x = 1, L = 1, M = K_t$), let $u$ be the Brownian-driven solution and $u_{K_t}(x, t) = \mathbb{E}[u(x, t) \mid \mathcal{F}_{\bm{\xi}, K_t}]$ its conditional projection onto $\{m_i(t)\}_{i=1}^{K_t}$ on $[0, T]$, where $\mathcal{F}_{\bm{\xi}, K_t} \equiv \sigma(\xi_1, \dots, \xi_{K_t})$. With spatial Fourier transform $\mathsf{F}_x$, the deterministic solution and Dol\'eans--Dade exponential are
\begin{equation*}
    u_{\mathrm{det}}(x, t) = \mathsf{F}_x^{-1}\left[e^{(-i 2\pi k v - (2\pi k)^2 \nu)t}\, \mathsf{F}_x[u_0](k)\right], \qquad
    Z(t) = \exp\left(\sigma W(t) - \frac{1}{2}\sigma^2 t\right),
\end{equation*}
satisfying $\mathrm{d}u = (-v\partial_x u + \nu \partial_{xx} u)\,\mathrm{d}t + \sigma u\,\mathrm{d}W(t)$ pathwise for $u = u_{\mathrm{det}} Z$. Setting $\mu_i(t) = \int_0^t m_i(s)\,\mathrm{d}s$, we decompose $W(t) = W_{K_t}(t) + W^\perp(t)$ where $W_{K_t}(t) = \sum_{i=1}^{K_t} \xi_i \mu_i(t)$ is $\mathcal{F}_{\bm{\xi}, K_t}$-measurable and $W^\perp(t)$ is an independent centered Gaussian remainder with variance $t - \sum_{i=1}^{K_t}\mu_i(t)^2$. Conditioning on $\mathcal{F}_{\bm{\xi}, K_t}$ integrates out $W^\perp(t)$ to yield $u_{K_t}(x, t) = u_{\mathrm{det}}(x, t) Z_{K_t}(t)$ with $Z_{K_t}(t) = \exp\big(\sigma W_{K_t}(t) - \tfrac{1}{2}\sigma^2 \sum_{i=1}^{K_t} \mu_i(t)^2\big)$. Factoring across $\xi_1, \dots, \xi_{K_t}$ via $\exp(z\xi - \tfrac{1}{2}z^2) = \sum_{n=0}^\infty (z^n / \sqrt{n!})\,[h_n(\xi)/\sqrt{n!}]$ ($z = \sigma \mu_i(t)$) uniquely identifies
\begin{equation}
    u_{\bm{\alpha}}^{\mathrm{exact}}(x, t) = u_{\mathrm{det}}(x, t) \prod_{i=1}^{K_t} \frac{\big(\sigma \mu_i(t)\big)^{\alpha_i}}{\sqrt{\alpha_i!}}, \qquad \text{for all } \bm{\alpha} \in \mathcal{J}_{M, P}.
    \label{eq:exact_modal_sol}
\end{equation}
Direct differentiation confirms $\partial_t u_{\bm{\alpha}}^{\mathrm{exact}} + v\partial_x u_{\bm{\alpha}}^{\mathrm{exact}} - \nu\partial_{xx} u_{\bm{\alpha}}^{\mathrm{exact}} = \sigma \sum_{i:\,\alpha_i \ge 1} \sqrt{\alpha_i}\, m_i(t)\, u_{\bm{\alpha} - \bm{\epsilon}_i}^{\mathrm{exact}}$ identically with zero truncation closure error for $|\bm{\alpha}| \le P$.

\begin{table}[pos=!htbp]
\centering
\caption{\textbf{Exact Eq.~\eqref{eq:trunc_split} basis-versus-order truncation split on 1D advection--diffusion ($K_x{=}1, K_t{=}4, P{=}2$).}}
\label{tab:eq22_linear_split}
{\scriptsize\setlength{\tabcolsep}{3.0pt}\setlength{\aboverulesep}{0.35ex}\setlength{\belowrulesep}{0.35ex}\renewcommand{\arraystretch}{0.95}%
\begin{tabular}{lccccc}
\toprule
Regime $(v, \nu, \sigma)$ & $\|\mathcal{E}_{\mathrm{basis}}\|_2 / \|\mathrm{Var}\|_2$ & $\|\mathcal{E}_{\mathrm{order}}\|_2 / \|\mathrm{Var}\|_2$ & $\|\mathcal{E}_{\mathrm{trunc}}\|_2 / \|\mathrm{Var}\|_2$ & $L^1$ Share (Basis / Order) & WCE vs.\ $3{,}000$-path MC (Table~\ref{tab:main_results}) \\
\midrule
Test~0 $(0.6, 0.05, 0.20)$ & $5.197\%$ & $0.0166\%$ & $5.205\%$ & $99.77\% / 0.23\%$ & $5.23\%$ \\
Test~1 $(0.9, 0.03, 0.28)$ & $5.230\%$ & $0.0631\%$ & $5.264\%$ & $99.15\% / 0.85\%$ & $5.23\%$ \\
\bottomrule
\end{tabular}%
}
\par\smallskip\noindent\parbox{\textwidth}{\footnotesize Evaluated on the $64 \times 21$ seed-$15$ grid matching Table~\ref{tab:main_results}, with $L^1$ shares $S_{\mathrm{basis}} = \|\mathcal{E}_{\mathrm{basis}}\|_{L^1} / (\|\mathcal{E}_{\mathrm{basis}}\|_{L^1} + \|\mathcal{E}_{\mathrm{order}}\|_{L^1})$ and $S_{\mathrm{order}} = 1 - S_{\mathrm{basis}}$ ($K_x = 1$; $\|\mathcal{E}_{\mathrm{trunc}}\|_2 \neq \|\mathcal{E}_{\mathrm{basis}}\|_2 + \|\mathcal{E}_{\mathrm{order}}\|_2$).}
\end{table}

\subsection{Nonlinear Quadratic Contraction Sanity Check: Stochastic Logistic Equation}
\label{app:logistic}
To isolate quadratic Feldheim contractions (Proposition~\ref{prop:triple}) and lower-triangular It\^o forcing without spatial discretization, we solve the multiplicative stochastic logistic equation $\mathrm{d}u = (a u - b u^2)\,\mathrm{d}t + \sigma u\,\mathrm{d}W_t$ with $a = 1.0, b = 0.8, \sigma = 0.25, u_0 = 0.5, T = 1.0$ using four-stage Runge--Kutta ($\Delta t = 10^{-3}$, float64) across $K_t = 5$ with $P \in \{1, 2, 3, 4\}$ and $K_t = 10$ with $P \in \{2, 3\}$. As the reference, we run $1{,}000{,}000$-path antithetic Milstein MC ($20$ independent batches of $50{,}000$ paths, seeds $2026\text{--}2045$, and step $\Delta t = 2\times 10^{-4}$), yielding terminal mean $0.797134$ (antithetic standard error (SE) $2.49\times 10^{-5}$; batch-$20$ SE $2.51\times 10^{-5}$) and variance $0.023802$ (batch-$20$ SE $4.94\times 10^{-5}$, relative SE $0.2075\%$). In Table~\ref{tab:logistic_wce}, the RK4 discrete residual $\big|\mathbb{E}[u_{\mathrm{WCE}}(T)^2] - u_0^2 - 2\int_0^T \langle u_{\mathrm{WCE}}, \partial_t u_{\mathrm{WCE}}\rangle\,\mathrm{d}s\big|$ checks time-integration accuracy ($7.28\times 10^{-9}\text{--}5.07\times 10^{-8}$, not It\^o structure). By contrast, the integrated It\^o balance gap against $(2a + \sigma^2)\mathbb{E}[u^2] - 2b\mathbb{E}[u^3]$ tests the $\sigma^2\mathbb{E}[u^2]$ term and drops $5.5\text{--}5.8\times$ from $P = 1$ to $P \ge 2$ at $K_t = 5$ (and to $6.24\times 10^{-5}$ at $K_t = 10, P = 3$). At $K_t = 5$, terminal variance error drops from $1.1464\%$ at $P = 1$ to $0.0891\%$ at $P = 2$ (within $0.43$ MC SE) and plateaus at $0.0735\%$ for $P \in \{3, 4\}$ (within MC sampling noise). Refining $K_t = 5 \to 10$ halves the mean truncation bias ($5.54\times 10^{-4} \to 2.54\times 10^{-4}$) and lowers variance error to $0.0029\%$ at $(K_t, P) = (10, 3)$.

\begin{table}[pos=!htbp]
\centering
\caption{\textbf{Stochastic logistic sanity check ($T{=}1$) comparing RK4 WCE with $10^6$-path antithetic Milstein MC.}}
\label{tab:logistic_wce}
{\scriptsize\setlength{\tabcolsep}{2.4pt}\setlength{\aboverulesep}{0.35ex}\setlength{\belowrulesep}{0.35ex}\renewcommand{\arraystretch}{0.95}%
\begin{tabular}{cccccccc}
\toprule
$(K_t, P)$ & $J / N_{\mathrm{nnz}}$ & $\mathbb{E}[u_{\mathrm{WCE}}(T)]$ & $\mathrm{Var}[u_{\mathrm{WCE}}(T)]$ & $\mathrm{RelErr}(\mathbb{E})$ & $\mathrm{RelErr}(\mathrm{Var})$ & RK4 Discrete Res. & It\^o Balance Gap \\
\midrule
$(5, 1)$ & $6 / 16$ & $0.797548$ & $0.024075$ & $5.19\times 10^{-4}$ & $1.1464\%$ & $7.28\times 10^{-9}$ & $7.51\times 10^{-4}$ \\
$(5, 2)$ & $21 / 261$ & $0.797576$ & $0.023824$ & $5.54\times 10^{-4}$ & $0.0891\%$ & $8.31\times 10^{-9}$ & $1.36\times 10^{-4}$ \\
$(5, 3)$ & $56 / 1{,}941$ & $0.797577$ & $0.023820$ & $5.55\times 10^{-4}$ & $0.0735\%$ & $8.30\times 10^{-9}$ & $1.30\times 10^{-4}$ \\
$(5, 4)$ & $126 / 13{,}251$ & $0.797577$ & $0.023820$ & $5.55\times 10^{-4}$ & $0.0735\%$ & $8.30\times 10^{-9}$ & $1.30\times 10^{-4}$ \\
\midrule
$(10, 2)$ & $66 / 1{,}496$ & $0.797337$ & $0.023806$ & $2.54\times 10^{-4}$ & $0.0144\%$ & $5.07\times 10^{-8}$ & $6.90\times 10^{-5}$ \\
$(10, 3)$ & $286 / 21{,}956$ & $0.797338$ & $0.023802$ & $2.55\times 10^{-4}$ & $0.0029\%$ & $5.07\times 10^{-8}$ & $6.24\times 10^{-5}$ \\
\bottomrule
\end{tabular}%
}
\par\smallskip\noindent\parbox{\textwidth}{\footnotesize $10^6$-path MC ($20$ batches $\times 50{,}000$, $\Delta t{=}2{\times}10^{-4}$): mean $0.797134 \pm 2.49{\times}10^{-5}$ (antithetic SE), var $0.023802 \pm 4.94{\times}10^{-5}$ (batch SE, $0.2075\%$ rel.).}
\end{table}
\FloatBarrier

\section{Reference Solvers, Notation, and Hyperparameters}
\label{app:hyperparams}
\label{app:mc_hyper}
Table~\ref{tab:symbol_glossary} summarizes recurring operators, residuals, and diagnostic quantities across Sections~\ref{sec:math}--\ref{sec:scaling_baselines}. For the 1D Burgers and Allen--Cahn benchmarks, MC reference ensembles on $\Omega = [0, 1)$ ($N_x = 64, \Delta t = 10^{-3}, \kappa_k = 2\pi k$) use $2/3$-dealiased Heun updates for the nonlinear terms and exact integration of diffusion ($e^{-\nu \kappa_k^2 \Delta t}$ or $e^{-\varepsilon^2 \kappa_k^2 \Delta t}$). Since $\sum_{j=1}^{K_x} e_j(x)^2 \equiv K_x$ for odd $K_x$ ($L = 1$), multiplicative noise uses $u(x, t_{n+1}) = u_{\mathrm{det}}(x, t_{n+1}) \exp\big(\sigma \sum_{j=1}^{K_x} e_j(x)\,\Delta W_j^n - \tfrac{1}{2}\sigma^2 K_x \Delta t\big)$ with $\Delta W_j^n \stackrel{\mathrm{i.i.d.}}{\sim} \mathcal{N}(0, \Delta t)$ (Tables~\ref{tab:hyperparams}--\ref{tab:mc_convergence}). In Table~\ref{tab:mc_convergence}, Boot.\ Dev.\ and $95\%$ Radius report the bootstrap deviation and $95$th-percentile radius over $200$ spatially correlated terminal resamples, auditing terminal MC sampling variability instead of full space--time uncertainty. Full-grid advection--diffusion $\mathrm{RelL}_2(\mathrm{Var})$ includes analytical temporal-basis truncation error, and advection--diffusion discrepancies are normalized by the analytical finite-WCE reference.

\begin{table}[pos=!htbp]
\centering
\caption{\textbf{Summary of recurring symbols, operators, residuals, and diagnostic quantities.}}
\label{tab:symbol_glossary}
{\scriptsize\setlength{\tabcolsep}{3.0pt}\setlength{\aboverulesep}{0.30ex}\setlength{\belowrulesep}{0.30ex}\renewcommand{\arraystretch}{0.92}%
\begin{tabular}{lll}
\toprule
Symbol & Meaning & First Use \\
\midrule
$u, u^{K_x}, q, u_{M, P}^{\mathrm{cl}}, \hat{u}_{M, P}$ & Full SPDE, $K_x$-noise, $\Pi_{M, P}u^{K_x}$, closed WCE, and neural fields & Sec.~\ref{sec:math} \\
$r_\perp, \mathcal{N}, \mathcal{N}_{\bm{\gamma}}^{\mathrm{cl}}$ & Orthogonal chaos tail $(I - \Pi_{M, P})u^{K_x}$, exact drift, closed drift & Prop.~\ref{prop:propagator}, Cor.~\ref{cor:end_to_end_closure} \\
$\Delta^{\mathrm{cl}}, D_P(q), \Delta_P(q)$ & Total closure defect, omitted quartic potential, internal cubic defect & Prop.~\ref{prop:propagator}, Rem.~\ref{rem:variational_closure} \\
$v_{\bm{\alpha}}, \widetilde{\mathcal{R}}_{\bm{\gamma}}, \mathcal{R}_{\bm{\gamma}}$ & Rescaled mode $\sigma^{-|\bm{\alpha}|}u_{\bm{\alpha}}$, rescaled residual, physical residual $\sigma^{|\bm{\gamma}|}\widetilde{\mathcal{R}}_{\bm{\gamma}}$ & Prop.~\ref{prop:scaling} \\
$\mathcal{V}_0, \mathcal{V}_1, \mathcal{V}_2$ & Unweighted rescaled, weighted rescaled, and physical Parseval validation losses & Rem.~\ref{rem:t_aliasing}, Sec.~\ref{app:opt_baselines} \\
$C_{\mathrm{rel}}(\delta), M_v, c_0, C_*$ & Small-noise relative constant, rescaled $L^\infty$ bound, $L^2$ floor, Gr\"onwall constant & Prop.~\ref{prop:scaling}, Thm.~\ref{thm:small_noise_stability} \\
$E_V, \mathcal{S}(\tau), \chi_V$ & $\mathrm{RelL}_2(\widehat{V}, V_{\mathrm{cl}})$, empirical reliability fraction, error-alignment cosine & Sec.~\ref{sec:error_attr} \\
$\Gamma_{\mathrm{det}}, \Gamma_J, \widehat{\Gamma}_J, \hat{\beta}, \eta(t)$ & Det./midpoint/neural compression integrals, spectral rate, ref.-free envelope & Sec.~\ref{sec:theory_nonlinear} \\
$C_{\mathrm{emp}}, C_{\mathrm{red}}, \nu^*$ & Unrestricted prefactor, reduced scaling prefactor, dimensionless $\nu T/L^2$ & Sec.~\ref{sec:controlled_gamma} \\
\bottomrule
\end{tabular}%
}
\end{table}

\begin{table}[pos=!htbp]
\centering
\caption{\textbf{Summary of WCE truncation, network architecture, and training hyperparameters across benchmarks.}}
\label{tab:hyperparams}
{\scriptsize\setlength{\tabcolsep}{2.4pt}\setlength{\aboverulesep}{0.35ex}\setlength{\belowrulesep}{0.35ex}\renewcommand{\arraystretch}{1.05}%
\begin{tabular}{lccc}
\toprule
Hyperparameter / Setting & Bench.\ 1 (Adv.--Diff.) & Bench.\ 2 (Burgers) & Bench.\ 3 (Allen--Cahn: 3-tier / 2-tier) \\
\midrule
Parameter domain $\Theta_{\mathrm{train}}$ & $v \in [0.2, 1.0],\, \nu \in [0.02, 0.10]$ & $\nu \in [0.02, 0.08]$ & $\varepsilon \in [0.04, 0.12]$ \\
Noise $\sigma_{\mathrm{train}}$ / Test $\sigma_{\mathrm{test}}$ & $[0.05, 0.30]$ / $0.28$ (near-bdry.) & $[0.05, 0.20]$ / $0.30$ (OOD) & $[0.05, 0.20]$ / $0.28$ (OOD) \\
Basis $(K_x, K_t, P) \to (M, J)$ & $(1, 4, 2) \to (4, 15)$ & $(3, 5, 2) \to (15, 136)$ & $(3, 5, 2) \to (15, 136)$ \\
Non-zero triples $N_{\mathrm{nnz}}$ (chunk) & $155$ ($512$) & $4{,}456$ ($512$) & $4{,}456$ ($512$) \\
Branch \& Trunk MLP widths & Modified-MLP, $[128]^3$ & Modified-MLP, $[256]^3$ & Modified-MLP, $[256]^3$ (2-tier: Std.) \\
Chaos Head \& Latent ranks & $[64, 64]$, $r_0=r_1=64,\, r=128$ & $[128, 128]$, $r_0=r_1=128,\, r=256$ & $[128, 128]$, $r_0=r_1=128,\, r=256$ (2-tier: $r_0=128$) \\
Fourier features $(F_x, F_t)$ & $(6, 3)$ ($\tanh$) & $(6, 5)$ ($\tanh$) & $(6, 5)$ ($\tanh$) (2-tier: $(6, 3)$) \\
Causal $\epsilon_c$ / $(\lambda_0, \lambda_1, \lambda_2)$ & $1.0$ (norm.) / $(5.0, 2.0, 0.5)$ & $1.0$ (norm.) / $(10.0, 2.0, 0.5)$ & $1.0$ (norm.) / $(10.0, 2.0, 0.5)$ (2-tier: $(1, 1, 0.5)$) \\
Epochs $E$ \& Batch size $B$ & $5{,}000$, $B = 32$ & $8{,}000$, $B = 32$ & $6{,}000$, $B = 32$ (2-tier: $5{,}000$) \\
Collocation $N_x \times N_t$ ($t$ grid) & $64 \times (32 + 4\text{ early})$ (strat.) & $64 \times (32 + 4\text{ early})$ (strat.) & $64 \times (32 + 4\text{ early})$ (strat.; 2-tier: $64{\times}32$ fixed) \\
EMA $\beta_{\mathrm{EMA}}$ / Val.\ interval & $0.999$ / $500$ ep.\ ($101$ pts) & $0.999$ / $500$ ep.\ ($101$ pts) & $0.999$ / $500$ ep.\ (2-tier: None) \\
Checkpoint selection & $\sigma$-norm val (ep.\ $5{,}000$) & Physical res.\ (ep.\ $8{,}000$) & Physical res.\ (ep.\ $5{,}500$--$6{,}000$; 2-tier: $5{,}000$) \\
Optimizer, lr \& clip & Adam ($10^{-3}{\to}2{\times}10^{-5}$), $1.0$ & Adam ($10^{-3}{\to}2{\times}10^{-5}$), $1.0$ & Adam ($10^{-3}{\to}2{\times}10^{-5}$), $1.0$ (2-tier: $5{\times}10^{-5}$) \\
Reference MC $N_{\mathrm{MC}}$ ($\Delta t$) & $3{,}000$ ($10^{-3}$) (1-tier: $10{,}000$) & $3{,}000$ ($10^{-3}$) & $3{,}000$ ($10^{-3}$) \\
\bottomrule
\end{tabular}%
}
\end{table}

\begin{table}[pos=!htbp]
\centering
\caption{\textbf{Monte Carlo convergence and $200$-resample terminal audit ($K_t{=}4, P{=}2$ Adv.--Diff.; $K_x{=}3$ nonlinear).}}
\label{tab:mc_convergence}
{\scriptsize\setlength{\tabcolsep}{2.4pt}\setlength{\aboverulesep}{0.35ex}\setlength{\belowrulesep}{0.35ex}\renewcommand{\arraystretch}{0.95}%
\begin{tabular}{lcccccc}
\toprule
Benchmark (Regime) & $(N_{\mathrm{MC}}, \Delta t)$ & $\mathrm{RelL}_2(\mathbb{E})$ & $\mathrm{RelL}_2(\mathrm{Var})$ & $\mathrm{RelL}_2(\mathrm{Var}_T)$ & Mean Boot.\ Dev. & Var Boot.\ Dev.\ ($95\%$ Radius) \\
\midrule
Adv.--Diff.\ (Test 0) & $(1{,}000, 10^{-3})$ & $0.0014$ & $0.0672$ & $0.0477$ & $0.0050$ & $0.0407$ ($0.1013$) \\
Adv.--Diff.\ (Test 0) & $(3{,}000, 10^{-3})$ & $0.0029$ & $0.0533$ & $0.0185$ & $0.0031$ & $0.0240$ ($0.0570$) \\
Adv.--Diff.\ (Test 0) & $(10{,}000, 10^{-3})$ & $0.0009$ & $0.0465$ & $0.0220$ & $0.0016$ & $0.0125$ ($0.0310$) \\
Adv.--Diff.\ (Test 0) & $(20{,}000, 5{\times}10^{-4})$ & $0.0009$ & $0.0488$ & $0.0002$ & $0.0011$ & $0.0103$ ($0.0228$) \\
\midrule
Burgers (OOD $\sigma{=}0.30$) & $(1{,}000, 10^{-3})$ & $0.0116$ & $0.0822$ & $0.0606$ & $0.0127$ & $0.0762$ ($0.1299$) \\
Burgers (OOD $\sigma{=}0.30$) & $(3{,}000, 10^{-3})$ & $0.0042$ & $0.0434$ & $0.0399$ & $0.0067$ & $0.0348$ ($0.0602$) \\
Burgers (OOD $\sigma{=}0.30$) & $(10{,}000, 10^{-3})$ & $0.0037$ & $0.0293$ & $0.0248$ & $0.0039$ & $0.0192$ ($0.0323$) \\
Burgers (OOD $\sigma{=}0.30$) & $(10{,}000, 5{\times}10^{-4})$ & $0.0039$ & $0.0216$ & $0.0204$ & $0.0038$ & $0.0213$ ($0.0364$) \\
Burgers (OOD $\sigma{=}0.30$) & $(20{,}000, 5{\times}10^{-4})$ & $0.0037$ & $0.0155$ & $0.0115$ & $0.0025$ & $0.0150$ ($0.0261$) \\
\midrule
Allen--Cahn (In-Dist) & $(1{,}000, 10^{-3})$ & $0.0040$ & $0.0363$ & $0.0223$ & $0.0034$ & $0.0432$ ($0.0753$) \\
Allen--Cahn (In-Dist) & $(3{,}000, 10^{-3})$ & $0.0021$ & $0.0275$ & $0.0261$ & $0.0019$ & $0.0239$ ($0.0379$) \\
Allen--Cahn (In-Dist) & $(10{,}000, 10^{-3})$ & $0.0014$ & $0.0186$ & $0.0163$ & $0.0011$ & $0.0136$ ($0.0214$) \\
Allen--Cahn (In-Dist) & $(10{,}000, 5{\times}10^{-4})$ & $0.0014$ & $0.0176$ & $0.0147$ & $0.0011$ & $0.0135$ ($0.0219$) \\
Allen--Cahn (In-Dist) & $(20{,}000, 5{\times}10^{-4})$ & $0.0015$ & $0.0122$ & $0.0114$ & $0.0007$ & $0.0092$ ($0.0141$) \\
\bottomrule
\end{tabular}%
}
\par\smallskip\noindent\parbox{\textwidth}{\footnotesize Independent $N_{\mathrm{MC}}$ ensembles (seed $999$) vs.\ analytical finite-chaos Adv.--Diff.\ ($K_t{=}4, P{=}2$; Adv.--Diff.\ $0.0533$ normalizes by $\|V_{\mathrm{exact}}\|_2$ vs.\ $0.0523$ in Table~\ref{tab:main_results} by $\|V_{\mathrm{MC}}\|_2$) and $20\text{k}$-MC (seed $2025$, $\Delta t{=}5{\times}10^{-4}, K_x{=}3$); $200$ terminal bootstrap resamples (Section~\ref{app:mc_hyper}).}
\end{table}

\FloatBarrier
\section{Optimization Mechanisms, Ablations, and Extended Baselines}
\label{app:opt_baselines}

\subsection{Optimization Mechanisms, Ablations, and Checkpoint Selection}
\begin{figure}[pos=t]
    \centering
    \includegraphics[width=0.96\textwidth]{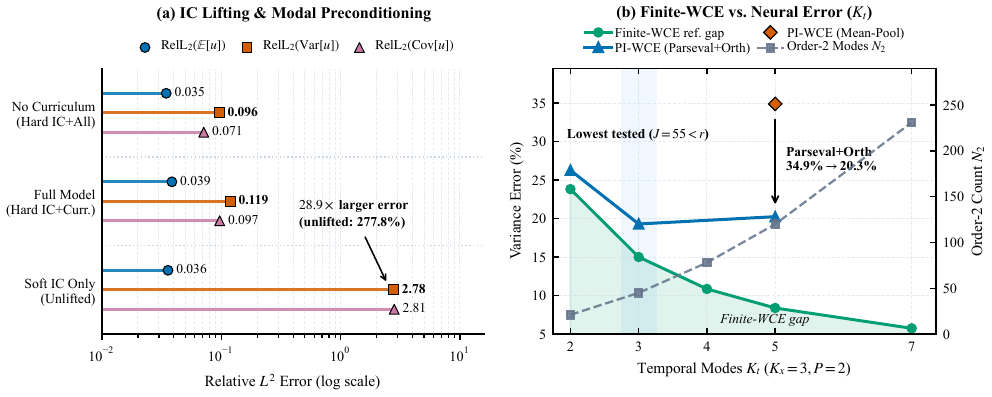}
    \caption{Module ablations: (a) initial-condition lifting and modal preconditioning on Benchmark~1; (b) Allen--Cahn finite-WCE reference gap versus neural variance error.}
    \label{fig:ablation}
\end{figure}

Over $B_{\mathrm{val}} = 8$ profiles on a $64 \times 101$ grid (Tables~\ref{tab:stopgrad_factorial}--\ref{tab:ablation}, Fig.~\ref{fig:ablation}), we compare unweighted $\mathcal{V}_0 = \sum_{\bm{\gamma}} \langle \widetilde{\mathcal{R}}_{\bm{\gamma}}^2 \rangle_{\mathrm{val}}$, weighted $\mathcal{V}_1 = \sum_{p=0}^P \lambda_p \sum_{|\bm{\gamma}|=p} \langle \widetilde{\mathcal{R}}_{\bm{\gamma}}^2 \rangle_{\mathrm{val}}$ with $(10.0, 2.0, 0.5)$, and physical $\mathcal{V}_2 = \sum_{\bm{\gamma}} \langle \mathcal{R}_{\bm{\gamma}}^2 \rangle_{\mathrm{val}}$. Table~\ref{tab:val_metric_study} reports offline development-stage correlation against classical-WCE errors used to fix $\mathcal{V}_2$. The selected nonlinear models use $\mathcal{V}_2$ for checkpoint selection, with no reference trajectories required during training or checkpoint evaluation. In the Soft-IC variant of Table~\ref{tab:ablation}, $\sigma^{|\bm{\alpha}|}$ noise-amplitude preconditioning remained active while higher modes ($|\bm{\alpha}| \ge 1$) carried no $t = 0$ penalty in the IC loss term; this ablation isolates failure under unconstrained higher-mode initial states instead of a tuned higher-mode soft penalty.

\begin{table}[pos=!htbp]
\centering
\caption{\textbf{Three-seed $2\times 2$ Burgers stop-gradient and causal ablation ($300$ epochs, $M{=}6, J{=}28$, seeds $42$--$44$).}}
\label{tab:stopgrad_factorial}
{\scriptsize\setlength{\tabcolsep}{4.0pt}\setlength{\aboverulesep}{0.35ex}\setlength{\belowrulesep}{0.35ex}\renewcommand{\arraystretch}{0.95}%
\begin{tabular}{lccccc}
\toprule
Variant & Stop-Grad & Causal $\epsilon_c$ & In-Dist $\mathrm{RelL}_2(\mathbb{E}) \downarrow$ & OOD $\mathrm{RelL}_2(\mathbb{E}) \downarrow$ & OOD $\mathrm{RelL}_2(\mathrm{Var}) \downarrow$ \\
\midrule
No Stop-Grad, No Causal & Off & $0.0$ & $0.499 \pm 0.027$ & $0.502 \pm 0.026$ & $0.952 \pm 0.008$ \\
Stop-Grad Only & On & $0.0$ & $\mathbf{0.288 \pm 0.064}$ & $\mathbf{0.291 \pm 0.064}$ & $\mathbf{0.865 \pm 0.066}$ \\
Causal Only & Off & $1.0$ & $0.521 \pm 0.018$ & $0.525 \pm 0.028$ & $0.952 \pm 0.002$ \\
Stop-Grad + Causal & On & $1.0$ & $0.473 \pm 0.085$ & $0.474 \pm 0.099$ & $0.908 \pm 0.050$ \\
\midrule
\multicolumn{6}{l}{\textbf{Converged $600$-epoch recipe ablation (seeds $42$--$44$, $\epsilon_c$ / Orth-Init / EMA; wall time in note)}} \\
Full (SG, $\epsilon_c{=}1$, Orth, EMA) & On & $1.0$ & $0.1310 \pm 0.0219$ & $0.1478 \pm 0.0250$ & $0.5314 \pm 0.0596$ \\
NoCausal (SG, $\epsilon_c{=}0$) & On & $0.0$ & $0.1207 \pm 0.0163$ & $0.1378 \pm 0.0180$ & $\mathbf{0.4818 \pm 0.0304}$ \\
HalfCausal (SG, $\epsilon_c{=}0.5$) & On & $0.5$ & $\mathbf{0.1133 \pm 0.0032}$ & $\mathbf{0.1312 \pm 0.0048}$ & $0.4862 \pm 0.0132$ \\
NoStopGrad (Off, $\epsilon_c{=}1$) & Off & $1.0$ & $0.2874 \pm 0.0353$ & $0.2978 \pm 0.0327$ & $0.7454 \pm 0.0411$ \\
NoOrthInit (SG, No Orth) & On & $1.0$ & $0.1419 \pm 0.0427$ & $0.1619 \pm 0.0356$ & $0.8371 \pm 0.0090$ \\
NoEMA (SG, No EMA) & On & $1.0$ & $0.1238 \pm 0.0196$ & $0.1412 \pm 0.0238$ & $0.4949 \pm 0.0577$ \\
\bottomrule
\end{tabular}%
}
\par\smallskip\noindent\parbox{\textwidth}{\footnotesize Best values per block are \textbf{bold}. $600$-ep.\ In-Dist $\mathrm{RelL}_2(\mathrm{Var})$ (CPU s/seed): Full $0.4586$ ($30.5$), NoCausal $0.4079$ ($27.8$), HalfCausal $0.4139$ ($28.0$), NoStopGrad $0.7160$ ($26.6$), NoOrthInit $0.8178$ ($29.8$), NoEMA $0.4179$ ($39.0$). In single-seed $400$-ep.\ fine-tuning at $M{=}15, J{=}136$ initialized from the $\epsilon_c{=}1.0$-trained $8{,}000$-ep.\ Burgers s42 checkpoint, $\epsilon_c{=}1.0$ ($0.0154/0.1843$ ID, $0.0166/0.2312$ OOD) beats $\epsilon_c{=}0.0$ ($0.0160/0.1969$, $0.0172/0.2478$).}
\end{table}

\begin{table}[pos=!htbp]
\centering
\caption{\textbf{Development-set correlation of residual criteria with terminal Burgers WCE errors (fixing $\mathcal{V}_2$).}}
\label{tab:val_metric_study}
{\scriptsize\setlength{\tabcolsep}{3.0pt}\setlength{\aboverulesep}{0.35ex}\setlength{\belowrulesep}{0.35ex}\renewcommand{\arraystretch}{1.00}%
\begin{tabular}{lcccccc}
\toprule
Candidate Validation Metric & \makecell{$\rho_{\mathrm{Var}}$ ($1$-IC \\ All, $N=17$)} & \makecell{$\rho_{\mathrm{Mean}}$ ($1$-IC \\ All, $N=17$)} & \makecell{$\rho_{\mathrm{Var}}$ ($1$-IC \\ Seed 42, $N=11$)} & \makecell{$\rho_{\mathrm{Var}}$ ($10$-IC \\ All, $N=17$)} & \makecell{$\rho_{\mathrm{Mean}}$ ($10$-IC \\ All, $N=17$)} & \makecell{$\rho_{\mathrm{Var}}$ ($10$-IC \\ Seed 42, $N=11$)} \\
\midrule
$\mathcal{V}_0$: $\sigma$-normalized & $-0.61$ & $-0.47$ & $-0.74$ & $-0.75$ & $-0.50$ & $-0.82$ \\
$\mathcal{V}_1$: Weighted ($10{:}2{:}0.5$) & $+0.68$ & $+0.57$ & $+0.52$ & $+0.44$ & $+0.58$ & $+0.38$ \\
$\bm{\mathcal{V}}_2$\textbf{: Physical Parseval} & $\mathbf{+0.91}$ & $\mathbf{+0.83}$ & $\mathbf{+0.94}$ & $\mathbf{+0.85}$ & $\mathbf{+0.86}$ & $\mathbf{+0.92}$ \\
\midrule
Component $\mathcal{V}_{2, p=1}$ (order-$1$) & $+0.80$ & $+0.63$ & $+0.84$ & --- & --- & --- \\
Component $\mathcal{V}_{2, p=2}$ (order-$2$) & $-0.64$ & $-0.50$ & $-0.74$ & --- & --- & --- \\
\bottomrule
\end{tabular}%
}
\par\smallskip\noindent\parbox{\textwidth}{\footnotesize Offline Spearman $\rho$ vs.\ terminal ($t=T$) classical WCE fixing $\mathcal{V}_2$; \textbf{bold} = best. On an expanded deduplicated pool ($N=37$ all / $N=29$ seed-$42$ across early and converged v3 runs), $(\rho_{\mathrm{Var}, 1}, \rho_{\mathrm{Var}, 10})$ equal $(+0.362, +0.298)$ for $\mathcal{V}_0$, $(+0.750, +0.704)$ for $\mathcal{V}_1$, $(+0.907, +0.946)$ for $\mathcal{V}_2$ (seed-$42$: $+0.978, +0.967$), $(+0.932, +0.967)$ for $\mathcal{V}_{2, p=1}$, and $(+0.341, +0.306)$ for $\mathcal{V}_{2, p=2}$.}
\end{table}

\begin{table}[pos=!htbp]
\centering
\caption{\textbf{Initial-condition lifting and curriculum ablation on single-tier 1D advection--diffusion (Test~0, seed $42$).}}
\label{tab:ablation}
{\footnotesize\setlength{\tabcolsep}{4.5pt}\setlength{\aboverulesep}{0.35ex}\setlength{\belowrulesep}{0.35ex}\renewcommand{\arraystretch}{0.95}%
\begin{tabular}{lcccc}
\toprule
Model Variant & $\mathrm{RelL}_2(\mathbb{E}[u]) \downarrow$ & $\mathrm{RelL}_2(\mathrm{Var}[u]) \downarrow$ & $\mathrm{RelL}_2(\mathrm{Cov}[u]) \downarrow$ & $W_1(T) \downarrow$ \\
\midrule
Hard IC + Curriculum (single-tier) & $0.0385$ & $0.1188$ & $0.0969$ & $0.0391$ \\
Hard IC + Joint Training (single-tier) & $\mathbf{0.0345}$ & $\mathbf{0.0960}$ & $\mathbf{0.0713}$ & $\mathbf{0.0365}$ \\
Soft IC (mode-$\bm{0}$ penalty only, curriculum) & $0.0357$ & $2.7780$ & $2.8142$ & $0.1068$ \\
\bottomrule
\end{tabular}%
}
\par\smallskip\noindent\parbox{\textwidth}{\footnotesize Single-tier PI-WCE-DeepONet ($r{=}64$, $2{,}500$ Tesla T4 epochs, $v{=}0.6, \nu{=}0.05, \sigma{=}0.20$) vs.\ Exact WCE and $2{,}000$-MC ($\Delta t{=}2{\times}10^{-3}$); \textbf{bold} = best. Soft-IC leaves $|\bm{\alpha}| \ge 1$ unpenalized at $t{=}0$ (Section~\ref{app:opt_baselines}).}
\end{table}

\subsection{Extended Baseline Comparisons}
\label{app:ext_baselines}
\begin{figure}[pos=!htbp]
    \centering
    \includegraphics[width=0.96\textwidth]{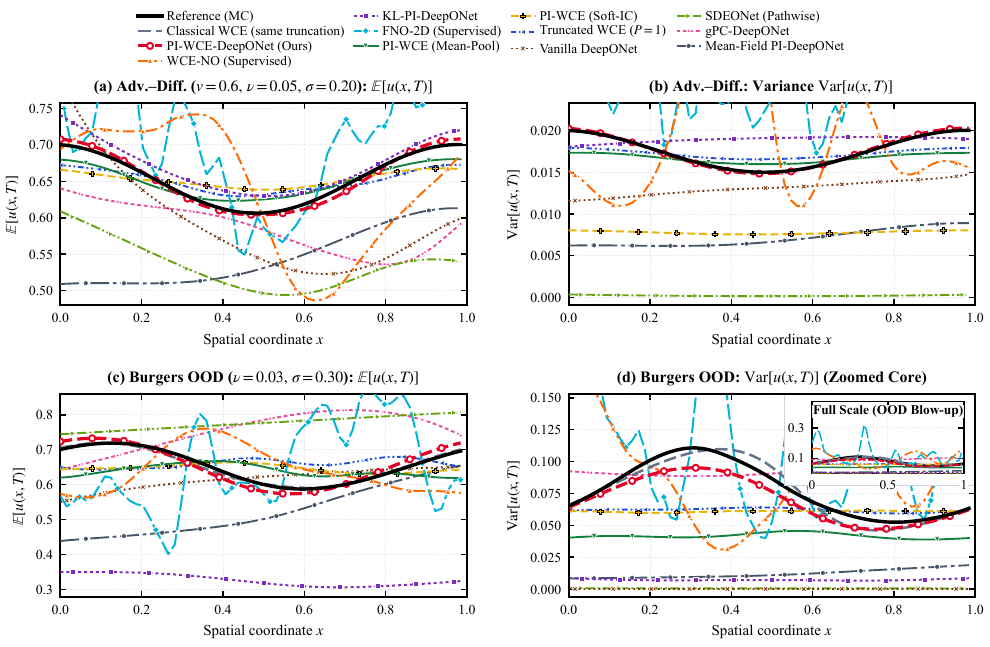}
    \caption{Terminal spatial responses across ten adapted baselines on 1D advection--diffusion (a--b) and 1D Burgers OOD (c--d) for three-tier PI-WCE (seed $42$).}
    \label{fig:10baselines}
\end{figure}

Unlike Table~\ref{tab:main_results} ($8{,}000 = 16{\times}500$ paths for WCE-NO), the extended comparison in Table~\ref{tab:baselines_full} and Fig.~\ref{fig:10baselines} evaluates 1D advection--diffusion ($v=0.6, \nu=0.05, \sigma=0.20$) and 1D Burgers OOD ($\nu=0.03, \sigma=0.30$). Supervised baselines train on $4{,}096 = 16 \times 256$ offline Monte Carlo paths ($\Delta t = 2{\times}10^{-3}$) spanning $16$ distinct $(u_0, \bm{\theta})$ pairs with lower parameter counts, except FNO-2D on advection--diffusion (Section~\ref{sec:exp_setup}). Here 1D PI-WCE (Soft-IC) in Table~\ref{tab:baselines_full} uses the mode-$\bm{0}$-only IC penalty of Table~\ref{tab:ablation}, unlike the full-mode 2D Soft-IC penalty in Table~\ref{tab:spde_2d}. Most auxiliary models train for $3{,}000$ epochs using cosine-decayed learning rates ($10^{-3}{\to}5{\times}10^{-5}$) for physics/WCE-NO, a constant $10^{-3}$ rate for Mean-Field, and a $2{\times}10^{-3}$ rate for supervised runs, whereas three-tier PI-WCE retains its benchmark-specific training budgets. Six-thread CPU MC takes $3.66\,\mathrm{s}$ (advection--diffusion) and $7.98\,\mathrm{s}$ (Burgers) for $4{,}096$ paths ($3.44\,\mathrm{s}$ and $11.97\,\mathrm{s}$ for $8{,}000$), reported separately from network training time in Table~\ref{tab:baselines_full}; Section~\ref{sec:scaling_baselines} reports synchronized CPU inference.

Across Tables~\ref{tab:baselines_full}--\ref{tab:multiseed_fairness}, all methods are evaluated against a $3{,}000$-path CPU MC test draw (seed $999$, step $\Delta t = 10^{-3}$) on a fixed test IC (seed $2026$). Both tables compute $W_1(T)$ from a unified $500$-sample Gaussian moment approximation $\mathcal{N}(\hat{u}_{\bm{0}}(\cdot, T), \widehat{V}(\cdot, T))$, which accounts for the $2.4{\times}\text{--}2.8{\times}$ shift in $W_1(T)$ and minor Burgers OOD variance shift relative to the full Wick--Hermite polynomial reconstruction in Table~\ref{tab:main_results} against GPU MC.

Only the frozen PI-WCE checkpoints are shared between Tables~\ref{tab:baselines_full} and~\ref{tab:multiseed_fairness}. Supervised baselines in Table~\ref{tab:multiseed_fairness} are independent three-seed ($42$--$44$) CPU re-runs trained on a separate $4{,}096$-path MC draw instead of a superset of the single-seed GPU runs in Table~\ref{tab:baselines_full}. Under fixed-data OOD extrapolation sensitivity, this separate draw explains why seed-$42$ supervised entries such as Burgers OOD WCE-NO variance ($0.6695$ vs.\ $3.7590 \pm 0.5517$) fall outside the three-seed CPU interval in Table~\ref{tab:multiseed_fairness}. Longer training further degrades supervised baselines in Table~\ref{tab:multiseed_fairness} due to fixed $16$-pair data overfitting instead of capacity-matched superiority. To separate data scarcity from network capacity, Table~\ref{tab:capacity_matched_wceno} isolates capacity-matched three-tier supervised WCE-NO trained on up to $32{,}768$ offline CPU paths against label-free PI-WCE.

\begin{table}[pos=!htbp]
\centering
\caption{\textbf{Extended $11$-model comparison (seed $42$, Tesla T4 GPU, $4{,}096$-MC training, $3{,}000$-MC eval).}}
\label{tab:baselines_full}
{\scriptsize\setlength{\tabcolsep}{2.2pt}\setlength{\aboverulesep}{0.35ex}\setlength{\belowrulesep}{0.35ex}\renewcommand{\arraystretch}{0.95}%
\begin{tabular}{llccccc}
\toprule
Benchmark & Method & MC & Ep. & Params & Train (+MC) & $\mathrm{RelL}_2(\mathbb{E})$ / $\mathrm{RelL}_2(\mathrm{Var})$ / $W_1(T)$ \\
\midrule
Adv.--Diff.\ (Test 0) & PI-WCE (Three-tier, Ours) & $0$ & $5\text{k}$ & $523{,}392$ & $1{,}016.5\,\mathrm{s}$ & $\mathbf{0.0084} / \mathbf{0.0536} / \mathbf{0.0156}$ \\
Adv.--Diff.\ (Test 0) & WCE-NO (Supervised) & $4.1\text{k}$ & $3\text{k}$ & $143{,}680$ & $18.2(+3.66)\,\mathrm{s}$ & $0.1667 / 1.0263 / 0.0851$ \\
Adv.--Diff.\ (Test 0) & KL-PI-DeepONet & $0$ & $3\text{k}$ & $92{,}160$ & $47.2\,\mathrm{s}$ & $0.0896 / 0.2160 / 0.0229$ \\
Adv.--Diff.\ (Test 0) & PI-WCE (Mean-Pool) & $0$ & $3\text{k}$ & $143{,}680$ & $118.0\,\mathrm{s}$ & $0.0413 / 0.1374 / 0.0235$ \\
Adv.--Diff.\ (Test 0) & PI-WCE (Soft-IC) & $0$ & $3\text{k}$ & $143{,}680$ & $112.7\,\mathrm{s}$ & $0.0602 / 0.6574 / 0.0438$ \\
Adv.--Diff.\ (Test 0) & Truncated WCE ($P=1$) & $0$ & $3\text{k}$ & $143{,}040$ & $115.9\,\mathrm{s}$ & $0.0463 / 0.1083 / 0.0260$ \\
Adv.--Diff.\ (Test 0) & FNO-2D (Supervised) & $4.1\text{k}$ & $3\text{k}$ & $595{,}458$ & $28.0(+3.66)\,\mathrm{s}$ & $0.1044 / 0.6756 / 0.0619$ \\
Adv.--Diff.\ (Test 0) & Vanilla DeepONet & $4.1\text{k}$ & $3\text{k}$ & $141{,}634$ & $11.8(+3.66)\,\mathrm{s}$ & $0.1989 / 0.2794 / 0.0821$ \\
Adv.--Diff.\ (Test 0) & SDEONet (Pathwise) & $4.1\text{k}$ & $3\text{k}$ & $92{,}161$ & $14.0(+3.66)\,\mathrm{s}$ & $0.2662 / 0.7530 / 0.1392$ \\
Adv.--Diff.\ (Test 0) & gPC-DeepONet & $4.1\text{k}$ & $3\text{k}$ & $92{,}623$ & $10.2(+3.66)\,\mathrm{s}$ & $0.1889 / 0.9271 / 0.0799$ \\
Adv.--Diff.\ (Test 0) & Mean-Field PI-DeepONet & $0$ & $3\text{k}$ & $104{,}576$ & $37.7\,\mathrm{s}$ & $0.1183 / 0.5646 / 0.1177$ \\
\midrule
Burgers (OOD $\sigma{=}0.30$) & PI-WCE (Three-tier, Ours) & $0$ & $8\text{k}$ & $1{,}930{,}368$ & $2{,}906.3\,\mathrm{s}$ & $\mathbf{0.0154} / \mathbf{0.2033} / \mathbf{0.0657}$ \\
Burgers (OOD $\sigma{=}0.30$) & WCE-NO (Supervised) & $4.1\text{k}$ & $3\text{k}$ & $566{,}144$ & $18.5(+7.98)\,\mathrm{s}$ & $0.1247 / 0.6695 / 0.1241$ \\
Burgers (OOD $\sigma{=}0.30$) & KL-PI-DeepONet & $0$ & $3\text{k}$ & $93{,}440$ & $49.6\,\mathrm{s}$ & $0.3650 / 0.9315 / 0.3256$ \\
Burgers (OOD $\sigma{=}0.30$) & PI-WCE (Mean-Pool) & $0$ & $3\text{k}$ & $566{,}144$ & $268.8\,\mathrm{s}$ & $0.1141 / 0.6225 / 0.0856$ \\
Burgers (OOD $\sigma{=}0.30$) & PI-WCE (Soft-IC) & $0$ & $3\text{k}$ & $566{,}144$ & $261.3\,\mathrm{s}$ & $0.1187 / 0.5642 / 0.0750$ \\
Burgers (OOD $\sigma{=}0.30$) & Truncated WCE ($P=1$) & $0$ & $3\text{k}$ & $550{,}784$ & $119.6\,\mathrm{s}$ & $0.1058 / 0.4041 / 0.0825$ \\
Burgers (OOD $\sigma{=}0.30$) & FNO-2D (Supervised) & $4.1\text{k}$ & $3\text{k}$ & $595{,}426$ & $22.9(+7.98)\,\mathrm{s}$ & $0.1814 / 1.6880 / 0.1681$ \\
Burgers (OOD $\sigma{=}0.30$) & Vanilla DeepONet & $4.1\text{k}$ & $3\text{k}$ & $141{,}378$ & $11.7(+7.98)\,\mathrm{s}$ & $0.2423 / 1.0000 / 0.2190$ \\
Burgers (OOD $\sigma{=}0.30$) & SDEONet (Pathwise) & $4.1\text{k}$ & $3\text{k}$ & $93{,}441$ & $14.1(+7.98)\,\mathrm{s}$ & $0.3009 / 0.8396 / 0.2512$ \\
Burgers (OOD $\sigma{=}0.30$) & gPC-DeepONet & $4.1\text{k}$ & $3\text{k}$ & $100{,}360$ & $10.4(+7.98)\,\mathrm{s}$ & $0.2205 / 0.6174 / 0.1473$ \\
Burgers (OOD $\sigma{=}0.30$) & Mean-Field PI-DeepONet & $0$ & $3\text{k}$ & $104{,}384$ & $38.6\,\mathrm{s}$ & $0.1590 / 0.8662 / 0.1589$ \\
\bottomrule
\end{tabular}%
}
\par\smallskip\noindent\parbox{\textwidth}{\footnotesize Parenthetical (+MC) gives offline $4{,}096$-path CPU MC cost; unsynchronized GPU inference timings are omitted in favor of synchronized CPU latencies in Section~\ref{sec:scaling_baselines}. Multi-seed core baselines appear in Table~\ref{tab:main_results}.}
\end{table}

\begin{table}[pos=!htbp]
\centering
\caption{\textbf{Three-seed ($42$--$44$) and matched-epoch baseline audit ($4{,}096$-MC training, $3{,}000$-MC CPU evaluation).}}
\label{tab:multiseed_fairness}
{\scriptsize\setlength{\tabcolsep}{3.6pt}\setlength{\aboverulesep}{0.35ex}\setlength{\belowrulesep}{0.35ex}\renewcommand{\arraystretch}{0.95}%
\begin{tabular}{llccc}
\toprule
Benchmark & Method (Epochs) & $\mathrm{RelL}_2(\mathbb{E}) \downarrow$ & $\mathrm{RelL}_2(\mathrm{Var}) \downarrow$ & $W_1(T) \downarrow$ \\
\midrule
Adv.--Diff. & PI-WCE (Three-tier, $5\text{k}$, 0 MC) & $\mathbf{0.0063{\pm}0.0019}$ & $\mathbf{0.0525{\pm}0.0010}$ & $\mathbf{0.0154{\pm}0.0001}$ \\
Adv.--Diff. & WCE-NO ($3\text{k} / 5\text{k}$) & $0.0966{\pm}0.0647/0.0975{\pm}0.0653$ & $0.7629{\pm}0.5098/0.7215{\pm}0.5155$ & $0.0610{\pm}0.0350/0.0603{\pm}0.0355$ \\
Adv.--Diff. & Vanilla DeepONet ($3\text{k} / 5\text{k}$) & $0.1861{\pm}0.1283/0.2573{\pm}0.1227$ & $0.7551{\pm}0.4242/1.0008{\pm}0.0015$ & $0.1259{\pm}0.0533/0.1405{\pm}0.0299$ \\
Adv.--Diff. & SDEONet ($3\text{k} / 5\text{k}$) & $0.2990{\pm}0.1265/0.3718{\pm}0.1676$ & $1.1315{\pm}0.3889/1.1293{\pm}0.3399$ & $0.1806{\pm}0.0666/0.2413{\pm}0.0965$ \\
Adv.--Diff. & gPC-DeepONet ($3\text{k} / 5\text{k}$) & $0.1460{\pm}0.0793/0.2093{\pm}0.1139$ & $0.5157{\pm}0.2774/1.4101{\pm}1.1701$ & $0.0631{\pm}0.0371/0.1147{\pm}0.0526$ \\
\midrule
Burgers OOD & PI-WCE (Three-tier, $8\text{k}$, 0 MC) & $\mathbf{0.0178{\pm}0.0035}$ & $\mathbf{0.1994{\pm}0.0073}$ & $\mathbf{0.0666{\pm}0.0010}$ \\
Burgers OOD & WCE-NO ($3\text{k} / 8\text{k}$) & $0.2195{\pm}0.1174/0.2338{\pm}0.1292$ & $3.7590{\pm}0.5517/3.9167{\pm}1.2263$ & $0.2434{\pm}0.0329/0.2360{\pm}0.0499$ \\
Burgers OOD & Vanilla DeepONet ($3\text{k} / 8\text{k}$) & $0.2058{\pm}0.0995/0.5262{\pm}0.0783$ & $1.3303{\pm}0.8181/0.9963{\pm}0.0064$ & $0.1785{\pm}0.0748/0.2782{\pm}0.0868$ \\
Burgers OOD & SDEONet ($3\text{k} / 8\text{k}$) & $0.3375{\pm}0.1453/0.4518{\pm}0.2266$ & $0.7680{\pm}0.0566/0.8750{\pm}0.0649$ & $0.2481{\pm}0.0721/0.2771{\pm}0.0579$ \\
Burgers OOD & gPC-DeepONet ($3\text{k} / 8\text{k}$) & $0.2153{\pm}0.0620/0.5168{\pm}0.1357$ & $0.4851{\pm}0.1267/0.6836{\pm}0.2053$ & $0.1043{\pm}0.0214/0.3053{\pm}0.1197$ \\
\bottomrule
\end{tabular}%
}
\par\smallskip\noindent\parbox{\textwidth}{\footnotesize Three-seed CPU re-runs (sharing only the frozen PI-WCE checkpoints with Table~\ref{tab:baselines_full}); Gaussian-moment $W_1(T)$, \textbf{bold} = best.}
\end{table}

\begin{table}[pos=!htbp]
\centering
\caption{\textbf{Capacity- and data-matched three-tier supervised WCE-NO versus label-free PI-WCE (seeds $42$--$44$, CPU).}}
\label{tab:capacity_matched_wceno}
{\scriptsize\setlength{\tabcolsep}{2.2pt}\setlength{\aboverulesep}{0.35ex}\setlength{\belowrulesep}{0.35ex}\renewcommand{\arraystretch}{0.95}%
\begin{tabular}{llcccc}
\toprule
Benchmark (Params) & Method (MC Pairs, Ep.) & Cost ($T_{\mathrm{MC}}+T_{\mathrm{tr}}$) & Reg.~1 ($\mathbb{E}/\mathrm{Var}$ vs.\ MC) & Reg.~2 ($\mathbb{E}/\mathrm{Var}$ vs.\ MC) & Reg.~2 ($\mathrm{Var}$ vs.\ WCE) \\
\midrule
Adv.--Diff.\ ($523\text{k}$) & PI-WCE 3-tier ($0$ MC) & GPU $1{,}016.5\,\mathrm{s}$ & $\mathbf{0.0050}/\mathbf{0.0509}$ & $\mathbf{0.0160}/\mathbf{0.0542}$ & $\mathbf{0.0214\pm0.0028}$ \\
Adv.--Diff.\ ($523\text{k}$) & Sup.\ 3-tier ($16{\times}256$, $1\text{k}$) & $3.7+48.4\,\mathrm{s}$ & $0.0664/0.2173$ & $0.1663/0.5313$ & $0.5416\pm0.0476$ \\
Adv.--Diff.\ ($523\text{k}$) & Sup.\ 3-tier ($128{\times}256$, $699$) & $18.1+35.2\,\mathrm{s}$ & $0.0196/0.0772$ & $0.0967/0.2297$ & $0.2275\pm0.0275$ \\
\midrule
Burgers ($1.93\text{M}$) & PI-WCE 3-tier ($0$ MC) & GPU $2{,}906.3\,\mathrm{s}$ & $\mathbf{0.0059}/\mathbf{0.1834}$ & $\mathbf{0.0178}/\mathbf{0.1994}$ & $\mathbf{0.2001\pm0.0077}$ \\
Burgers ($1.93\text{M}$) & Sup.\ 3-tier ($16{\times}256$, $386$) & $6.7+54.2\,\mathrm{s}$ & $0.1365/0.5637$ & $0.2002/1.1588$ & $1.1966\pm0.0463$ \\
Burgers ($1.93\text{M}$) & Sup.\ 3-tier ($64{\times}256$, $477$) & $28.0+70.6\,\mathrm{s}$ & $0.0601/0.2611$ & $0.1123/0.5667$ & $0.5936\pm0.2162$ \\
\bottomrule
\end{tabular}%
}
\par\smallskip\noindent\parbox{\textwidth}{\footnotesize Unified CPU seed-$999$ $3{,}000$-MC and Exact/Classical WCE evaluation (IC seed $15$ Adv.--Diff., $2026$ Burgers; Reg.~1/2: Test~0/1 Adv.--Diff., In-Dist/OOD $\sigma{=}0.30$ Burgers). Supervised CPU wall times are per-seed means ($+$ offline MC generation).}
\end{table}

\FloatBarrier
\section{Stochastic Resolution, Latent Capacity, and Convergence Audits}
\label{app:wce_scaling}
Tables~\ref{tab:kt_convergence}--\ref{tab:ref_convergence_app} document temporal-basis, spatial-basis, latent-rank, multi-axis WCE, and spatial--temporal reference convergence diagnostics supporting Sections~\ref{sec:error_attr}, \ref{sec:aposteriori_assessment}, \ref{sec:modal_decomp}, and~\ref{sec:basis_rank}. In Table~\ref{tab:kt_convergence}, WCE-$95\%$ conditional envelopes span $0.79\text{--}3.84$ to $24.33\text{--}27.91\,\mathrm{pp}$ (MC spread in Table~\ref{tab:mc_convergence}), with classical WCE $95\%$ bootstrap CIs $[0.2244, 0.2549]$ for $K_t = 2$ alongside $[0.1350, 0.1699]$ for $K_t = 3$ and $[0.0699, 0.1057]$ for $K_t = 5$; neural columns report point estimates on the same $3{,}000$-MC draw because original single-tier checkpoints were not retained. Raising rank $r = 256 \to 384$ in Table~\ref{tab:rank_kx5_app} ($220$ epochs, seed $42$) cuts WCE-referenced mean error ($30.6\% \to 18.7\%$; variance $31.3\% \to 30.6\%$, vs.\ MC $35.7\% \to 38.3\%$). In Table~\ref{tab:multiaxis_wce}, the upper block evaluates the canonical IC, while the lower block averages three ICs (canonical seed~$2026$ plus locked indices~$0, 1$); fixed $K_t = 4$ holds $M = 12$ and fixed $P = 2$ spans $M \in \{6, 9, 15, 21\}$ and $N_{\mathrm{nnz}} \in \{406, 1{,}135, 4{,}456, 11{,}341\}$.

Across all $30$ tested $(N_x, \Delta t)$ pairs in Table~\ref{tab:ref_convergence_app} (such as $(64, 2.5{\times}10^{-4})$ and $(128, 10^{-3})$, as well as $(128, 2.5{\times}10^{-4})$ and $(256, 10^{-3})$), the grid errors obey $E_{\mathrm{grid}}^{\mathbb{E}} \le 6.10{\times}10^{-5}$ and $E_{\mathrm{grid}}^{V} \le 6.30{\times}10^{-4}$ ($\le 1.93{\times}10^{-4}$ for $\Delta t \le 10^{-3}$). Under those same refinements, $B_{\mathrm{linear}}$ varies by at most $0.00015$, while $\mathcal{R}_{\mathrm{rad}}$ shifts by at most $0.1\,\mathrm{pp}$ and $\mathcal{C}_{\mathcal{F}}$ by at most $0.01\times$. For the reference-free Burgers bounds of Corollary~\ref{cor:ref_free_burgers} (Section~\ref{sec:aposteriori_assessment}), single-seed spatial refinement across $N_x \in \{64, 128, 256\}$ stabilizes $\int_0^T \hat{\beta}\,\mathrm{d}t$ at $1.4954 \to 1.4959 \to 1.4962$ at $\nu = 0.04$ ($I_{\mathrm{eff}}(T) = 9.86\times$ to $9.87\times$) and $1.9089 \to 1.9106 \to 1.9111$ at $\nu = 0.015$ ($I_{\mathrm{eff}}(T) = 8.56\times$ to $8.57\times$). Temporal refinement from $N_t = 21$ to $N_t = 81$ on In-Dist shifts $\eta(T)$ from $0.1222$ to $0.1241$, keeping all changes within $1.6\%$ (per-viscosity bound summaries appear in Table~\ref{tab:cor3_by_nu_app}, Section~\ref{app:reg_sensitivity}).

\begin{table}[pos=!htbp]
\centering
\caption{\textbf{Single-seed temporal-basis sensitivity on 1D Allen--Cahn ($K_x{=}3, P{=}2, r{=}128$, matching Fig.~\ref{fig:ablation}(b)).}}
\label{tab:kt_convergence}
{\scriptsize\setlength{\tabcolsep}{2.4pt}\setlength{\aboverulesep}{0.35ex}\setlength{\belowrulesep}{0.35ex}\renewcommand{\arraystretch}{0.95}%
\begin{tabular}{cccccccc}
\toprule
$(K_x, K_t, P)$ & $(M, J)$ & Aggregation \& Head & \makecell{$\mathrm{RelL}_2(\mathrm{Var})$ \\ (WCE vs.\ MC)} & $\mathrm{RelL}_2(\mathbb{E}[u]) \downarrow$ & $\mathrm{RelL}_2(\mathrm{Var}[u]) \downarrow$ & $W_1(T) \downarrow$ & \makecell{$\mathrm{LB}_{\mathrm{MC}}$ on \\ $E_{\mathrm{NN\text{-}WCE}}$} \\
\midrule
$(3, 2, 2)$ & $(6, 28)$ & Parseval + Orth-Init & $0.2383 \pm 0.0078$ & $0.0435$ & $0.2628$ & $0.0268$ & $0.0245$ \\
$(3, 3, 2)$ & $(9, 55)$ & Parseval + Orth-Init & $0.1501 \pm 0.0085$ & $0.0356$ & $\mathbf{0.1930}$ & $0.0216$ & $0.0429$ \\
$(3, 5, 2)$ & $(15, 136)$ & Parseval + Orth-Init & $0.0839 \pm 0.0088$ & $0.1003$ & $0.2025$ & $0.0753$ & $0.1186$ \\
$(3, 5, 2)$ & $(15, 136)$ & Mean-Pool (MLP Head) & $0.0839 \pm 0.0088$ & $\mathbf{0.0306}$ & $0.3490$ & $\mathbf{0.0187}$ & $0.2651$ \\
\midrule
\multicolumn{8}{l}{\textbf{Controlled three-tier Allen--Cahn ($K_x{=}1, P{=}2, r{=}64 > J$, $900$ ep., seeds $42$--$44$, vs.\ $10^4$-MC)}} \\
$(1, 2, 2)$ & $(2, 6)$ & Three-tier ($r{=}64$) & $0.2258$ & $0.0248$ (WCE) & $0.2298 \pm 0.0060$ & --- & $0.0830$ (NN-WCE) \\
$(1, 3, 2)$ & $(3, 10)$ & Three-tier ($r{=}64$) & $0.1404$ & $0.0253$ (WCE) & $0.1529 \pm 0.0092$ & --- & $0.0836$ (NN-WCE) \\
$(1, 5, 2)$ & $(5, 21)$ & Three-tier ($r{=}64$) & $0.0768$ & $0.0241$ (WCE) & $\mathbf{0.1140 \pm 0.0017}$ & --- & $0.0889$ (NN-WCE) \\
\bottomrule
\end{tabular}%
}
\par\smallskip\noindent\parbox{\textwidth}{\footnotesize Upper: $3{,}000$ ep., s42, $N_x{=}64$, $(\varepsilon{=}0.08, \sigma{=}0.12)$ vs.\ $3{,}000$-MC; $\mathrm{LB}_{\mathrm{MC}} = \big|\|\mathrm{Var}[\hat{u}] - V_{\mathrm{MC}}\|_2 - \|\mathrm{Var}[u_{\mathrm{WCE}}] - V_{\mathrm{MC}}\|_2\big| / \|V_{\mathrm{MC}}\|_2$. Lower: $(\varepsilon{=}0.08, \sigma{=}0.20)$, $r{=}64 > J$, listing exact NN-WCE mean (Col.~5) and var (Col.~8) errors ($232/222/451\,\mathrm{s}$ CPU/seed).}
\end{table}

\begin{table}[pos=!htbp]
\centering
\caption{\textbf{Spatial noise-resolution ($K_x$) and latent-rank ($r$) sensitivity on two-tier 1D Burgers (seed $42$).}}
\label{tab:kx_rank_ablation}
{\scriptsize\setlength{\tabcolsep}{4.0pt}\setlength{\aboverulesep}{0.35ex}\setlength{\belowrulesep}{0.35ex}\renewcommand{\arraystretch}{0.95}%
\begin{tabular}{llcccc}
\toprule
Study & Config & $(M, J)$ & Time (s) & In-Dist ($\mathbb{E} / \mathrm{Var} / W_1$) $\downarrow$ & OOD ($\mathbb{E} / \mathrm{Var} / W_1$) $\downarrow$ \\
\midrule
Spatial Basis & $K_x = 1$ ($r=256$) & $(5, 21)$ & $269.8$ & $0.0663 / 0.4084 / 0.0540$ & $0.0784 / 0.4396 / 0.0701$ \\
Spatial Basis & $K_x = 3$ ($r=256$) & $(15, 136)$ & $679.3$ & $0.0600 / \mathbf{0.4034} / 0.0450$ & $\mathbf{0.0603} / \mathbf{0.3897} / \mathbf{0.0479}$ \\
Spatial Basis & $K_x = 5$ ($r=256, B=8$) & $(25, 351)$ & $733.5$ & $\mathbf{0.0565} / 0.4816 / \mathbf{0.0349}$ & $0.0659 / 0.4962 / 0.0520$ \\
\midrule
Latent Rank & $r = 64$ ($K_x = 3$) & $(15, 136)$ & $658.3$ & $\mathbf{0.0504} / 0.4962 / \mathbf{0.0455}$ & $\mathbf{0.0570} / 0.4963 / \mathbf{0.0519}$ \\
Latent Rank & $r = 128$ ($K_x = 3$) & $(15, 136)$ & $667.5$ & $0.0588 / 0.4657 / 0.0508$ & $0.0696 / 0.4566 / 0.0525$ \\
Latent Rank & $r = 256$ ($r > J$) & $(15, 136)$ & $681.4$ & $0.0620 / \mathbf{0.4079} / 0.0489$ & $0.0639 / \mathbf{0.3916} / \mathbf{0.0511}$ \\
\bottomrule
\end{tabular}%
}
\par\smallskip\noindent\parbox{\textwidth}{\footnotesize $3{,}000$ Tesla T4 updates ($K_t{=}5, P{=}2, r_0{=}128$) vs.\ same-$K_x$, $3{,}000$-MC; best per block \textbf{bold}. Batch size $B = 32$ ($96{,}000$ profile samples) for $K_x \in \{1, 3\}$ and $B = 8$ ($24{,}000$ samples) at $K_x = 5$ ($J = 351 > 200$). Evaluated on test IC seed $2026$ ($N_x = 64$, $\Delta t = 10^{-3}$, MC seed $999$); the two blocks execute $K_x = 3, r = 256$ in separate GPU runs.}
\end{table}

\begin{table}[pos=!htbp]
\centering
\caption{\textbf{Spatial-basis convergence and rank sensitivity on 1D advection--diffusion (vs.\ $K_x{=}9$, $10^4$-MC).}}
\label{tab:rank_kx5_app}
{\scriptsize\setlength{\tabcolsep}{2.0pt}\setlength{\aboverulesep}{0.35ex}\setlength{\belowrulesep}{0.35ex}\renewcommand{\arraystretch}{0.95}%
\begin{tabular}{lccccccc}
\toprule
Configuration & $(M, J)$ & Rank $r$ & \makecell{$\mathrm{RelL}_2(\mathbb{E})$ \\ (vs.\ WCE)} & \makecell{$\mathrm{RelL}_2(\mathrm{Var})$ \\ (vs.\ WCE)} & \makecell{WCE Gap \\ vs.\ $K_x{=}9$} & \makecell{NN Var \\ vs.\ $K_x{=}9$} & Train Time \\
\midrule
$K_x = 1$ / $K_x = 3$ & $(5, 21)$ / $(15, 136)$ & $384$ & $0.184 / 0.192$ & $0.185 / 0.289$ & $0.572 / 0.259$ & $0.619 / 0.428$ & --- \\
$K_x = 5$, $r < J$ & $(25, 351)$ & $64 / 128$ & $0.292 / 0.301$ & $0.430 / 0.319$ & $0.184$ & $0.496 / 0.363$ & --- \\
$K_x = 5$, $r \approx J$ / $r > J$ & $(25, 351)$ & $256 / 384$ & $0.306 / \mathbf{0.187}$ & $0.313 / \mathbf{0.306}$ & $0.184$ & $\mathbf{0.357} / 0.383$ & $99.8\,\mathrm{s} / 162.8\,\mathrm{s}$ \\
\midrule
\multicolumn{8}{l}{\textbf{Matched-budget trace-class $Q$-Wiener convergence ($K_t{=}3, P{=}2, B{=}16, r{=}160 > J$, $w_j = (1 + \lfloor j/2 \rfloor)^{-2}$)}} \\
$K_x = 1$ & $(3, 10)$ & $160$ & $0.0969$ & $0.1259$ & $0.1292$ & $0.1983$ & $90.8\,\mathrm{s}$ \\
$K_x = 3$ & $(9, 55)$ & $160$ & $0.0965$ & $0.1337$ & $0.0968$ & $0.1841$ & $109.6\,\mathrm{s}$ \\
$K_x = 5$ & $(15, 136)$ & $160$ & $0.0970$ & $0.1395$ & $\mathbf{0.0957}$ & $\mathbf{0.1760}$ & $190.8\,\mathrm{s}$ \\
\bottomrule
\end{tabular}%
}
\par\smallskip\noindent\parbox{\textwidth}{\footnotesize Upper: $220$ epochs, seed $42$, $24{\times}10$ grid ($v{=}0.6, \nu{=}0.05, \sigma{=}0.20, K_t{=}5, P{=}2$) vs.\ $K_x{=}9$, $10^4$-MC (seed $314$; distinct from Table~\ref{tab:multiaxis_wce}). Lower: $250$ epochs, seed $42$, $24{\times}8$ collocation, $64{\times}21$ eval ($v{=}0.6, \nu{=}0.05, \sigma{=}0.25$) vs.\ trace-class $K_x{=}9$, $10^4$-MC (seed $314$). Best per block \textbf{bold}.}
\end{table}

\begin{table}[pos=!htbp]
\centering
\caption{\textbf{Multi-axis and disentangled finite-WCE sensitivity on Burgers and Allen--Cahn.}}
\label{tab:multiaxis_wce}
{\scriptsize\setlength{\tabcolsep}{1.8pt}\setlength{\aboverulesep}{0.35ex}\setlength{\belowrulesep}{0.35ex}\renewcommand{\arraystretch}{0.95}%
\resizebox{\textwidth}{!}{%
\begin{tabular}{llccccc}
\toprule
Axis & Config & $(M, J)$ & $N_{\mathrm{nnz}}$ & $\mathrm{RelL}_2(\mathbb{E})$ & $\mathrm{RelL}_2(\mathrm{Var})$ & $\mathrm{RelL}_2(\mathrm{Var}_T)$ \\
\midrule
Burgers $(K_t, P)$ & $(3, 2, 2)$ / $(3, 3, 2)$ & $(6, 28)$ / $(9, 55)$ & $406 / 1{,}135$ & $0.0113 / 0.0068$ & $0.2965 / 0.1603$ & $0.1527 / 0.0565$ \\
Burgers $(K_t, P)$ & $(3, 5, 1)$ ($P{=}1$) & $(15, 16)$ & $46$ & $0.0080$ & $0.1796$ & $0.1890$ \\
Burgers $(K_t, P)$ & $(3, 5, 2)$ (default) & $(15, 136)$ & $4{,}456$ & $0.0044$ & $0.0806$ & $0.0621$ \\
Burgers $(K_t, P)$ & $(3, 7, 2)$ / $(3, 4, 3)$ & $(21, 253)$ / $(12, 455)$ & $11{,}341 / 42{,}835$ & $0.0038 / 0.0051$ & $\mathbf{0.0642} / 0.0979$ & $0.0648 / \mathbf{0.0355}$ \\
\midrule
Allen--Cahn $(K_t, P)$ & $(3, 2, 2)$ / $(3, 3, 2)$ & $(6, 28)$ / $(9, 55)$ & $406 / 1{,}135$ & $0.0023 / 0.0016$ & $0.2493 / 0.1598$ & $0.0101 / 0.0030$ \\
Allen--Cahn $(K_t, P)$ & $(3, 5, 1)$ ($P{=}1$) & $(15, 16)$ & $46$ & $0.0012$ & $0.0827$ & $0.0228$ \\
Allen--Cahn $(K_t, P)$ & $(3, 5, 2)$ / $(3, 7, 2)$ & $(15, 136)$ / $(21, 253)$ & $4{,}456 / 11{,}341$ & $0.0012 / \mathbf{0.0011}$ & $0.0925 / \mathbf{0.0647}$ & $0.0026 / \mathbf{0.0024}$ \\
Allen--Cahn $(K_t, P)$ & $(3, 4, 3)$ ($P{=}3$) & $(12, 455)$ & $42{,}835$ & $0.0014$ & $0.1179$ & $0.0028$ \\
\midrule
Burgers $K_x$ (vs.\ $K_x{=}9$) & WCE $K_x{=}1 / 3 / 5$ & $J{=}21 / 136 / 351$ & $18{,}551$ ($K_x{=}5$) & $0.0090 / 0.0046 / 0.0037$ & $0.5911 / 0.2727 / \mathbf{0.1953}$ & --- \\
Burgers $K_x$ (vs.\ $K_x{=}9$) & $10^4$-MC $K_x{=}5 / 7$ & --- & --- & $0.0037 / 0.0036$ & $0.0901 / \mathbf{0.0388}$ & --- \\
\midrule
\multicolumn{7}{l}{\textbf{Disentangled 3-IC $10^4$-MC Audit} ($5\text{k}/5\text{k}$ MC split $0.0264 / 0.0283 / 0.0293$; 3-seed three-tier vs.\ $10^4$-MC: $0.1397 / 0.1040 / 0.0875$)} \\
Burgers In-Dist ($K_t{=}4$) & $P{=}1 / 2 / 3$ & $13 / 91 / 455$ & $37 / 2{,}431 / 42{,}835$ & $0.0015 / 0.0013 / 0.0013$ & $0.1125 / 0.1023 / 0.1025$ & $0.0463 / 0.0146 / \mathbf{0.0124}$ \\
Burgers In-Dist ($P{=}2$) & $K_t{=}2 / 3 / 5 / 7$ & $28 / 55 / 136 / 253$ & $406\text{--}11{,}341$ & $0.0022 / 0.0016 / \mathbf{0.0012} / \mathbf{0.0012}$ & $0.3033 / 0.1728 / 0.0716 / \mathbf{0.0458}$ & $0.1620 / 0.0468 / 0.0157 / 0.0165$ \\
Allen--Cahn In-Dist ($K_t{=}4$) & $P{=}1 / 2 / 3$ & $13 / 91 / 455$ & $37 / 2{,}431 / 42{,}835$ & $0.0012 / 0.0013 / 0.0013$ & $0.1192 / 0.1288 / 0.1287$ & $0.0180 / \mathbf{0.0086} / \mathbf{0.0086}$ \\
Allen--Cahn In-Dist ($P{=}2$) & $K_t{=}2 / 3 / 5 / 7$ & $28 / 55 / 136 / 253$ & $406\text{--}11{,}341$ & $0.0022 / 0.0015 / 0.0011 / \mathbf{0.0010}$ & $0.2721 / 0.1745 / 0.1011 / \mathbf{0.0707}$ & $0.0180 / 0.0097 / \mathbf{0.0086} / \mathbf{0.0086}$ \\
Allen--Cahn OOD ($K_t{=}4$) & $P{=}1 / 2 / 3$ & $13 / 91 / 455$ & $37 / 2{,}431 / 42{,}835$ & $0.0046 / 0.0055 / 0.0055$ & $0.0938 / 0.1223 / 0.1218$ & $0.1132 / \mathbf{0.0148} / 0.0150$ \\
Allen--Cahn OOD ($P{=}2$) & $K_t{=}2 / 3 / 5 / 7$ & $28 / 55 / 136 / 253$ & $406\text{--}11{,}341$ & $0.0112 / 0.0074 / 0.0045 / \mathbf{0.0034}$ & $0.2577 / 0.1657 / 0.0961 / \mathbf{0.0673}$ & $0.0123 / 0.0147 / 0.0133 / \mathbf{0.0116}$ \\
\bottomrule
\end{tabular}%
}%
}
\par\smallskip\noindent\parbox{\textwidth}{\footnotesize Upper: Burgers OOD ($\nu{=}0.03, \sigma{=}0.30$) and Allen--Cahn In-Dist ($\varepsilon{=}0.08, \sigma{=}0.12$) vs.\ $20\text{k}$-MC ($\Delta t{=}5{\times}10^{-4}$); Burgers $K_x$ ($\nu{=}0.04, \sigma{=}0.20$) vs.\ $K_x{=}9, 10^4$-MC ($\Delta t{=}10^{-3}$). Lower: 3-IC mean vs.\ $10^4$-MC ($5\text{k}{+}5\text{k}$ paired seeds, $\Delta t{=}5{\times}10^{-4}$); \textbf{bold} = lowest per block.}
\end{table}

\begin{table}[pos=!htbp]
\centering
\caption{\textbf{Spatial and temporal reference convergence of Burgers WCE diagnostics (three-IC aggregate, $\sigma{=}0.15$).}}
\label{tab:ref_convergence_app}
{\scriptsize\setlength{\tabcolsep}{3.0pt}\setlength{\aboverulesep}{0.35ex}\setlength{\belowrulesep}{0.35ex}\renewcommand{\arraystretch}{0.95}%
\begin{tabular}{ccccccc}
\toprule
$\nu$ & $(N_x, \Delta t)$ & $E_{\mathrm{grid}}^{\mathbb{E}}\;(\times 10^{-5})$ & $E_{\mathrm{grid}}^{V}\;(\times 10^{-4})$ & $\Gamma$ & $B_{\mathrm{linear}}$ & $\mathcal{R}_{\mathrm{rad}}$ / $\mathcal{C}_{\mathcal{F}}$ \\
\midrule
$0.015$ & $(64, 2.0{\times}10^{-3})$ & $6.10$ & $6.30$ & $4.395$ & $-0.5765$ & $76.7\%$ / $1.82\times$ \\
$0.015$ & $(64, 1.0{\times}10^{-3})$ & $1.39$ & $1.42$ & $4.394$ & $-0.5765$ & $76.7\%$ / $1.82\times$ \\
$0.015$ & $(64, 5.0{\times}10^{-4})$ & $0.89$ & $0.54$ & $4.393$ & $-0.5765$ & $76.7\%$ / $1.82\times$ \\
$0.015$ & $(128, 5.0{\times}10^{-4})$ & $1.19$ & $0.74$ & $4.406$ & $-0.5764$ & $76.7\%$ / $1.82\times$ \\
$0.015$ & $(256, 5.0{\times}10^{-4})$ & $0.40$ & $0.42$ & $4.409$ & $-0.5765$ & $76.7\%$ / $1.82\times$ \\
$0.015$ & $(256, 2.5{\times}10^{-4})$ & Ref. & Ref. & $4.409$ & $-0.5765$ & $76.7\%$ / $1.82\times$ \\
\midrule
$0.020$ & $(64, 2.0{\times}10^{-3})$ & $5.30$ & $4.20$ & $3.602$ & $-0.4397$ & $74.9\%$ / $1.96\times$ \\
$0.020$ & $(64, 1.0{\times}10^{-3})$ & $2.55$ & $1.54$ & $3.601$ & $-0.4396$ & $74.9\%$ / $1.96\times$ \\
$0.020$ & $(64, 5.0{\times}10^{-4})$ & $2.11$ & $1.28$ & $3.600$ & $-0.4396$ & $74.9\%$ / $1.96\times$ \\
$0.020$ & $(128, 5.0{\times}10^{-4})$ & $2.36$ & $1.48$ & $3.607$ & $-0.4396$ & $74.9\%$ / $1.96\times$ \\
$0.020$ & $(256, 5.0{\times}10^{-4})$ & $1.16$ & $0.69$ & $3.609$ & $-0.4397$ & $74.9\%$ / $1.96\times$ \\
$0.020$ & $(256, 2.5{\times}10^{-4})$ & Ref. & Ref. & $3.609$ & $-0.4397$ & $74.9\%$ / $1.96\times$ \\
\midrule
$0.040$ & $(64, 2.0{\times}10^{-3})$ & $2.30$ & $1.33$ & $2.131$ & $-0.1263$ & $62.6\%$ / $2.26\times$ \\
$0.040$ & $(64, 1.0{\times}10^{-3})$ & $1.10$ & $0.63$ & $2.131$ & $-0.1263$ & $62.6\%$ / $2.25\times$ \\
$0.040$ & $(64, 5.0{\times}10^{-4})$ & $1.36$ & $0.82$ & $2.131$ & $-0.1262$ & $62.6\%$ / $2.25\times$ \\
$0.040$ & $(128, 5.0{\times}10^{-4})$ & $1.55$ & $0.93$ & $2.132$ & $-0.1262$ & $62.6\%$ / $2.26\times$ \\
$0.040$ & $(256, 5.0{\times}10^{-4})$ & $0.75$ & $0.52$ & $2.133$ & $-0.1263$ & $62.6\%$ / $2.26\times$ \\
$0.040$ & $(256, 2.5{\times}10^{-4})$ & Ref. & Ref. & $2.133$ & $-0.1263$ & $62.6\%$ / $2.26\times$ \\
\bottomrule
\end{tabular}%
}
\par\smallskip\noindent\parbox{\textwidth}{\footnotesize Three-IC aggregate (canonical seed~$2026$ plus median-/high-$\Gamma$ locked ICs, $\sigma{=}0.15$; distinct from Section~\ref{sec:modal_decomp}) on native grids vs.\ $(N_x{=}256, \Delta t{=}2.5{\times}10^{-4})$. All $30$-pair bounds are summarized in Section~\ref{app:wce_scaling}.}
\end{table}

\FloatBarrier
\section{Extended Closure, Covariance, Shift, and Hypothesis Audits}
\label{app:diag_cov}

Table~\ref{tab:classical_floor_broad} compares deterministic classical WCE against fine-step $10{,}000$-path MC references ($\Delta t = 5 \times 10^{-4}$), reporting shell modal errors $e_p = (\sum_{|\bm{\alpha}|=p}\|\hat{u}_{\bm{\alpha}} - u_{\bm{\alpha}}^{\mathrm{cl}}\|_2^2)^{1/2} / (\sum_{|\bm{\alpha}|=p}\|u_{\bm{\alpha}}^{\mathrm{cl}}\|_2^2)^{1/2}$. With $a = \|V_{\mathrm{cl}} - V_{\mathrm{MC}}\|_2 / \|V_{\mathrm{MC}}\|_2$ and $b = \|\widehat{V} - V_{\mathrm{cl}}\|_2 / \|V_{\mathrm{cl}}\|_2$, MC-normalized neural-to-WCE intervals $[b(1-a), b(1+a)]$ span $[14.00, 16.46]\%$ for Burgers In-Dist ($a = 8.10\%$), $[18.25, 21.77]\%$ for Burgers OOD ($a = 8.82\%$), $[1.66, 2.02]\%$ for Allen--Cahn In-Dist ($a = 9.72\%$), and $[4.13, 4.99]\%$ for Allen--Cahn OOD ($a = 9.41\%$). Terminal ($t = T$) order-$2$ variance shares equal $3.72\%$ (Burgers In-Dist) and $16.08\%$ (Burgers OOD), compared with $0.37\%$ (Allen--Cahn In-Dist) and $2.15\%$ (Allen--Cahn OOD). Canonical per-seed alignment cosines $\chi_V$ (seeds $42$--$44$) are $(+0.533, +0.538, +0.511)$ for Burgers In-Dist, $(+0.206, +0.201, +0.207)$ for Burgers OOD, $(+0.267, +0.300, +0.133)$ for Allen--Cahn In-Dist, and $(-0.334, -0.341, -0.311)$ for Allen--Cahn OOD.

\begin{figure}[pos=!htbp]
    \centering
    \includegraphics[width=0.94\textwidth]{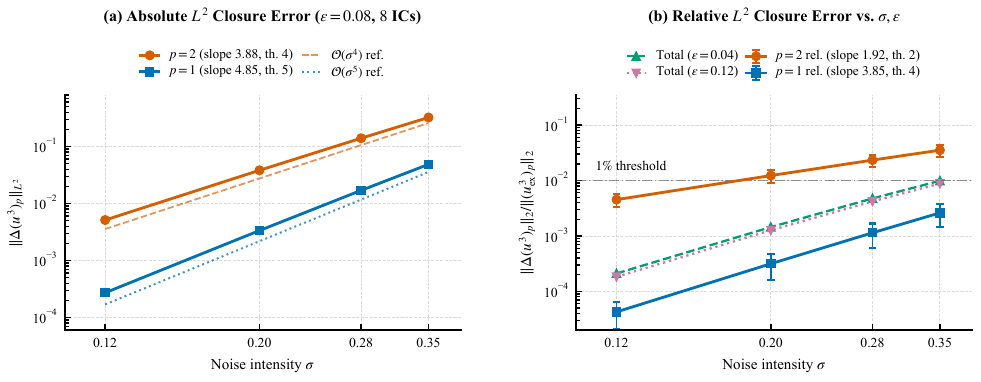}
    \caption{Allen--Cahn cubic closure scaling across $\sigma$ and $\varepsilon$ ($8$ profiles): (a) absolute $L^2$ defect $\|\Delta(u^3)_p\|_2$; (b) per-order and total relative error.}
    \label{fig:ac_closure}
\end{figure}

\begin{figure}[pos=!htbp]
    \centering
    \includegraphics[width=0.96\textwidth]{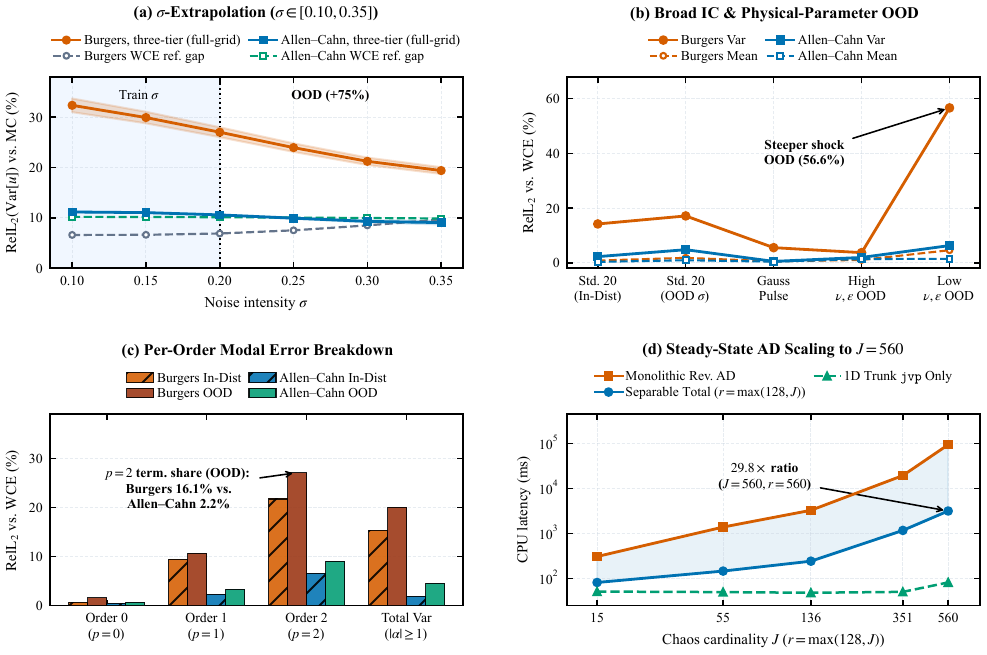}
    \caption{Generalization and scaling diagnostics: (a) $\sigma$ noise sweep; (b) unseen-IC, pulse, and parameter-OOD errors; (c) per-order modal errors; (d) CPU scaling to $J{=}560$.}
    \label{fig:broad_gen}
\end{figure}

\begin{table}[pos=!htbp]
\centering
\caption{\textbf{Finite-WCE reference gap versus neural modal approximation across nonlinear SPDEs ($M{=}15, P{=}2$, $10^4$-path MC, $\Delta t{=}5{\times}10^{-4}$).}}
\label{tab:classical_floor_broad}
{\scriptsize\setlength{\tabcolsep}{2.0pt}\setlength{\aboverulesep}{0.35ex}\setlength{\belowrulesep}{0.35ex}\renewcommand{\arraystretch}{0.95}%
\begin{tabular}{llcccccc}
\toprule
Benchmark (Regime) & Comparison & $\mathrm{RelL}_2(\mathbb{E})$ & $\mathrm{RelL}_2(\mathrm{Var})$ & $\mathrm{RelL}_2(\mathrm{Var}_T)$ & $p=1$ & $p=2$ & $p=2$ Share \\
\midrule
Burgers (In-Dist) & Class.\ WCE vs.\ $10^4$-MC & $0.0021$ & $0.0810$ & $0.0185$ & --- & --- & $2.44\%$ \\
Burgers (In-Dist) & Three-tier vs.\ Class.\ WCE & $0.0062 \pm 0.0008$ & $0.1523 \pm 0.0094$ & $0.1103 \pm 0.0105$ & $0.0942$ & $0.2171$ & --- \\
Burgers (In-Dist) & Three-tier vs.\ $10^4$-MC ($T$: $3\text{k}^*$) & $0.0056 \pm 0.0009$ & $0.1973 \pm 0.0077$ & $0.1272 \pm 0.0101^*$ & --- & --- & --- \\
\midrule
Burgers (OOD $\sigma=0.30$) & Class.\ WCE vs.\ $10^4$-MC & $0.0058$ & $0.0882$ & $0.0542$ & --- & --- & $10.90\%$ \\
Burgers (OOD $\sigma=0.30$) & Three-tier vs.\ Class.\ WCE & $0.0156 \pm 0.0036$ & $0.2001 \pm 0.0077$ & $0.1144 \pm 0.0073$ & $0.1061$ & $0.2707$ & --- \\
Burgers (OOD $\sigma=0.30$) & Three-tier vs.\ $10^4$-MC ($T$: $3\text{k}^*$) & $0.0180 \pm 0.0034$ & $0.2252 \pm 0.0069$ & $0.0677 \pm 0.0109^*$ & --- & --- & --- \\
\midrule
Allen--Cahn (In-Dist) & Class.\ WCE vs.\ $10^4$-MC & $0.0013$ & $0.0972$ & $0.0102$ & --- & --- & $0.28\%$ \\
Allen--Cahn (In-Dist) & Three-tier vs.\ Class.\ WCE & $0.0037 \pm 0.0004$ & $0.0184 \pm 0.0029$ & $0.0176 \pm 0.0057$ & $0.0223$ & $0.0657$ & --- \\
Allen--Cahn (In-Dist) & Three-tier vs.\ $10^4$-MC ($T$: $3\text{k}^*$) & $0.0038 \pm 0.0005$ & $0.1024 \pm 0.0009$ & $0.0372 \pm 0.0058^*$ & --- & --- & --- \\
\midrule
Allen--Cahn (OOD $\sigma=0.28$) & Class.\ WCE vs.\ $10^4$-MC & $0.0043$ & $0.0941$ & $0.0114$ & --- & --- & $1.60\%$ \\
Allen--Cahn (OOD $\sigma=0.28$) & Three-tier vs.\ Class.\ WCE & $0.0064 \pm 0.0014$ & $0.0456 \pm 0.0059$ & $0.0625 \pm 0.0080$ & $0.0333$ & $0.0902$ & --- \\
Allen--Cahn (OOD $\sigma=0.28$) & Three-tier vs.\ $10^4$-MC ($T$: $3\text{k}^*$) & $0.0087 \pm 0.0020$ & $0.0897 \pm 0.0014$ & $0.0934 \pm 0.0075^*$ & --- & --- & --- \\
\bottomrule
\end{tabular}%
}
\par\smallskip\noindent\parbox{\textwidth}{\footnotesize $^*$Terminal validation vs.\ independent $3{,}000$-MC draw (not paired with $10^4$-MC). Shell errors $e_p$ are three-seed means (Section~\ref{sec:error_attr}). Table~\ref{tab:mc_convergence} gives Burgers OOD ($0.0602$) and AC In-Dist ($0.0379$) MC radii.}
\end{table}
This section archives supporting Allen--Cahn cubic-closure scaling (Fig.~\ref{fig:ac_closure}, plotting reference slopes $\mathcal{O}(\sigma^5)$ for $p=1$ and $\mathcal{O}(\sigma^4)$ for $p=2$ in absolute error, and $\mathcal{O}(\sigma^4)$ and $\mathcal{O}(\sigma^2)$ in relative error) and spatial covariance Frobenius accuracy (Table~\ref{tab:cov_frob}). It also collects distribution-shift sweeps across noise amplitudes, initial profiles, and physical parameters (Table~\ref{tab:broad_generalization}; Fig.~\ref{fig:broad_gen} plots the $\sigma \in [0.10, 0.35]$ noise sweep against $5{,}000$-path MC and classical WCE under the full-grid variance metric). The remaining tables report shell-resolved bias and $20$-IC pass rates (Table~\ref{tab:shell_bias_reliability}), periodic front alignment predictors (Table~\ref{tab:alignment_predictors_app}), and structural conservation, semi-gradient, and aliasing audits (Table~\ref{tab:structure_opt_audit_app}), together with empirical a posteriori audits of the $(M_v, c_0)$ hypotheses of Theorem~\ref{thm:small_noise_stability} across canonical sweeps and locked profiles (Table~\ref{tab:thm2_mv_c0_audit}), referenced in Sections~\ref{sec:allencahn}, \ref{sec:error_attr}, \ref{sec:controlled_gamma}, and~\ref{sec:modal_decomp}. In Fig.~\ref{fig:broad_gen}(a), smaller relative variance error $\|\widehat{V}_\sigma - V_\sigma\|_2 / \|V_\sigma\|_2$ at larger $\sigma$ reflects the growing denominator $\|V_\sigma\|_2$ alongside numerator behavior and confirms stable relative accuracy across the tested range without implying smaller absolute error.

\begin{table}[pos=!htbp]
\centering
\caption{\textbf{Three-seed closed-system spatial covariance accuracy versus classical WCE ($M{=}15, P{=}2$, seeds $42$--$44$).}}
\label{tab:cov_frob}
{\scriptsize\setlength{\tabcolsep}{4.5pt}\setlength{\aboverulesep}{0.35ex}\setlength{\belowrulesep}{0.35ex}\renewcommand{\arraystretch}{0.95}%
\begin{tabular}{llcc}
\toprule
Benchmark & Regime $(\nu \text{ or } \varepsilon,\, \sigma)$ & Full-Grid $\mathrm{RelFrob}$ ($N_t = 21$) $\downarrow$ & Terminal $\mathrm{RelFrob}$ ($t = T$) $\downarrow$ \\
\midrule
Allen--Cahn & In-Dist $(0.08, 0.12)$ & $0.0210 \pm 0.0012$ & $0.0184 \pm 0.0050$ \\
Allen--Cahn & OOD $(0.06, 0.28)$ & $0.0462 \pm 0.0051$ & $0.0618 \pm 0.0073$ \\
Burgers & In-Dist $(0.04, 0.15)$ & $0.1289 \pm 0.0091$ & $0.0926 \pm 0.0106$ \\
Burgers & OOD $(0.03, 0.30)$ & $0.1684 \pm 0.0069$ & $0.0975 \pm 0.0070$ \\
\bottomrule
\end{tabular}%
}
\par\smallskip\noindent\parbox{\textwidth}{\footnotesize Relative Frobenius error $\mathrm{RelFrob}(\widehat{C}, C_{\mathrm{WCE}}) \equiv \|\widehat{C} - C_{\mathrm{WCE}}\|_F / \|C_{\mathrm{WCE}}\|_F$ (mean $\pm$ SD) on $64{\times}64{\times}21$ and terminal $64{\times}64$ grids (distinct from total unprojected SPDE covariance error).}
\end{table}

\begin{table}[pos=!htbp]
\centering
\caption{\textbf{Broad operator generalization across unseen initial profiles, noise sweeps, and parameter OOD shifts.}}
\label{tab:broad_generalization}
{\scriptsize\setlength{\tabcolsep}{2.0pt}\setlength{\aboverulesep}{0.35ex}\setlength{\belowrulesep}{0.35ex}\renewcommand{\arraystretch}{0.95}%
\begin{tabular}{llcccc}
\toprule
Suite & Benchmark / Setting & $\mathrm{RelL}_2(\mathbb{E})$ & $\mathrm{RelL}_2(\mathrm{Var})$ & \makecell{Median (IQR) / \\ Var vs.\ WCE$^*$} & \makecell{Ref.\ (Blocks 1--2) / \\ $W_1(T)$ vs.\ $5\text{k}$-MC} \\
\midrule
20 Unseen ICs & Adv.--Diff.\ (Test 0) & $0.0036 \pm 0.0002$ & $0.0085 \pm 0.0004$ & $0.0083$ ($0.0058$--$0.0097$) & Exact WCE \\
20 Unseen ICs & Burgers (In-Dist) & $0.0081 \pm 0.0007$ & $0.1419 \pm 0.0023$ & $0.1568$ ($0.0978$--$0.1767$) & Class.\ WCE \\
20 Unseen ICs & Burgers (OOD $\sigma=0.30$) & $0.0180 \pm 0.0014$ & $0.1712 \pm 0.0025$ & $0.1851$ ($0.1231$--$0.1963$) & Class.\ WCE \\
20 Unseen ICs & Allen--Cahn (In-Dist) & $0.0031 \pm 0.0002$ & $0.0224 \pm 0.0008$ & $0.0140$ ($0.0076$--$0.0260$) & Class.\ WCE \\
20 Unseen ICs & Allen--Cahn (OOD $\sigma=0.28$) & $0.0093 \pm 0.0009$ & $0.0478 \pm 0.0025$ & $0.0346$ ($0.0247$--$0.0583$) & Class.\ WCE \\
\midrule
Out-of-Family ($8$) & Burgers (Pulses) & $0.0052 \pm 0.0004$ & $0.0552 \pm 0.0010$ & $0.0543$ ($0.0340$--$0.0724$) & Class.\ WCE \\
Out-of-Family ($8$) & Allen--Cahn (Pulses) & $0.0039 \pm 0.0001$ & $0.0050 \pm 0.0001$ & $0.0049$ ($0.0046$--$0.0055$) & Class.\ WCE \\
Out-of-Family ($8$) & Burgers ($K_{\mathrm{IC}}{=}6$) & $0.1704 \pm 0.0007$ & $0.0828 \pm 0.0038$ & $0.0926$ ($0.0525$--$0.1067$) & Class.\ WCE \\
Out-of-Family ($8$) & Allen--Cahn ($K_{\mathrm{IC}}{=}6$) & $0.1523 \pm 0.0008$ & $0.0482 \pm 0.0032$ & $0.0440$ ($0.0379$--$0.0477$) & Class.\ WCE \\
Out-of-Family ($8$) & Burgers ($C^0$ tent, alias $0.10\%$) & $0.0162 \pm 0.0002$ & $0.1122 \pm 0.0018$ & $0.1121$ (vs.\ $N_x{=}256$) & Class.\ WCE \\
Out-of-Family ($8$) & Allen--Cahn ($C^0$ tent, alias $0.10\%$) & $0.0131 \pm 0.0000$ & $0.0098 \pm 0.0006$ & $0.0098$ (vs.\ $N_x{=}256$) & Class.\ WCE \\
\midrule
Param.\ OOD & Burgers ($\nu{=}0.10, \sigma{=}0.15$) & $0.0101 \pm 0.0023$ & $0.0764 \pm 0.0082$ & $0.0370$ (vs.\ WCE) & $0.0056$ \\
Param.\ OOD & Burgers ($\nu{=}0.015, \sigma{=}0.15$) & $0.0456 \pm 0.0043$ & $0.5645 \pm 0.0143$ & $0.5664$ (vs.\ WCE) & $0.0388$ \\
Param.\ OOD & Burgers ($\nu{=}0.015, \sigma{=}0.25$) & $0.0346 \pm 0.0024$ & $0.4578 \pm 0.0138$ & $0.4708$ (vs.\ WCE) & $0.0389$ \\
Param.\ OOD & Allen--Cahn ($\varepsilon{=}0.15, \sigma{=}0.12$) & $0.0132 \pm 0.0010$ & $0.0982 \pm 0.0063$ & $0.0194$ (vs.\ WCE) & $0.0111$ \\
Param.\ OOD & Allen--Cahn ($\varepsilon{=}0.03, \sigma{=}0.12$) & $0.0145 \pm 0.0008$ & $0.1053 \pm 0.0050$ & $0.0628$ (vs.\ WCE) & $0.0132$ \\
Param.\ OOD & Allen--Cahn ($\varepsilon{=}0.03, \sigma{=}0.25$) & $0.0152 \pm 0.0019$ & $0.0964 \pm 0.0052$ & $0.0668$ (vs.\ WCE) & $0.0175$ \\
\bottomrule
\end{tabular}%
}
\par\smallskip\noindent\parbox{\textwidth}{\footnotesize $^*$Blocks~1--2: seed-$4000$ ($20$-IC) and seed-$5000$ ($8$-IC) three-seed averages vs.\ Exact/Classical WCE (distinct from the seed-$54321$ pool in Table~\ref{tab:shell_bias_reliability}); median ($25\text{th}$--$75\text{th}$ pct.). Block~3: $5{,}000$-MC ($\Delta t{=}10^{-3}$), col.~5 vs.\ Classical WCE; Table~\ref{tab:mc_convergence} gives MC spread.}
\end{table}

\begin{table}[pos=!htbp]
\centering
\caption{\textbf{Chaos-order shell bias ($E_k, B_k$) and independent $20$-IC reliability ($M{=}15, P{=}2$).}}
\label{tab:shell_bias_reliability}
{\scriptsize\setlength{\tabcolsep}{2.2pt}\setlength{\aboverulesep}{0.35ex}\setlength{\belowrulesep}{0.35ex}\renewcommand{\arraystretch}{0.95}%
\begin{tabular}{lcccccc}
\toprule
Benchmark (Regime) & Shell $E_1 / E_2\downarrow$ & Signed $B_1 / B_2$ & $B_{\mathrm{tot}}$ & \makecell{20-IC Med / P90 / Max} & \makecell{Pass ($5 / 10 / 20\%$)} & \makecell{Corr($R_{\mathrm{phys}}, E_V$) $r$ / $\rho$} \\
\midrule
Burgers (In-Dist) & $0.1491 / 0.3376$ & $-0.0803 / -0.0055$ & $-0.0859{\pm}0.0050$ & $0.1572 / 0.2090 / 0.2396$ & $10\% / 25\% / 85\%$ & $0.768 / 0.856$ \\
Burgers (OOD) & $0.1755 / 0.4063$ & $-0.0979 / -0.0326$ & $-0.1305{\pm}0.0063$ & --- & --- & --- \\
Allen--Cahn (In-Dist) & $0.0184 / 0.0312$ & $-0.0026 / -0.0000$ & $-0.0026{\pm}0.0024$ & $0.0075 / 0.0738 / 0.0920$ & $75\% / 100\% / 100\%$ & $0.827 / 0.803$ \\
Allen--Cahn (OOD) & $0.0460 / 0.0440$ & $+0.0250 / +0.0001$ & $+0.0251{\pm}0.0037$ & --- & --- & --- \\
\bottomrule
\end{tabular}%
}
\par\smallskip\noindent\parbox{\textwidth}{\footnotesize Three-tier PI-WCE vs.\ classical WCE; $20$-IC quantiles use independent seed-$54321$ draw (distinct from the seed-$4000$ pool in Table~\ref{tab:broad_generalization}), with pass rates for $E_V \le 5\%, 10\%, 20\%$. On locked $30$ Burgers ICs (seed $20261215$), median $(e_1, e_2, B_{\mathrm{tot}})$ equal $(0.0810, 0.1830, -7.37\%)$ ID and $(0.1213, 0.2645, -8.21\%)$ OOD.}
\end{table}

\begin{table}[pos=!htbp]
\centering
\caption{\textbf{Periodic front alignment, translation-tangent diagnostics, and regime predictors (seeds $42$--$44$).}}
\label{tab:alignment_predictors_app}
{\scriptsize\setlength{\tabcolsep}{2.4pt}\setlength{\aboverulesep}{0.35ex}\setlength{\belowrulesep}{0.35ex}\renewcommand{\arraystretch}{0.95}%
\begin{tabular}{lccccc}
\toprule
Regime (Front Alignment) & Mean $E_{\mathrm{raw}} / E_{\mathrm{al}}$ & Mean $G_{\mathrm{align}}$ & Var $E_{\mathrm{raw}} / E_{\mathrm{al}}$ & Var $G_{\mathrm{align}}$ & $\overline{\mathcal{T}}_{[0.25, 1]} / \mathcal{T}(T)$ \\
\midrule
Burgers ($\nu=0.08, \sigma=0.15$) & $0.0049 / 0.0034$ & $31.6\%$ & $0.0240 / 0.0221$ & $10.4\%$ & $0.153 / 0.116$ \\
Burgers ($\nu=0.06, \sigma=0.15$) & $0.0031 / 0.0026$ & $15.2\%$ & $0.0382 / 0.0340$ & $10.9\%$ & $0.181 / 0.145$ \\
Burgers ($\nu=0.04, \sigma=0.15$) & $0.0062 / 0.0054$ & $12.4\%$ & $0.1523 / 0.1505$ & $1.2\%$ & $0.217 / 0.193$ \\
Burgers ($\nu=0.025, \sigma=0.15$) & $0.0193 / 0.0190$ & $1.3\%$ & $0.3637 / 0.3613$ & $0.7\%$ & $0.251 / 0.255$ \\
Burgers ($\nu=0.015, \sigma=0.15$) & $0.0459 / 0.0457$ & $0.5\%$ & $0.5664 / 0.5597$ & $1.2\%$ & $0.278 / 0.316$ \\
Allen--Cahn ($\varepsilon=0.08, \sigma=0.12$) & $0.0037 / 0.0037$ & $0.3\%$ & $0.0184 / 0.0179$ & $3.1\%$ & $0.117 / 0.156$ \\
\midrule
Predictor Set ($r / \rho$ vs.\ $E_V$) & $\nu^{-1}$ / $\mathrm{Re}_{\mathrm{eff}}$ & $\mathcal{S}_0$ & $\Gamma$ & SVD Tail $e_{32}$ & Physical $R_{\mathrm{phys}}$ \\
\midrule
Phase Map ($25$ Burgers cells) & $0.969 / 0.928$ ($0.969 / 0.928$) & Const. & $\mathbf{0.993 / 0.995}$ & $0.908 / 0.942$ & $0.855 / 0.731$ \\
Held-Out $20$ ICs ($\nu=0.04$) & Const.\ ($0.718 / 0.681$) & $0.518 / 0.553$ & $\mathbf{0.891 / 0.902}$ & $0.230 / 0.292$ & $0.768 / 0.856$ \\
Pooled $45$ Burgers Cases & $0.945 / 0.883$ ($\mathbf{0.957} / 0.919$) & $0.163 / 0.330$ & $0.941 / \mathbf{0.950}$ & $0.756 / 0.513$ & $0.831 / 0.827$ \\
\bottomrule
\end{tabular}%
}
\par\smallskip\noindent\parbox{\textwidth}{\footnotesize Upper block: raw/shifted errors ($E_{\mathrm{raw}}, E_{\mathrm{al}}$), per-seed averaged gain $G_{\mathrm{align}} \equiv 1 - E_{\mathrm{al}}/E_{\mathrm{raw}}$, and order-$1$ classical-WCE gradient energy fraction $\mathcal{T}(t)$ onto $\partial_x u_{\bm{0}}^{\mathrm{cl}}$. Lower block: Pearson $r$ and Spearman $\rho$ with three-seed Burgers $E_V$ (including SVD tail error $e_{32}$).}
\end{table}

\begin{table}[pos=!htbp]
\centering
\caption{\textbf{Covariance eigenspectrum, mass/It\^o conservation, semi-gradient alignment, and temporal aliasing audits.}}
\label{tab:structure_opt_audit_app}
{\scriptsize\setlength{\tabcolsep}{1.8pt}\setlength{\aboverulesep}{0.35ex}\setlength{\belowrulesep}{0.35ex}\renewcommand{\arraystretch}{1.04}%
\begin{tabular}{lccccc}
\toprule
Benchmark / Audit & Metric~1 & Metric~2 & Metric~3 & Metric~4 & Metric~5 \\
\midrule
Cov.\ Spec.\ ($t=T$, AC) & \makecell{$\lambda_{1\text{--}3}$ err:\\$0.53 / 0.84 / 1.34\%$} & \makecell{$\lambda_{4\text{--}5}$ err:\\$9.2 / 10.6\%$} & \makecell{Trace err:\\$0.55 \pm 0.45\%$} & \makecell{$\mathrm{HS}$ err:\\$1.84 \pm 0.50\%$} & \makecell{Schatten-$1$:\\$2.04 \pm 0.36\%$} \\
Cov.\ Spec.\ ($t=T$, BG) & \makecell{$\lambda_{1\text{--}3}$ err:\\$5.59 / 4.87 / 5.01\%$} & \makecell{$\lambda_{4\text{--}5}$ err:\\$27.4 / 26.1\%$} & \makecell{Trace err:\\$5.42 \pm 0.58\%$} & \makecell{$\mathrm{HS}$ err:\\$9.26 \pm 1.06\%$} & \makecell{Schatten-$1$:\\$10.09 \pm 0.80\%$} \\
Burgers Bal.\ (3-tier / WCE) & \makecell{Term.\ mass:\\$0.45\% / 9{\times}10^{-8}$} & \makecell{Max mass:\\$0.48\% / 3{\times}10^{-7}$} & \makecell{It\^o defect:\\$0.27\% / 0.33\%$} & \makecell{$\Delta E{+}\mathrm{Diss}$:\\$0.0298$} & \makecell{It\^o source:\\$0.0310$} \\
Adv.--Diff.\ Mass (3-tier / Ex.) & \makecell{Mean drift:\\$0.011\% / 0.0\%$} & \makecell{$\mathbb{E}[M_T^2]$ ($P{=}2$):\\$0.032\%$} & \makecell{Ex.\ vs.\ $P{=}2$:\\$1.8{\times}10^{-10}$} & \makecell{3-tier vs.\ GBM:\\$0.031\%$} & \makecell{Ex.\ vs.\ GBM:\\$1.0{\times}10^{-5}$} \\
\midrule
Semi-Grad ($g_{\mathrm{full}}, g_{\mathrm{sg}}$) & \makecell[c]{Fwd $|\Delta\mathcal{L}|$:\\[2pt]$\le 3{\times}10^{-8}$} & \makecell{AC $\mathcal{G}_{\mathrm{omit}}$:\\$17.3 \pm 6.6\%$} & \makecell{AC $\cos\vartheta$:\\$0.984 \pm 0.010$} & \makecell{BG $\mathcal{G}_{\mathrm{omit}}$:\\$76.8 \pm 3.5\%$} & \makecell{BG $\cos\vartheta$:\\$0.641 \pm 0.041$} \\
Aliasing ($N_t{=}128/32$) & \makecell{Adv.--Diff.\ $A_{\mathrm{alias}}$:\\$0.936 \pm 0.021$} & \makecell{BG $A_{\mathrm{alias}}$:\\$1.014 \pm 0.001$} & \makecell{AC $A_{\mathrm{alias}}$:\\$0.980 \pm 0.001$} & \makecell{$\mathcal{L}_{\mathrm{dense}}$ (BG):\\$0.691$} & \makecell{$\mathcal{L}_{\mathrm{dense}}$ (AC):\\$0.0111$} \\
\bottomrule
\end{tabular}%
}
\par\smallskip\noindent\parbox{\textwidth}{\footnotesize Frozen three-seed ensembles (mean $\pm$ SD) for Adv.--Diff., Burgers (BG), and Allen--Cahn (AC); covariance reports relative Hilbert--Schmidt ($\mathrm{HS}$), trace, and Schatten-$1$ errors plus $\lambda_{1\text{--}5}$. Burgers balance includes Classical WCE ($9.14{\times}10^{-8}$ drift, $0.33\%$ It\^o defect); Adv.--Diff.\ reports geometric Brownian motion ($\mathrm{GBM}$) mass moments.}
\end{table}

\begin{table}[pos=!htbp]
\centering
\caption{\textbf{Empirical a posteriori audit of Theorem~\ref{thm:small_noise_stability} bounds $M_v$ and first-shell floors $c_0$.}}
\label{tab:thm2_mv_c0_audit}
{\scriptsize\setlength{\tabcolsep}{2.2pt}\setlength{\aboverulesep}{0.35ex}\setlength{\belowrulesep}{0.35ex}\renewcommand{\arraystretch}{0.95}%
\begin{tabular}{llcccc}
\toprule
Benchmark & Suite / Regime & $M_v^{\mathrm{cl}}$ & $\widehat{M}_v$ ($64{\times}41$ / $128{\times}81$) & $c_0^{\mathrm{cl}}$ ($\mathcal{D}$ / $\mathcal{D}_{0.1}$) & $\hat{c}_0$ (Mean / Min seed) \\
\midrule
Adv.--Diff. & Canon.\ $\sigma \in [0.05, 0.28]$ & $1.306$ & $1.306 / 1.307$ & $0.2421 / 0.2421$ & $0.2424\text{--}0.2427 / 0.2419$ \\
Burgers & Canon.\ $\nu{=}0.04, \sigma \in [0.05, 0.30]$ & $1.306$ & $1.306 / 1.307$ & $0.4496\text{--}0.4831 / 0.4492\text{--}0.4827$ & $0.4186\text{--}0.4215 / 0.4139$ \\
Burgers & Canon.\ $\nu{=}0.015, \sigma{=}0.15$ & $2.261$ & $1.306 / 1.307$ & $0.7763 / 0.7759$ & $0.4218 / 0.4102$ \\
Allen--Cahn & Canon.\ $\varepsilon{=}0.08, \sigma \in [0.05, 0.28]$ & $1.306$ & $1.306 / 1.307$ & $0.4107\text{--}0.4518 / 0.4102\text{--}0.4514$ & $0.4218\text{--}0.4520 / 0.4207$ \\
\midrule
Adv.--Diff. & Locked $30$ ICs ($\sigma{=}0.20$) & $0.812\text{--}2.060$ & $0.812\text{--}2.060$ & $0.1542\text{--}1.2045$ (med $0.5391$) & $0.1543\text{--}1.2082$ (min $0.1534$) \\
Burgers & Locked $30$ ICs ($\nu{=}0.04, \sigma{=}0.15$) & $0.812\text{--}2.320$ & $0.812\text{--}2.060$ & $0.2985\text{--}2.0147$ (med $1.0330$) & $0.2898\text{--}1.9035$ (min $0.2883$) \\
Allen--Cahn & Locked $30$ ICs ($\varepsilon{=}0.08, \sigma{=}0.12$) & $0.945\text{--}2.060$ & $0.947\text{--}2.060$ & $0.3814\text{--}0.4925$ (med $0.4820$) & $0.3743\text{--}0.4912$ (min $0.3706$) \\
\bottomrule
\end{tabular}%
}
\par\smallskip\noindent\parbox{\textwidth}{\footnotesize Canonical IC seed $2026$; locked $30$-IC seed $20261215$ on $\mathcal{D} = \Omega{\times}[0, 1]$ ($\mathcal{D}_{0.1} = \Omega{\times}[0.1, 1]$). $\widehat{M}_v$ takes max across seeds $42\text{--}44$; locked rows show min--max across $30$ ICs.}
\end{table}

\FloatBarrier
\section{Burgers Regime Maps, Reference-Free Bounds, and Selective Ranking}
\label{app:reg_sensitivity}
\begin{figure}[pos=!htbp]
    \centering
    \includegraphics[width=0.98\textwidth]{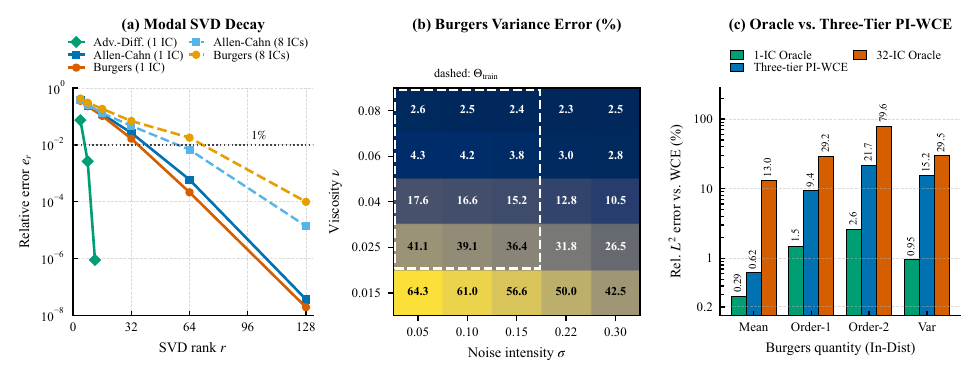}
    \caption{Burgers mechanism diagnostics: (a) modal SVD singular-value decay; (b) variance error phase map across $(\nu, \sigma)$; (c) supervised oracle versus three-tier PI-WCE.}
    \label{fig:burgers_mechanisms}
\end{figure}

This section compiles the cross-IC singular-value decomposition rank spectrum ($r_{99} = 78$ on Burgers vs.\ $59$ on Allen--Cahn), $(\nu, \sigma)$ Burgers phase map, and $32$-trajectory oracle comparison (Fig.~\ref{fig:burgers_mechanisms}), per-viscosity Corollary~\ref{cor:ref_free_burgers} effectivity and finiteness audits versus generic Proposition~\ref{prop:stability} exponents (Table~\ref{tab:cor3_by_nu_app}), and full $\mathrm{AURC}_{0.2}$ selective ranking metrics (Table~\ref{tab:selective_ranking}) supporting Sections~\ref{sec:controlled_gamma}, \ref{sec:aposteriori_assessment}, and~\ref{sec:selective_reliability}. Least-squares regression of $\log E_V$ on $\Gamma_{\mathrm{det}}$ and $\log R_{\mathrm{phys}}$ using the $20$ development profiles (seed $54321$) yields the coefficients in Eq.~\eqref{eq:s_comb_def}: $(\beta_0, \beta_1, \beta_2) = (-2.6242, 0.6452, 0.2805)$ for S42 and $(-2.5372, 0.6307, 0.3141)$ for Ens3. Selective deployment in Section~\ref{sec:selective_reliability} uses variance-averaged ensemble aggregation $\widehat{V}_{\mathrm{ens}} = \tfrac{1}{3}\sum_{s=1}^3 \widehat{V}_s$ and $R_{\mathrm{phys}}^{\mathrm{ens}} = \tfrac{1}{3}\sum_{s=1}^3 R_{\mathrm{phys}}^{(s)}$, distinct from the coefficient-averaged ensemble evaluated in Section~\ref{sec:aposteriori_assessment}.

\begin{table}[pos=!htbp]
\centering
\caption{\textbf{Per-viscosity Corollary~\ref{cor:ref_free_burgers} audit versus generic Proposition~\ref{prop:stability} exponents ($50$ Burgers cases, $\sigma{=}0.15$).}}
\label{tab:cor3_by_nu_app}
{\scriptsize\setlength{\tabcolsep}{2.6pt}\setlength{\aboverulesep}{0.35ex}\setlength{\belowrulesep}{0.35ex}\renewcommand{\arraystretch}{0.95}%
\begin{tabular}{ccccccc}
\toprule
\makecell{$\nu$ \\ ($n{=}10$)} & \makecell{Prop.~\ref{prop:stability} Exp. \\ Med (Range)} & \makecell{$\int_0^T \hat{\beta}\,\mathrm{d}t$ \\ Med (Range)} & \makecell{$\eta(T)$ Med \\ (S42/Ens3)} & \makecell{$I_{\mathrm{eff}}(T)$ Med \\ (S42/Ens3)} & \makecell{Eq.~\eqref{eq:var_interval_l1} Finite \\ (Med $I$)} & \makecell{Eq.~\eqref{eq:var_l2_rel_spacetime} Finite \\ (Med $I$)} \\
\midrule
$0.015$ & $3{,}581.4$ ($2{,}278\text{--}5{,}659$) & $1.993$ ($1.45\text{--}2.28$) & $0.697 / 0.703$ & $10.17{\times}/10.04{\times}$ & $0/10$ ($56.9{\times}/55.1{\times}$) & $0/10$ ($129.2{\times}/120.2{\times}$) \\
$0.025$ & $2{,}149.5$ ($1{,}367\text{--}3{,}396$) & $1.829$ ($1.33\text{--}2.11$) & $0.404 / 0.401$ & $10.59{\times}/10.41{\times}$ & $1/10$ ($48.0{\times}/47.0{\times}$) & $0/10$ ($78.6{\times}/75.5{\times}$) \\
$0.040$ & $1{,}344.0$ ($855\text{--}2{,}123$) & $1.559$ ($1.13\text{--}1.82$) & $0.187 / 0.180$ & $11.06{\times}/11.23{\times}$ & $6/10$ ($45.3{\times}/43.8{\times}$) & $1/10$ ($59.8{\times}/55.7{\times}$) \\
$0.060$ & $896.5$ ($571\text{--}1{,}416$) & $1.279$ ($0.93\text{--}1.49$) & $0.091 / 0.081$ & $12.92{\times}/12.11{\times}$ & $10/10$ ($82.5{\times}/61.0{\times}$) & $7/10, 8/10$ ($83.9{\times}/65.6{\times}$) \\
$0.080$ & $672.8$ ($428\text{--}1{,}062$) & $1.085$ ($0.81\text{--}1.25$) & $0.086 / 0.068$ & $14.56{\times}/15.72{\times}$ & $10/10$ ($106.9{\times}/84.0{\times}$) & $7/10, 8/10$ ($132.4{\times}/114.5{\times}$) \\
\midrule
All ($50$) & $1{,}391.7$ ($428\text{--}5{,}659$) & $1.501$ ($0.81\text{--}2.28$) & $0.184 / 0.173$ & $12.08{\times}/11.75{\times}$ & $27/50$ ($56.1{\times}/51.8{\times}$) & $15/50, 17/50$ ($85.5{\times}/77.5{\times}$) \\
\bottomrule
\end{tabular}%
}
\par\smallskip\noindent\parbox{\textwidth}{\footnotesize S42 $\int_0^T\hat{\beta}\,\mathrm{d}t$ shown (Ens3: min $0.815$, IQR $[1.215, 1.834]$, med $1.501$, P90 $2.071$, max $2.275$; S42 $\eta(T)$ IQR $[0.102, 0.442]$, P90 $0.667$; $I_{\mathrm{eff}}(T)$ IQR $[9.798, 13.512]$, P90 $15.517$). Cols.~6--7 list finite relative-bound counts (S42, Ens3 when distinct) and absolute-bound median effectivities $I$ (overall P90: $122.4{\times}/90.4{\times}$ Eq.~\eqref{eq:var_interval_l1}, $175.8{\times}/141.3{\times}$ Eq.~\eqref{eq:var_l2_rel_spacetime}).}
\end{table}

\begin{table}[pos=!htbp]
\centering
\caption{\textbf{Normalized partial $\mathrm{AURC}_{0.2}$ selective ranking on $50$-IC and fresh $200$-IC sets (Burgers $\nu{=}0.04, \sigma{=}0.15$).}}
\label{tab:selective_ranking}
{\footnotesize\setlength{\tabcolsep}{1.1pt}\setlength{\aboverulesep}{0.35ex}\setlength{\belowrulesep}{0.35ex}\renewcommand{\arraystretch}{0.95}%
\begin{tabular}{lccccc}
\toprule
Ranking Score & \makecell{50-IC Ens3 \\ ($\tau{=}20\%$)} & \makecell{200 Ens3 \\ ($\tau{=}10 / 20\%$)} & \makecell{200 S42 \\ ($\tau{=}10 / 20\%$)} & \makecell{$\sigma{=}0.05$ BG \\ ($\rho$, 30-IC$^\dagger$)} & \makecell{AC 50-IC \\ ($\rho$ / $\mathrm{AURC}_{2\%}$)} \\
\midrule
Random acceptance & $0.2400$ & $0.6350 / 0.2200$ & $0.6450 / 0.2450$ & --- & --- / $0.2200$ \\
Thm.~\ref{thm:small_noise_stability} Rescaled $\mathcal{E}_{\mathrm{res}}$ & $0.0908$ & $0.3887 / 0.0963$ & $0.3963 / 0.1148$ & $0.814$ & $\mathbf{0.966}$ / $\mathbf{0.0343}$ \\
Physical residual $R_{\mathrm{phys}}$ & $0.0771$ & $0.3622 / 0.0688$ & $0.3704 / 0.0819$ & $0.870$ & $0.799$ / $0.0409$ \\
Deterministic $\Gamma_{\mathrm{det}}$ & $0.0619$ & $0.3563 / \mathbf{0.0442}$ & $0.3639 / \mathbf{0.0599}$ & $\mathbf{0.926}$ & --- \\
Combined ($\Gamma_{\mathrm{det}}{+}R_{\mathrm{phys}}$) & $\mathbf{0.0605}$ & $\mathbf{0.3530} / 0.0467$ & $\mathbf{0.3613} / 0.0613$ & --- & --- \\
\bottomrule
\end{tabular}%
}
\par\smallskip\noindent\parbox{\textwidth}{\footnotesize Best values per column are \textbf{bold}. Paired $200$-IC bootstrap $95\%$ CI for $\mathrm{AURC}(\Gamma_{\mathrm{det}}) - \mathrm{AURC}(\mathrm{Comb})$ at $\tau=20\%$: $[-0.0050, -0.0003]$ (Ens3) and $[-0.0042, +0.0018]$ (S42). $^\dagger$Small-noise ($\sigma{=}0.05$) correlations evaluate the first $30$ profiles of the $50$-IC seed-$20261217$ pool using WCE-mean $\Gamma$ (nearly indistinguishable from $\Gamma_{\mathrm{det}}$ at $\sigma{=}0.05$).}
\end{table}

\FloatBarrier
\section{Computational Scaling, Amortization, and Extended Horizons}

\subsection{Differentiation Scaling and Tolerance-Indexed Amortization}
\label{app:scaling_cost}
\begin{figure}[pos=!htbp]
    \centering
    \includegraphics[width=0.96\textwidth]{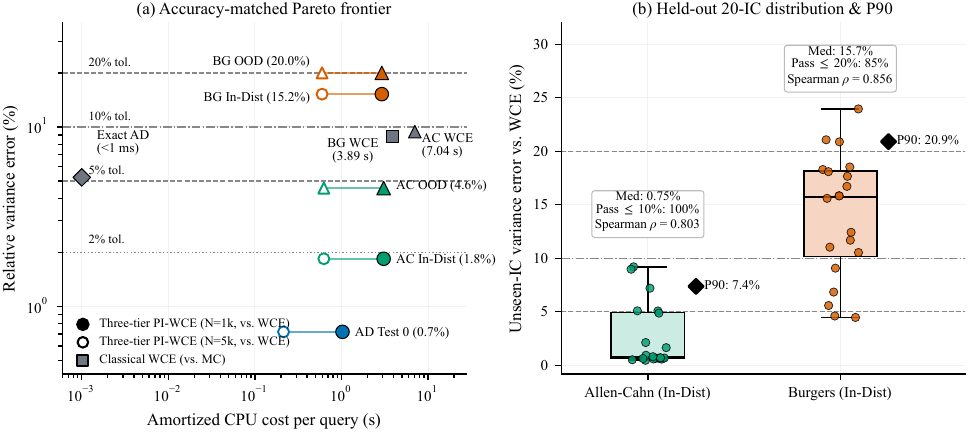}
    \caption{Amortization and reliability diagnostics: (a) amortized CPU cost versus variance error and tolerance bands; (b) held-out $20$-IC error distribution and residual correlation.}
    \label{fig:pareto_reliability}
\end{figure}

\begin{figure}[pos=!htbp]
    \centering
    \includegraphics[width=0.96\textwidth]{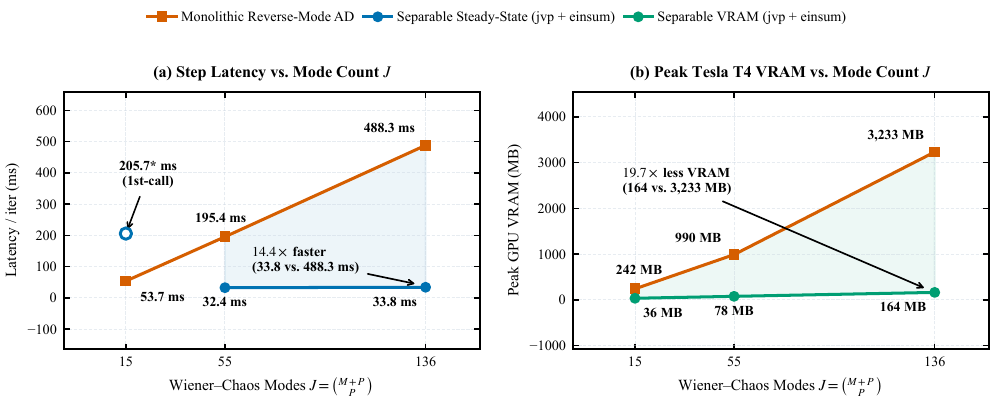}
    \caption{Tesla T4 scaling across chaos size $J$: (a) per-iteration latency with first-call compilation marker; (b) peak GPU VRAM for separable versus monolithic AD.}
    \label{fig:scaling}
\end{figure}

This subsection houses the structural complexity comparison (Table~\ref{tab:complexity}), GPU training scaling (Table~\ref{tab:scaling} and Fig.~\ref{fig:scaling}), and steady-state CPU scaling up to $J = 560$ (Table~\ref{tab:steady_ad_app}, where $P=2$ trunk JVP stays within $48.0\text{--}51.0\,\mathrm{ms}$). It also collects matched $2 \times 2$ factorial CPU AD microbenchmarks (Table~\ref{tab:ad_microbench_app}) and tolerance-indexed break-even analyses (Table~\ref{tab:amortization_tol} and Fig.~\ref{fig:pareto_reliability}, plotting amortized CPU cost at $N \in \{1{,}000, 5{,}000\}$) supporting Proposition~\ref{prop:complexity} (Section~\ref{sec:ad_amortization}). Locked $30$-IC $95\%$ lower confidence bounds on $\tau$-reliability are $90.5\%$ for advection--diffusion ($\tau \ge 5\%$), $76.14\%$ ($27/30$ at $5\%$) and $90.5\%$ ($30/30$ seed $42$ at $10\%$, vs.\ $85.1\%$ for $29/30$ ensemble) for Allen--Cahn, and $68.1\%$ ($25/30$) for Burgers. Corresponding three-seed training sums $T_{\mathrm{train}}^{(3)}$ equal $3{,}037.3\,\mathrm{s}$ (advection--diffusion), $9{,}097.9\,\mathrm{s}$ (Allen--Cahn, unscreened $N^* \approx 1{,}302$), and $8{,}765.3\,\mathrm{s}$ (Burgers, Table~\ref{tab:hybrid_amortization}).

\begin{table}[pos=!htbp]
\centering
\caption{\textbf{Structural complexity comparison across parametric SPDE methods.}}
\label{tab:complexity}
{\scriptsize\setlength{\tabcolsep}{4.0pt}\setlength{\aboverulesep}{0.35ex}\setlength{\belowrulesep}{0.35ex}\renewcommand{\arraystretch}{0.95}%
\begin{tabular}{lccc}
\toprule
Method & Trajectory Gen. & Coordinate Diff. & Moment Evaluation \\
\midrule
Classical WCE Solver~\cite{hou2006wiener} & No & Numerical PDE derivatives & Direct modal sums \\
Supervised WCE-NO~\cite{shi2026expanding} & Per protocol & None in supervised loss & Direct modal sums \\
Pathwise KL-PI-DeepONet (adapted from~\cite{wang2021learning}) & No & Pathwise residual AD & MC sampling \\
Monolithic WCE-PI-DeepONet & No & Mode-wise coordinate AD & Direct modal sums \\
\textbf{PI-WCE-DeepONet (Ours)} & \textbf{No} & \textbf{Shared coordinate JVPs} & \textbf{Direct modal sums} \\
\bottomrule
\end{tabular}%
}
\par\smallskip\noindent\parbox{\textwidth}{\footnotesize Asymptotic coordinate-differentiation scalings appear in Proposition~\ref{prop:complexity} ($N_g = N_x N_t$, chaos cardinality $J = \tbinom{M+P}{P}$).}
\end{table}

\begin{table}[pos=!htbp]
\centering
\caption{\textbf{Tolerance-indexed and reliability-conditioned cross-hardware break-even queries $N^*$ (seed $42$).}}
\label{tab:amortization_tol}
{\scriptsize\setlength{\tabcolsep}{1.6pt}\setlength{\aboverulesep}{0.35ex}\setlength{\belowrulesep}{0.35ex}\renewcommand{\arraystretch}{0.95}%
\resizebox{\textwidth}{!}{%
\begin{tabular}{lccccccc}
\toprule
Benchmark (Regime) & $T_{\mathrm{train}}$ (s) & $T_{\mathrm{WCE}}$ / $T_{\mathrm{infer}}$ & \makecell{$2\%$ Tol. \\ (WCE)} & \makecell{$5\%$ Tol. \\ (WCE)} & \makecell{$10\%$ \\ (WCE / MC)} & \makecell{$20\%$ \\ (WCE / MC)} & \makecell{Empirical $N_{\mathrm{emp}}^*$ at $\hat{p} \ge 0.90$ \\ ($\tau = 5 / 10 / 20\%$)} \\
\midrule
Adv.--Diff.\ (Test 0)$^*$ & $1{,}016.5$ & $0.285\,\mathrm{s}^* / 10.84\,\mathrm{ms}$ & $3{,}709$ & $3{,}709$ & $3{,}709 / 3{,}709$ & $3{,}709 / 3{,}709$ & $3{,}709 / 3{,}709 / 3{,}709$ \\
Adv.--Diff.\ (Test 1)$^*$ & $1{,}016.5$ & $0.285\,\mathrm{s}^* / 10.84\,\mathrm{ms}$ & Not att. & $3{,}709$ & $3{,}709 / 3{,}709$ & $3{,}709 / 3{,}709$ & --- \\
Allen--Cahn (In-Dist) & $3{,}055.9$ & $7.036\,\mathrm{s} / 14.40\,\mathrm{ms}$ & $436$ & $436$ & $436 / \text{Not att.}$ & $436 / 436$ & $436 / 436 / 436$ \\
Allen--Cahn (OOD) & $3{,}055.9$ & $7.036\,\mathrm{s} / 14.40\,\mathrm{ms}$ & Not att. & $436$ & $436 / 436$ & $436 / 436$ & --- \\
Burgers (In-Dist) & $2{,}906.3$ & $3.889\,\mathrm{s} / 15.75\,\mathrm{ms}$ & Not att. & Not att. & Not att.\ (both) & $751 / 751$ & Not att.\ ($\mathcal{S}_{20}=83.3\%$) \\
Burgers (OOD) & $2{,}906.3$ & $3.889\,\mathrm{s} / 15.75\,\mathrm{ms}$ & Not att. & Not att. & Not att.\ (both) & Not att.\ (both) & --- \\
\bottomrule
\end{tabular}%
}%
}
\par\smallskip\noindent\parbox{\textwidth}{\footnotesize
$^*$Exact 1D WCE runs in $<1\,\mathrm{ms}$ (never amortized); rows compare Tesla T4 $T_{\mathrm{train}}$ vs.\ $4$-thread time-stepped CPU WCE ($0.285\,\mathrm{s}$ Adv.--Diff.) at $\mathrm{RelL}_2(\mathrm{Var}) \le \tau$. Burgers ID $20\%$ ($751/751$) uses the $10^4$-MC reference in Table~\ref{tab:classical_floor_broad} ($0.1973 < 0.20$); $15.75\,\mathrm{ms}$ ($30$-IC) vs.\ $18.44\,\mathrm{ms}$ (Table~\ref{tab:hybrid_amortization}) reflect separate evaluation runs with identical $N^*{=}751$.}
\end{table}

\begin{table}[pos=!htbp]
\centering
\caption{\textbf{Tesla T4 GPU latency and VRAM scaling across chaos mode count $J$ ($B{=}16, N_x{\times}N_t{=}48{\times}24$).}}
\label{tab:scaling}
{\footnotesize\setlength{\tabcolsep}{4.5pt}\setlength{\aboverulesep}{0.35ex}\setlength{\belowrulesep}{0.35ex}\renewcommand{\arraystretch}{0.95}%
\begin{tabular}{cccccc}
\toprule
$(M, P)$ & $J$ Modes & Sep.\ Lat.\ (ms) $\downarrow$ & Mono.\ Lat.\ (ms) $\downarrow$ & Sep.\ VRAM (MB) $\downarrow$ & Mono.\ VRAM (MB) $\downarrow$ \\
\midrule
$(4, 2)$ & 15 & $205.7^*$ & $53.7$ & $\mathbf{36}$ & $242$ \\
$(9, 2)$ & 55 & $\mathbf{32.4}$ & $195.4$ & $\mathbf{78}$ & $990$ \\
$(15, 2)$ & 136 & $\mathbf{33.8}$ & $488.3$ & $\mathbf{164}$ & $3{,}233$ \\
\bottomrule
\end{tabular}%
}
\par\smallskip\noindent\parbox{\textwidth}{\footnotesize $^*$One-time first-call forward-mode graph compilation overhead; $J \in \{55, 136\}$ report steady-state latency, and $J=15$ latency is unbolded due to mismatched compilation vs.\ steady-state timing protocols (\textbf{bold} = best).}
\end{table}

\begin{table}[pos=!htbp]
\centering
\caption{\textbf{Post-warmup steady-state CPU scaling up to $J{=}560$ on Benchmark~1 ($r{=}\max(128, J)$).}}
\label{tab:steady_ad_app}
{\scriptsize\setlength{\tabcolsep}{4.0pt}\setlength{\aboverulesep}{0.35ex}\setlength{\belowrulesep}{0.35ex}\renewcommand{\arraystretch}{0.95}%
\begin{tabular}{cccccc}
\toprule
$(M, P, J)$ & Rank $r$ & Sep.\ Total (ms) $\downarrow$ & Trunk JVP (ms) $\downarrow$ & Mono.\ Rev.\ AD (ms) $\downarrow$ & Ratio $\uparrow$ \\
\midrule
$(4, 2, 15)$ & $128$ & $81.2$ & $51.0$ & $306.6$ & $3.8\times$ \\
$(9, 2, 55)$ & $128$ & $145.6$ & $49.6$ & $1{,}386.5$ & $9.5\times$ \\
$(15, 2, 136)$ & $136$ & $241.6$ & $48.0$ & $3{,}270.2$ & $13.5\times$ \\
$(25, 2, 351)$ & $351$ & $1{,}168.2$ & $50.2$ & $19{,}383.8$ & $16.6\times$ \\
\midrule
$(13, 3, 560)$ & $560$ & $3{,}156.2$ & $81.4$ & $93{,}986.3$ & $\mathbf{29.8\times}$ \\
\bottomrule
\end{tabular}%
}
\par\smallskip\noindent\parbox{\textwidth}{\footnotesize $P{=}2$ ($J{=}15\text{--}351$) and $P{=}3$ ($J{=}560$); Ryzen 5 5500U, $6$ threads, FP32; $3+8$ separable, $1+2\text{--}3$ monolithic passes, two-pass ratios; \textbf{bold} = largest.}
\end{table}

\begin{table}[pos=!htbp]
\centering
\caption{\textbf{Matched $2{\times}2$ factorial CPU AD microbenchmark ($B=8, r=128$, FP32) and earlier asymmetric audit.}}
\label{tab:ad_microbench_app}
{\scriptsize\setlength{\tabcolsep}{2.2pt}\setlength{\aboverulesep}{0.35ex}\setlength{\belowrulesep}{0.35ex}\renewcommand{\arraystretch}{0.95}%
\begin{tabular}{lcccccc}
\toprule
Grid ($N_p$, $J$) & Mono-Rev AD (ms) & Sep-Rev AD (ms) & Mono-JVP (ms) & Sep-JVP (ms) & Mono-JVP / Sep-JVP & Mono-Rev / Sep-JVP \\
\midrule
1D $32{\times}24$ ($768, 136$) & $2{,}806.8$ & $516.3$ & $133.0$ & $\mathbf{62.2}$ & $2.14\times$ & $45.1\times$ \\
1D $64{\times}24$ ($1{,}536, 136$) & $4{,}794.3$ & $759.1$ & $256.2$ & $\mathbf{101.8}$ & $2.52\times$ & $47.1\times$ \\
1D $128{\times}24$ ($3{,}072, 136$) & $7{,}788.9$ & $973.2$ & $387.4$ & $\mathbf{228.8}$ & $1.69\times$ & $34.0\times$ \\
1D $256{\times}24$ ($6{,}144, 136$) & $24{,}430.1$ & $1{,}652.1$ & $1{,}176.1$ & $\mathbf{476.5}$ & $2.47\times$ & $51.3\times$ \\
\midrule
2D $10{\times}10{\times}10$ ($1{,}000, 55$) & $7{,}489.4$ & $999.4$ & $371.9$ & $\mathbf{100.9}$ & $3.69\times$ & $74.2\times$ \\
2D $14{\times}14{\times}10$ ($1{,}960, 55$) & $10{,}514.0$ & $774.3$ & $355.8$ & $\mathbf{231.6}$ & $1.54\times$ & $45.4\times$ \\
2D $20{\times}20{\times}10$ ($4{,}000, 55$) & $23{,}226.6$ & $1{,}555.6$ & $935.9$ & $\mathbf{324.1}$ & $2.89\times$ & $71.7\times$ \\
2D $14{\times}14{\times}10$ ($1{,}960, 136$) & $15{,}437.0$ & $946.9$ & $778.1$ & $\mathbf{212.4}$ & $3.66\times$ & $72.7\times$ \\
\bottomrule
\end{tabular}%
}
\par\smallskip\noindent\parbox{\textwidth}{\footnotesize Matched models evaluate identical output fields $(u, u_t, u_x, u_{xx})$ (2D also includes $u_{yy}$) on $4$ CPU threads. In our earlier asymmetric comparison ($48{\times}24, J{=}136$), non-separable Shared JVP contracting only $(u_t, u_{xx})$ ran in $119.8\,\mathrm{ms}$ vs.\ $434.8\,\mathrm{ms}$ for $4$-field Sep-JVP.}
\end{table}

\FloatBarrier
\subsection{Two-Dimensional Visuals and Zero-Retraining Markovian Rollout}
\label{app:extension_2d}
\begin{figure}[pos=!htbp]
    \centering
    \includegraphics[width=0.94\textwidth]{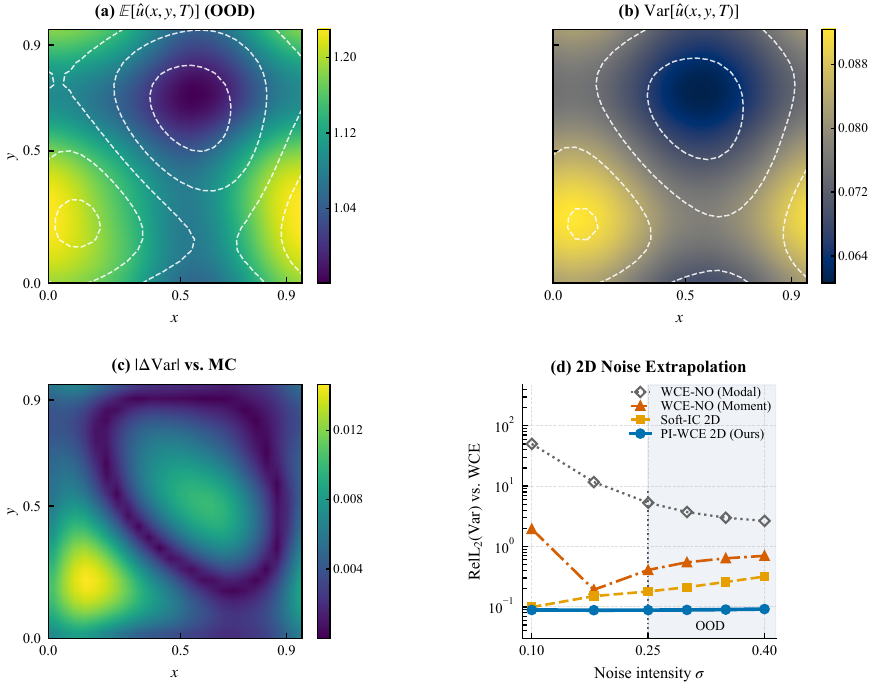}
    \caption{Two-dimensional stochastic advection--diffusion ($\sigma{=}0.35$, seed $42$): (a--b) terminal mean and variance with MC contours; (c) pointwise variance error; (d) noise sweep.}
    \label{fig:spde_2d}
\end{figure}

Multi-window reuse of learned transition operators~\cite{wan2005adaptive,hou2006wiener} avoids global temporal basis growth across $S$ windows $[t_s, t_{s+1}]$ ($t_s = s\Delta T$) by drawing independent local Wiener coordinates $\bm{\xi}^{(s)} \sim \mathcal{N}(\bm{0}, \bm{I}_M)$ via
\begin{equation}
\begin{aligned}
    \hat{u}^{(s+1)}(x, t_s + \tilde{t}, \omega)
    &= \sum_{\bm{\alpha} \in \mathcal{J}_{M, P}} \hat{u}_{\bm{\alpha}}\big(x, \tilde{t};\; \hat{u}^{(s)}(\cdot, t_s, \omega),\, \bm{\theta}\big) \\
    &\qquad \times H_{\bm{\alpha}}\big(\bm{\xi}^{(s)}(\omega)\big), \qquad \tilde{t} \in [0, \Delta T].
\end{aligned}
    \label{eq:markov_rollout}
\end{equation}
Propagating $2{,}048$ draws across window boundaries without retraining lowers full-grid variance error to $7.24\%\text{--}8.97\%$ on $T_{\mathrm{long}} = 3.0$ Allen--Cahn ($2.7\text{--}3.1\times$ below single-window WCE) and holds $T_{\mathrm{long}} = 4.0$ advection--diffusion at $6.23\% \pm 2.23\%$ (Table~\ref{tab:markov_rollout}), while exchanging single-pass moment evaluation for ensemble sampling across windows. Because zero-retraining rollout feeds noise-broadened window states $\hat{u}^{(s)}(\cdot, t_s, \omega)$ back into an operator trained on band-limited ($K_{\mathrm{IC}} = 3$) initial profiles, input distribution shift contributes to multi-window error accumulation. Per-window audits confirm that out-of-band Fourier energy ($k > 3$) stays below $0.05\%$ across all three cases, while out-of-range states outside $[0.5, 1.5]$ reach $37.2\%$ by window~$4$ on advection--diffusion (versus at most $0.4\%$ in-distribution and $4.0\%$ OOD on Allen--Cahn) with bounded per-window variance errors (Table~\ref{tab:markov_rollout}). Figure~\ref{fig:spde_2d} visualizes the two-dimensional advection--diffusion test from Section~\ref{sec:2d_extension}, including the noise sweep against Exact 2D WCE.

\begin{table}[pos=!htbp]
\centering
\caption{\textbf{Zero-retraining Markovian rollout over $T_{\mathrm{long}} \in \{3, 4\}$ (Eq.~\eqref{eq:markov_rollout}, seeds $42$--$44$, $2{,}048$ draws/window).}}
\label{tab:markov_rollout}
{\scriptsize\setlength{\tabcolsep}{2.0pt}\setlength{\aboverulesep}{0.35ex}\setlength{\belowrulesep}{0.35ex}\renewcommand{\arraystretch}{0.95}%
\begin{tabular}{llcccc}
\toprule
Benchmark (Horizon) & Method (Zero Retrain) & $\mathrm{RelL}_2(\mathbb{E}) \downarrow$ & $\mathrm{RelL}_2(\mathrm{Var}) \downarrow$ & $\mathrm{RelL}_2(\mathrm{Var}_T) \downarrow$ & CPU Time \\
\midrule
Adv.--Diff.\ OOD ($\sigma{=}0.35, T{=}4, S{=}4$) & Single-Win WCE ($P{=}2$) & $\mathbf{0.0000}$ & $0.0711$ & $\mathbf{0.0352}$ & --- \\
Adv.--Diff.\ OOD ($\sigma{=}0.35, T{=}4, S{=}4$) & Direct $t$-Extrap.\ (No Rollout) & $1.0656{\pm}0.2045$ & $4.8187{\pm}1.1739$ & $9.4515{\pm}3.1769$ & --- \\
Adv.--Diff.\ OOD ($\sigma{=}0.35, T{=}4, S{=}4$) & \textbf{PI-WCE (3-tier Rollout)} & $0.0075{\pm}0.0019$ & $\mathbf{0.0623{\pm}0.0223}$ & $0.0586{\pm}0.0741$ & $2.13\,\mathrm{s}$ \\
\midrule
Allen--Cahn In-Dist ($\sigma{=}0.20, T{=}3, S{=}3$) & Single-Win WCE ($P{=}2$) & $0.0100$ & $0.2432$ & $\mathbf{0.0164}$ & --- \\
Allen--Cahn In-Dist ($\sigma{=}0.20, T{=}3, S{=}3$) & Direct $t$-Extrap.\ (No Rollout) & $0.4530{\pm}0.0456$ & $23.1393{\pm}2.9419$ & $15.6331{\pm}1.4034$ & --- \\
Allen--Cahn In-Dist ($\sigma{=}0.20, T{=}3, S{=}3$) & \textbf{PI-WCE (3-tier Rollout)} & $\mathbf{0.0074{\pm}0.0003}$ & $\mathbf{0.0897{\pm}0.0061}$ & $0.0300{\pm}0.0049$ & $18.49\,\mathrm{s}$ \\
\midrule
Allen--Cahn OOD ($\sigma{=}0.28, T{=}3, S{=}3$) & Single-Win WCE ($P{=}2$) & $0.0179$ & $0.2238$ & $\mathbf{0.0202}$ & --- \\
Allen--Cahn OOD ($\sigma{=}0.28, T{=}3, S{=}3$) & Direct $t$-Extrap.\ (No Rollout) & $0.4575{\pm}0.0462$ & $23.7669{\pm}3.0322$ & $15.5522{\pm}1.3696$ & --- \\
Allen--Cahn OOD ($\sigma{=}0.28, T{=}3, S{=}3$) & \textbf{PI-WCE (3-tier Rollout)} & $\mathbf{0.0156{\pm}0.0026}$ & $\mathbf{0.0724{\pm}0.0068}$ & $0.0561{\pm}0.0051$ & $17.78\,\mathrm{s}$ \\
\bottomrule
\end{tabular}%
}
\par\smallskip\noindent\parbox{\textwidth}{\footnotesize Adv.--Diff.\ OOD $\mathrm{RelL}_2(\mathrm{Var}_T)$ per seed ($42, 43, 44$): $0.1436, 0.0070, 0.0253$ ($2{,}048$-draw terminal spread at $T=4.0$). Per-window $\mathrm{RelL}_2(\mathrm{Var})$ (and out-of-range $[0.5, 1.5]$ share, out-of-band $k > 3$ energy): Adv.--Diff.\ $0.0734 \to 0.0402 \to 0.0653 \to 0.0605$ ($0.0 \to 37.2\%$, $\le 0.05\%$); Allen--Cahn In-Dist $0.0992 \to 0.0839 \to 0.0818$ ($\le 0.4\%$, $\le 0.03\%$); Allen--Cahn OOD $0.0897 \to 0.0597 \to 0.0642$ ($\le 4.0\%$, $\le 0.02\%$). Reference: exact WCE (Adv.--Diff.) and $10^4$-MC (Allen--Cahn); \textbf{bold} = best per block.}
\end{table}

\FloatBarrier

\bibliographystyle{elsarticle-num}
\bibliography{references}

\end{document}